\documentclass[nologo,numbers]{agibot-report}

\usepackage{amsmath,amssymb}
\usepgflibrary{svg.path}

\usepackage{booktabs}    
\usepackage{multirow}
\usepackage{colortbl}    
\usepackage{xfp}         
\usepackage{longtable}
\usepackage{placeins}
\usepackage{caption}
\usepackage{subcaption}  
\usepackage{microtype}
\usepackage{pifont}      
\usepackage{xspace}

\definecolor{revcolor}{HTML}{1D4ED8}

\definecolor{ruaOffText}{HTML}{2B2B2B}    
\definecolor{ruaSlowText}{HTML}{7A5B3A}   
\definecolor{ruaMedText}{HTML}{994B2B}    
\definecolor{ruaRTText}{HTML}{710014}     

\definecolor{ruaHeatFill}{HTML}{710014}   
\definecolor{ruaOffFill}{HTML}{52504D}
\definecolor{ruaSlowFill}{HTML}{A37B52}
\definecolor{ruaMedFill}{HTML}{C26D47}
\definecolor{ruaRTFill}{HTML}{710014}

\definecolor{ruaEmbBg}{HTML}{F4F4F5}      
\definecolor{ruaOverallBg}{HTML}{F5ECEE}  
\definecolor{ruaRuleCol}{HTML}{161616}    

\definecolor{ruaEmbSG}{HTML}{2B5C82}
\definecolor{ruaEmbDG}{HTML}{21655C}
\definecolor{ruaEmbSD}{HTML}{4C5086}
\definecolor{ruaEmbDD}{HTML}{734874}

\definecolor{ruaCapTS}{HTML}{6C6054}
\definecolor{ruaCapPE}{HTML}{252628}
\definecolor{ruaCapMP}{HTML}{650014}
\definecolor{ruaCapRC}{HTML}{BBC5C7}
\definecolor{ruaCapLH}{HTML}{AB8465}
\colorlet{ruaCapRCInk}{ruaCapRC!40!black}
\colorlet{ruaCapLHInk}{ruaCapLH!64!black}

\newcolumntype{V}{!{\color{ruaRuleCol!28}\vrule width 0.5pt}}

\newcommand{\ruaMark}[2]{%
  \makebox[1.04em][c]{%
    \raisebox{\dimexpr .32em-.5\height\relax}[0pt][0pt]{%
      \includegraphics[page=#1,width=#2]{image/logos/rua-model-marks.pdf}}}%
  \kern.28em\relax}
\newcommand{\ruaOpenAI}[1]{\ruaMark{1}{.91em}#1}
\newcommand{\ruaClaude}[1]{\ruaMark{2}{.89em}#1}
\newcommand{\ruaQwen}[1]{\ruaMark{3}{.89em}#1}
\newcommand{\ruaZhipu}[1]{\ruaMark{4}{.98em}#1}
\newcommand{\ruaDeepSeek}[1]{\ruaMark{5}{1.02em}#1}
\newcommand{\ruaPI}[1]{\ruaMark{6}{.89em}#1}
\newcommand{\ruaMiniMax}[1]{\ruaMark{7}{.96em}#1}
\newcommand{\ruaNvidia}[1]{\ruaMark{8}{1.04em}#1}
\newcommand{\ruaTsinghua}[1]{\ruaMark{9}{1.01em}#1}

\newcommand{\offline}{\textcolor{ruaOffText}{Offline}\xspace}
\newcommand{\onlineslow}{\textcolor{ruaSlowText}{Online-Slow}\xspace}
\newcommand{\onlinemedium}{\textcolor{ruaMedText}{Online-Medium}\xspace}
\newcommand{\onlinerealtime}{\textcolor{ruaRTText}{Online-Real-Time}\xspace}

\providecommand{\tbd}{\textcolor{ruaRuleCol!28}{--}}
\newcommand{\zval}[1]{\ifdim #1pt=0pt \textcolor{ruaRuleCol!34}{#1}\else #1\fi}
\newcommand{\hmCell}[4]{%
  \ifdim #2pt=0pt \textcolor{ruaRuleCol!34}{#4}\else
  \cellcolor{#1!\fpeval{round(min(24, max(2, (#2/#3)*24)), 0)}}#4\fi
}
\newcommand{\hmSR}[2]{\hmCell{#1}{#2}{25}{#2}}
\newcommand{\hmSc}[2]{\hmCell{#1}{#2}{35}{#2}}

\newcommand{\hmSRb}[2]{\hmCell{#1}{#2}{25}{\textbf{#2}}}
\newcommand{\hmScb}[2]{\hmCell{#1}{#2}{35}{\textbf{#2}}}

\newcommand{\affname}[2]{\mbox{\textsuperscript{#1}\kern1.25pt\textbf{#2}}}

\newcommand{\ruaTitleName}{RUABench}
\newcommand{\ruaTitleFirst}{A Real-Time Dynamic Manipulation}
\newcommand{\ruaTitleSecond}{Benchmark for Robot-Use Agents}
\title{\ruaTitleName: \ruaTitleFirst\space\ruaTitleSecond}

\author{RUABench Team}
\hypersetup{pdfauthor={RUABench Team}}

\ifPDFTeX
  \newcommand{\ruaCoverFont}{\rmfamily}
  \newcommand{\ruaFindTimes}[2]{%
    \ifdefined\ruaRegularFile\else
      \IfFileExists{#1}{\IfFileExists{#2}{%
        \def\ruaRegularFile{#1}\def\ruaBoldFile{#2}}{}}{}%
    \fi}
  \ruaFindTimes{times.ttf}{timesbd.ttf}
  \ruaFindTimes{Times_New_Roman.ttf}{Times_New_Roman_Bold.ttf}
  \ruaFindTimes{Times.TTF}{Timesbd.TTF}
  \ruaFindTimes{/usr/share/fonts/truetype/msttcorefonts/Times_New_Roman.ttf}%
               {/usr/share/fonts/truetype/msttcorefonts/Times_New_Roman_Bold.ttf}
  \ruaFindTimes{/usr/share/fonts/truetype/msttcorefonts/times.ttf}%
               {/usr/share/fonts/truetype/msttcorefonts/timesbd.ttf}
  \ifdefined\ruaRegularFile
    \pdfmapline{=utmr8r TimesNewRomanPSMT <8r.enc <\ruaRegularFile}
    \pdfmapline{=utmb8r TimesNewRomanPS-BoldMT <8r.enc <\ruaBoldFile}
    \renewcommand{\ruaCoverFont}{\fontfamily{utm}\selectfont}
  \else
    \PackageWarningNoLine{RUABench}{Times New Roman not found. Using template Times.\MessageBreak
       Add times.ttf and timesbd.ttf next to main.tex for Times New Roman}
  \fi
\else
  \newfontfamily\ruaCoverFont{Times New Roman}[Ligatures=TeX]
\fi
\newcommand{\ruaName}[2]{\mbox{\textbf{#1}\textsuperscript{#2}}}
\newcommand{\ruaLine}[1]{\hbox to\linewidth{\hfil#1\hfil}}
\newcommand{\ruaRow}[1]{\hbox to\linewidth{#1\hfil}}
\newcommand{\ruaSix}[7][0pt]{%
  \ruaRow{\makebox[.19\linewidth][l]{#2}\makebox[.163\linewidth][l]{#3}%
          \makebox[.166\linewidth][l]{#4}\makebox[\dimexpr.161\linewidth+#1\relax][l]{#5}%
          \makebox[\dimexpr.17\linewidth-#1\relax][l]{#6}#7}}
\newcommand{\ruaRole}[1]{{\rmfamily\bfseries\fontsize{10.2}{12}\selectfont\color{agiblue}#1}}
\newcommand{\ruaCoreEntry}[3]{%
  \hbox to .482\linewidth{%
    \makebox[.191\linewidth][l]{\ruaName{#1}{#2}}%
    {\fontsize{8.5}{11}\selectfont\color{black!80}#3}\hfil}}
\newcommand{\ruaCorePair}[2]{%
  \hbox to\linewidth{\strut #1\hfil
    {\color{agiblue!28}\vrule width .45pt}\hfil #2}}
\newcommand{\ruaCoreNames}{%
    \ruaCorePair%
      {\ruaCoreEntry{Peihong Wang}{8,10,*}{Architecture \& Core Codebase}}%
      {\ruaCoreEntry{Shengbang Liu}{1,2,*}{Benchmark Narrative \& Visualization}}%
    \ruaCorePair%
      {\ruaCoreEntry{Shengjie Ye}{1,20,*}{Closed-Loop Evaluation \& Baselines}}%
      {\ruaCoreEntry{Xingyu Liu}{9,*}{Dynamic Task \& Scenario Design}}%
    \ruaCorePair%
      {\ruaCoreEntry{Huanming Zhang}{1,*}{Experimental Protocol \& Analysis}}%
      {\ruaCoreEntry{Yuzhuo Miao}{8,17,*}{Expert Solvers \& Task Verification}}%
    \ruaCorePair%
      {\ruaCoreEntry{Mingjie Wei}{4,8,17,*}{Multi-Robot Teleoperation \& Data}}%
      {\ruaCoreEntry{Yixian Zhang}{1,2,*}{Project Conception \& Coordination}}}
\newcommand{\ruaContributors}{%
    \nointerlineskip\lineskiplimit=0pt
    \ruaSix%
      {\ruaName{Le Yu}{9}}%
      {\ruaName{Chang Ge}{19}}%
      {\ruaName{Haoyang Yu}{21}}%
      {\ruaName{Weiwen Zhu}{3,9}}%
      {\ruaName{Zhiyi He}{3,9}}%
      {\ruaName{Zhengye Du}{1}}%
    \ruaSix%
      {\ruaName{Tianlin Li}{14}}%
      {\ruaName{Yufan Chen}{18}}%
      {\ruaName{Bencheng Zhou}{9}}%
      {\ruaName{Lingkun Long}{9}}%
      {\ruaName{Yihan Xiao}{9}}%
      {\ruaName{Tianyi Wang}{9}}%
    \ruaSix%
      {\ruaName{Zhenyuan Zhou}{9}}%
      {\ruaName{Maocheng Zuo}{9}}%
      {\ruaName{Yutong Zhu}{9}}%
      {\ruaName{Wenhao Tang}{1,2}}%
      {\ruaName{Xudong Huang}{22}}%
      {\ruaName{Qixin Zeng}{11}}}
\newcommand{\ruaAdvisors}{%
    \nointerlineskip\lineskiplimit=0pt
    \ruaSix[11pt]%
      {\ruaName{Quanlu Zhang}{3}}%
      {\ruaName{Ao Zhou}{9}}%
      {\ruaName{Yang Ye}{4}}%
      {\ruaName{Xiao-Xiao Long}{16}}%
      {\ruaName{Lijun Yue}{5}}%
      {\ruaName{Weinan Zhang}{15}}%
    \ruaSix[11pt]%
      {\ruaName{Guanbin Li}{19}}%
      {\ruaName{Yufeng Yue}{10}}%
      {\ruaName{Yaodong Yang}{14}}%
      {\ruaName{Lun Li}{7}}%
      {\ruaName{Hongyang Li}{13}}%
      {\ruaName{Kaifeng Zhang}{4}}%
    \ruaSix[11pt]%
      {\ruaName{Jianfei Yang}{12}}%
      {\ruaName{Lin Shao}{11}}%
      {\ruaName{Liang Lin}{19}}%
      {\ruaName{Jianlei Yang}{9}}%
      {\ruaName{Boxun Li}{3}}%
      {\ruaName{Yu Wang}{1,3}}%
    \ruaSix[11pt]%
      {\ruaName{Wenbo Ding}{1,6}}%
      {\ruaName{Feng Gao}{2}}{}{}{}{}}
\newcommand{\ruaCorrespondingAuthor}{\ruaName{Chao Yu}{1,2}}
\newcommand{\ruaTypesetPage}{%
  \ruaCoverFont\edef\rmdefault{\csname f@family\endcsname}\normalfont
  \setlength{\parskip}{0pt}%
  \setlength{\parindent}{0pt}%
  \renewcommand{\textsuperscript}[1]{%
    \kern.4pt\raisebox{.44em}{\scalebox{.68}{\normalfont\textcolor{black!72}{##1}}}}}
\definecolor{ruaLogoBlack}{HTML}{0A0A0A}
\definecolor{ruaLogoRed}{HTML}{F20A0A}
\newcommand{\ruaTitleLogo}{%
  \resizebox{.320\linewidth}{!}{%
    \begin{pgfpicture}
      \pgftransformxscale{.1}\pgftransformyscale{-.1}%
      \pgfseteorule
      \pgfsetfillcolor{ruaLogoBlack}%
      \pgfpathsvg{M204.5,121.7
        C200.7,121.8 198.7,123.3 196.8,124.9
        C194.8,126.5 193.0,128.0 192.6,131.4
        C191.9,137.8 192.2,156.9 192.8,163.1
        C193.1,166.0 194.6,167.2 196.2,168.7
        C197.7,170.2 199.0,171.7 202.0,172.1
        C207.2,172.9 227.1,173.4 227.1,173.4
        C227.1,173.4 228.0,174.6 228.0,175.7
        C228.1,178.1 227.5,187.7 227.5,187.7
        C227.5,187.7 197.7,196.2 187.4,199.9
        C177.2,203.6 172.1,206.7 165.5,210.0
        C159.0,213.4 154.5,216.0 148.2,220.1
        C142.0,224.1 134.8,229.1 128.2,234.3
        C121.6,239.6 114.3,246.0 108.6,251.4
        C102.9,256.8 98.5,261.5 94.0,266.8
        C89.4,272.0 85.5,277.0 81.2,283.0
        C76.9,289.0 72.1,296.3 68.2,303.0
        C64.2,309.7 60.8,316.4 57.6,323.4
        C54.4,330.4 51.3,338.4 49.0,345.1
        C46.6,351.9 45.0,357.9 43.6,363.7
        C42.1,369.6 41.1,374.2 40.2,380.3
        C39.2,386.5 38.3,393.3 38.0,400.4
        C37.6,407.6 37.8,416.4 38.2,423.3
        C38.6,430.3 39.4,435.7 40.4,442.1
        C41.5,448.5 42.6,454.4 44.6,461.9
        C46.7,469.3 50.1,479.7 52.7,486.8
        C55.4,493.8 57.3,498.1 60.3,504.2
        C63.3,510.3 67.1,517.3 70.8,523.4
        C74.5,529.4 78.0,534.4 82.6,540.3
        C87.1,546.1 92.7,552.9 97.9,558.6
        C103.1,564.3 108.8,569.6 113.9,574.3
        C119.1,578.9 123.1,582.3 128.7,586.4
        C134.4,590.6 141.6,595.5 147.8,599.3
        C154.0,603.2 159.6,606.3 166.0,609.5
        C172.5,612.6 179.7,615.7 186.7,618.2
        C193.6,620.7 201.2,622.8 208.0,624.5
        C214.8,626.2 220.9,627.3 227.6,628.2
        C234.4,629.1 241.4,629.8 248.7,629.9
        C255.9,630.1 264.4,629.8 271.1,629.3
        C277.8,628.8 283.0,628.1 289.1,627.0
        C295.2,625.8 301.4,624.4 307.7,622.6
        C314.1,620.7 321.3,618.2 327.3,615.8
        C333.4,613.5 337.0,612.1 344.0,608.5
        C350.9,604.9 362.0,598.5 368.9,594.1
        C375.9,589.7 380.1,586.4 385.5,582.0
        C391.0,577.6 396.2,573.1 401.7,567.8
        C407.1,562.6 413.1,556.2 418.2,550.4
        C423.2,544.5 427.4,539.2 432.0,532.5
        C436.6,525.8 441.9,517.4 446.0,510.1
        C450.1,502.8 453.4,495.9 456.5,488.7
        C459.7,481.5 462.5,474.0 464.9,466.7
        C467.3,459.4 469.3,451.5 470.8,445.0
        C472.4,438.4 473.3,434.1 474.3,427.5
        C475.2,420.8 476.1,412.1 476.5,405.0
        C476.8,397.9 476.8,392.2 476.2,384.6
        C475.7,377.1 474.4,367.0 473.2,359.6
        C472.0,352.2 470.1,343.8 469.0,340.1
        C468.6,338.8 467.0,337.7 467.0,337.7
        L420.0,353.9
        C420.0,353.9 424.3,379.5 425.0,390.2
        C425.6,400.9 425.1,408.8 424.1,418.0
        C423.1,427.1 421.5,435.9 419.0,445.1
        C416.4,454.3 413.0,464.3 408.9,473.4
        C404.8,482.4 399.7,491.3 394.3,499.5
        C388.9,507.6 383.5,514.8 376.4,522.3
        C369.4,529.7 360.1,538.0 352.0,544.2
        C343.9,550.4 335.5,555.2 327.9,559.4
        C320.2,563.5 313.2,566.4 306.1,568.9
        C299.0,571.5 293.1,573.3 285.3,574.8
        C277.4,576.2 267.3,577.3 259.1,577.6
        C250.8,577.9 243.9,577.6 235.9,576.6
        C227.8,575.6 218.8,573.9 210.8,571.7
        C202.9,569.4 195.4,566.5 188.3,563.2
        C181.1,560.0 174.6,556.6 167.7,552.1
        C160.8,547.6 152.6,541.2 146.7,536.1
        C140.8,531.1 136.4,526.4 132.4,522.1
        C128.5,517.8 126.3,515.1 123.0,510.5
        C119.6,506.0 115.5,499.8 112.4,494.7
        C109.3,489.7 106.9,485.1 104.5,480.0
        C102.1,474.9 99.9,470.1 97.8,464.1
        C95.6,458.0 93.0,449.5 91.5,443.7
        C89.9,437.9 89.3,434.7 88.5,429.3
        C87.7,424.0 86.7,419.5 86.7,411.5
        C86.7,403.3 86.8,390.8 88.5,380.3
        C90.2,369.8 93.4,358.5 97.1,348.6
        C100.7,338.7 105.2,329.6 110.4,320.9
        C115.6,312.2 121.8,303.8 128.4,296.3
        C135.0,288.7 142.4,281.8 149.9,275.7
        C157.4,269.6 164.7,264.7 173.6,259.8
        C182.6,254.8 194.5,249.5 203.6,246.1
        C212.7,242.7 220.1,241.1 228.0,239.5
        C236.0,237.9 244.6,237.1 251.3,236.5
        C258.1,235.9 263.2,236.0 268.7,236.1
        C274.2,236.3 278.5,236.6 284.4,237.5
        C290.2,238.3 298.2,239.9 303.8,241.3
        C309.4,242.7 312.8,243.8 318.0,245.9
        C323.1,247.9 329.3,250.7 334.7,253.5
        C340.1,256.3 345.1,259.3 350.4,262.8
        C355.7,266.3 366.7,274.5 366.7,274.5
        C366.7,274.5 372.6,270.8 376.7,266.9
        C382.8,261.2 403.2,240.2 403.2,240.2
        C403.2,240.2 402.6,238.1 401.4,237.1
        C398.6,234.4 393.1,229.2 386.2,224.3
        C379.3,219.4 368.1,212.2 360.1,207.7
        C352.1,203.2 346.4,200.7 338.1,197.4
        C329.7,194.1 309.9,187.9 309.9,187.9
        C309.9,187.9 309.3,178.4 309.4,176.0
        C309.5,174.7 310.4,173.3 310.4,173.3
        C310.4,173.3 330.2,173.0 335.2,172.4
        C338.0,172.1 339.2,170.9 340.8,169.6
        C342.4,168.4 343.8,166.7 344.6,164.8
        C345.5,163.0 345.9,161.4 346.0,158.5
        C346.2,153.3 346.2,138.3 345.8,133.1
        C345.6,130.4 344.7,129.1 343.7,127.5
        C342.6,125.9 341.5,124.6 339.5,123.6
        C337.5,122.6 335.3,121.6 331.7,121.6
        C309.2,121.2 227.0,121.1 204.5,121.7Z}%
      \pgfusepath{fill}%
      \pgfsetfillcolor{ruaLogoRed}%
      \pgfpathsvg{M115.5,358.3
        C112.2,358.5 108.8,361.3 108.8,361.3
        C108.8,361.3 106.1,364.6 106.0,367.8
        C105.5,377.9 105.7,412.0 106.0,421.9
        C106.0,424.4 106.7,425.7 107.6,427.2
        C108.5,428.7 109.9,429.9 111.5,430.7
        C113.0,431.5 114.4,431.9 117.0,431.9
        C121.5,432.0 138.3,431.2 138.3,431.2
        C138.3,431.2 133.0,422.8 131.9,418.6
        C130.8,414.4 131.3,409.4 131.6,406.1
        C132.0,402.9 133.1,401.4 134.1,399.3
        C135.2,397.2 135.7,395.8 137.9,393.7
        C140.4,391.4 145.7,387.1 149.2,385.4
        C152.7,383.6 155.4,383.3 158.7,383.1
        C161.9,383.0 165.7,383.5 168.6,384.3
        C171.4,385.1 173.0,385.8 176.0,387.8
        C179.0,389.9 186.7,396.5 186.7,396.5
        L188.5,396.0
        C188.5,396.0 188.8,372.1 188.6,366.6
        C188.5,364.6 187.8,363.7 187.0,362.5
        C186.1,361.3 185.2,360.1 183.4,359.4
        C181.7,358.7 179.6,358.2 176.3,358.2
        C165.0,358.0 126.7,357.8 115.5,358.3Z
        M126.6,371.9
        C126.6,376.0 123.2,379.3 119.1,379.3
        C115.0,379.3 111.7,376.0 111.7,371.9
        C111.7,367.8 115.0,364.4 119.1,364.4
        C123.2,364.4 126.6,367.8 126.6,371.9Z
        M182.9,371.8
        C182.9,375.9 179.6,379.2 175.5,379.2
        C171.4,379.2 168.1,375.9 168.1,371.8
        C168.1,367.7 171.4,364.4 175.5,364.4
        C179.6,364.4 182.9,367.7 182.9,371.8Z
        M155.8,389.3
        C152.8,389.9 149.4,391.2 146.7,393.2
        C144.0,395.2 141.3,398.4 139.7,401.2
        C138.1,403.9 137.1,406.6 136.9,409.7
        C136.8,412.9 137.8,417.4 138.6,419.9
        C139.3,422.5 139.8,423.0 141.4,425.1
        C143.5,427.8 146.5,431.2 150.8,436.0
        C158.7,445.1 181.9,471.6 188.9,479.2
        C190.4,480.8 192.7,482.0 192.7,482.0
        C192.7,482.0 193.6,473.5 195.3,469.1
        C197.0,464.7 200.1,459.3 203.1,455.6
        C206.1,451.8 209.2,449.2 213.2,446.7
        C217.2,444.2 224.5,441.9 226.9,440.7
        C227.5,440.4 227.7,439.3 227.7,439.3
        C227.7,439.3 183.4,401.2 172.9,392.9
        C169.8,390.5 167.7,390.2 164.9,389.6
        C162.0,389.0 158.8,388.7 155.8,389.3Z
        M126.5,418.1
        C126.5,422.2 123.2,425.5 119.1,425.5
        C115.0,425.5 111.7,422.2 111.7,418.1
        C111.7,414.0 115.0,410.7 119.1,410.7
        C123.2,410.7 126.5,414.0 126.5,418.1Z
        M274.1,483.2
        C274.1,503.7 257.5,520.3 237.0,520.3
        C216.5,520.3 199.9,503.7 199.9,483.2
        C199.9,462.7 216.5,446.1 237.0,446.1
        C257.5,446.1 274.1,462.7 274.1,483.2Z
        M254.3,483.0
        C254.3,492.6 246.6,500.4 237.0,500.4
        C227.4,500.4 219.6,492.6 219.6,483.0
        C219.6,473.4 227.4,465.6 237.0,465.6
        C246.6,465.6 254.3,473.4 254.3,483.0Z}%
      \pgfusepath{fill}%
      \pgfsetfillcolor{ruaLogoRed}%
      \pgfpathsvg{M367.8,294.1
        L356.1,305.3
        C356.1,305.3 355.2,309.8 355.3,311.6
        C355.5,313.3 355.7,314.2 357.0,315.8
        C361.4,321.1 381.8,343.1 381.8,343.1
        C381.8,343.1 383.6,343.6 384.9,343.1
        C387.6,342.1 395.6,338.6 398.0,337.2
        C399.2,336.6 399.8,335.0 399.8,335.0
        C399.8,335.0 399.9,333.5 399.3,332.6
        C394.5,326.1 376.2,302.6 371.0,296.2
        C369.9,294.9 367.8,294.1 367.8,294.1Z
        M354.4,323.2
        C354.4,323.2 351.9,324.5 350.3,326.1
        C330.7,345.3 237.1,438.5 237.1,438.5
        L238.1,439.8
        C238.1,439.8 249.9,441.7 254.5,443.4
        C259.0,445.1 261.9,447.2 265.2,450.0
        C268.4,452.7 271.5,456.0 274.0,459.9
        C276.5,463.8 280.3,473.4 280.3,473.4
        C280.3,473.4 284.5,469.1 287.3,465.2
        C302.5,443.5 371.2,343.4 371.2,343.4
        C371.2,343.4 371.4,340.7 370.2,339.3
        C367.4,335.9 354.4,323.2 354.4,323.2Z}%
      \pgfusepath{fill}%
      \pgfsetfillcolor{ruaLogoRed}%
      \pgfpathsvg{M421.8,252.0
        C418.3,251.7 417.0,252.2 414.3,254.5
        C408.4,259.5 391.8,274.2 386.4,281.9
        C381.4,288.8 381.8,300.2 381.8,300.2
        C381.8,300.2 390.4,315.6 396.4,320.4
        C402.4,325.2 412.1,327.2 417.6,329.2
        C422.7,331.1 424.1,333.0 429.3,332.5
        C434.4,331.9 442.3,329.7 448.4,325.9
        C454.5,322.0 462.8,312.8 465.9,309.4
        C467.2,308.0 467.2,307.3 467.1,305.4
        C467.0,303.4 465.3,297.6 465.3,297.6
        L463.1,296.1
        C463.1,296.1 451.6,298.5 448.2,300.4
        C444.8,302.2 445.9,305.4 442.5,307.3
        C439.0,309.3 430.6,311.3 427.5,312.0
        C425.7,312.4 425.2,312.3 423.5,311.7
        C420.7,310.6 410.4,305.8 410.4,305.8
        L406.4,287.9
        C406.4,287.9 415.1,277.5 419.3,274.8
        C423.5,272.1 427.8,271.9 431.6,271.9
        C435.4,272.0 438.2,275.1 442.2,275.0
        C446.2,275.0 453.1,272.5 455.7,271.6
        C457.0,271.1 457.9,269.5 457.9,269.5
        C457.9,269.5 456.7,262.9 455.9,260.9
        C455.2,259.2 454.9,258.3 453.0,257.8
        C447.3,256.3 428.3,252.6 421.8,252.0Z}%
      \pgfusepath{fill}%
      \pgfsetfillcolor{ruaLogoBlack}%
      \pgfpathsvg{M554.5,328.0
        C552.7,328.0 550.7,329.2 550.7,329.2
        C550.7,329.2 548.8,333.7 547.6,337.4
        C539.5,361.9 513.0,443.3 502.4,476.2
        C493.9,502.7 487.1,524.8 484.0,535.2
        C483.6,536.6 484.0,538.5 484.0,538.5
        C484.0,538.5 485.6,539.4 487.0,539.4
        C495.3,539.5 524.3,539.6 533.7,539.4
        C537.9,539.4 543.0,538.5 543.0,538.5
        C543.0,538.5 562.0,474.8 566.1,461.6
        C566.5,460.4 567.9,459.4 567.9,459.4
        C567.9,459.4 571.2,459.0 572.5,459.0
        C573.8,459.0 574.8,459.1 575.6,459.5
        C576.4,459.9 576.8,460.4 577.5,461.4
        C585.7,474.9 625.1,540.4 625.1,540.4
        L698.5,540.4
        L698.9,538.8
        C698.9,538.8 697.4,535.9 695.9,533.6
        C687.7,520.8 649.8,462.3 649.8,462.3
        C649.8,462.3 650.7,461.1 651.7,461.0
        C655.6,460.6 667.3,460.7 672.8,460.0
        C678.3,459.3 680.7,458.5 684.8,456.6
        C689.0,454.7 693.9,451.8 697.7,448.6
        C701.5,445.3 704.5,442.2 707.5,437.3
        C710.5,432.5 713.1,428.0 715.8,419.6
        C719.3,408.9 726.5,383.3 728.7,373.2
        C730.0,366.8 729.7,363.2 728.8,358.7
        C727.9,354.2 725.3,349.2 723.5,346.0
        C721.6,342.8 720.0,341.5 717.6,339.6
        C715.3,337.6 712.1,335.6 709.3,334.2
        C706.6,332.8 704.5,331.9 701.2,331.0
        C697.8,330.0 694.7,328.7 689.3,328.5
        C664.8,328.1 577.6,327.9 554.5,328.0Z
        M595.8,372.7
        C594.8,372.7 593.8,373.6 593.8,373.6
        C593.8,373.6 593.0,374.8 592.7,375.8
        C590.6,382.3 583.0,406.0 581.2,412.7
        C580.8,414.0 581.7,415.7 581.7,415.7
        C581.7,415.7 631.1,416.4 642.8,415.9
        C647.1,415.7 649.1,414.4 651.8,412.6
        C654.4,410.8 656.7,409.2 658.5,405.0
        C660.6,400.4 663.6,389.1 664.3,384.7
        C664.8,381.8 663.7,380.1 662.8,378.4
        C661.8,376.7 660.5,375.3 658.5,374.3
        C656.6,373.3 654.5,372.7 651.0,372.6
        C640.5,372.3 605.4,372.6 595.8,372.7Z}%
      \pgfusepath{fill}%
      \pgfsetfillcolor{ruaLogoBlack}%
      \pgfpathsvg{M761.5,328.0
        C761.5,328.0 759.2,329.1 758.6,330.8
        C755.6,339.4 750.0,357.6 743.6,379.8
        C736.1,406.0 718.5,467.1 713.2,488.0
        C711.3,495.6 711.5,501.1 711.5,505.3
        C711.5,508.7 712.2,510.3 713.0,512.8
        C713.8,515.4 714.7,518.0 716.3,520.6
        C717.8,523.1 719.6,525.7 722.1,528.1
        C724.5,530.4 727.6,532.9 730.8,534.7
        C734.0,536.5 737.7,538.0 741.4,539.1
        C745.2,540.1 747.9,541.0 753.4,541.1
        C771.2,541.5 829.9,541.7 848.5,541.3
        C855.9,541.1 859.7,539.9 864.7,538.5
        C869.6,537.1 874.2,535.1 878.2,533.0
        C882.2,530.9 885.4,528.7 888.8,525.9
        C892.2,523.2 895.8,519.6 898.6,516.4
        C901.4,513.2 903.4,510.5 905.6,506.8
        C907.9,503.1 910.1,500.4 911.9,494.4
        C920.6,464.7 957.7,328.8 957.7,328.8
        C957.7,328.8 956.1,327.9 954.7,327.9
        C946.6,327.8 918.6,327.7 909.3,327.9
        C904.6,327.9 898.8,328.9 898.8,328.9
        C898.8,328.9 891.1,350.9 885.6,369.1
        C878.3,393.0 860.8,453.7 855.1,472.3
        C853.9,476.2 853.1,478.1 851.4,480.5
        C849.6,482.9 847.2,485.2 844.9,486.7
        C842.5,488.1 840.9,489.1 837.4,489.2
        C828.4,489.7 799.8,489.6 791.0,489.5
        C788.0,489.4 786.3,489.3 784.4,488.7
        C782.6,488.2 780.9,487.2 779.8,486.0
        C778.6,484.9 778.0,483.4 777.6,481.6
        C777.2,479.8 776.7,478.0 777.4,475.3
        C784.2,449.9 818.4,329.4 818.4,329.4
        C818.4,329.4 817.1,327.9 815.7,327.9
        C806.2,327.7 761.5,328.0 761.5,328.0Z}%
      \pgfusepath{fill}%
      \pgfsetfillcolor{ruaLogoBlack}%
      \pgfpathsvg{M1055.1,327.3
        C1045.6,327.3 1038.1,327.1 1034.0,327.4
        C1032.2,327.6 1031.4,327.8 1030.5,329.3
        C1012.9,356.8 949.6,458.7 928.6,492.8
        C917.5,510.9 909.1,525.8 904.7,533.5
        C903.3,535.8 901.9,538.7 901.9,538.7
        L902.3,540.6
        L967.6,540.5
        C967.6,540.5 984.9,508.7 989.0,501.8
        C989.9,500.3 990.8,499.7 992.0,499.1
        C993.2,498.6 994.4,498.6 996.3,498.6
        C1008.3,498.6 1064.0,498.9 1064.0,498.9
        C1064.0,498.9 1066.2,500.5 1066.4,502.5
        C1067.0,509.0 1067.6,531.9 1068.0,538.2
        C1068.1,539.4 1069.2,540.7 1069.2,540.7
        C1069.2,540.7 1118.8,541.2 1129.3,541.1
        C1130.8,541.1 1132.4,540.2 1132.4,540.2
        C1132.4,540.2 1134.0,527.7 1133.0,517.5
        C1129.5,482.3 1111.6,328.9 1111.6,328.9
        C1111.6,328.9 1110.1,327.4 1108.6,327.3
        C1099.1,327.1 1067.6,327.3 1055.1,327.3Z
        M1057.7,379.6
        C1057.7,379.6 1030.5,424.5 1023.7,436.2
        C1020.2,442.0 1017.7,446.8 1016.5,449.3
        C1016.1,450.2 1016.8,451.4 1016.8,451.4
        C1016.8,451.4 1052.3,451.9 1060.0,451.8
        C1061.5,451.8 1063.3,450.8 1063.3,450.8
        C1063.3,450.8 1062.0,419.1 1061.4,408.1
        C1060.7,397.8 1060.0,389.9 1059.4,385.1
        C1059.1,382.6 1057.7,379.6 1057.7,379.6Z}%
      \pgfusepath{fill}%
      \pgfsetfillcolor{ruaLogoBlack}%
      \pgfpathsvg{M1195.1,327.3
        C1193.1,327.3 1190.6,327.8 1190.6,327.8
        C1190.6,327.8 1189.2,328.8 1188.8,330.0
        C1185.6,341.1 1177.6,370.0 1171.4,394.2
        C1165.2,418.5 1156.1,455.6 1151.4,475.6
        C1147.4,492.8 1145.4,503.2 1143.4,513.9
        C1141.4,524.7 1139.4,540.1 1139.4,540.1
        C1139.4,540.1 1141.5,541.1 1143.3,541.1
        C1167.8,541.3 1259.5,541.7 1286.1,541.3
        C1293.7,541.2 1297.9,540.0 1302.8,538.6
        C1307.7,537.3 1311.8,535.5 1315.6,533.4
        C1319.3,531.3 1322.3,529.1 1325.4,526.2
        C1328.4,523.3 1331.3,520.0 1334.0,516.2
        C1336.7,512.4 1338.8,508.8 1341.3,503.5
        C1343.9,498.2 1347.2,490.3 1349.2,484.3
        C1351.1,478.4 1352.5,473.0 1353.2,468.0
        C1353.8,463.0 1353.7,458.3 1353.0,454.2
        C1352.3,450.1 1351.1,446.9 1348.9,443.3
        C1346.7,439.6 1340.0,432.5 1340.0,432.5
        C1340.0,432.5 1353.0,422.2 1356.9,418.4
        C1360.3,415.1 1361.3,412.6 1363.0,409.8
        C1364.7,407.0 1365.8,405.5 1367.0,401.5
        C1369.2,394.4 1374.8,374.7 1376.2,367.1
        C1377.2,362.0 1376.2,359.0 1375.5,355.7
        C1374.8,352.3 1373.7,349.8 1372.1,347.1
        C1370.5,344.4 1368.3,341.6 1366.0,339.5
        C1363.8,337.3 1361.2,335.6 1358.4,334.1
        C1355.5,332.6 1352.6,331.4 1348.9,330.3
        C1345.1,329.3 1341.7,327.9 1335.7,327.8
        C1310.1,327.3 1219.3,327.3 1195.1,327.3Z
        M1218.7,454.7
        C1217.5,454.7 1216.2,455.7 1216.2,455.7
        C1216.2,455.7 1215.3,457.3 1214.9,458.8
        C1213.5,464.3 1208.6,483.5 1207.6,489.1
        C1207.3,490.5 1208.6,492.2 1208.6,492.2
        C1208.6,492.2 1260.3,492.8 1272.3,492.2
        C1276.6,492.0 1278.7,490.6 1281.2,488.7
        C1283.7,486.8 1285.6,484.7 1287.1,480.6
        C1288.7,476.6 1290.2,468.0 1290.4,464.4
        C1290.6,461.9 1289.4,460.6 1288.3,459.2
        C1287.2,457.8 1285.7,456.7 1283.6,455.9
        C1281.5,455.1 1279.3,454.7 1275.6,454.6
        C1264.8,454.4 1228.6,454.5 1218.7,454.7Z
        M1238.5,372.7
        C1238.5,372.7 1236.7,373.7 1236.3,375.1
        C1234.7,379.9 1230.3,396.6 1229.0,401.8
        C1228.5,403.7 1228.2,406.2 1228.2,406.2
        L1229.8,407.4
        C1229.8,407.4 1282.7,407.3 1294.5,406.7
        C1297.5,406.5 1298.8,405.2 1300.5,404.0
        C1302.2,402.8 1303.6,402.2 1304.9,399.7
        C1306.5,396.7 1309.1,388.9 1309.9,385.8
        C1310.5,383.6 1310.2,382.2 1310.0,380.8
        C1309.8,379.4 1309.4,378.2 1308.7,377.2
        C1308.0,376.1 1307.0,375.1 1305.8,374.4
        C1304.6,373.6 1303.5,372.8 1301.4,372.8
        C1290.2,372.5 1238.5,372.7 1238.5,372.7Z}%
      \pgfusepath{fill}%
      \pgfsetfillcolor{ruaLogoBlack}%
      \pgfpathsvg{M1447.5,347.3
        C1438.0,347.8 1432.4,349.9 1426.8,351.6
        C1421.2,353.4 1418.1,355.2 1413.8,358.0
        C1409.5,360.7 1405.3,363.5 1401.2,368.0
        C1397.1,372.4 1392.5,378.3 1389.2,384.7
        C1385.9,391.0 1384.2,396.3 1381.3,406.2
        C1376.2,423.7 1362.6,473.5 1358.5,490.0
        C1356.9,496.6 1356.7,500.3 1356.9,505.0
        C1357.0,509.7 1358.3,514.6 1359.5,518.1
        C1360.6,521.5 1361.7,523.3 1363.6,525.6
        C1365.5,527.9 1368.1,530.2 1370.8,532.0
        C1373.6,533.8 1376.7,535.1 1379.9,536.2
        C1383.2,537.4 1385.6,538.7 1390.4,538.8
        C1413.0,539.2 1515.8,539.0 1515.8,539.0
        C1515.8,539.0 1517.2,537.8 1517.6,536.5
        C1519.4,531.0 1524.1,513.5 1526.2,506.0
        C1527.9,499.6 1529.3,494.5 1529.8,491.7
        C1530.0,490.6 1529.2,489.2 1529.2,489.2
        C1529.2,489.2 1447.9,489.0 1430.6,488.5
        C1428.3,488.5 1427.1,487.5 1425.8,486.7
        C1424.6,485.8 1423.7,484.9 1423.1,483.4
        C1422.5,482.0 1422.0,479.9 1422.0,478.0
        C1422.0,476.0 1422.6,473.2 1423.0,471.5
        C1423.4,469.8 1424.3,467.8 1424.3,467.8
        C1424.3,467.8 1425.9,466.8 1427.3,466.7
        C1446.3,466.4 1537.9,466.1 1537.9,466.1
        C1537.9,466.1 1554.0,413.3 1557.6,399.1
        C1559.6,391.3 1559.6,386.5 1559.6,381.3
        C1559.7,376.2 1558.8,371.8 1557.8,368.4
        C1556.8,364.9 1555.3,363.1 1553.6,360.9
        C1551.9,358.7 1550.2,357.0 1547.9,355.3
        C1545.6,353.6 1542.7,352.0 1539.7,350.8
        C1536.7,349.6 1533.7,348.7 1530.1,348.1
        C1526.4,347.5 1523.3,347.1 1517.7,347.0
        C1503.9,346.9 1462.6,346.5 1447.5,347.3Z
        M1455.8,396.3
        C1452.3,396.6 1450.7,397.8 1448.5,399.4
        C1446.3,400.9 1444.6,402.2 1442.7,405.5
        C1440.8,409.0 1438.1,416.5 1437.1,419.9
        C1436.3,422.5 1436.6,425.9 1436.6,425.9
        C1436.6,425.9 1478.8,426.6 1488.0,426.5
        C1489.8,426.4 1491.8,425.3 1491.8,425.3
        C1491.8,425.3 1496.8,410.8 1497.7,406.9
        C1498.2,404.7 1497.7,403.4 1497.2,402.0
        C1496.7,400.6 1496.3,399.4 1494.7,398.5
        C1493.0,397.5 1490.8,396.3 1487.3,396.1
        C1480.9,395.8 1462.3,395.8 1455.8,396.3Z}%
      \pgfusepath{fill}%
      \pgfsetfillcolor{ruaLogoBlack}%
      \pgfpathsvg{M1586.9,347.4
        C1586.9,347.4 1585.4,348.3 1585.0,349.5
        C1583.9,352.3 1582.5,357.6 1580.7,364.2
        C1572.4,395.8 1534.8,538.5 1534.8,538.5
        C1534.8,538.5 1536.3,539.4 1537.7,539.4
        C1546.2,539.5 1576.2,539.6 1586.0,539.4
        C1590.8,539.3 1596.5,538.3 1596.5,538.3
        L1631.9,402.8
        C1631.9,402.8 1633.5,401.4 1635.0,401.3
        C1641.2,401.0 1662.2,401.1 1669.0,401.3
        C1672.1,401.3 1674.0,401.4 1675.9,402.0
        C1677.7,402.5 1679.1,403.4 1680.3,404.5
        C1681.4,405.7 1682.3,407.3 1682.7,409.1
        C1683.2,410.9 1683.6,412.7 1683.0,415.5
        C1677.7,436.9 1651.4,537.8 1651.4,537.8
        L1652.5,539.1
        C1652.5,539.1 1654.5,539.4 1656.1,539.4
        C1666.5,539.3 1715.3,538.8 1715.3,538.8
        C1715.3,538.8 1746.6,423.6 1753.1,396.6
        C1755.2,388.1 1754.6,381.7 1754.6,377.2
        C1754.6,373.8 1753.8,372.2 1753.0,369.8
        C1752.2,367.5 1751.2,365.2 1749.7,363.1
        C1748.2,361.0 1746.5,359.0 1744.3,357.2
        C1742.1,355.4 1739.1,353.6 1736.5,352.4
        C1733.8,351.1 1731.9,350.4 1728.6,349.6
        C1725.3,348.8 1722.3,347.6 1716.9,347.5
        C1693.3,347.2 1586.9,347.4 1586.9,347.4Z}%
      \pgfusepath{fill}%
      \pgfsetfillcolor{ruaLogoBlack}%
      \pgfpathsvg{M1933.8,347.0
        C1915.3,347.0 1848.0,346.6 1826.5,347.7
        C1816.4,348.2 1811.3,350.6 1804.7,353.5
        C1798.1,356.5 1791.8,361.2 1787.0,365.5
        C1782.2,369.8 1779.0,374.5 1775.9,379.4
        C1772.9,384.4 1770.9,387.7 1768.7,395.2
        C1763.3,413.0 1748.3,469.2 1743.9,486.4
        C1742.5,491.6 1742.4,494.5 1742.2,498.3
        C1742.0,502.2 1742.1,506.0 1742.7,509.4
        C1743.3,512.9 1744.4,516.3 1745.7,519.1
        C1747.1,521.9 1748.0,523.8 1750.8,526.4
        C1753.6,528.9 1757.6,532.1 1762.6,534.2
        C1767.6,536.3 1772.3,538.7 1780.8,539.0
        C1801.6,539.9 1869.2,539.4 1887.7,539.3
        C1889.5,539.3 1891.6,538.4 1891.6,538.4
        C1891.6,538.4 1902.9,497.9 1905.1,489.3
        C1905.4,488.0 1904.8,486.4 1904.8,486.4
        C1904.8,486.4 1833.3,485.9 1818.1,485.5
        C1815.8,485.4 1814.7,484.5 1813.4,483.7
        C1812.2,482.9 1811.4,482.1 1810.7,480.8
        C1810.0,479.5 1809.5,477.8 1809.4,476.1
        C1809.2,474.5 1809.2,473.1 1809.8,470.7
        C1812.5,460.8 1821.9,427.4 1825.6,416.7
        C1827.3,411.6 1829.8,409.0 1832.0,406.5
        C1834.2,404.0 1836.2,403.0 1838.7,401.8
        C1841.1,400.7 1843.0,399.7 1846.8,399.6
        C1860.8,399.1 1923.1,398.9 1923.1,398.9
        C1923.1,398.9 1935.6,358.3 1937.9,349.8
        C1938.2,348.7 1937.4,347.5 1937.4,347.5
        C1937.4,347.5 1935.4,347.0 1933.8,347.0Z}%
      \pgfusepath{fill}%
      \pgfsetfillcolor{ruaLogoBlack}%
      \pgfpathsvg{M1974.2,279.7
        C1974.2,279.7 1972.2,281.1 1971.7,282.8
        C1966.4,300.7 1953.5,344.2 1942.9,386.7
        C1932.3,429.3 1908.0,538.3 1908.0,538.3
        C1908.0,538.3 1912.5,539.4 1916.3,539.4
        C1926.7,539.4 1970.0,538.5 1970.0,538.5
        L2003.3,402.8
        C2003.3,402.8 2005.0,401.5 2006.7,401.4
        C2014.2,401.1 2040.2,401.1 2048.3,401.3
        C2051.5,401.3 2053.3,401.7 2055.2,402.3
        C2057.1,402.9 2058.5,403.8 2059.6,404.9
        C2060.7,406.1 2061.3,407.3 2061.6,409.2
        C2062.0,411.1 2062.6,413.2 2061.9,416.4
        C2056.8,437.8 2031.2,538.1 2031.2,538.1
        C2031.2,538.1 2033.0,539.4 2034.7,539.4
        C2045.9,539.5 2098.4,538.9 2098.4,538.9
        C2098.4,538.9 2099.7,537.6 2100.0,536.2
        C2105.8,513.1 2127.5,425.7 2133.2,400.1
        C2135.0,392.3 2134.8,387.7 2134.4,382.4
        C2134.1,377.0 2132.8,371.7 2131.2,367.9
        C2129.7,364.2 2127.5,362.1 2125.1,359.7
        C2122.8,357.2 2120.4,355.1 2117.2,353.3
        C2114.0,351.5 2110.2,349.8 2106.2,348.6
        C2102.3,347.4 2097.9,346.7 2093.5,346.0
        C2089.1,345.4 2085.5,344.9 2079.8,344.7
        C2074.0,344.5 2068.4,344.2 2059.2,345.0
        C2048.8,346.0 2017.3,350.4 2017.3,350.4
        C2017.3,350.4 2016.6,348.6 2017.0,347.1
        C2020.0,335.4 2035.4,280.4 2035.4,280.4
        C2035.4,280.4 2033.6,279.5 2032.0,279.5
        C2021.8,279.4 1974.2,279.7 1974.2,279.7Z}%
      \pgfusepath{fill}%
      \pgfsetfillcolor{ruaLogoBlack}%
      \pgfpathsvg{M599.9,274.0
        C599.9,292.1 585.2,306.9 567.0,306.9
        C548.9,306.9 534.1,292.1 534.1,274.0
        C534.1,255.8 548.9,241.1 567.0,241.1
        C585.2,241.1 599.9,255.8 599.9,274.0Z}%
      \pgfusepath{fill}%
      \pgfsetfillcolor{ruaLogoBlack}%
      \pgfpathsvg{M689.2,274.0
        C689.2,292.2 674.5,307.0 656.3,307.0
        C638.1,307.0 623.3,292.2 623.3,274.0
        C623.3,255.8 638.1,241.0 656.3,241.0
        C674.5,241.0 689.2,255.8 689.2,274.0Z}%
      \pgfusepath{fill}%
      \pgfsetfillcolor{ruaLogoRed}%
      \pgfpathsvg{M777.7,274.1
        C777.7,292.1 763.1,306.7 745.0,306.7
        C727.0,306.7 712.4,292.1 712.4,274.1
        C712.4,256.0 727.0,241.4 745.0,241.4
        C763.1,241.4 777.7,256.0 777.7,274.1Z}%
      \pgfusepath{fill}%
    \end{pgfpicture}}}

\newcommand{\ruaOverview}[2]{%
  \hbox to\linewidth{\hss\includegraphics[width=#1]{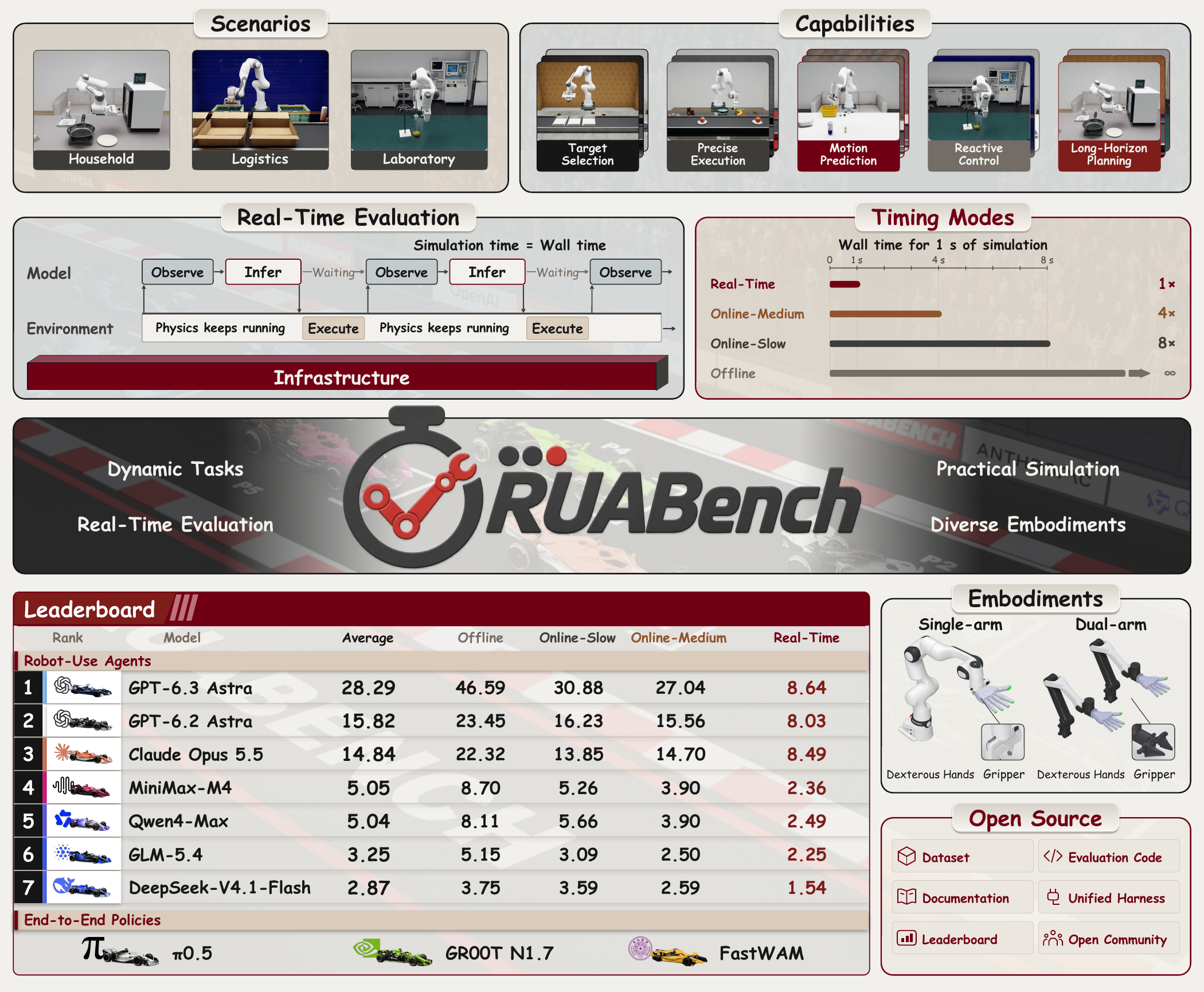}\hss}%
  \vskip 7pt\nointerlineskip
  \hbox to\linewidth{\hss\begin{minipage}{#2}%
    \captionsetup{type=figure,skip=0pt}%
    \caption[Overview of RUABench]{\textbf{Overview of RUABench.} RUABench evaluates dynamic robotic manipulation across 73 configurations spanning three scenarios (\emph{top left}) and five core capabilities (\emph{top right}). Its real-time infrastructure advances physics continuously during inference (\emph{middle left}) under four progressive timing modes from \offline{} to \onlinerealtime{} (\emph{middle right}). Across four single- and dual-arm gripper and dexterous embodiments alongside open-source datasets, code, and harness (\emph{bottom right}), the leaderboard (\emph{bottom left}) benchmarks robot-use agents and end-to-end policies under unified real-time constraints.}
    \label{fig:overview}%
  \end{minipage}\hss}}
\newcommand{\ruaAffiliations}[2]{%
  \begingroup
    \fontsize{#1}{#2}\selectfont
    \nointerlineskip\lineskiplimit=0pt
    \hbox to\linewidth{%
      \affname{1}{THU}\hfill%
      \affname{2}{Striding AI}\hfill%
      \affname{3}{Infinigence AI}\hfill%
      \affname{4}{Sharpa}\hfill%
      \affname{5}{Tencent Robotics X}\hfill%
      \affname{6}{Xspark AI}\hfill%
      \affname{7}{CAICT}\hfill%
      \affname{8}{ZGCA}\hfill%
      \affname{9}{BUAA}}%
    \hbox to\linewidth{%
      \affname{10}{BIT}\hfill%
      \affname{11}{NUS}\hfill%
      \affname{12}{NTU}\hfill%
      \affname{13}{HKU}\hfill%
      \affname{14}{PKU}\hfill%
      \affname{15}{SJTU}\hfill%
      \affname{16}{NJU}\hfill%
      \affname{17}{HIT}\hfill%
      \affname{18}{HUST}\hfill%
      \affname{19}{SYSU}\hfill%
      \affname{20}{SCU}\hfill%
      \affname{21}{SDU}\hfill%
      \affname{22}{BUPT}}%
  \endgroup}
\newcommand{\ruaLogo}[2]{%
  \raisebox{-.5\height}{\includegraphics[width=#1\linewidth]{image/logos/#2}}}
\newcommand{\ruaSvgLogo}[2]{%
  \raisebox{-.5\height}{\includegraphics[width=#1\linewidth,height=.044\linewidth,keepaspectratio]{#2}}}
\newcommand{\ruaLogoRow}[7]{%
  \hbox to\linewidth{%
    \makebox[.118\linewidth][l]{#1}\hfill%
    \makebox[.118\linewidth][c]{#2}\hfill%
    \makebox[.118\linewidth][c]{#3}\hfill%
    \makebox[.118\linewidth][c]{#4}\hfill%
    \makebox[.118\linewidth][c]{#5}\hfill%
    \makebox[.118\linewidth][c]{#6}\hfill%
    \makebox[.118\linewidth][r]{#7}}}
\newcommand{\ruaFrontLogos}{%
  \begingroup
    \nointerlineskip\baselineskip=0pt\lineskiplimit=0pt\lineskip=7pt
    \ruaLogoRow
      {\ruaLogo{.118}{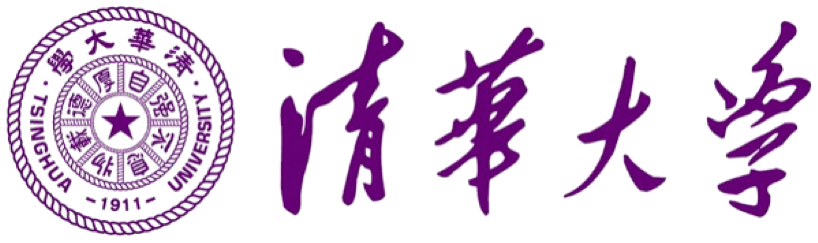}}%
      {\ruaSvgLogo{.118}{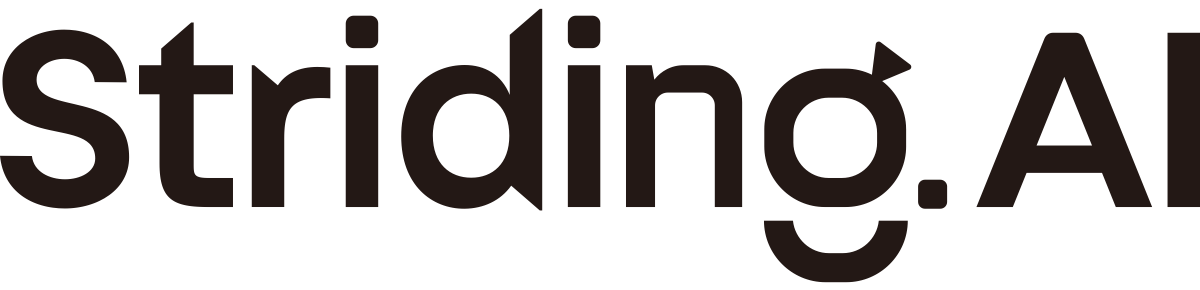}}%
      {\ruaLogo{.110}{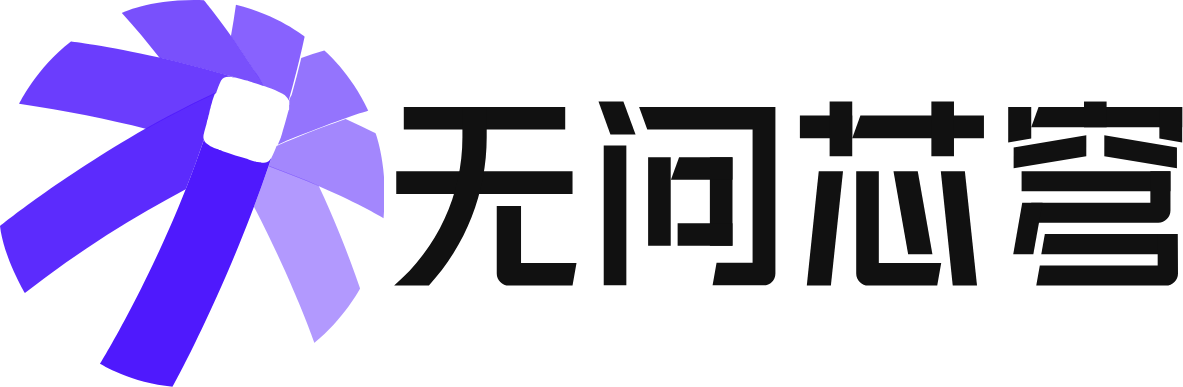}}%
      {\ruaLogo{.110}{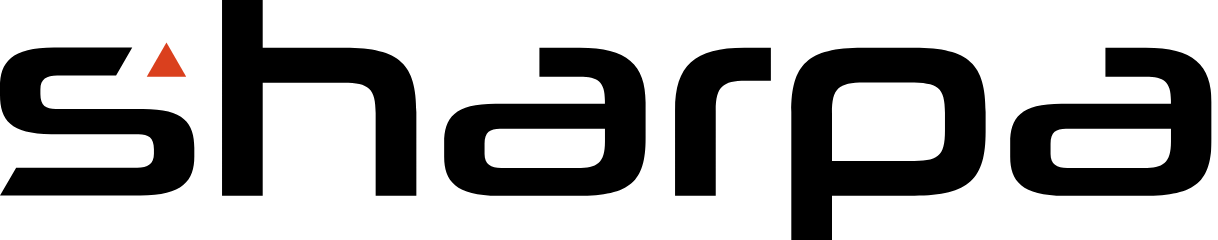}}%
      {\ruaSvgLogo{.110}{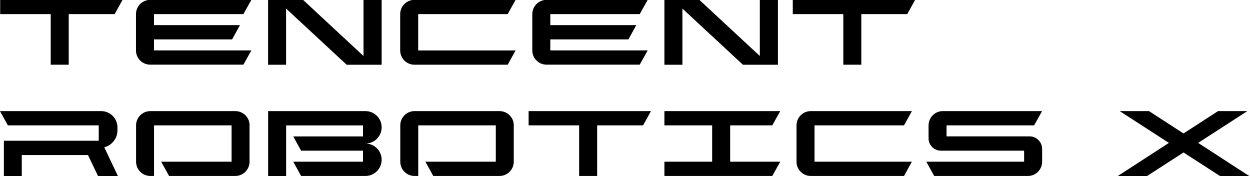}}%
      {\ruaLogo{.110}{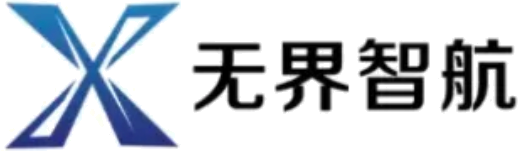}}%
      {\ruaLogo{.110}{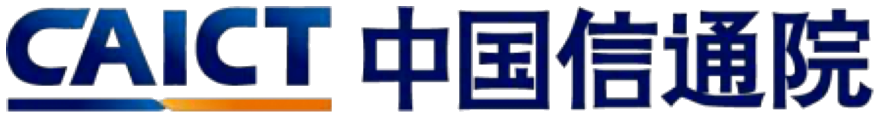}}%
    \ruaLogoRow
      {\ruaLogo{.114}{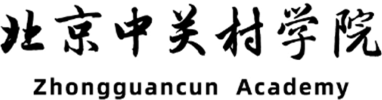}}%
      {\ruaLogo{.114}{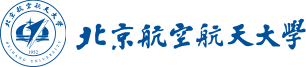}}%
      {\ruaLogo{.110}{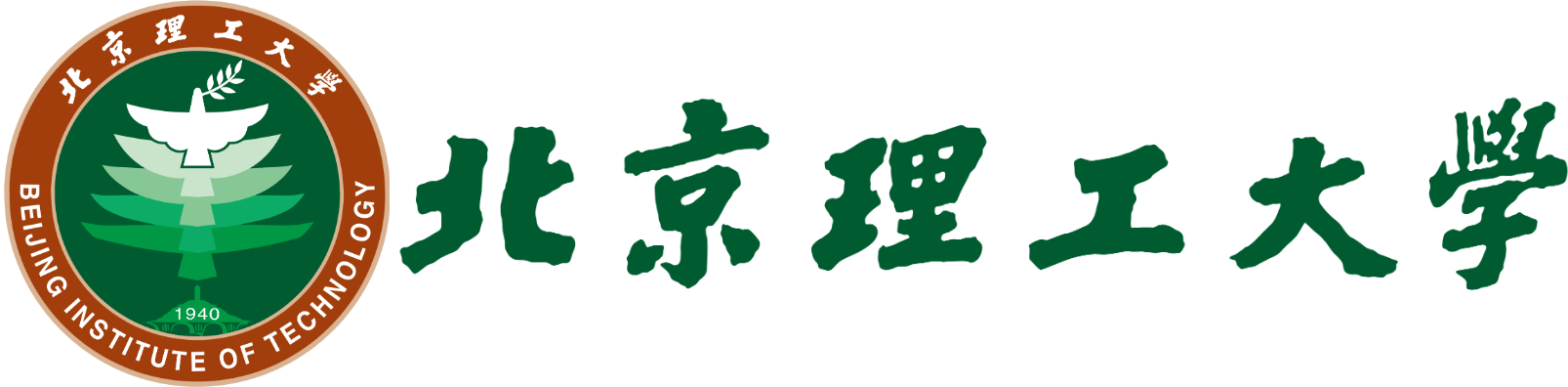}}%
      {\ruaLogo{.084}{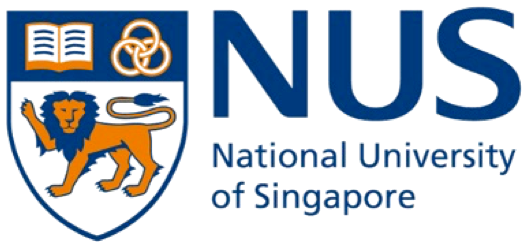}}%
      {\ruaLogo{.102}{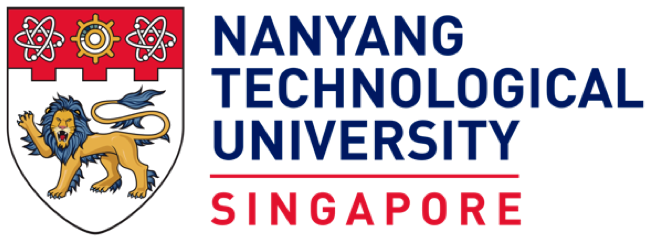}}%
      {\ruaLogo{.114}{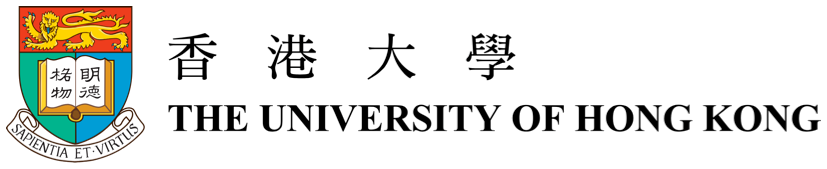}}%
      {\ruaLogo{.110}{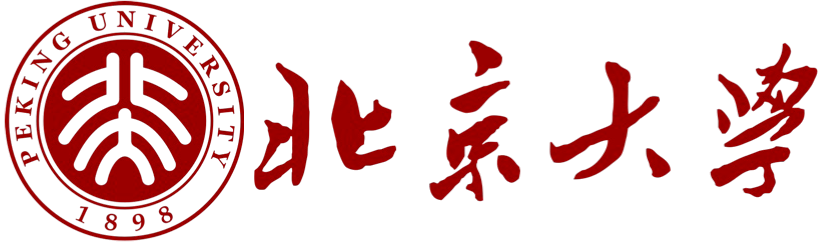}}%
    \hbox to\linewidth{%
      \ruaLogo{.110}{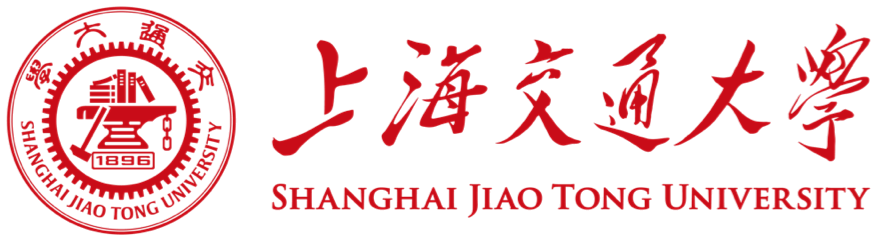}\hfill%
      \ruaLogo{.110}{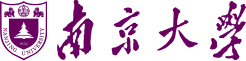}\hfill%
      \ruaLogo{.110}{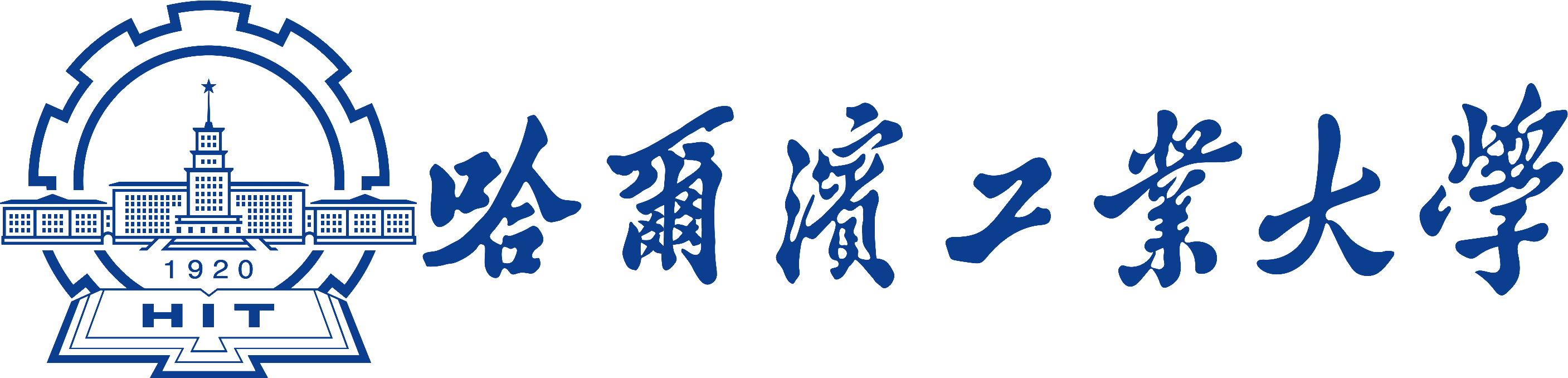}\hfill%
      \ruaLogo{.110}{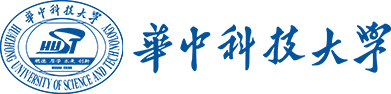}\hfill%
      \ruaLogo{.096}{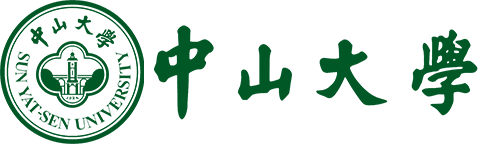}\hfill%
      \ruaLogo{.103}{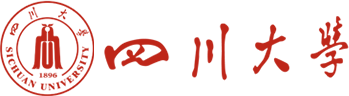}\hfill%
      \ruaLogo{.093}{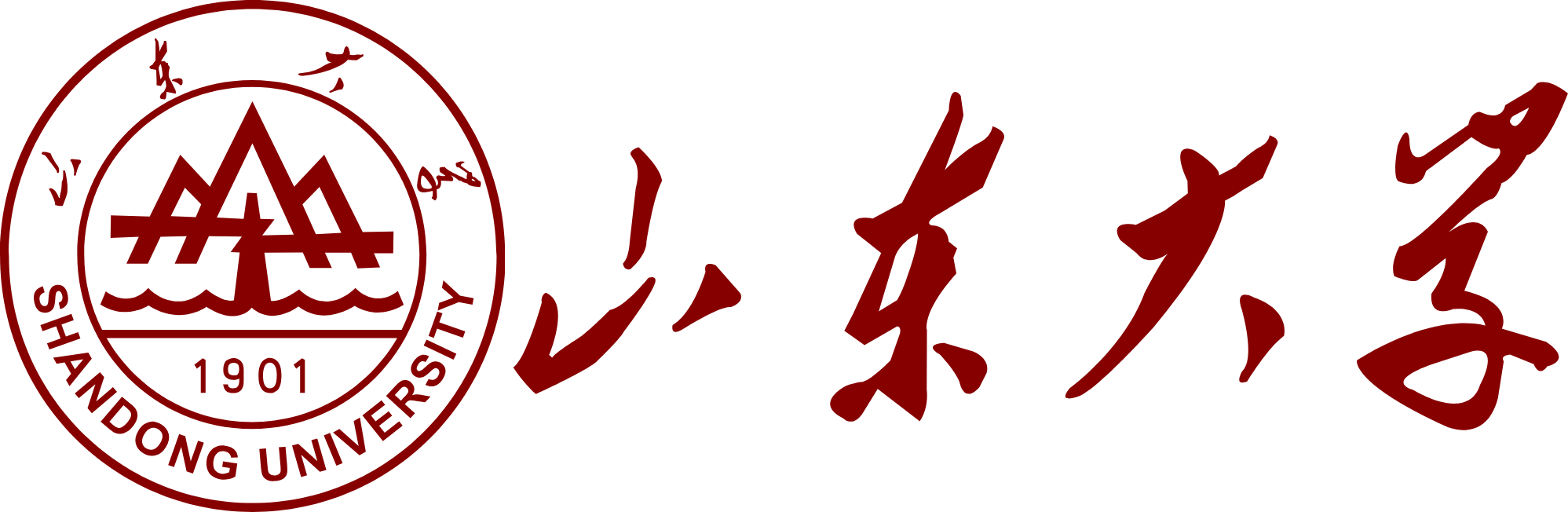}\hfill%
      \ruaLogo{.110}{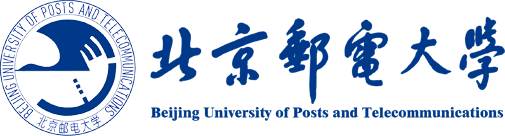}}%
  \endgroup}
\newcommand{\ruaAffiliationText}{\ruaAffiliations{9.65}{15.6}}
\newsavebox{\ruaInstitutionBox}
\newcommand{\ruaBuildInstitutionPanel}{%
  \sbox{\ruaInstitutionBox}{%
    \vbox{%
      \hsize=1.13\textwidth\linewidth=\hsize
      \ruaTypesetPage
      \offinterlineskip
      \ruaAffiliationText%
      \vskip 9pt
      \ruaFrontLogos
    }%
  }%
}
\newcommand{\ruaInstitutionPanel}{%
  \hbox to\linewidth{\resizebox{\linewidth}{!}{\usebox{\ruaInstitutionBox}}\hss}}
\newcommand{\ruaWebsiteURL}{https://ruabench.github.io/}
\newcommand{\ruaCodeURL}{https://github.com/RLinf/RUABench}
\newcommand{\ruaDatasetURL}{https://huggingface.co/datasets/RLinf/RUABench/tree/main/}
\newcommand{\ruaDocumentURL}{https://ruabench.github.io/docs/}
\colorlet{ruaWebRed}{agiblue}
\newcommand{\ruaWebIcon}{%
  \begin{tikzpicture}[x=1pt,y=1pt,baseline=-3.55pt,draw=ruaWebRed,line width=.68pt]
    \draw (0,0) circle[radius=5.45pt] (0,0) ellipse[x radius=2.45pt,y radius=5.45pt];
    \draw (-5.45,0)--(5.45,0) (-4.55,2.9)--(4.55,2.9) (-4.55,-2.9)--(4.55,-2.9);
  \end{tikzpicture}}
\newcommand{\ruaCodeIcon}{%
  \raisebox{-2.05pt}{\resizebox{12.3pt}{!}{%
    \begin{pgfpicture}
      \pgfsetfillcolor{ruaWebRed}%
      \pgftransformyscale{-1}%
      \pgfpathsvg{M 12 .297 c -6.63 0 -12 5.373 -12 12 0 5.303 3.438 9.8 8.205 11.385 .6 .113 .82 -.258 .82 -.577 0 -.285 -.01 -1.04 -.015 -2.04 -3.338 .724 -4.042 -1.61 -4.042 -1.61 C 4.422 18.07 3.633 17.7 3.633 17.7 c -1.087 -.744 .084 -.729 .084 -.729 1.205 .084 1.838 1.236 1.838 1.236 1.07 1.835 2.809 1.305 3.495 .998 .108 -.776 .417 -1.305 .76 -1.605 -2.665 -.3 -5.466 -1.332 -5.466 -5.93 0 -1.31 .465 -2.38 1.235 -3.22 -.135 -.303 -.54 -1.523 .105 -3.176 0 0 1.005 -.322 3.3 1.23 .96 -.267 1.98 -.399 3 -.405 1.02 .006 2.04 .138 3 .405 2.28 -1.552 3.285 -1.23 3.285 -1.23 .645 1.653 .24 2.873 .12 3.176 .765 .84 1.23 1.91 1.23 3.22 0 4.61 -2.805 5.625 -5.475 5.92 .42 .36 .81 1.096 .81 2.22 0 1.606 -.015 2.896 -.015 3.286 0 .315 .21 .69 .825 .57 C 20.565 22.092 24 17.592 24 12.297 c 0 -6.627 -5.373 -12 -12 -12}%
      \pgfusepath{fill}%
    \end{pgfpicture}}}}
\newcommand{\ruaDatasetIcon}{%
  \begin{tikzpicture}[x=1pt,y=1pt,baseline=-3.55pt,draw=ruaWebRed,line width=.78pt,line join=round]
    \draw (0,3.65) ellipse[x radius=4.95pt,y radius=1.85pt];
    \draw (-4.95,3.65)--(-4.95,-3.65) arc[start angle=180,end angle=360,x radius=4.95pt,y radius=1.85pt]--(4.95,3.65);
    \draw (-4.95,0) arc[start angle=180,end angle=360,x radius=4.95pt,y radius=1.85pt];
  \end{tikzpicture}}
\newcommand{\ruaBookIcon}{%
  \begin{tikzpicture}[x=1pt,y=1pt,baseline=-3.4pt,draw=ruaWebRed,line width=.82pt,line join=round]
    \draw (0,-4.65) .. controls (-1.7,-3.35) and (-4.4,-3.25) .. (-6.2,-3.8)
      -- (-6.2,4.35) .. controls (-4,4.9) and (-1.8,4.8) .. (0,3.5)
      .. controls (1.8,4.8) and (4,4.9) .. (6.2,4.35)
      -- (6.2,-3.8) .. controls (4.4,-3.25) and (1.7,-3.35) .. cycle;
    \draw (0,-4.65)--(0,3.5);
    \draw[line width=.52pt] (-4.8,2.3) .. controls (-3.4,2.5) and (-2.65,2.4) .. (-1.5,1.9)
      (4.8,2.3) .. controls (3.4,2.5) and (2.65,2.4) .. (1.5,1.9);
  \end{tikzpicture}}
\newcommand{\ruaResource}[3]{%
  \href{#1}{\hbox to .238\linewidth{%
    \rule[-8.4pt]{0pt}{24.5pt}%
    \hfil
    \textcolor{ruaWebRed}{%
      \raisebox{\dimexpr 3.85pt-.5\height+.5\depth\relax}{#2}}%
    \kern4.6pt\textcolor{black}{\textbf{#3}}%
    \hfil}}}
\newcommand{\ruaLinks}{%
  \hbox to\linewidth{%
    \ruaResource{\ruaWebsiteURL}{\ruaWebIcon}{Website}\hfill
    \ruaResource{\ruaCodeURL}{\ruaCodeIcon}{Code}\hfill
    \ruaResource{\ruaDatasetURL}{\ruaDatasetIcon}{Dataset}\hfill
    \ruaResource{\ruaDocumentURL}{\ruaBookIcon}{Document}}}
\newcommand{\ruaTeamLink}{\hyperlink{ruaTeamRoster}{\textcolor{black}{RUABench Team}}}

\newcommand{\ruaTitleRow}{%
  \ruaLine{\ruaTitleLogo}%
  \vskip 7.5pt
  \ruaLine{\bfseries\fontsize{20.5}{23}\selectfont\ruaTitleFirst}%
  \vskip 4pt
  \ruaLine{\bfseries\fontsize{20.5}{23}\selectfont\ruaTitleSecond}}
\newcommand{\ruaOverviewCover}{%
  \hbox to\textwidth{\hss
  \vbox to\textheight{%
    \hsize=1.19\textwidth\linewidth=\hsize
    \vskip -32pt plus .65fil
    \offinterlineskip
    \ruaTitleRow
    \vskip 9pt plus .50fil
    \ruaLine{\color{agiblue!36}\rule[3.5pt]{.163\textwidth}{.5pt}\kern12pt
      {\fontsize{14.25}{16}\selectfont\bfseries\ruaTeamLink}\kern12pt
      \rule[3.5pt]{.163\textwidth}{.5pt}}%
    \vskip 9pt plus .35fil
    \ruaInstitutionPanel
    \vskip 7.5pt plus .35fil
    {\fontsize{12.2}{14}\selectfont\ruaLinks}%
    \vskip 7.5pt plus .5fil
    \ruaOverview{.958\linewidth}{\linewidth}%
    \vskip -32pt plus .65fil}%
  \hss}}

\newcommand{\ruaTeamRoster}{%
  \par\addvspace{15pt}%
  \begingroup
    \ruaTypesetPage
    \nointerlineskip
    \vbox{%
      \offinterlineskip
      \hbox{\hypertarget{ruaTeamRoster}{}\pdfbookmark[1]{RUABench Team}{ruaTeamBookmark}}%
      \hbox to\linewidth{%
        \color{agiblue!36}\hyperlink{page.1}{{\color{agiblue}\bfseries\fontsize{14}{16}\selectfont RUABench Team}}\kern10pt
        \leaders\hrule height 3.8pt depth -3.35pt\hfill}%
      \vskip 9pt
      \ruaRow{\ruaRole{Core Contributors}\kern10pt
        {\fontsize{8.5}{10}\selectfont\color{black!72}%
        \textsuperscript{*}\kern1pt These authors contributed equally and are listed alphabetically by technical domain.}}%
      \vskip 3.5pt
      {\fontsize{9.7}{15.5}\selectfont\ruaCoreNames}%
      \vskip 7pt
      \ruaRow{\ruaRole{Contributors}}%
      \vskip 5.5pt
      {\fontsize{9.7}{13.5}\selectfont\ruaContributors}%
      \vskip 8pt
      \ruaRow{\ruaRole{Advisors}}%
      \vskip 5.5pt
      {\fontsize{9.7}{13.5}\selectfont\ruaAdvisors}%
      \vskip 8pt
      \ruaRow{\ruaRole{Corresponding Author}}%
      \vskip 5.5pt
      \ruaRow{{\fontsize{10.5}{12}\selectfont\ruaCorrespondingAuthor}}%
      \vskip 9pt
      \ruaRow{\ruaRole{Affiliations}}%
      \vskip 5.5pt
      \hbox to\linewidth{\resizebox{\linewidth}{!}{%
        \vbox{\hsize=1.13\textwidth\linewidth=\hsize
          \offinterlineskip\ruaAffiliationText}}\hss}%
      \vskip 9pt
      {\color{agiblue!36}\hrule height .45pt}}%
  \endgroup
  \par}

\renewcommand{\topfraction}{0.90}
\renewcommand{\textfraction}{0.08}
\hypersetup{pdftitle={RUABench: A Real-Time Dynamic Manipulation Benchmark for Robot-Use Agents}}
\begin{document}
\ruaBuildInstitutionPanel

\begingroup
  \ruaTypesetPage
  \thispagestyle{empty}%
  \ruaOverviewCover
\endgroup
\clearpage

\etocdepthtag.toc{body}
\reportcontents{\contentsname}{subsubsection}{none}
\clearpage

\raggedbottom 
\begingroup
\renewenvironment{abstract}{%
  \par\setlength{\parskip}{0pt}%
  \centerline{\large\bfseries\color{agiblue}\abstractname}%
  \vspace{7pt}%
  \setlength{\leftskip}{17pt}%
  \setlength{\rightskip}{17pt}%
  \fontsize{10}{12.8}\selectfont\noindent\ignorespaces
}{\par\vspace{4pt}}
\begin{abstract}
Robot-use agents powered by foundation models have emerged as a promising paradigm for general-purpose robotic manipulation, bringing strong reasoning and planning capabilities to physical tasks.
However, their substantial inference latency threatens reliable deployment in dynamic environments where scenes evolve continuously under finite temporal windows.
Existing manipulation benchmarks either freeze simulation during inference or approximate latency without capturing continuous closed-loop interaction, obscuring how decision delays govern execution.
To bridge this gap, we introduce the Robot-Use Agent Benchmark (\textbf{RUABench}), comprising 73 dynamic task configurations across household, logistics, and laboratory scenarios, four robot embodiments pairing single or dual arms with grippers or dexterous hands, and five core manipulation capabilities.
Across four progressive timing modes from offline execution to real-time pacing, RUABench binds physical simulation time to wall-clock inference latency so that action timing becomes a direct criterion for task success.
To sustain accurate real-time simulation, we introduce systematic runtime optimizations with strict timing monitoring and a unified non-blocking interface.
Evaluating representative robot-use agents and end-to-end policies reveals steep real-time degradation and complementary trade-offs between generalization and responsiveness across paradigms.
Our diagnostic analysis further shows that while deeper reasoning brings substantial gains under relaxed timing, its advantage over low-effort reasoning narrows sharply under real-time deadlines, as synchronous turn-based execution leaves most online time blocked on inference.
The project page is available at \url{https://ruabench.github.io/}.
\end{abstract}
\endgroup
\section{Introduction}
\label{sec:intro}

Driven by large-scale foundation models~\citep{driess2023palme,brohan2023rt2,pi0,pi2025pi05,bjorck2025gr00tn1,team2025geminirobotics}, robot-use agents have emerged as a promising paradigm for general-purpose robotic manipulation~\citep{fu2026capx,shi2026maestro,jia2026agentaspolicy,chu2026openrua,diao2026liberoagent}.
Moving beyond scripted controllers and end-to-end visuomotor policies~\citep{chi2023diffusionpolicy,zhao2023act,kim2024openvla,liu2025rdt}, these agents endow robots with high-level reasoning, task planning, and tool invocation to tackle open-ended physical tasks~\citep{ahn2022saycan,huang2022innermonologue,liang2022codeaspolicies,voxposer,singh2023progprompt,mu2024robocodex,shi2025hirobot,lu2026aspire,santos2026alrm}.
However, reliable physical deployment requires more than semantic correctness, as real-world environments continue to evolve while an agent deliberates.
Across household, logistics, and laboratory scenarios, objects move continuously~\citep{honda2026sweep}, physical and chemical processes progress over time, and task goals update mid-episode~\citep{jiang2026dtubench}, binding critical actions to finite temporal windows~\citep{zhan2026await}.
Consequently, the substantial inference latency of iterative reasoning directly threatens closed-loop execution, elevating action timing from an efficiency concern to a decisive criterion for task success~\citep{black2025rtc,tang2025vlash,wen2026vlalagbench}.

Despite these deployment demands, existing manipulation evaluations fall short at both the benchmark and system levels.
At the benchmark level, widely used static and agentic suites freeze the simulation clock while waiting for the next action~\citep{metaworld,rlbench,calvin,maniskill2,libero,robocasa,tao2025maniskill3,bigym,chen2025robotwin2,li2025labutopia,chen2026robodojo,yang2025embodiedbench,fu2026capx,diao2026liberoagent}.
Emerging dynamic suites remain similarly constrained: dynamic scene benchmarks still pause physics during queries~\citep{fang2026domino,huang2026mind2act}, whereas latency-replay protocols fast-forward delays only after blocking queries finish~\citep{wen2026vlalagbench,ren2026liberodynamic,zhao2026roboclock}, precluding live sensing during motion, in-flight preemption, and asynchronous control while leaving compositional tasks and dexterous embodiments unexamined.
At the system level, replacing paused or replayed clocks with live real-time simulation introduces three practical challenges: the runtime must isolate simulator clock lag and camera frame age from policy inference so simulator stalls do not corrupt outcomes~\citep{li2025simpler,wu2026realtimevla}, run multiple environments concurrently on one GPU because wall-clock episodes cannot fast-forward~\citep{tao2025maniskill3,chen2026robodojo}, and connect multi-second agents and high-frequency policies through one non-blocking interface~\citep{shi2025hirobot,bjorck2025gr00tn1,hu2026orchestrating,dey2026asynchronous}.
Closing these gaps requires treating real-time evaluation as a joint benchmark and system problem that couples continuous dynamics with decision latency under enforceable timing bounds and a shared non-blocking contract.

To this end, we introduce the Robot-Use Agent Benchmark (\textbf{RUABench}), a real-time dynamic manipulation benchmark designed to evaluate embodied systems under realistic temporal constraints, as shown in Figure~\ref{fig:overview}.
Specifically, grounded in household, logistics, and laboratory scenarios, RUABench comprises 73 dynamic task configurations across four embodiments covering single-arm and dual-arm platforms with grippers or dexterous hands.
We organize these tasks around five core manipulation capabilities, covering target selection, precise execution, motion prediction, reactive control, and long-horizon planning.
The suite pairs self-contained atomic tasks with compositional tasks that chain atomic skills without resetting the clock and cross-embodiment tasks that compare robot platforms under identical dynamics.
Crucially, rather than pausing the scene during inference, RUABench formally couples simulation time with wall-clock decision latency across four progressive timing modes, from \offline{} through \onlineslow{} and \onlinemedium{} to \onlinerealtime{}, preserving invariant task dynamics to expose how latency governs closed-loop control.

To meet these system demands, we build a real-time simulation infrastructure on NVIDIA Isaac Sim and Isaac Lab~\citep{nvidia2026isaacsim,mittal2025isaaclab}.
First, continuous timing monitoring bounds simulator clock lag and camera frame age at every control step, ensuring that task failures reflect slow policy reactions rather than simulator stalls or delayed frames.
Second, decoupling 200\,Hz physics from 20\,Hz ray-traced cameras and GPU motion planning, paired with targeted runtime optimizations, supports concurrent single-GPU execution while preserving task dynamics and contact fidelity.
Finally, to compare slow reasoning agents and 20\,Hz policies fairly on this moving world, a unified non-blocking interface enforces identical real-robot observations and pairs with a cross-embodiment agentic harness for visual 3D localization, unprivileged motion planning, and gripper or dexterous hand control.

Across this unified interface, we systematically evaluate representative robot-use agents and end-to-end policies on RUABench, showing that performance drops steeply from \offline{} to \onlinerealtime{}, large \offline{} advantages compress sharply under real-time deadlines, and agents and policies exhibit complementary trade-offs between generalization and responsiveness.
Diagnosing the bottlenecks behind these real-time drops and paradigm trade-offs, our analysis shows that deeper reasoning delivers large gains under relaxed timing, but its margin over low-effort reasoning narrows sharply as deadlines tighten.
Moreover, synchronous turn-based harnesses are primarily bottlenecked by inference blocking and repetitive state queries, while multi-stage long-horizon tasks remain challenging even without latency pressure.
RUABench is therefore designed not merely as a static leaderboard, but as a diagnostic evaluation loop for improving robotic manipulation in dynamic environments.
In summary, our main contributions are as follows:
\begin{itemize}[leftmargin=*, itemsep=2pt, topsep=3pt, parsep=0pt]
\item We introduce \textbf{RUABench}, covering 73 dynamic task configurations across three practical scenarios, four single- and dual-arm gripper and dexterous embodiments, and five manipulation capabilities, paired with four progressive timing modes that couple closed-loop success directly to wall-clock latency.
\item We build a \textbf{real-time simulation infrastructure} that combines step-level timing monitoring, decoupled runtime optimizations for concurrent single-GPU simulation with preserved contact fidelity, and a unified non-blocking interface with a cross-embodiment agentic harness.
\item We conduct \textbf{systematic evaluations} of representative robot-use agents and end-to-end policies on RUABench, characterizing key temporal, capability, and scheduling bottlenecks across paradigms. We also release the benchmark and maintain an open leaderboard for reproducible evaluation.
\end{itemize}
\section{Related Work}
\label{sec:related}

We review related work along two lines, covering generalist manipulation policy paradigms in Section~\ref{sec:policy-paradigms} and benchmarks and evaluation protocols in Section~\ref{sec:benchmarks-protocols}.

\subsection{Policy Paradigms}
\label{sec:policy-paradigms}

\noindent\textbf{End-to-End Policies.}
End-to-end visuomotor policies have evolved from visual imitation learning~\citep{chi2023diffusionpolicy,zhao2023act} to vision-language-action and world-action models.
Specifically, autoregressive vision-language-action models generate discrete action tokens from images and language~\citep{brohan2023rt2,kim2024openvla,pertsch2025fast}, whereas subsequent approaches introduce continuous action chunking~\citep{pi0,pi2025pi05,nvidia2026gr00tn17} and parallel decoding~\citep{kim2025oft} to improve control continuity and frequency.
Meanwhile, world-action models and video policies leverage predictive dynamics by extracting actions from generated videos~\citep{du2023unipi}, jointly modeling future observations and actions~\citep{wu2024gr1,zhu2025uwm,ye2026dreamzero}, or conditioning control on predictive visual features and planning at test time~\citep{hu2025vpp,jia2025video2act,liao2026genie,yuan2026fastwam,kim2026cosmospolicy}.
To speed up deployment, recent methods shorten inference latency via asynchronous execution and faster denoising~\citep{black2025rtc,wu2026realtimevla}.
However, each query still takes time, and predicted action chunks execute open-loop without new visual feedback.
Consequently, as scenes evolve continuously, these policies often act on outdated observations~\citep{tang2025vlash,xie2026dynamicvla,wen2026vlalagbench}.

\noindent\textbf{Robot-Use Agents.}
Building on foundation model reasoning, robot-use agents offer a complementary zero-shot paradigm combining multimodal planning with physical interaction.
Early hierarchical frameworks decouple high-level language planning from low-level skills to sequence manipulation primitives~\citep{ahn2022saycan,huang2022innermonologue,driess2023palme,song2023llmplanner,shi2025hirobot}, while code-as-policy methods directly synthesize executable programs over perception and motion APIs~\citep{liang2022codeaspolicies,singh2023progprompt,voxposer,mu2024robocodex,fu2026capx}.
More recently, agent-as-policy harnesses embed foundation models in iterative closed-loop execution that inspects live visual feedback and invokes manipulation tools~\citep{chu2026openrua,rpent2026,zhang2026harnessvla,si2026fewer,santos2026alrm,he2026multiagent,lu2026aspire,jia2026agentaspolicy}.
In practice, however, most agent harnesses execute synchronously, pausing the robot during multi-turn reasoning and repeated tool calls~\citep{fu2026capx,jia2026agentaspolicy}.
Even when planning runs asynchronously alongside skill execution~\citep{dey2026asynchronous}, multi-second model inference can still miss tight action windows~\citep{zhan2026await}.
RUABench evaluates robot-use agents and end-to-end policies together under identical real-time constraints to quantify these temporal bottlenecks.

\subsection{Benchmarks and Evaluation Protocols}
\label{sec:benchmarks-protocols}

\begin{table}[tb]
\centering
\caption{\textbf{Comparison with existing manipulation benchmarks.} Static, agentic, and dynamic suites are compared across task scale, scene dynamics, task design, robot embodiments, and wall-clock evaluation, contrasting paused clocks, latency replay, and live real-time execution across agents and policies. Checkmarks, half-circles, and crosses denote full, partial, and absent support.}
\label{tab:benchmark-comparison}
\begingroup
\fontsize{9}{10.8}\selectfont
\setlength{\tabcolsep}{3.4pt}
\renewcommand{\arraystretch}{1.16}
\setlength{\aboverulesep}{0pt}
\setlength{\belowrulesep}{0pt}
\setlength{\extrarowheight}{0.9pt}
\newcommand{\RUAHead}[1]{{\fontsize{9}{10.2}\selectfont\bfseries\begin{tabular}[c]{@{}c@{}}#1\end{tabular}}}
\newcommand{\RUAyes}{\textcolor{black!78}{\ding{51}}}
\newcommand{\RUAyesOurs}{\textcolor{ruaRTText}{\ding{51}}}
\newcommand{\RUAno}{\textcolor{black!26}{\ding{55}}}
\newcommand{\RUApart}{\tikz[baseline=-0.5ex]{%
  \fill[black!52] (0,0) ++(90:0.44ex) arc (90:270:0.44ex) -- cycle;%
  \draw[black!52, line width=0.45pt] (0,0) circle (0.44ex);}}
\newcommand{\RUAGrp}[1]{%
\midrule
\rowcolor{ruaEmbBg}%
\multicolumn{8}{@{}l}{\textit{\textbf{#1}}} \\
}
\resizebox{\linewidth}{!}{%
\begin{tabular}{@{} l V cccccc V c @{}}
\toprule
\RUAHead{Benchmark}
& \RUAHead{\#Tasks}
& \RUAHead{Scene\\Dynamics}
& \RUAHead{Task\\Composition}
& \RUAHead{Subtask\\Scoring}
& \RUAHead{Domain\\Randomization}
& \RUAHead{Embodiments}
& \RUAHead{Wall-Clock\\Evaluation} \\
\RUAGrp{Static Manipulation Benchmarks}
robosuite~\citep{zhu2020robosuite} & 9 & Static & \RUAno & \RUAno & \RUAyes & Single, Dual & \RUAno \\
Meta-World~\citep{metaworld} & 50 & Static & \RUAno & \RUAno & \RUAno & Single & \RUAno \\
RLBench~\citep{rlbench} & 100 & Static & \RUApart & \RUAno & \RUAyes & Single & \RUAno \\
CALVIN~\citep{calvin} & 34 & Static & \RUAyes & \RUAyes & \RUApart & Single & \RUAno \\
ManiSkill2~\citep{maniskill2} & 20 & Static & \RUAno & \RUAno & \RUApart & Single, Dual, Mobile & \RUAno \\
LIBERO~\citep{libero} & 130 & Static & \RUApart & \RUAno & \RUAno & Single & \RUAno \\
FurnitureBench~\citep{heo2023furniturebench} & 8 & Static & \RUApart & \RUAyes & \RUAno & Single & \RUAno \\
BEHAVIOR-1K~\citep{li2023behavior1k} & 1,000 & Static & \RUAyes & \RUAyes & \RUAyes & Dual, Mobile & \RUAno \\
THE COLOSSEUM~\citep{pumacay2024colosseum} & 20 & Static & \RUApart & \RUAno & \RUAyes & Single & \RUAno \\
RoboCasa~\citep{robocasa} & 100 & Static & \RUAyes & \RUAno & \RUAyes & Single, Mobile & \RUAno \\
BiGym~\citep{bigym} & 40 & Static & \RUApart & \RUAno & \RUAno & Dual, Mobile & \RUAno \\
VLABench~\citep{zhang2025vlabench} & 100 & Static & \RUAyes & \RUAyes & \RUAyes & Single & \RUAno \\
RoboTwin 2.0~\citep{chen2025robotwin2} & 50 & Static & \RUApart & \RUAno & \RUAyes & Dual\textsuperscript{*} & \RUAno \\
LabUtopia~\citep{li2025labutopia} & 30 & Static & \RUAyes & \RUAno & \RUApart & Single, Mobile & \RUAno \\
RoboDojo~\citep{chen2026robodojo} & 60 & Static & \RUApart & \RUAyes & \RUAyes & Dual\textsuperscript{*} & \RUAno \\
\RUAGrp{Agentic Manipulation Benchmarks}
EmbodiedBench~\citep{yang2025embodiedbench} & 228 & Static & \RUApart & \RUApart & \RUAno & Single & \RUAno \\
CaP-X~\citep{fu2026capx} & 187 & Static & \RUApart & \RUAno & \RUApart & Single, Dual\textsuperscript{*} & \RUAno \\
LIBERO-Agent~\citep{diao2026liberoagent} & 200 & Static & \RUAyes & \RUAyes & \RUAno & Single & \RUAno \\
\RUAGrp{Dynamic Manipulation Benchmarks}
DOMINO~\citep{fang2026domino} & 35 & Dynamic & \RUApart & \RUAno & \RUAyes & Dual\textsuperscript{*} & \RUAno \\
Mind2Act World~\citep{huang2026mind2act} & 30 & Dynamic & \RUAyes & \RUAyes & \RUAyes & Dual & \RUAno \\
VLALagBench~\citep{wen2026vlalagbench} & 4 & Dynamic & \RUAno & \RUAno & \RUAno & Single & Latency Replay (E2E) \\
LIBERO-Dynamic~\citep{ren2026liberodynamic} & 40 & Dynamic & \RUApart & \RUAno & \RUAno & Single & Latency Replay (E2E) \\
RoboClock~\citep{zhao2026roboclock} & 60 & Dynamic & \RUApart & \RUAyes & \RUApart & Dual & Latency Replay (RUA + E2E) \\
\midrule
\rowcolor{ruaRTText!7}
\textcolor{ruaRTText}{\textbf{RUABench (Ours)}} & \textbf{73} & \textbf{Dynamic} & \RUAyesOurs & \RUAyesOurs & \RUAyesOurs & \textbf{Single, Dual, Dex\textsuperscript{*}} & \textbf{Real-Time (RUA + E2E)} \\
\bottomrule
\end{tabular}}
\par\smallskip
\begin{minipage}{\linewidth}
\scriptsize\raggedright
\textbf{Notes:} \#Tasks uses each benchmark's reported unit (manipulation subset for EmbodiedBench; 73 tasks for RUABench). Half-circles denote subset-level, non-compositional, or limited support. \textit{Dex}: dexterous; \textsuperscript{*}: multi-embodiment evaluation.
\end{minipage}
\endgroup
\end{table}

\noindent\textbf{Static Manipulation Benchmarks.}
Standardized benchmarks have long anchored robotic manipulation evaluation, as summarized in Table~\ref{tab:benchmark-comparison}.
Early suites focused on single-stage tabletop skills for reinforcement and imitation learning~\citep{zhu2020robosuite,metaworld,rlbench,mandlekar2022robomimic,maniskill2}, while subsequent benchmarks expanded to language-conditioned long-horizon tasks, everyday scenes, and structured domain randomization~\citep{calvin,libero,heo2023furniturebench,li2023behavior1k,pumacay2024colosseum,robocasa,li2025simpler,zhang2025vlabench}.
More recent suites broaden GPU-parallel simulation, robot embodiment, and task taxonomy coverage for bimanual coordination, cross-embodiment transfer, and capability diagnosis~\citep{tao2025maniskill3,bigym,chen2025robotwin2,li2025labutopia,chen2026robodojo,wu2026atombench}, while complementary progress evaluators study failure recovery and progress tracking~\citep{liu2026robovalue,xu2026robodopamine2}.
Nevertheless, all of these static benchmarks pause physics during inference, decoupling decision latency from physical execution.

\noindent\textbf{Agentic Manipulation Benchmarks.}
With the rise of agents powered by foundation models, dedicated benchmarks evaluate multimodal planning, tool invocation, and code execution in robotic manipulation.
Early agentic suites assess instruction following and code-as-policy control across single-arm and dual-arm primitives~\citep{yang2025embodiedbench,fu2026capx}, and subsequent work adds structured subtask scoring over compositional tabletop tasks~\citep{diao2026liberoagent}.
However, these benchmarks still operate on static scenes with paused clocks, omit continuous physical dynamics and dexterous hands, and lack a unified real-time protocol comparing agents alongside end-to-end policies.

\noindent\textbf{Dynamic and Real-Time Benchmarks.}
Moving beyond static settings, recent benchmarks introduce moving targets, evolving physical processes, and mid-episode goal updates to test anticipatory and reactive control.
Specifically, dynamic scene suites still pause physics during model queries so moving objects freeze while actions are computed~\citep{fang2026domino,huang2026mind2act,xie2026dynamicvla,zhang2026movebench,li2026robodyna,jiang2026dtubench,honda2026sweep}, whereas latency-replay protocols fast-forward preset or measured delays only after paused queries finish, spanning single-arm policy suites~\citep{wen2026vlalagbench,ren2026liberodynamic,chen2026reflex,black2025rtc,tang2025vlash} and bimanual policy-and-agent suites~\citep{zhao2026roboclock}.
Furthermore, frameworks with continuous clocks step environments independently of inference across reinforcement learning, manipulation, and agentic control~\citep{ramstedt2019realtime,xiao2020thinking,liu2026motionforge,wang2026efe}, but target control formulations or narrow settings rather than standardized multi-embodiment benchmarks. 
Real-time digital agent benchmarks likewise focus on API environments outside the manipulation scope of Table~\ref{tab:benchmark-comparison}~\citep{froger2026gaia2,tang2026realtimebench,wen2026realtimereasoning}.
In contrast, RUABench runs physics continuously throughout reasoning and actuation under step-level timing bounds.
Because the world never freezes for blocking queries, this live real-time design goes beyond post-hoc delay replay to mirror physical deployment and enable live sensing during motion, in-flight preemption, and asynchronous dual-system control.
Paired with concurrent single-GPU simulation and four progressive timing modes, it standardizes wall-clock evaluation of both agents and end-to-end policies across 73 atomic, compositional, and cross-embodiment dynamic tasks spanning four gripper and dexterous embodiments, with subtask scoring and domain randomization.

\section{Robot-Use Agent Benchmark}
\label{sec:bench}

In this section, we present the specification of RUABench.
We first introduce the benchmark overview covering capability dimensions, embodiments, assets, scenarios, and skills in Section~\ref{sec:overview}, then detail the task construction splits and temporal dynamics in Section~\ref{sec:task-design}, and finally define the progressive timing modes and domain randomization settings in Section~\ref{sec:eval-settings}.

\subsection{Benchmark Overview}
\label{sec:overview}

\subsubsection{Task Suite and Capabilities}
\label{sec:capability-dimensions}

\begin{figure}[!htbp]
  \centering
  \includegraphics[
    width=\textwidth,
    height=0.85\textheight,
    keepaspectratio
  ]{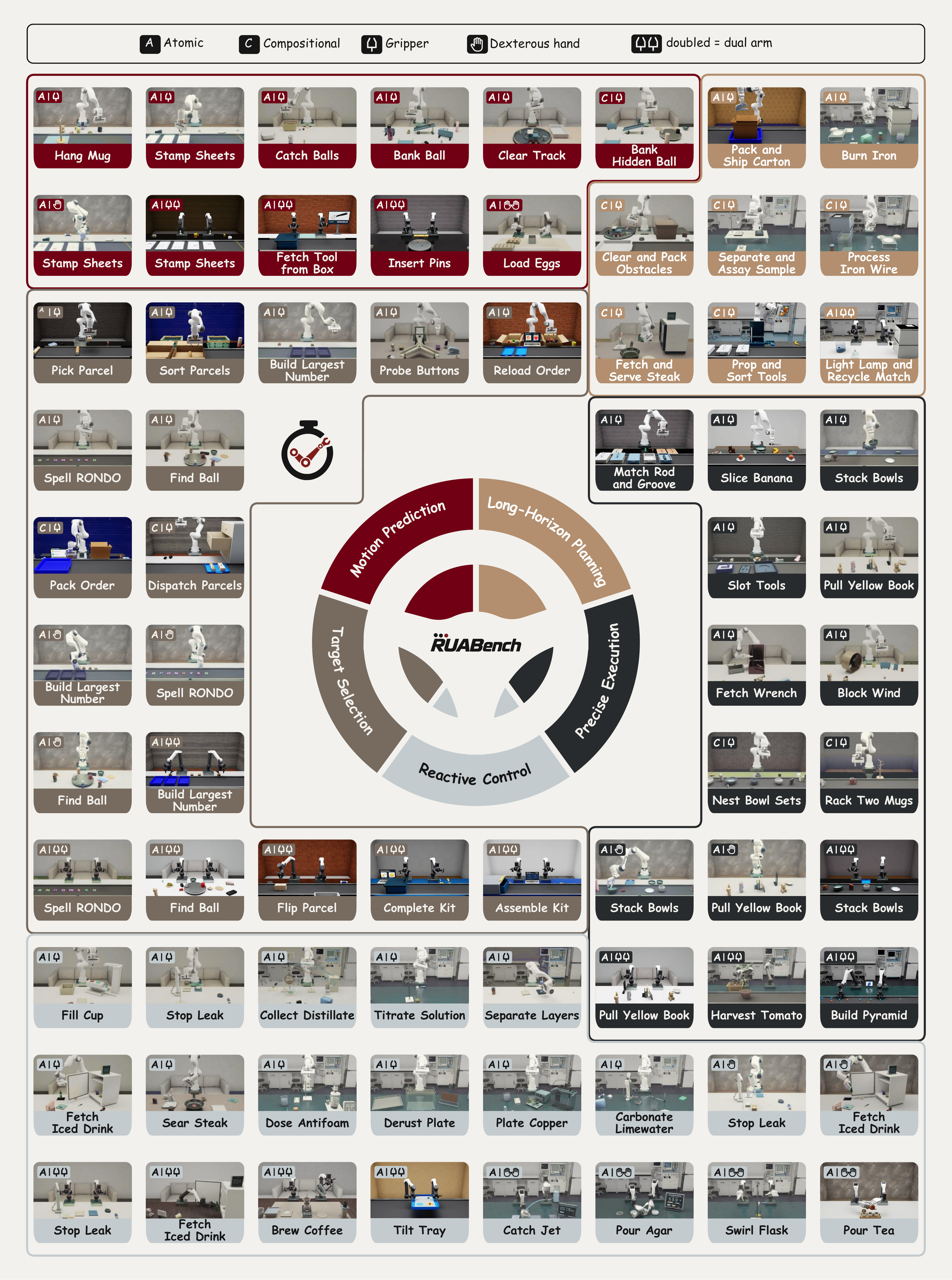}
  \caption{\textbf{Capability dimensions in RUABench.} The 73 dynamic task configurations are grouped by primary capability. The five colors correspond to Target Selection, Precise Execution, Motion Prediction, Reactive Control, and Long-Horizon Planning. Each card identifies the task as atomic (A) or compositional (C). Icons distinguish grippers from dexterous hands, with paired icons indicating dual-arm robots.}
  \label{fig:task-overview}
\end{figure}

As shown in Figure~\ref{fig:task-overview}, RUABench comprises 73 dynamic task configurations across 57 unique workflows spanning household, logistics, and laboratory scenarios.
We organize all 73 configurations into five capability dimensions to isolate distinct manipulation bottlenecks.
Each task receives one primary capability label representing its dominant requirement along with optional secondary tags for co-occurring demands, and every long-horizon planning task carries at least one secondary tag from the remaining four dimensions.

\noindent\textbf{Target Selection.}
Covering 18 configurations, this dimension evaluates target identification under visual ambiguity, partial observability, or changing specifications.
For example, in \textit{Reload Order}, an in-scene display revises the required items mid-episode, requiring the system to locate updated targets and revise its packing plan online.
Details of the target selection tasks are provided in Appendix~\ref{app:target_selection}.

\noindent\textbf{Precise Execution.}
These 15 configurations involve contact-rich manipulation demanding fine-grained motion control under strict spatial alignment and stability tolerances.
In \textit{Slice Banana}, for instance, the system must align the blade accurately with the fruit and maintain steady contact throughout slicing and transfer.
Details of the precise execution tasks are provided in Appendix~\ref{app:precise_execution}.

\noindent\textbf{Motion Prediction.}
Spanning 11 configurations, this dimension focuses on interacting with moving targets through trajectory prediction and preemptive interception.
In \textit{Catch Balls}, the system must anticipate the trajectories of five sequentially released balls, intercept at least three of them, and place them in the basket.
Details of the motion prediction tasks are provided in Appendix~\ref{app:motion_prediction}.

\noindent\textbf{Reactive Control.}
Encompassing 21 configurations, reactive control tests the regulation of continuous physical, chemical, or thermal processes through closed-loop visual monitoring and timely intervention.
For example, in \textit{Derust Plate}, the system tracks visual rust removal in an acid bath and withdraws the metal plate before over-etching occurs.
Details of the reactive control tasks are provided in Appendix~\ref{app:reactive_control}.

\noindent\textbf{Long-Horizon Planning.}
These 8 configurations span multi-stage workflows that coordinate dependent steps as intermediate states propagate across stages.
In \textit{Separate and Assay Sample}, earlier phase separation outcomes determine downstream titration targets, requiring consistent state tracking and execution across stages.
Details of the long-horizon planning tasks are provided in Appendix~\ref{app:long_horizon}.

\subsubsection{Embodiments, Assets, and Scenarios}
\label{sec:task-coverage}

\begin{figure}[tb]
  \centering
  \includegraphics[width=\linewidth]{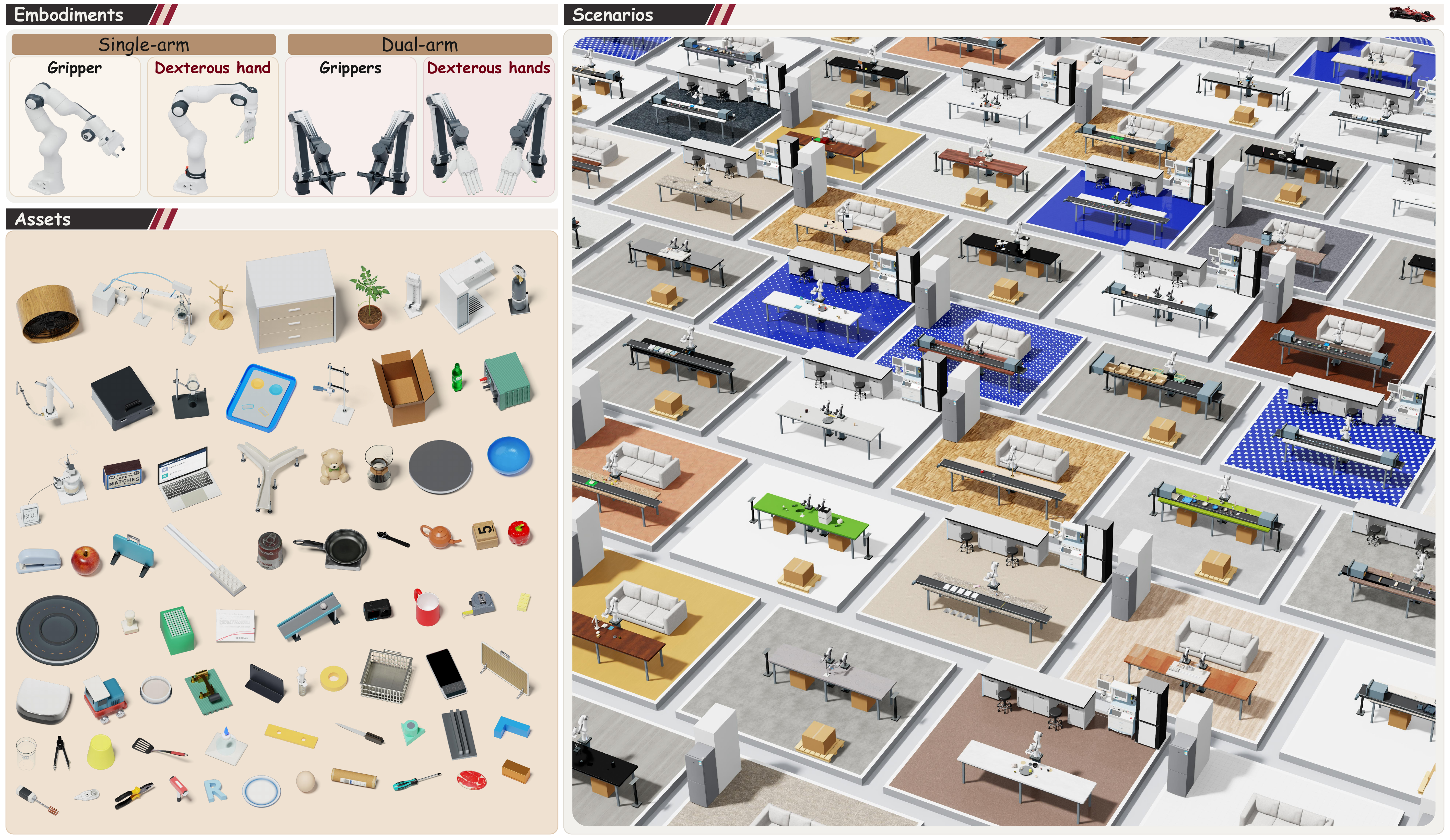}
  \caption{\textbf{Embodiments, assets, and scenarios in RUABench.} Top-left: four robot embodiments. Bottom-left: rigid, articulated, active, and continuous-process assets. Right: household, logistics, and laboratory scenarios across randomized visual appearances.}
  \label{fig:benchmark-assets}
\end{figure}

\noindent\textbf{Robot Embodiments.}
RUABench spans four robot platforms, comprising 42 configurations on a single-arm gripper, 8 on a single-arm dexterous hand, 18 on a dual-arm gripper, and 5 on a dual-arm dexterous hand.
Across these platforms, the benchmark pairs shared dynamic workflows instantiated across multiple embodiments with dedicated tasks tailored to bimanual coordination and multi-finger dexterity.
Detailed specifications of the robot platforms and simulation dynamics are provided in Appendix~\ref{app:sim-foundation}.

\noindent\textbf{Interactive Assets.}
As shown in the bottom-left panel of Figure~\ref{fig:benchmark-assets}, task objects span four functional categories: rigid manipulable items, articulated mechanisms, active workspace devices, and continuous process apparatus.
These include everyday household and packaging items, cabinets, drawers, and hinged containers, as well as active devices such as conveyors, fans, hotplates, and in-scene displays alongside laboratory apparatus including burettes, acid baths, beakers, and separatory funnels.
Details of asset preparation are provided in Appendix~\ref{app:asset_processing}.

\noindent\textbf{Task Scenarios.}
As shown in the right panel of Figure~\ref{fig:benchmark-assets}, RUABench grounds its tasks in three practical scenarios, namely household, logistics, and laboratory, under varied visual appearances and robot platforms.
Household tasks involve cooking, serving, and table organization with moving or heated objects; logistics tasks cover parcel sorting, order packing, and conveyor schedules with mid-episode updates; and laboratory tasks encompass continuous physical and chemical procedures such as titration, distillation, and acid etching.
The visual background varies independently: \textit{Pick Parcel}, for example, remains a logistics task whether executed against the Home, Warehouse, or Laboratory background.
Across these scenarios, our single-GPU runtime supports concurrent real-time evaluation while preserving contact and visual fidelity, as detailed in Section~\ref{sec:concurrent-runtime}.

\subsubsection{Skill Diversity}
\label{sec:skill-diversity}

\begin{figure}[tb]
  \centering
  \includegraphics[width=\textwidth]{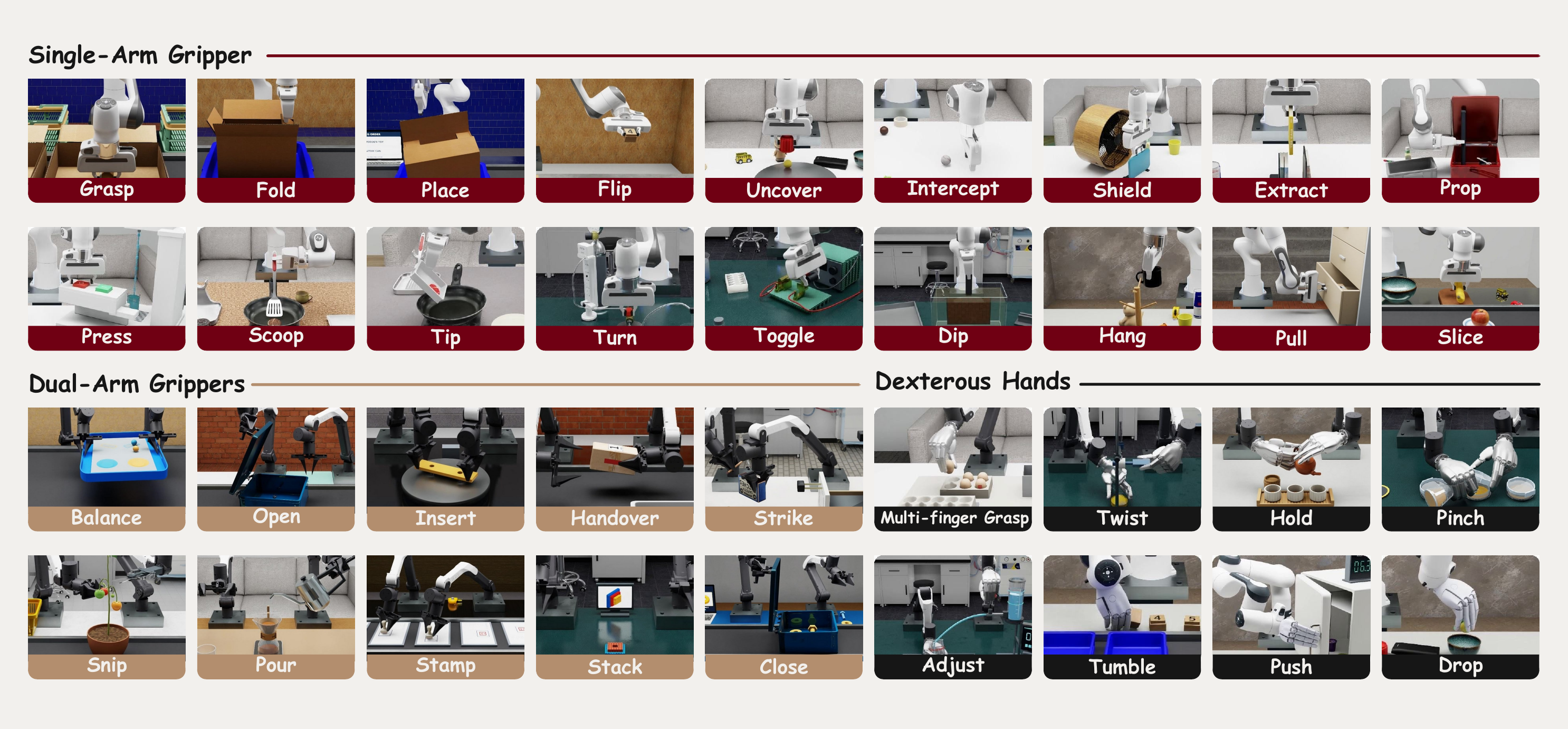}
  \caption{\textbf{Skill diversity in RUABench.} All 36 manipulation skills grouped by embodiment: 18 single-arm gripper, 10 dual-arm gripper, and 8 dexterous-hand skills.}
  \label{fig:skill-diversity}
\end{figure}

As shown in Figure~\ref{fig:skill-diversity}, RUABench encompasses 36 representative manipulation skills grouped by robot embodiment.
Single-arm gripper tasks cover 18 skills involving contact-rich tool use and dynamic interaction, including grasping, folding, flipping, uncovering, scooping, dipping, slicing, toggling switches, and intercepting moving targets.
Dual-arm gripper tasks introduce 10 bimanual coordination skills, including balancing, pouring, handover, stamping, snipping, and synchronized insertion or stacking.
Dexterous hand tasks cover 8 multi-finger and in-hand control skills, including multi-finger grasping, pinching, twisting, tumbling, pushing, and in-hand adjustment.

\subsection{Task Design}
\label{sec:task-design}

\subsubsection{Task Construction}
\label{sec:task-construction}

\begin{figure}[tb]
  \centering
  \includegraphics[width=\textwidth]{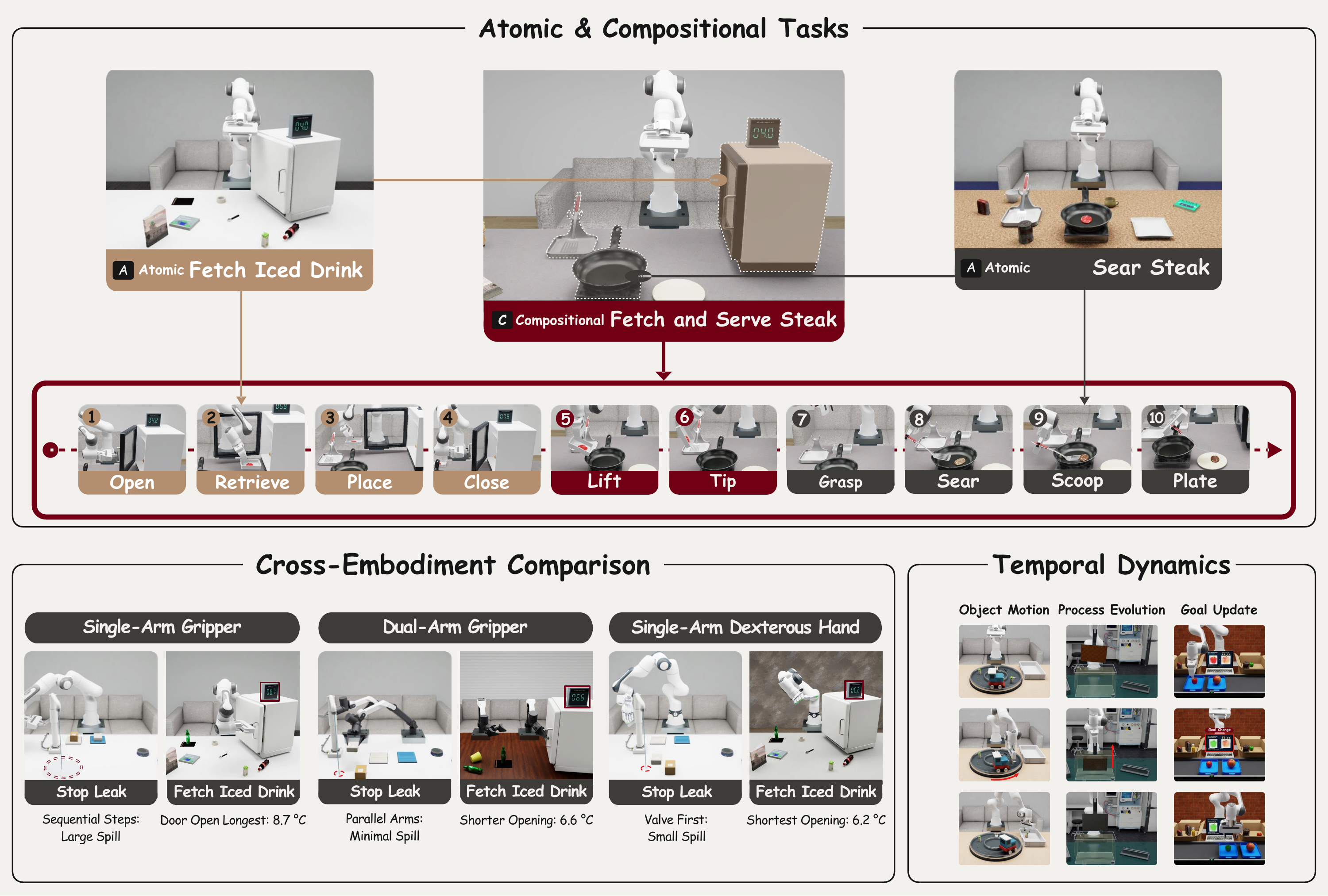}
  \caption{\textbf{Task design in RUABench.} Top: compositional tasks chain atomic skills without resetting physical state or simulation time. Bottom-left: shared workflows compare embodiments under identical dynamics. Bottom-right: object motion, process evolution, and mid-episode goal updates define finite action windows.}
  \label{fig:task-design}
\end{figure}

As illustrated in the top and bottom-left panels of Figure~\ref{fig:task-design}, RUABench organizes its 73 task configurations into atomic, compositional, cross-embodiment, and dedicated dual-arm and dexterous splits.

\noindent\textbf{Atomic Tasks.}
The atomic split consists of 32 single-arm gripper tasks, each defining a self-contained dynamic workflow over core manipulation skills and temporal constraints.
Covering all five capability dimensions across household, logistics, and laboratory scenarios, these tasks serve both as standalone evaluation units and as building blocks for compositional workflows and cross-embodiment variants.

\noindent\textbf{Compositional Tasks.}
Following prior evaluations of skill composition~\citep{calvin,wu2026atombench}, we test whether familiar skills transfer to unseen sequences.
Our 10 held-out compositional tasks chain dependent subtasks into multi-stage workflows within a single episode while keeping all required skills within the atomic set.
Because episodes do not reset between stages, intermediate physical states and elapsed simulation time propagate continuously.
For example, as shown in the top panel of Figure~\ref{fig:task-design}, \textit{Fetch and Serve Steak} chains \textit{Fetch Iced Drink} and \textit{Sear Steak} across 10 steps coupling cabinet temperature, steak doneness, and elapsed time.

\noindent\textbf{Cross-Embodiment Tasks.}
To isolate robot embodiment under identical dynamic conditions, 8 shared atomic tasks are instantiated across the single-arm gripper, single-arm dexterous hand, and dual-arm gripper platforms, adding 16 matched configurations.
Because completion is verified strictly from environment states and temporal constraints rather than reference trajectories, each platform can adopt strategies suited to its kinematics.
As shown in the bottom-left panel of Figure~\ref{fig:task-design}, parallel dual-arm coordination minimizes spillage in \textit{Stop Leak}, while faster manipulation in \textit{Fetch Iced Drink} lowers peak cabinet temperature from $8.7\,^{\circ}\mathrm{C}$ on a single-arm gripper to $6.6\,^{\circ}\mathrm{C}$ on a dual-arm gripper and $6.2\,^{\circ}\mathrm{C}$ on a single-arm dexterous hand.

\noindent\textbf{Dedicated Tasks.}
Completing the 73 configurations, RUABench includes 10 dedicated dual-arm gripper tasks and 5 dedicated dual-arm dexterous hand tasks whose workflows require bimanual coordination or multi-finger control.
The dual-arm gripper tasks focus on synchronized pouring, bimanual balancing and alignment, moving-container assembly, and snipping under tight timing constraints, whereas the dual-arm dexterous hand tasks emphasize fine-grained multi-finger manipulation such as loading eggs, swirling flasks, and pouring tea or agar.

\subsubsection{Temporal Dynamics}
\label{sec:temporal-dynamics}

\noindent\textbf{Sources of Dynamics.}
As shown in the bottom-right panel of Figure~\ref{fig:task-design}, every task in RUABench evolves continuously in simulation time through one or more of three mechanisms.
\textbf{Object Motion} moves targets such as parcels on conveyors, rolling balls, liquid streams, and vehicles along tracks, requiring timely interception and stable placement.
\textbf{Process Evolution} updates physical, chemical, or thermal states continuously, either autonomously from episode start or in response to robot actions such as acid etching in \textit{Derust Plate}, titration, or searing food.
\textbf{Goal Updates} revise task specifications mid-episode through in-scene displays, such as the target change in \textit{Reload Order}, requiring online plan updates before the deadline.

\noindent\textbf{Action Windows.}
These dynamics bind each critical action to a finite temporal window~\citep{zhan2026await}, where acting too early violates preconditions and acting too late misses the target or causes irreversible failure such as overshooting a titration endpoint.
Physical inertia is preserved throughout execution, requiring systems to anticipate trajectories and terminate processes preemptively to account for residual motion, reaction, or heat.
Because internal process variables and update schedules remain privileged simulator state, systems must infer window boundaries solely from visual cues such as liquid levels, color transitions, rust removal, and in-scene gauges.
When multiple dynamic events overlap, systems must also prioritize competing deadlines.
Under online evaluation, simulation time continues to advance during inference, so decision latency directly shrinks the remaining action window as formalized in the timing modes below.

\subsection{Evaluation Settings}
\label{sec:eval-settings}

\subsubsection{Timing Modes}
\label{sec:timing-modes}

RUABench evaluates systems under four progressive timing modes that keep dynamics, actuation parameters, and deadlines fixed in simulation time. While \offline{} pauses simulation during inference, the three online modes enforce a target real-time factor $\rho\in\{1/8,1/4,1\}$, measured in simulated seconds per wall-clock second~\citep{chen2026reflex}.

Suppose an action window has $W$ simulated seconds remaining when a camera frame is captured.
Let $A$ denote the wall-clock frame-delivery delay and $\tau$ the wall-clock deliberation time from frame delivery to command submission.
At target rate $\rho$, this wall-clock delay consumes $\rho(A+\tau)$ simulated seconds, leaving a remaining simulation window
\begin{equation}
  W' = \max\bigl(0,\; W - \rho(A + \tau)\bigr),
  \qquad W' > 0 \iff A + \tau < \frac{W}{\rho}.
  \label{eq:remaining-window}
\end{equation}
Equivalently, slower online modes stretch the wall-clock reaction budget $W/\rho$ to $8W$ and $4W$ before reaching $W$ in \onlinerealtime{}, while the robot must still complete physical execution before the window closes.
Section~\ref{sec:sim-platform} details how we check clock lag and frame age.

\noindent\textbf{\offline{} (Step-Based).}
Simulation pauses during inference and advances only during action execution or explicit waiting.
This latency-free setting establishes a reference baseline for quantifying degradation under online time pressure.

\noindent\textbf{\onlineslow{} ($\rho = 1/8$).}
Simulation advances continuously at one-eighth of real time during both inference and execution, imposing mild temporal pressure.
Allocating eight seconds of wall-clock time per simulated second preserves wide reaction margins for slower robot-use agents while still penalizing prolonged stalling.

\noindent\textbf{\onlinemedium{} ($\rho = 1/4$).}
Simulation advances continuously at one-quarter of real time, allocating four seconds of wall-clock time per simulated second.
This intermediate mode narrows valid action windows and exposes how multi-step reasoning delays trigger missed interceptions and process overshoots.

\noindent\textbf{\onlinerealtime{} ($\rho = 1$).}
Simulation advances synchronously with wall-clock time, coupling decision latency directly to evolving task dynamics in real time.
Every second spent on inference consumes one second of the physical action window, demanding fast closed-loop perception and execution.

\subsubsection{Domain Randomization}
\label{sec:domain-randomization}

To evaluate visual robustness under identical physical dynamics, RUABench applies deterministic randomization along two axes while keeping collisions, task fixtures, and temporal deadlines strictly invariant.

\noindent\textbf{Visual Perturbations.}
At the start of each episode, the benchmark randomizes surface textures and distractor placement~\citep{tobin2017domain,pumacay2024colosseum} using fixed seeds while preserving the underlying contact geometry and temporal schedules.

\noindent\textbf{Scene Backgrounds.}
In addition to local appearance variations, the surrounding room environment can be switched across three interchangeable visual scene backgrounds: Home adapted from ArtVIP~\citep{jin2026artvip}, Warehouse, and Laboratory adapted from LabUtopia~\citep{li2025labutopia}.
Any household, logistics, or laboratory workflow can be instantiated across all three backgrounds to evaluate appearance generalization under identical physical dynamics.

\section{Technical Implementation}
\label{sec:infra}

Real-time evaluation of dynamic manipulation must balance physical realism against execution throughput.
Realistic benchmarking requires the physical environment to advance continuously during policy inference while rendering clear visual cues such as liquid levels, chemical color transitions, and live displays, ensuring that task failures reflect slow policy reactions rather than simulator stalls or delayed frames.
Because wall-clock episodes cannot fast-forward, practical evaluation also requires running multiple environments concurrently on a single GPU.
To satisfy both requirements, we build the RUABench runtime on NVIDIA Isaac Sim and Isaac Lab~\citep{nvidia2026isaacsim,mittal2025isaaclab} across three components.
First, Section~\ref{sec:sim-platform} establishes fair wall-clock pacing by completing initialization before timing begins, advancing simulation continuously during inference, and verifying step-level simulator lag.
Second, Section~\ref{sec:concurrent-runtime} decouples physics, camera rendering, and motion planning so concurrent environments share a single GPU without blocking.
Finally, Section~\ref{sec:interface-harness} connects deliberative reasoning agents and high-frequency control policies to this moving world under identical sensory constraints.

\subsection{Real-Time Execution Protocol}
\label{sec:sim-platform}

\begin{figure}[tb]
  \centering
  \includegraphics[width=\linewidth]{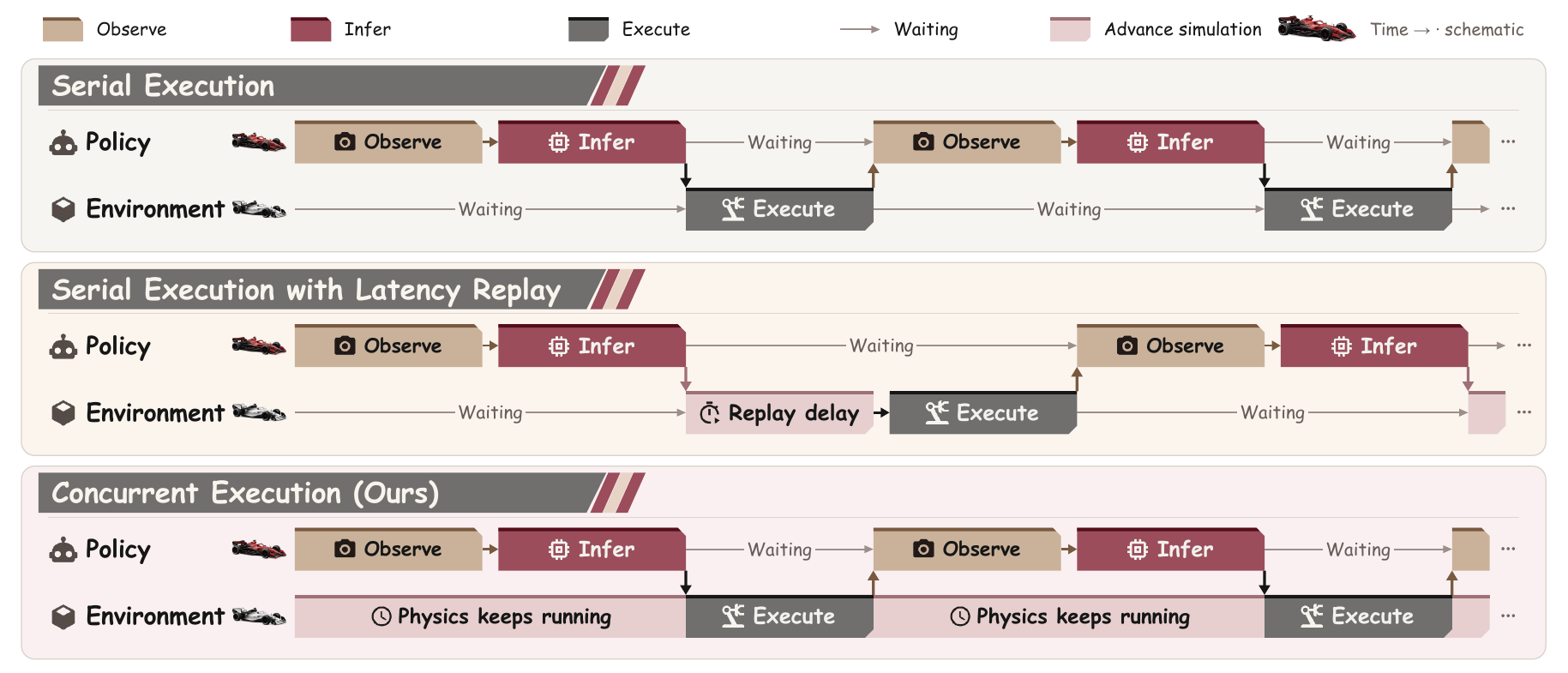}
  \caption{\textbf{Comparison of benchmark execution protocols.} Serial execution pauses physics during inference; latency replay likewise pauses physics during inference and fast-forwards preset or measured delay afterward, preventing mid-motion observation or cancellation. Concurrent execution in RUABench advances physics and rendering continuously alongside wall-clock inference across all online modes.}
  \label{fig:execution-protocols}
\end{figure}

\noindent\textbf{Continuous Execution.}
On physical hardware, task timing begins only after objects rest stably on the worktable and cameras and controllers are active, after which the environment evolves continuously during computation.
In simulation, however, scene loading and initial camera rendering or motion-planning calls incur heavy one-time startup delays that would prematurely shrink action windows if clocked.
Before starting the episode clock, RUABench settles all objects onto supporting surfaces, warms up rendering and motion planning, and confirms policy readiness.
Once timing begins, physics advances at 200\,Hz, with task processes synchronized to simulation time, while camera rendering and control commands update every 50\,ms at 20\,Hz.
Throughout each online episode, simulated time advances continuously at the target rate $\rho$ defined in Section~\ref{sec:timing-modes}.
This live protocol differs fundamentally from prior evaluation schemes in Figure~\ref{fig:execution-protocols}: traditional serial benchmarks pause simulation during inference~\citep{libero,chen2025robotwin2,fu2026capx,fang2026domino,huang2026mind2act,li2026robodyna} and eliminate decision latency, whereas latency-replay benchmarks fast-forward preset or measured delays only after an action returns~\citep{wen2026vlalagbench,ren2026liberodynamic,chen2026reflex,zhan2026await}, preventing the robot from observing intermediate scene changes or stopping mid-motion.
Advancing the environment live during inference ensures that every wall-clock second of deliberation directly consumes $\rho$ seconds of the physical action window.

\noindent\textbf{Timing Verification.}
Live wall-clock pacing remains fair only if the simulator itself sustains real-time speed; otherwise, missed dynamic targets would confound slow policy reactions with transient simulator stalls.
Checking only the episode-average real-time factor $\mathrm{RTF}$ cannot catch such freezes, because a half-second simulator stall during grasping followed by accelerated stepping still produces a nominal average $\mathrm{RTF}$ while invalidating the grasp.
To verify timing at every 50\,ms control step, RUABench continuously monitors two step-level wall-clock delays.
First, \emph{clock lag} $L$ compares elapsed wall-clock time $t_{\mathrm{wall}}$ against simulated time $t_{\mathrm{sim}}$.
Second, \emph{frame age} $A$ (Eq.~\eqref{eq:remaining-window}) measures the wall-clock delay from capturing a camera frame at $t_{\mathrm{cap}}$ to delivering the rendered image to the policy at $t_{\mathrm{del}}$:
\begin{equation}
  L = t_{\mathrm{wall}} - \frac{t_{\mathrm{sim}}}{\rho}, \qquad
  A = t_{\mathrm{del}} - t_{\mathrm{cap}}, \qquad
  \max(L, A) < \delta\!\left(\frac{1}{\rho} + 1\right),
  \label{eq:timing-gate}
\end{equation}
where $\delta = 250$\,ms (five control steps) sets the base tolerance.
Under this timing gate in Figure~\ref{fig:infra-overview}(b,d), neither peak clock lag nor peak frame age may exceed 500\,ms in \onlinerealtime{}, 1,250\,ms in \onlinemedium{}, or 2,250\,ms in \onlineslow{}, and sustained mean clock lag in \onlinerealtime{} must remain within 250\,ms.
Rollouts exceeding these bounds are flagged as simulator timing faults, whereas policy errors and task failures are scored normally.
Every scored online rollout on our leaderboard is verified against these bounds.
For instance, as reported in Section~\ref{sec:sys_eff}, all 630 episodes of a full \onlinerealtime{} single-arm gripper run pass on the first execution with a median $\mathrm{RTF}$ of 1.0002 and a peak clock lag of 244\,ms.
Additional details of the timing protocol are provided in Appendix~\ref{app:timing_params}.

\subsection{Single-GPU Concurrent Runtime}
\label{sec:concurrent-runtime}

\begin{figure}[tb]
  \centering
  \includegraphics[width=\linewidth]{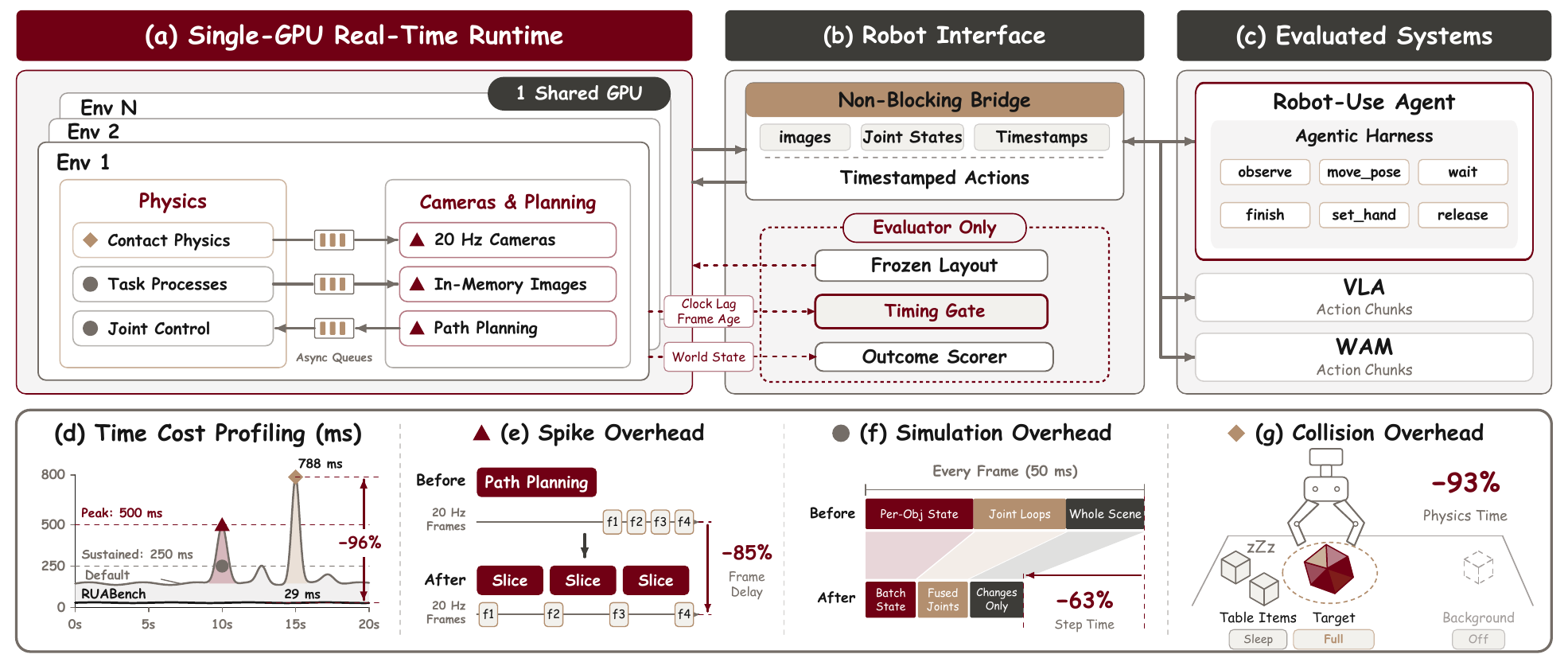}
  \caption[Overview of the RUABench real-time runtime and evaluation architecture]{\textbf{Overview of the RUABench real-time runtime and evaluation architecture.} \textbf{(a)}~Decoupled 200\,Hz physics and 20\,Hz rendering/planning queues on one shared GPU. \textbf{(b)}~Non-blocking robot bridge isolating evaluator-only layouts, timing gates, and scoring. \textbf{(c)}~Unified access for robot-use agents (via an agentic harness) and VLA/WAM policies. \textbf{(d)~Time Cost Profiling:} peak clock lag drops from 788\,ms to 29\,ms ($-96\%$) via three optimizations---{\protect\textcolor[HTML]{710014}{$\blacktriangle$}}~\textbf{(e)}~sliced planning, {\protect\textcolor[HTML]{746D67}{\protect\scalebox{0.72}{\protect\ding{108}}}}~\textbf{(f)}~batched state sync, and {\protect\textcolor[HTML]{B38F6F}{$\blacklozenge$}}~\textbf{(g)}~selective collision sleeping.}
  \label{fig:infra-overview}
\end{figure}

\noindent\textbf{Decoupled Execution.}
Meeting strict sub-second timing bounds becomes challenging when multiple environments share one GPU.
High-throughput reinforcement learning simulators achieve speed through simple, identical scenes and lightweight graphics~\citep{tao2025maniskill3,mittal2025isaaclab}, whereas the dynamic tasks in Section~\ref{sec:temporal-dynamics} require perceiving liquid levels through glass, subtle chemical color transitions, and live displays.
Supporting these visual cues demands ray-traced RGB-D cameras alongside 200\,Hz contact physics and collision-free GPU motion planning via cuRobo~\citep{sundaralingam2023curobo}.
Executing physics, camera rendering, and motion planning sequentially in a single loop causes severe GPU contention: as shown in Section~\ref{sec:sys_eff}, a single motion-planning query stalls both physics and camera updates, pushing four-environment clock lag to 74--788\,ms (567--788\,ms on five of six completed tasks) or timing out before the first image appears.
To prevent cross-stage blocking, we decouple each environment across asynchronous queues so every stage executes at its natural rate on one shared GPU, as shown in Figure~\ref{fig:infra-overview}(a).
Contact physics and joint control run at 200\,Hz on the CPU without waiting for the GPU, while continuous task processes advance with simulation time. Every 10 physics steps (50\,ms), the system exchanges lightweight pose and action updates with a separate 20\,Hz camera renderer and a motion-planning worker.
Rendered camera views pass directly as in-memory images without disk writes, ensuring that heavy motion-planning requests delay only the returned arm trajectory rather than freezing the moving world.

\noindent\textbf{Overhead Mitigation.}
Asynchronous decoupling eliminates direct loop blocking, yet parallel environments still contend for shared GPU and CPU resources within every 50\,ms frame.
As traced on the default lag curve in Figure~\ref{fig:infra-overview}(d), stage profiling isolates three remaining delay sources addressed in Figure~\ref{fig:infra-overview}(e)--(g):
\begin{itemize}[leftmargin=*, itemsep=2pt, topsep=3pt, parsep=0pt]
  \item \textit{Class I: Spike Overhead.} In Figure~\ref{fig:infra-overview}(e), camera rendering requires steady GPU access every 50\,ms, whereas cuRobo motion planning runs in heavy bursts that can delay pending 20\,Hz frames by hundreds of milliseconds. Prioritizing camera rendering, splitting each motion-planning job into short slices between 20\,Hz renders, and staggering render phases across parallel environments cut peak frame age by $6.8\times$, an 85\% reduction.
  \item \textit{Class II: Simulation Overhead.} In Figure~\ref{fig:infra-overview}(f), reading per-object states individually, updating robot joints in separate loops, and resending the entire 3D scene consume most of each 50\,ms step budget. Batching object-state reads, fusing arm and hand joint updates, and sending the renderer only modified object poses and visual attributes at 20\,Hz cut representative step time by 63\%.
  \item \textit{Class III: Collision Overhead.} In Figure~\ref{fig:infra-overview}(g), solving fine-grained contacts across every room object expends computation on geometry untouched by the robot. Matching contact cost to functional role disables collision checks on decorative backgrounds, keeps uncontacted tabletop items asleep until touched, and retains full contact precision on manipulated targets, cutting representative physics time by 93\%. Every task is verified against expert rollouts, restoring full contact precision whenever simplified collisions induce grasp slip.
\end{itemize}
Together, these three optimizations cut peak clock lag by 96\%, from 788\,ms to 29\,ms in the representative trace of Figure~\ref{fig:infra-overview}(d), while preserving task physics.
For formal \onlinerealtime{} leaderboard runs on 24\,GB GPUs, we isolate one environment per GPU under full ray tracing so every frame remains below the 500\,ms age limit with zero discarded rollouts, whereas multi-environment execution in Section~\ref{sec:sys_eff} scales single-GPU throughput up to four concurrent environments under the same ray-tracing preset whenever GPU memory permits.
Additional details of the concurrent runtime and optimizations are provided in Appendix~\ref{app:rt_optimizations}.

\subsection{Unified Evaluation Interface}
\label{sec:interface-harness}

\noindent\textbf{Non-Blocking Bridge.}
Once the simulator sustains real-time execution, fair evaluation must compare control paradigms that deliberate and act across widely separated timescales, as shown in Figure~\ref{fig:infra-overview}(c).
Specifically, robot-use agents reason over multi-second turns before invoking manipulation tools, whereas vision-language-action models and world-action models stream 20\,Hz joint-space action chunks.
As shown in Figure~\ref{fig:infra-overview}(b), we connect every system as a separate process through one non-blocking bridge that exchanges timestamped observations and actions like a physical robot controller.
Across this bridge, scene physics advances continuously during inference while the robot tracks its queued trajectory or holds its latest pose once the command queue drains.
Every system receives strictly deployable sensory inputs comprising timestamped multi-view RGB-D images, camera parameters, robot joint states, and the task instruction, while privileged simulator state such as exact world coordinates, internal chemical progress, and upcoming goal updates remains restricted to the evaluator.

\noindent\textbf{Agentic Harness.}
Built atop this non-blocking bridge in Figure~\ref{fig:infra-overview}(c), our cross-embodiment agentic harness standardizes zero-shot foundation-model control within a persistent Python code-execution session through 17 embodiment-adapted \texttt{robo} primitives.
First, perception and 3D localization primitives capture fresh multi-view RGB-D frames and robot states via \texttt{observe}, \texttt{view\_env\_state}, and \texttt{view\_camera\_meta}, and back-project image pixels into metric 3D workspace targets via \texttt{back\_project} and \texttt{point\_at\_pixel}.
Second, motion primitives backed by cuRobo planning, conditioned solely on robot kinematics and the static worktable, execute single-arm pose, relative-offset, and wrist adjustments via \texttt{move\_pose}, \texttt{move\_delta}, \texttt{rotate\_wrist}, and \texttt{rotate\_pitch} alongside coordinated bimanual trajectories via \texttt{move\_dual}.
Third, end-effector and episode primitives adapt actuation across parallel-jaw grippers via \texttt{set\_gripper} and \texttt{release} and 22-DoF dexterous hands via \texttt{set\_hand}, \texttt{grasp\_hand}, and \texttt{hand\_quat}, paired with explicit simulated waiting and episode termination via \texttt{wait} and \texttt{finish}.
Details of the evaluation bridge and agentic harness are provided in Appendices~\ref{app:info_contract} and~\ref{app:c_1}.

\noindent\textbf{Instance Verification.}
Fair comparison further requires identical starting scenes and objective outcome scoring inside the evaluator, as shown in Figure~\ref{fig:infra-overview}(b).
Every test episode loads a pre-settled frozen layout verified as solvable by a reference expert whose trajectory is excluded from all training data.
Before starting the episode clock, the evaluator verifies that all live object and joint positions match this frozen layout.
At episode termination, an evaluator-only outcome scorer determines task completion and partial subtask progress directly from the physical world state rather than trusting client \texttt{finish} calls.
Additional details of scene construction and frozen layouts are provided in Appendix~\ref{app:config_frozen_layouts}.

\edef\ruaSavedFloatCount{\number\value{totalnumber}}
\setcounter{totalnumber}{1}
\section{Experiments}
\label{sec:experiments}
In Section~\ref{sec:exp_setup}, we detail the evaluated baselines, policy training setup, evaluation protocol, and metrics.
In Section~\ref{sec:main_results}, we report the full leaderboard and cross-embodiment results across all four timing modes.
Finally, in Section~\ref{sec:sys_eff}, we evaluate concurrent runtime throughput and step-level timing validity.

\subsection{Experimental Setup}
\label{sec:exp_setup}

\begin{table}[tb]
\centering
\caption{\textbf{RUABench leaderboard for robot-use agents.} Success rate (SR, \%) and mean subtask score (Score, 0--100) across 73 configurations; \textit{Overall} averages all four timing modes. \textcolor{ruaRTText}{\textbf{Bold}} and \underline{underlined} values indicate the best and second-best results per column.}
\label{tab:main-results}
\begingroup
\fontsize{8.6}{10.4}\selectfont
\setlength{\tabcolsep}{3.2pt}
\renewcommand{\arraystretch}{1.36}
\setlength{\aboverulesep}{0pt}
\setlength{\belowrulesep}{0pt}
\setlength{\extrarowheight}{1.4pt}
\renewcommand{\tbd}{\textcolor{ruaRuleCol!55}{--}}
\renewcommand{\hmSRb}[2]{\hmCell{#1}{#2}{25}{\textcolor{ruaRTText}{\textbf{#2}}}}
\renewcommand{\hmScb}[2]{\hmCell{#1}{#2}{35}{\textcolor{ruaRTText}{\textbf{#2}}}}
\newcommand{\RUAHead}[1]{{\fontsize{8.4}{9.8}\selectfont\bfseries #1}}
\newcommand{\RUASub}[1]{{\fontsize{7.5}{8.9}\selectfont\bfseries #1}}
\newcommand{\hmSRu}[2]{\hmCell{#1}{#2}{25}{\underline{#2}}}
\newcommand{\hmScu}[2]{\hmCell{#1}{#2}{35}{\underline{#2}}}
\resizebox{\linewidth}{!}{%
\begin{tabular}{@{} l V *{8}{w{c}{32pt}} V *{2}{w{c}{32pt}} @{}}
\toprule
\multirow{2}{*}{\RUAHead{System}}
  & \multicolumn{2}{c}{\cellcolor{ruaOffFill!9}\textcolor{ruaOffText}{\RUAHead{Offline}}}
  & \multicolumn{2}{c}{\cellcolor{ruaSlowFill!15}\textcolor{ruaSlowText}{\RUAHead{Online-Slow}}}
  & \multicolumn{2}{c}{\cellcolor{ruaMedFill!15}\textcolor{ruaMedText}{\RUAHead{Online-Medium}}}
  & \multicolumn{2}{c V}{\cellcolor{ruaRTFill!12}\textcolor{ruaRTText}{\RUAHead{Online-Real-Time}}}
  & \multicolumn{2}{c}{\cellcolor{ruaRTText}\textcolor{white}{\RUAHead{Overall}}} \\
\arrayrulecolor{ruaRuleCol!45}\cmidrule(lr){2-3}\cmidrule(lr){4-5}\cmidrule(lr){6-7}\cmidrule(lr){8-9}\cmidrule(l){10-11}\arrayrulecolor{black}
  & \textcolor{ruaOffText}{\RUASub{SR}} & \textcolor{ruaOffText}{\RUASub{Score}}
  & \textcolor{ruaSlowText}{\RUASub{SR}} & \textcolor{ruaSlowText}{\RUASub{Score}}
  & \textcolor{ruaMedText}{\RUASub{SR}} & \textcolor{ruaMedText}{\RUASub{Score}}
  & \textcolor{ruaRTText}{\RUASub{SR}} & \textcolor{ruaRTText}{\RUASub{Score}}
  & \textcolor{ruaRTText}{\RUASub{SR}} & \textcolor{ruaRTText}{\RUASub{Score}} \\
\midrule
\ruaOpenAI{GPT-6.3 Astra}
  & \hmSRb{ruaHeatFill}{28.86} & \hmScb{ruaHeatFill}{46.59}
  & \hmSRb{ruaHeatFill}{17.44} & \hmScb{ruaHeatFill}{30.88}
  & \hmSRb{ruaHeatFill}{14.61} & \hmScb{ruaHeatFill}{27.04}
  & \hmSRu{ruaHeatFill}{1.64} & \hmScb{ruaHeatFill}{8.64}
  & \hmSRb{ruaHeatFill}{15.64} & \hmScb{ruaHeatFill}{28.29} \\
\ruaOpenAI{GPT-6.2 Astra}
  & \hmSR{ruaHeatFill}{9.77} & \hmScu{ruaHeatFill}{23.45}
  & \hmSRu{ruaHeatFill}{5.30} & \hmScu{ruaHeatFill}{16.23}
  & \hmSRu{ruaHeatFill}{5.39} & \hmScu{ruaHeatFill}{15.56}
  & \hmSR{ruaHeatFill}{1.46} & \hmSc{ruaHeatFill}{8.03}
  & \hmSRu{ruaHeatFill}{5.48} & \hmScu{ruaHeatFill}{15.82} \\
\ruaClaude{Claude Opus 5.5}
  & \hmSRu{ruaHeatFill}{10.96} & \hmSc{ruaHeatFill}{22.32}
  & \hmSR{ruaHeatFill}{2.74} & \hmSc{ruaHeatFill}{13.85}
  & \hmSR{ruaHeatFill}{4.11} & \hmSc{ruaHeatFill}{14.70}
  & \hmSRb{ruaHeatFill}{2.74} & \hmScu{ruaHeatFill}{8.49}
  & \hmSR{ruaHeatFill}{5.14} & \hmSc{ruaHeatFill}{14.84} \\
\ruaMiniMax{MiniMax-M4}
  & \hmSR{ruaHeatFill}{1.55} & \hmSc{ruaHeatFill}{8.70}
  & \hmSR{ruaHeatFill}{0.82} & \hmSc{ruaHeatFill}{5.26}
  & \hmSR{ruaHeatFill}{0.27} & \hmSc{ruaHeatFill}{3.90}
  & \hmSR{ruaHeatFill}{0.37} & \hmSc{ruaHeatFill}{2.36}
  & \hmSR{ruaHeatFill}{0.75} & \hmSc{ruaHeatFill}{5.05} \\
\ruaQwen{Qwen4-Max}
  & \hmSR{ruaHeatFill}{1.83} & \hmSc{ruaHeatFill}{8.11}
  & \hmSR{ruaHeatFill}{1.19} & \hmSc{ruaHeatFill}{5.66}
  & \hmSR{ruaHeatFill}{0.55} & \hmSc{ruaHeatFill}{3.90}
  & \hmSR{ruaHeatFill}{0.09} & \hmSc{ruaHeatFill}{2.49}
  & \hmSR{ruaHeatFill}{0.91} & \hmSc{ruaHeatFill}{5.04} \\
\ruaZhipu{GLM-5.4}
  & \hmSR{ruaHeatFill}{1.00} & \hmSc{ruaHeatFill}{5.15}
  & \hmSR{ruaHeatFill}{0.46} & \hmSc{ruaHeatFill}{3.09}
  & \hmSR{ruaHeatFill}{0.18} & \hmSc{ruaHeatFill}{2.50}
  & \hmSR{ruaHeatFill}{0.18} & \hmSc{ruaHeatFill}{2.25}
  & \hmSR{ruaHeatFill}{0.46} & \hmSc{ruaHeatFill}{3.25} \\
\ruaDeepSeek{DeepSeek-V4.1-Flash}
  & \hmSR{ruaHeatFill}{0.73} & \hmSc{ruaHeatFill}{3.75}
  & \hmSR{ruaHeatFill}{0.46} & \hmSc{ruaHeatFill}{3.59}
  & \hmSR{ruaHeatFill}{0.27} & \hmSc{ruaHeatFill}{2.59}
  & \hmSR{ruaHeatFill}{0.00} & \hmSc{ruaHeatFill}{1.54}
  & \hmSR{ruaHeatFill}{0.37} & \hmSc{ruaHeatFill}{2.87} \\
\bottomrule
\end{tabular}%
}
\endgroup
\end{table}

\noindent\textbf{Robot-Use Agents.}
We study zero-shot robot use with GPT-6.3 Astra~\citep{openai2026gpt63astra}, GPT-6.2 Astra~\citep{openai2026gpt62astra}, Claude Opus 5.5~\citep{anthropic2026claudeopus55}, Qwen4-Max~\citep{qwen2026qwen4max}, GLM-5.4~\citep{zhipu2026glm54}, MiniMax-M4~\citep{minimax2026m4}, and DeepSeek-V4.1-Flash~\citep{deepseek2026v41flash}.
All seven robot-use agents are evaluated across the full 73-configuration suite.
We evaluate all robot-use agents in code-execution mode using the same RPent harness~\citep{rpent2026,zhang2026harnessvla}. We query each model through its official API with reasoning effort set to \textit{low} by default.
They share a unified prompt without cross-episode memory and control the robot through embodiment-specific primitives for visual observation, 3D localization, and motion execution.
Additional details of the robot-use agent setup are provided in Appendix~\ref{app:c_1}.

\noindent\textbf{End-to-End Policies.}
Alongside robot-use agents, we evaluate three open-weight end-to-end policies spanning two vision-language-action models, $\pi_{0.5}$~\citep{pi2025pi05} and GR00T N1.7~\citep{nvidia2026gr00tn17}, and one world-action model, FastWAM~\citep{yuan2026fastwam}.
We fine-tune $\pi_{0.5}$ and GR00T N1.7 per embodiment on demonstrations collected from the single-arm Franka Emika Panda, the dual-arm ARX5, and the single-arm Franka Research 3 equipped with a Sharpa Wave W01 dexterous hand.
FastWAM is trained and evaluated on the two parallel-jaw gripper platforms.
Compositional tasks and unseen bimanual splits, including the dual-arm dexterous suite, are held out from all training datasets.
Each checkpoint is deployed locally across all four timing modes without mode-specific tuning, rolling out action chunks open-loop at 20\,Hz.
Details of demonstration collection and policy training are provided in Appendix~\ref{app:demo_collection} and Appendix~\ref{app:c_2}, respectively.

\noindent\textbf{Evaluation Protocol.}
We evaluate all 73 task configurations using 15 fixed randomized layouts per configuration, with five layouts in each of the three visual scene backgrounds.
On every matched layout, all systems receive identical task instructions, sensory observations, simulation time budgets, and verification rules.
Due to API rate limits, Claude Opus 5.5 is evaluated on one representative layout per configuration.
Additional details of the evaluation setup are provided in Appendix~\ref{app:c_3}.

\noindent\textbf{Evaluation Metrics.}
Task outcomes are verified directly from the underlying physical state using two primary metrics.
Success Rate (SR) measures the percentage of episodes satisfying all physical and temporal success conditions.
Subtask Score (Score) captures partial progress across intermediate substeps on a 0--100 scale without requiring full completion. 
Metrics are averaged over layouts within each configuration with equal weight per configuration, and overall results average the four timing modes equally.

\subsection{Main Results}
\label{sec:main_results}

\begin{table}[tb]
\centering
\caption{\textbf{Performance across robot embodiments.} Four-mode mean success rate (SR, \%) and mean subtask score (Score, 0--100), ranking agents and policies jointly per column. \textcolor{ruaRTText}{\textbf{Bold}} and \underline{underlined} values mark the best and second-best nonzero results. Dashes denote unevaluated pairs.}
\label{tab:embodiment-results}
\begingroup
\fontsize{8.6}{10.4}\selectfont
\setlength{\tabcolsep}{3.4pt}
\renewcommand{\arraystretch}{1.24}
\setlength{\aboverulesep}{0pt}
\setlength{\belowrulesep}{0pt}
\setlength{\extrarowheight}{1.4pt}
\renewcommand{\tbd}{\textcolor{ruaRuleCol!55}{--}}
\renewcommand{\hmSRb}[2]{\hmCell{#1}{#2}{25}{\textcolor{ruaRTText}{\textbf{#2}}}}
\renewcommand{\hmScb}[2]{\hmCell{#1}{#2}{35}{\textcolor{ruaRTText}{\textbf{#2}}}}
\newcommand{\RUAHead}[1]{{\fontsize{8.4}{9.8}\selectfont\bfseries #1}}
\newcommand{\RUASub}[1]{{\fontsize{7.5}{8.9}\selectfont\bfseries #1}}
\newcommand{\hmSRu}[2]{\hmCell{#1}{#2}{25}{\underline{#2}}}
\newcommand{\hmScu}[2]{\hmCell{#1}{#2}{35}{\underline{#2}}}
\newcommand{\RUAGrp}[1]{%
\midrule
\rowcolor{ruaOffFill!6}%
\multicolumn{9}{@{}l}{\textit{\textbf{#1}}} \\
}
\resizebox{\linewidth}{!}{%
\begin{tabular}{@{} l V *{8}{w{c}{41pt}} @{}}
\toprule
\multirow{2}{*}{\RUAHead{System}}
& \multicolumn{2}{c}{\textcolor{ruaEmbSG}{\RUAHead{Single-Arm Gripper}}}
& \multicolumn{2}{c}{\textcolor{ruaEmbDG}{\RUAHead{Dual-Arm Gripper}}}
& \multicolumn{2}{c}{\textcolor{ruaEmbSD}{\RUAHead{Single-Arm Dex. Hand}}}
& \multicolumn{2}{c}{\textcolor{ruaEmbDD}{\RUAHead{Dual-Arm Dex. Hand}}} \\
\arrayrulecolor{ruaRuleCol!45}\cmidrule(lr){2-3}\cmidrule(lr){4-5}\cmidrule(lr){6-7}\cmidrule(l){8-9}\arrayrulecolor{black}
& \RUASub{SR} & \RUASub{Score}
& \RUASub{SR} & \RUASub{Score}
& \RUASub{SR} & \RUASub{Score}
& \RUASub{SR} & \RUASub{Score} \\
\RUAGrp{Robot-Use Agents}
\ruaOpenAI{GPT-6.3 Astra}
& \hmSRb{ruaHeatFill}{22.14} & \hmScb{ruaHeatFill}{38.54}
& \hmSRb{ruaHeatFill}{7.96} & \hmScu{ruaHeatFill}{16.65}
& \hmSRb{ruaHeatFill}{6.25} & \hmScb{ruaHeatFill}{12.02}
& \hmSRb{ruaHeatFill}{3.67} & \hmScu{ruaHeatFill}{10.07} \\
\ruaOpenAI{GPT-6.2 Astra}
& \hmSRu{ruaHeatFill}{8.41} & \hmScu{ruaHeatFill}{21.89}
& \hmSR{ruaHeatFill}{1.94} & \hmSc{ruaHeatFill}{8.45}
& \hmSR{ruaHeatFill}{1.46} & \hmSc{ruaHeatFill}{7.02}
& \hmSR{ruaHeatFill}{0.00} & \hmSc{ruaHeatFill}{5.38} \\
\ruaClaude{Claude Opus 5.5}
& \hmSR{ruaHeatFill}{8.33} & \hmSc{ruaHeatFill}{19.25}
& \hmSR{ruaHeatFill}{1.39} & \hmSc{ruaHeatFill}{8.32}
& \hmSR{ruaHeatFill}{0.00} & \hmScu{ruaHeatFill}{9.22}
& \hmSR{ruaHeatFill}{0.00} & \hmScb{ruaHeatFill}{10.25} \\
\ruaQwen{Qwen4-Max}
& \hmSR{ruaHeatFill}{1.47} & \hmSc{ruaHeatFill}{6.44}
& \hmSR{ruaHeatFill}{0.28} & \hmSc{ruaHeatFill}{3.32}
& \hmSR{ruaHeatFill}{0.00} & \hmSc{ruaHeatFill}{2.64}
& \hmSR{ruaHeatFill}{0.00} & \hmSc{ruaHeatFill}{3.34} \\
\ruaMiniMax{MiniMax-M4}
& \hmSR{ruaHeatFill}{1.19} & \hmSc{ruaHeatFill}{6.12}
& \hmSR{ruaHeatFill}{0.28} & \hmSc{ruaHeatFill}{3.74}
& \hmSR{ruaHeatFill}{0.00} & \hmSc{ruaHeatFill}{2.22}
& \hmSR{ruaHeatFill}{0.00} & \hmSc{ruaHeatFill}{5.33} \\
\ruaZhipu{GLM-5.4}
& \hmSR{ruaHeatFill}{0.75} & \hmSc{ruaHeatFill}{3.63}
& \hmSR{ruaHeatFill}{0.09} & \hmSc{ruaHeatFill}{2.96}
& \hmSR{ruaHeatFill}{0.00} & \hmSc{ruaHeatFill}{2.01}
& \hmSR{ruaHeatFill}{0.00} & \hmSc{ruaHeatFill}{3.02} \\
\ruaDeepSeek{DeepSeek-V4.1-Flash}
& \hmSR{ruaHeatFill}{0.63} & \hmSc{ruaHeatFill}{3.31}
& \hmSR{ruaHeatFill}{0.00} & \hmSc{ruaHeatFill}{2.41}
& \hmSR{ruaHeatFill}{0.00} & \hmSc{ruaHeatFill}{1.40}
& \hmSR{ruaHeatFill}{0.00} & \hmSc{ruaHeatFill}{3.14} \\
\RUAGrp{End-to-End Policies}
\ruaPI{$\pi_{0.5}$}
& \hmSR{ruaHeatFill}{5.56} & \hmSc{ruaHeatFill}{16.81}
& \hmSRu{ruaHeatFill}{6.76} & \hmScb{ruaHeatFill}{21.57}
& \hmSRu{ruaHeatFill}{1.67} & \hmSc{ruaHeatFill}{6.02}
& \tbd & \tbd \\
\ruaTsinghua{FastWAM}
& \hmSR{ruaHeatFill}{2.34} & \hmSc{ruaHeatFill}{7.29}
& \hmSR{ruaHeatFill}{1.20} & \hmSc{ruaHeatFill}{7.76}
& \tbd & \tbd
& \tbd & \tbd \\
\ruaNvidia{GR00T N1.7}
& \hmSR{ruaHeatFill}{1.47} & \hmSc{ruaHeatFill}{6.61}
& \hmSR{ruaHeatFill}{0.00} & \hmSc{ruaHeatFill}{5.95}
& \hmSR{ruaHeatFill}{1.25} & \hmSc{ruaHeatFill}{8.63}
& \tbd & \tbd \\
\bottomrule
\end{tabular}%
}
\endgroup
\end{table}

\noindent\textbf{Overall Performance.}
Table~\ref{tab:main-results} summarizes agent performance on 73 task configurations under four timing modes.
In \offline{}, GPT-6.3 Astra achieves both the highest success rate at 28.86\% and the highest mean subtask score at 46.59.
Averaged across modes, GPT-6.3 Astra reaches a mean subtask score of 28.29, compared with 15.82 for GPT-6.2 Astra and 14.84 for Claude Opus 5.5.
The remaining four agents score at most 5.05.

\noindent\textbf{Timing Degradation.}
Across the seven agents, mean subtask scores fall by 56.3\% to 81.5\% from \offline{} to \onlinerealtime{}.
For GPT-6.3 Astra, the success rate falls from 28.86\% to 1.64\% and the mean subtask score drops from 46.59 to 8.64, while GPT-6.2 Astra drops from 9.77\% to 1.46\% and from 23.45 to 8.03.
DeepSeek-V4.1-Flash completes no task in \onlinerealtime{}.

\begin{samepage}
\noindent\textbf{Embodiment Comparison.}
Table~\ref{tab:embodiment-results} reports the four-mode averages for each embodiment.
GPT-6.3 Astra achieves a mean subtask score of 38.54 on the single-arm gripper, 16.65 on the dual-arm gripper, 12.02 on the single-arm dexterous hand, and 10.07 on the dual-arm dexterous hand.
At default \textit{low} reasoning effort, GPT-6.3 Astra is the only agent to complete tasks on the dual-arm dexterous hand, reaching 14.67\% in \offline{}, and on the single-arm dexterous hand online, reaching 4.17\% in \onlineslow{} and 0.83\% in \onlinemedium{}. Across all seven agents, success remains 0.00\% on the dual-arm dexterous hand in all online modes and on both dexterous platforms in \onlinerealtime{}.
Detailed per-embodiment results across all timing modes are provided in Appendix~\ref{app:embodiment-results}.\par
\end{samepage}
 
\begin{samepage}
\noindent\textbf{Comparison with End-to-End Policies.}
Among the end-to-end policies, $\pi_{0.5}$ leads in mean subtask score on both gripper platforms, reaching a success rate of 6.76\% and a mean subtask score of 21.57 on the dual-arm gripper.
On the single-arm dexterous hand, $\pi_{0.5}$ records the highest success rate at 1.67\%, while GR00T N1.7 achieves the highest policy mean subtask score at 8.63.
Broken down by timing mode, in \onlinerealtime{}, the strongest policy on each of the three shared embodiments outperforms every evaluated agent on both metrics.\par
\end{samepage}
 
\subsection{System Efficiency}
\label{sec:sys_eff}

\begin{table}[tb]
\centering
\caption{\textbf{Real-time concurrency across robot embodiments.} Configurations passing the \onlinerealtime{} timing gate in single-GPU rollouts, with minimum real-time factor (RTF) and peak GPU memory summarized over passing four-worker runs. Dashes denote no passing four-worker runs.}
\label{tab:system-efficiency}
\begingroup
\fontsize{8.6}{10.4}\selectfont
\setlength{\tabcolsep}{0pt}
\renewcommand{\arraystretch}{1.22}
\setlength{\aboverulesep}{0pt}
\setlength{\belowrulesep}{0pt}
\setlength{\extrarowheight}{1.3pt}
\renewcommand{\tbd}{\textcolor{ruaRuleCol!55}{--}}
\newcommand{\RUAHead}[1]{{\fontsize{8.4}{9.8}\selectfont\bfseries #1}}
\newcommand{\RUASub}[1]{{\fontsize{7.8}{9.2}\selectfont\bfseries #1}}
\newcommand{\RUAGrp}[1]{%
\midrule
\rowcolor{ruaOffFill!6}%
\multicolumn{6}{@{}l}{\textit{\textbf{#1}}} \\
}
\begin{tabular}{@{}w{l}{\dimexpr.280\linewidth-.5pt\relax} V w{c}{.115\linewidth} w{c}{.115\linewidth} w{c}{.115\linewidth} w{c}{.165\linewidth} w{c}{.210\linewidth}@{}}
\toprule
\multirow{2}{*}{\RUAHead{Embodiment}} &
\multicolumn{3}{c}{\cellcolor{ruaRTFill!10}\textcolor{ruaRTText}{\RUAHead{Timing Gate Pass}}} &
\multicolumn{2}{c}{\cellcolor{ruaOffFill!9}\textcolor{ruaOffText}{\RUAHead{At Four Workers}}} \\
\arrayrulecolor{ruaRuleCol!45}\cmidrule(lr){2-4}\cmidrule(l){5-6}\arrayrulecolor{black}
& \textcolor{ruaRTText}{\RUASub{1 Worker}} & \textcolor{ruaRTText}{\RUASub{2 Workers}} & \textcolor{ruaRTText}{\RUASub{4 Workers}} & \textcolor{ruaOffText}{\RUASub{Min.\ RTF}} & \textcolor{ruaOffText}{\RUASub{Peak VRAM (GiB)}} \\
\RUAGrp{NVIDIA RTX PRO 6000 (96\,GB)}
\textcolor{ruaEmbSG}{Single-Arm Gripper}    & 42/42 & 42/42 & 41/42 & 1.00005 & 26.79 \\
\textcolor{ruaEmbDG}{Dual-Arm Gripper}      & 18/18 & 18/18 & 17/18 & 1.00003 & 34.78 \\
\textcolor{ruaEmbSD}{Single-Arm Dex.\ Hand} &  8/8  &  8/8  &  8/8  & 1.00000 & 25.53 \\
\textcolor{ruaEmbDD}{Dual-Arm Dex.\ Hand}   &  5/5  &  5/5  &  5/5  & 1.00000 & 38.41 \\
\arrayrulecolor{ruaRuleCol!32}\specialrule{.35pt}{0pt}{0pt}\arrayrulecolor{black}
\rowcolor{ruaRTFill!5}
\textcolor{ruaRTText}{\textbf{All Configurations}} & \textbf{73/73} & \textbf{73/73} & \textbf{71/73} & \textbf{1.00000} & \textbf{38.41} \\
\RUAGrp{NVIDIA RTX 4090 (24\,GB)}
\textcolor{ruaEmbSG}{Single-Arm Gripper}    & 41/42 & 41/42 & 41/42 & 1.00004 & 23.62 \\
\textcolor{ruaEmbDG}{Dual-Arm Gripper}      & 18/18 & 18/18 & 13/18 & 1.00003 & 23.92 \\
\textcolor{ruaEmbSD}{Single-Arm Dex.\ Hand} &  8/8  &  8/8  &  8/8  & 1.00000 & 23.02 \\
\textcolor{ruaEmbDD}{Dual-Arm Dex.\ Hand}   &  5/5  &  5/5  &  0/5  & \tbd    & \tbd  \\
\arrayrulecolor{ruaRuleCol!32}\specialrule{.35pt}{0pt}{0pt}\arrayrulecolor{black}
\rowcolor{ruaRTFill!5}
\textcolor{ruaRTText}{\textbf{All Configurations}} & \textbf{72/73} & \textbf{72/73} & \textbf{62/73} & \textbf{1.00000} & \textbf{23.92} \\
\bottomrule
\end{tabular}%
\endgroup
\end{table}

\noindent\textbf{Concurrent Throughput.}
Because online rollouts advance at wall-clock pace, sequential single-environment evaluation requires hundreds of GPU-hours per mode.
Under unoptimized execution, running four environments on one GPU fails on every tested task, incurring 74--788\,ms of peak clock lag, at least 567\,ms on five of six completed tasks, or timing out before the first frame renders.
Our decoupled runtime and three-class optimizations eliminate this cross-stage blocking and sustain real-time concurrency on a single GPU.
Table~\ref{tab:system-efficiency} summarizes our MiniMax-M4 concurrency sweep: at one and two concurrent environments, RTX PRO 6000 passes all 73 configurations and RTX 4090 passes 72 of 73, including every dual-arm and dexterous-hand task and missing only \textit{Fetch and Serve Steak} during startup physics.

\noindent\textbf{Memory Bottleneck.}
Comparing four-worker execution across the two GPUs in Table~\ref{tab:system-efficiency} shows that memory capacity, rather than compute speed, separates workstation and consumer hardware.
With ample memory, RTX PRO 6000 passes 71 of 73 configurations at four workers, including all 13 dexterous-hand tasks, while only \textit{Fetch and Serve Steak} and \textit{Brew Coffee} drop to two workers due to startup contact physics and a single-worker camera timeout.
On RTX 4090, four-worker coverage totals 62 of 73 configurations, matching the workstation card on single-arm tasks with 41 of 42 gripper tasks and all eight dexterous-hand tasks, but dropping to 13 of 18 dual-arm gripper tasks and zero of five dual-arm dexterous tasks as extra wrist-camera streams and high-DoF hand, contact, and planning buffers raise memory demand.
This pressure grows from single-arm dexterous \textit{Fetch Iced Drink} to dual-arm gripper tasks such as \textit{Brew Coffee} and \textit{Harvest Tomato}, and peaks on dual-arm dexterous tasks such as \textit{Load Eggs}, \textit{Pour Agar}, and \textit{Swirl Flask}, none of which fits four workers on RTX 4090 even though all 23 dual-arm tasks pass at two workers.

\noindent\textbf{Timing Validity.}
Formal multi-layout online sweeps in Section~\ref{sec:main_results} enforce the timing gate in Eq.~\eqref{eq:timing-gate} under verified concurrency.
For instance, when running one isolated environment per RTX 4090 GPU, all 630 \onlinerealtime{} GPT-6.2 Astra single-arm gripper episodes across 42 configurations and 15 layouts pass on the first execution with zero discards, achieving a median $\mathrm{RTF}$ of 1.0002 and a peak clock lag of 244\,ms.
These results confirm that the \onlinerealtime{} score drops in Section~\ref{sec:main_results} stem from model inference latency rather than simulator stalls.
Detailed failure logs, memory profiles, and fidelity checks are provided in Appendix~\ref{app:rt_results} and Appendix~\ref{app:behavior_checks}.
\clearpage\section{Analysis}
\label{sec:analysis}

\newcommand{\ruafinding}[3]{%
  \par\nobreak
  \begin{tcolorbox}[
    enhanced,arc=1.5pt,boxsep=0pt,boxrule=.5pt,
    left=10pt,right=10pt,top=10pt,bottom=8pt,
    before skip=5pt,after skip=10pt,
    colframe=ruaRTText!36!white,colback=ruaOverallBg!50!white,
    title={\textsc{Finding}~#1},fonttitle=\normalfont\normalsize,coltitle=ruaRTText,
    attach boxed title to top left={xshift=6pt,yshift=-\tcboxedtitleheight/2},
    boxed title style={sharp corners,frame hidden,boxrule=0pt,boxsep=0pt,
      top=0pt,bottom=0pt,left=4pt,right=4pt,colback=white},
    coltext=black!91,fontupper={\normalfont\fontsize{10}{12.5}\selectfont}]
    {\bfseries\hyphenpenalty=10000\exhyphenpenalty=10000
     \rightskip=0pt plus .60\linewidth\parfillskip=0pt plus .16\linewidth
     #2\par}%
    \vspace{3pt}%
    \finalhyphendemerits=100000 #3\par
  \end{tcolorbox}%
}

In Section~\ref{sec:temporal-degradation} and Section~\ref{sec:paradigm-comparison}, we diagnose why performance degrades across timing modes and contrast robot-use agents with end-to-end policies.
In Section~\ref{sec:capability-profiles} and Section~\ref{sec:reasoning-effort}, we analyze capability specialization and examine how deeper reasoning trades off against real-time deadlines.
Finally, in Section~\ref{sec:harness-scheduling}, we profile closed-loop harness scheduling to isolate execution bottlenecks.

\subsection{Temporal Degradation}
\label{sec:temporal-degradation}

\ruafinding{1}{Real-time pacing induces stage-wise degradation and compresses large offline advantages to near parity.}{Frontier agents absorb moderate pacing before dropping steeply at real-time deadlines, where responsiveness erases most offline score margins and shifts the leading success rate.}

\noindent\textbf{Progressive Degradation.}
Table~\ref{tab:main-results} reveals a two-stage degradation curve rather than a uniform drop across all seven agents, with mean subtask scores falling by 56.3\% to 81.5\% from \offline{} to \onlinerealtime{}.
Moving from \offline{} to \onlineslow{} immediately lowers GPT-6.3 Astra from 46.59 to 30.88, GPT-6.2 Astra from 23.45 to 16.23, and Claude Opus 5.5 from 22.32 to 13.85 as scenes begin evolving during inference.
Across \onlineslow{} and \onlinemedium{}, all three frontier agents hold comparatively steady, reaching 27.04, 15.56, and 14.70, because moderate wall-clock slack still leaves room for closed-loop recovery.
Only in \onlinerealtime{} does performance drop steeply again, pushing GPT-6.3 Astra to 8.64, Claude Opus 5.5 to 8.49, and GPT-6.2 Astra to 8.03 while leaving the remaining four agents at 0.00\% to 0.37\% success as decision latency crosses task time constants.

\noindent\textbf{Offline-Online Decoupling.}
Because timing sensitivity varies sharply with deliberation overhead, \offline{} margins mispredict real-time deployability.
In Table~\ref{tab:main-results}, GPT-6.3 Astra retains the highest mean subtask score in every timing mode, yet suffers the steepest relative drop at 81.5\% as its score plunges from 46.59 in \offline{} to 8.64 in \onlinerealtime{} and its success rate falls from 28.86\% to 1.64\%.
Its score advantage over Claude Opus 5.5 consequently shrinks from 24.27 points in \offline{} to just 0.15 points in \onlinerealtime{}, while its lead over GPT-6.2 Astra narrows from 23.14 points to 0.61 points.
Moreover, under its single-layout protocol, Claude Opus 5.5 overtakes both GPT models in \onlinerealtime{} success rate at 2.74\% versus 1.64\% and 1.46\%, and surpasses GPT-6.2 Astra in score at 8.49 versus 8.03.
This gap compression and success-rate reversal show that scaling \offline{} reasoning alone yields diminishing returns under real-time deadlines; sustaining closed-loop competence instead demands fast decision turns alongside concise reasoning.

\subsection{Paradigm Comparison}
\label{sec:paradigm-comparison}

\ruafinding{2}{Robot-use agents and end-to-end policies exhibit complementary strengths in generalization breadth and real-time control.}{Zero-shot agents span diverse tasks and embodiments but degrade under real-time pacing, whereas the strongest trained policies sustain responsive control yet remain bounded by demonstration coverage.}

\noindent\textbf{Complementary Strengths.}
Table~\ref{tab:embodiment-results} highlights two distinct paradigm profiles across embodiments and timing modes.
Leveraging pretrained semantic reasoning, frontier robot-use agents lead four-mode averages on both single-arm platforms.
GPT-6.3 Astra reaches 38.54 on the single-arm gripper and 12.02 on the single-arm dexterous hand, surpassing the strongest policies at 16.81 for $\pi_{0.5}$ and 8.63 for GR00T N1.7, while GPT-6.2 Astra at 21.89 and Claude Opus 5.5 at 19.25 also surpass $\pi_{0.5}$ on the single-arm gripper.
Agents likewise remain the only zero-shot systems on held-out compositional workflows and on the dual-arm dexterous hand, where Claude Opus 5.5 reaches 10.25 and GPT-6.3 Astra reaches 10.07 with the sole completions at 3.67\% four-mode success.
Conversely, strong end-to-end policies rely on high-frequency local control to resist temporal degradation: although GPT-6.3 Astra leads the dual-arm gripper in \offline{}, $\pi_{0.5}$ leads across all three online modes to retain the four-mode mean subtask score lead at 21.57 versus 16.65.
Across all three shared embodiments in \onlinerealtime{}, the strongest trained policy continues to outperform every evaluated agent on both success rate and mean subtask score.
Additional cross-embodiment analyses on matched workflows are provided in Appendix~\ref{app:agent_cross_embodiment}.

\noindent\textbf{Paradigm Boundaries.}
Neither paradigm alone resolves real-time generalist manipulation.
On the policy side, strong performance is neither uniform across architectures nor transferable beyond demonstration coverage: in Table~\ref{tab:embodiment-results}, FastWAM at 7.29 and GR00T N1.7 at 6.61 trail all three frontier agents on the single-arm gripper, while unseen embodiments such as the dual-arm dexterous hand and held-out compositional tasks remain outside policy training coverage.
On the agent side, even a substantially stronger foundation model such as GPT-6.3 Astra loses its \offline{} lead whenever continuous dynamics demand rapid closed-loop intervention, dropping to 0.00\% success on the dual-arm gripper and both dexterous hands in \onlinerealtime{}.
These complementary trade-offs motivate hierarchical dual-system architectures pairing agent-level semantic planning with fast policy-level continuous control.
Additional failure mode analyses are provided in Appendix~\ref{app:failure_analysis}.

\subsection{Capability Profiles}
\label{sec:capability-profiles}

\ruafinding{3}{Stronger agents raise every capability ceiling while peers specialize selectively, yet long-horizon planning records zero completions.}{Visual precision does not automatically transfer to dynamic motion prediction across frontier models, and zero long-horizon completions show that lower latency alone cannot replace cross-stage state tracking and recovery.}

\begin{figure}[!tbp]
  \centering
  \includegraphics[
    width=\linewidth,
    height=0.65\textheight,
    keepaspectratio
  ]{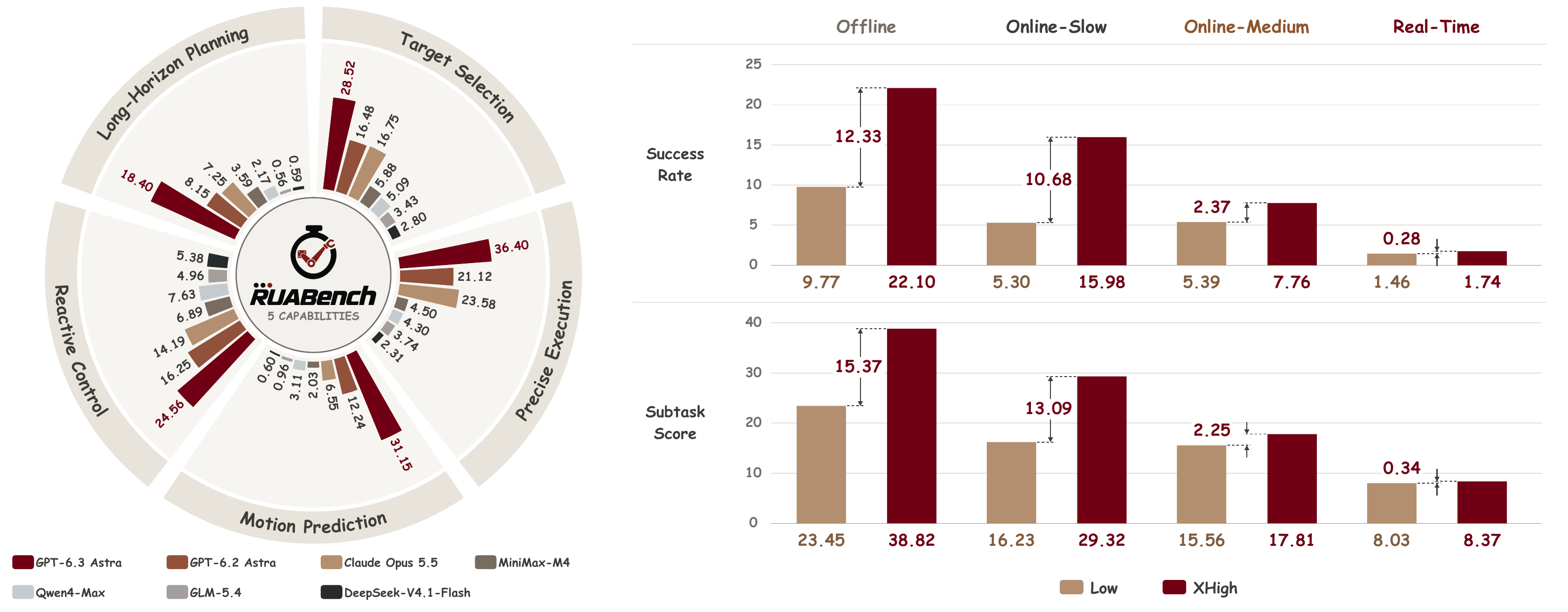}
  \caption{\textbf{Agent capability profiles and reasoning-effort scaling.} Left: four-mode mean subtask scores of seven robot-use agents across five primary capabilities. Right: success rates and mean subtask scores of GPT-6.2 Astra at \textit{low} vs.\ \textit{xhigh} reasoning effort across all 73 configurations and four timing modes.}
  \label{fig:cap-reasoning}
\end{figure}

\noindent\textbf{Capability Differentiation.}
The left panel of Figure~\ref{fig:cap-reasoning} compares the five capabilities by four-mode mean subtask score across all seven agents.
GPT-6.3 Astra leads all five dimensions by 8.31 to 18.91 points, achieving its widest margin on motion prediction at 31.15 versus 12.24 for the runner-up. Across the remaining four dimensions, it reaches 36.40 versus 23.58 on precise execution, 28.52 versus 16.75 on target selection, 24.56 versus 16.25 on reactive control, and 18.40 versus 8.15 on long-horizon planning.
Behind GPT-6.3 Astra, however, Claude Opus 5.5 and GPT-6.2 Astra still specialize sharply: they diverge most on motion prediction, where GPT-6.2 Astra reaches 12.24 versus 6.55 for Claude Opus 5.5, showing that strong visual precision does not ensure accurate interception of moving dynamics.
Elsewhere between the two runners-up, Claude Opus 5.5 leads GPT-6.2 Astra on precise execution at 23.58 versus 21.12 and edges ahead on target selection at 16.75 versus 16.48, whereas GPT-6.2 Astra leads on reactive control at 16.25 versus 14.19 and long-horizon planning at 8.15 versus 7.25.
The remaining four agents perform best on reactive control, ranging from 4.96 to 7.63.
Detailed per-capability results across all timing modes are provided in Appendix~\ref{app:capability-results}.

\noindent\textbf{Partial Progress.}
In the left panel of Figure~\ref{fig:cap-reasoning}, long-horizon planning records the lowest score ceiling among the five capabilities, ranging from 0.56 to 18.40 across the seven agents.
Moreover, none of the seven \textit{low}-effort agents completes a long-horizon task even in \offline{}, showing that partial subtask progress fails to translate into end-to-end completion.
Because these multi-stage failures persist without latency pressure, faster inference alone is insufficient; reliable multi-stage manipulation requires cross-stage state tracking, mid-episode error recovery, and reusable compositional skills.
Additional compositional generalization analyses are provided in Appendix~\ref{app:e2e_generalization}.

\subsection{Reasoning Effort}
\label{sec:reasoning-effort}

\ruafinding{4}{Deeper reasoning yields large gains under relaxed timing, but its benefits nearly vanish under real-time pacing.}{Extra deliberation improves planning when wall-clock slack is ample, yet longer turns erode closed-loop responsiveness as deadlines tighten, motivating adaptive reasoning depth matched to task urgency.}

\noindent\textbf{Reasoning Scaling.}
The right panel of Figure~\ref{fig:cap-reasoning} evaluates this trade-off by comparing GPT-6.2 Astra at \textit{low} and \textit{xhigh} reasoning effort across all 73 configurations and four timing modes.
When wall-clock slack is ample, deeper deliberation delivers clear improvements in mean subtask score, rising by 15.37 points in \offline{} from 23.45 to 38.82 and by 13.09 points in \onlineslow{} from 16.23 to 29.32.
These gains show that additional reasoning budget unlocks stronger planning and manipulation accuracy whenever scenes evolve slowly enough to absorb longer inference delays.

\noindent\textbf{Real-Time Performance.}
As simulation pacing tightens, however, the advantage of higher reasoning effort diminishes rapidly.
In the right panel of Figure~\ref{fig:cap-reasoning}, the score gain narrows to 2.25 points in \onlinemedium{}, from 15.56 to 17.81, and to just 0.34 points in \onlinerealtime{}, from 8.03 to 8.37.
Fixed high-effort deliberation stretches per-turn inference latency, leaving too few closed-loop interventions before physical deadlines expire.
Deployable agents should therefore adapt reasoning depth dynamically to task urgency, reserving longer deliberation for stable planning phases while keeping mid-episode interventions fast.
Detailed reasoning-effort ablation results are provided in Appendix~\ref{app:reasoning-effort}.

\subsection{Harness Scheduling}
\label{sec:harness-scheduling}

\ruafinding{5}{Synchronous turn-based execution spends most online wall-clock time in model inference rather than physical actuation.}{Single-arm profiling isolates slow inference, repetitive state queries, and uneven explicit waiting across models, motivating disciplined queries, structured waiting, and overlapping deliberation with execution.}

\begin{figure}[!tbp]
  \centering
  \includegraphics[
    width=\linewidth,
    height=0.65\textheight,
    keepaspectratio
  ]{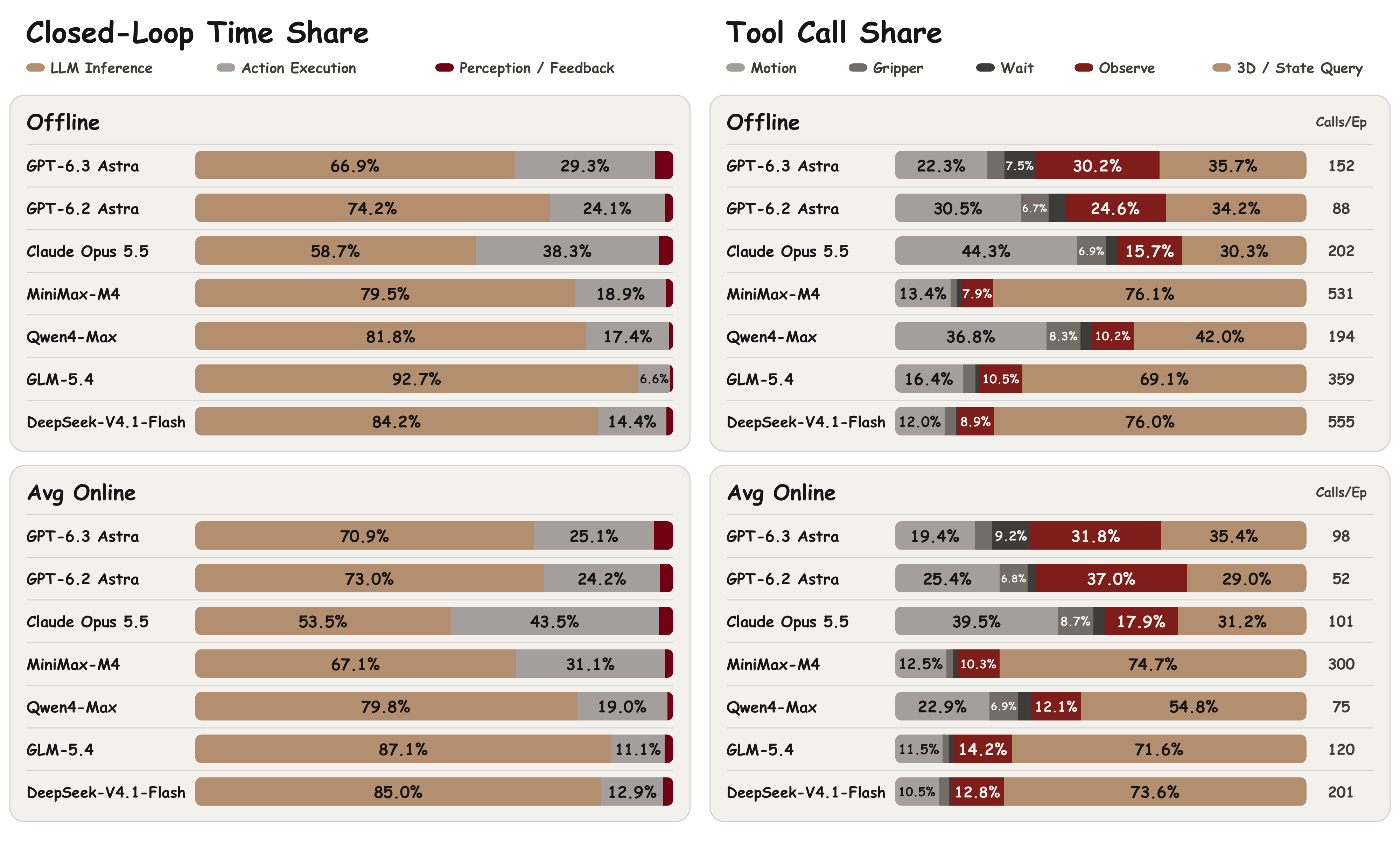}
  \caption{\textbf{Closed-loop time allocation and tool use on the single-arm gripper.} Comparison between \offline{} and the three-mode online average across 42 configurations: wall-clock time share across inference, actuation, and perception/feedback (left), and tool-call count share with mean calls per episode (right).}
  \label{fig:harness-tools}
\end{figure}

\noindent\textbf{Reasoning-Execution Split.}
The left panel of Figure~\ref{fig:harness-tools} profiles online wall-clock time allocation across the 42 single-arm gripper configurations, averaged over the three online modes.
Across all seven agents, model inference dominates execution at 53.5\% to 87.1\% of online time, whereas perception and feedback take at most 4.05\%.
Claude Opus 5.5 spends 43.5\% of online time in actuation and leads single-arm \onlinerealtime{} success rate among agents at 4.76\%.
GPT-6.3 Astra allocates 70.9\% to inference and 25.05\% to actuation while achieving the highest single-arm \onlinerealtime{} agent mean subtask score at 12.66.
Actuation share alone, however, does not determine real-time competence: MiniMax-M4 spends 31.1\% in actuation, exceeding both GPT-6.3 Astra and GPT-6.2 Astra at 24.2\%, despite far lower scores.
Meanwhile, GLM-5.4, DeepSeek-V4.1-Flash, and Qwen4-Max spend 87.1\%, 85.0\%, and 79.8\% of online time in inference, leaving only 11.1\%, 12.9\%, and 19.0\% for actuation.

\noindent\textbf{Tool Allocation.}
The right panel of Figure~\ref{fig:harness-tools} traces this divergence to two distinct scheduling bottlenecks.
Frontier models maintain compact call budgets: Claude Opus 5.5 issues 101 online calls per episode with 48.2\% on motion and gripper control, while GPT-6.2 Astra issues 52 calls and shifts from 3D state queries toward direct visual observation.
GPT-6.3 Astra likewise averages 98 online calls, splitting 23.6\% on actuation alongside 31.8\% on visual observation and 35.4\% on 3D state queries.
Qwen4-Max keeps a compact budget of 75 calls, yet remains bottlenecked by slow single-turn inference.
In contrast, MiniMax-M4 at 300 calls, DeepSeek-V4.1-Flash at 201 calls, and GLM-5.4 at 120 calls issue up to six times as many invocations, devoting 74.7\%, 73.6\%, and 71.6\% to repetitive 3D and state queries while only 13\% to 15\% reaches actuation.
Because lightweight queries finish far faster than physical motions and model inference, call-count shares diverge sharply from wall-clock shares: observation and state queries represent 49.1\% to 86.4\% of online calls across the seven agents, yet perception and feedback consume at most 4.05\% of online wall-clock time.

\noindent\textbf{Synchronization Gap.}
Comparing \offline{} against online averages in the right panel of Figure~\ref{fig:harness-tools} shows that online pacing cuts tool calls per episode by 35\% to 67\% across the seven models, from 152 to 98 for GPT-6.3 Astra and from 359 to 120 for GLM-5.4.
Explicit waiting behavior varies markedly across models: six of the seven agents keep explicit waiting below 4.0\% of tool calls in both \offline{} and online modes, whereas GPT-6.3 Astra raises its explicit waiting share from 7.50\% in \offline{} to 9.24\% online.
Because these fractions reflect call counts rather than wall-clock duration, even higher \texttt{wait} usage still leaves GPT-6.3 Astra spending 70.9\% of online time in model inference.
Since the evaluated turn-based harness executes synchronous observe-think-act loops that block motion during every model call, improving real-time performance requires faster models alongside disciplined perception queries, structured event-driven waiting, and overlapping deliberation with motion execution.
\section{Conclusion}
\label{sec:conclusion}
We presented RUABench, a real-time dynamic benchmark that couples physical simulation time directly to wall-clock inference latency across evolving manipulation scenarios, four single- and dual-arm gripper and dexterous embodiments, and progressive timing modes.
To support accurate and practical online evaluation, we built a real-time simulation infrastructure integrating step-level timing verification, decoupled single-GPU concurrency with preserved contact fidelity, and a unified non-blocking interface with a cross-embodiment agentic harness.

Evaluating representative robot-use agents and end-to-end policies reveals that real-time pacing erodes large offline advantages and shifts top success rates, while exposing complementary trade-offs between agent-level generalization and policy-level responsiveness.
Our diagnostic analysis further shows that the large offline advantage of deeper reasoning narrows sharply under real-time deadlines, long-horizon execution remains fragile even without latency pressure, and synchronous turn-based execution leaves most online wall-clock time blocked on model inference.
While our baseline agent evaluations use synchronous turn-based loops in simulation, extending evaluation to physical hardware and hierarchical dual-system controllers remains an important direction for future work.
As an open benchmark, RUABench will continue expanding its public leaderboard with emerging models, policies, harnesses, and community submissions.
We hope RUABench serves as a practical diagnostic testbed for building responsive and reliable robotic manipulation in dynamic environments.
\setcounter{totalnumber}{\ruaSavedFloatCount}

\ruaTeamRoster

\bibliography{references}

\clearpage
\phantomsection
\addcontentsline{toc}{section}{Appendix}
\etocdepthtag.toc{appendix}
\reportcontents{Appendix Contents}{none}{subsection}
\clearpage
\appendix

\raggedbottom
\interlinepenalty=0\relax
\clubpenalty=300\relax
\widowpenalty=300\relax
\postdisplaypenalty=10000\relax
\edef\ruaSavedAppTopNumber{\number\value{topnumber}}
\setcounter{topnumber}{2}
\setcounter{bottomnumber}{2}
\setcounter{totalnumber}{3}
\renewcommand{\topfraction}{0.90}
\renewcommand{\bottomfraction}{0.82}
\renewcommand{\textfraction}{0.06}
\renewcommand{\floatpagefraction}{0.75}
\setlength{\textfloatsep}{10pt plus 2pt minus 2pt}
\setlength{\floatsep}{8pt plus 2pt minus 2pt}
\setlength{\intextsep}{8pt plus 2pt minus 2pt}
\setlength{\parskip}{4pt plus 1pt minus 2pt}
\section{Simulation Platform Details}
\label{app:sim-platform}
\begingroup
\newcommand{\Astyle}[1][8.6]{%
  \fontsize{#1}{12.5}\selectfont
  \setlength{\parskip}{0pt}%
  \setlength{\tabcolsep}{0pt}%
  \setlength{\aboverulesep}{0pt}%
  \setlength{\belowrulesep}{0pt}%
  \setlength{\extrarowheight}{0pt}%
  \renewcommand{\arraystretch}{1}%
}
\newcommand{\Ahead}[1]{{\fontsize{8.4}{9.8}\selectfont\bfseries #1}}

This section details the simulated robot embodiments and physical process dynamics, along with the digital asset preparation and validation pipeline.
We also describe offline generation of frozen evaluation instances and multi-embodiment demonstration collection.

\subsection{Platform and Dynamics}
\label{app:sim-foundation}

\noindent\textbf{Robot Platforms.}
Table~\ref{tab:app-robot-platforms} summarizes the four simulated robot embodiments supported by the platform.
The suite comprises a single-arm Franka Panda with a 7-DoF arm and parallel gripper, a dual-arm ARX5 with two 6-DoF arms and parallel grippers, a single-arm Franka Research 3 with a 7-DoF arm and a 22-DoF Sharpa Wave W01 hand, and a dual-arm ARX5 equipped with two 22-DoF Sharpa Wave W01 hands.
Every configuration pairs one fixed external camera with one wrist-mounted camera per arm, rendering synchronized $640\times480$ RGB-D observations at 20\,Hz.

\begin{table}[!ht]
\centering
\caption{\textbf{Simulated robot embodiments in RUABench.} All 73 configurations render $640\times480$ RGB-D views at 20\,Hz and run joint control at 200\,Hz.}
\label{tab:app-robot-platforms}
\Astyle
\begin{tabular}{@{}w{l}{\dimexpr.215\linewidth-.5pt\relax} V @{\hspace{8pt}}w{l}{\dimexpr.325\linewidth-8pt\relax} w{c}{.155\linewidth} w{c}{.205\linewidth} w{c}{.100\linewidth}@{}}
\toprule
\Ahead{Embodiment} & \Ahead{Platform} & \Ahead{Arm / Hand DoF} & \Ahead{Camera Views} & \Ahead{\#Tasks} \\
\midrule
\textcolor{ruaEmbSG}{Single-Arm Gripper} & Franka Panda, parallel gripper & 7 / 1 & External, wrist & 42 \\
\textcolor{ruaEmbDG}{Dual-Arm Gripper} & Dual ARX5, parallel grippers & 12 / 2 & External, two wrists & 18 \\
\textcolor{ruaEmbSD}{Single-Arm Dex. Hand} & FR3, Sharpa Wave W01 & 7 / 22 & External, wrist & 8 \\
\textcolor{ruaEmbDD}{Dual-Arm Dex. Hand} & Dual ARX5, two Sharpa Wave W01 & 12 / 44 & External, two wrists & 5 \\
\bottomrule
\end{tabular}
\end{table}

\noindent\textbf{Rigid-Body Dynamics.}
We simulate rigid bodies, articulated joints, rotating turntables, and moving conveyors directly at 200\,Hz using the PhysX CPU backend in Isaac Sim and Isaac Lab~\citep{nvidia2026isaacsim,mittal2025isaaclab}.
Policy control and task evaluation step at 20\,Hz, while the low-level joint controller linearly interpolates between successive 20\,Hz targets across ten 200\,Hz physics substeps.
In \textit{Pick Parcel}, surface friction carries each parcel along the conveyor, and gripper contact can induce sliding or rotation during pickup.

\noindent\textbf{Process Dynamics.}
For continuous liquid, chemical, and thermal tasks such as pouring, titration, distillation, and electroplating, we use task-specific analytical models to track the evolution of liquid volume, concentration, and temperature over time.
These latent process variables are never exposed to evaluated systems; instead, the renderer updates RGB-D visual cues at 20\,Hz, including liquid levels, color transitions, rising bubbles, surface coatings, and in-scene displays, whereas the evaluator inspects the underlying process state directly.
In \textit{Titrate Solution}, closing the burette stopcock halts incoming titrant flow, yet reagent already inside the beaker continues mixing and reacting afterward.
Among the three runs in Figure~\ref{fig:app-titration}, only the middle trial closes the stopcock early enough to settle at a uniformly green solution after mixing.

\begin{figure}[b]
  \centering
  \includegraphics[width=.93\linewidth]{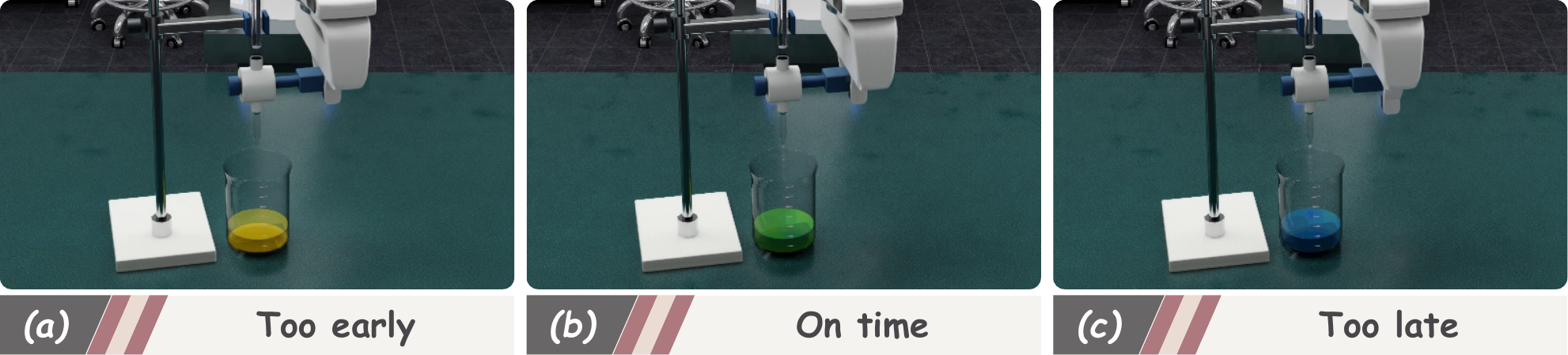}
  \caption{\textbf{Anticipating continuous process dynamics in titration.} Residual mixing and reaction continue after closing the stopcock, requiring preemptive termination: (a)~too early (yellow), (b)~on time (target green), and (c)~too late (blue).}
  \label{fig:app-titration}
\end{figure}

\subsection{Asset Preparation}
\label{app:asset_processing}

\noindent\textbf{Asset Modeling.}
The digital asset library spans household, logistics, and laboratory objects drawn from public repositories and custom generation pipelines.
We source everyday items and mechanical components from RoboDojo~\citep{chen2026robodojo}, ArtVIP~\citep{jin2026artvip}, RoboCasa~\citep{robocasa}, Objaverse~\citep{deitke2023objaverse}, YCB, and Google Scanned Objects, while adapting laboratory apparatus from LabUtopia~\citep{li2025labutopia} and ChemLab-Assets.
We build additional task-specific objects through procedural modeling and image-to-3D generation using Hunyuan3D-2.1~\citep{tencent2025hunyuan3d} and EmbodiedGen.
All assets undergo metric scale normalization, local coordinate-frame alignment, and physical parameter standardization, either reusing verified USD colliders or constructing new collision meshes via CoACD~\citep{wei2022coacd} convex decomposition and compound primitives.

\noindent\textbf{Affordance Annotation.}
We annotate every interactive asset with mass, bounding dimensions, support height, articulated joint limits, and local grasp and placement offsets where applicable.
For vessels used in liquid and chemical tasks, we additionally record internal cavity geometry, namely inner cross-sectional area, base height, and rim height.
In a glass beaker, wall colliders govern physical contact with the gripper while cavity parameters map fluid volume directly to rendered surface height.
These structured annotations support both collision-free scene layout sampling and automated trajectory synthesis.

\noindent\textbf{Asset Validation.}
Every asset passes a two-stage validation suite combining static inspection with dynamic simulation tests in Isaac Sim.
Static checks verify USD reference integrity, geometric bounding boxes, and watertight collision meshes.
Physics tests then settle rigid objects and containers onto supporting surfaces to screen out pose drift, contact loss, or interpenetration, and actuate hinged or sliding mechanisms such as drawers and stopcocks across their full joint limits.
Filtering assets before task integration eliminates geometric and contact artifacts that could otherwise confound policy evaluation.

\subsection{Frozen Task Instances}
\label{app:config_frozen_layouts}

\noindent\textbf{Scene Construction.}
Modular YAML configurations specify the robot embodiment, camera views, scene assets, randomization ranges, and timing parameters for each task prior to launch.
Every workflow can be instantiated across three interchangeable visual rooms, namely Home, Warehouse, and Laboratory, all sharing an identical physical workcell and floor collider.
Under deterministic seed control, scene instantiation draws table, wall, and floor materials from room-specific pools illuminated by a shared HDR dome light and two overhead fill lights.
It then places task objects via non-overlapping rejection sampling within bounded regions clear of table edges and reserved zones, and adds clearance-checked and visibility-checked distractors outside the active manipulation area.
In \textit{Pick Parcel}, for example, room appearance and surrounding clutter vary across instances while conveyor geometry, motion schedules, and scoring rules remain invariant.

\noindent\textbf{Instance Freezing.}
Because rigid-body contact resolution can settle objects into slightly different resting poses across repeated resets even under identical seeds, we generate all evaluation instances offline.
During initialization, conveyors remain stationary and continuous processes stay paused to allow objects to settle under gravity.
At $t_{\mathrm{sim}}=0$, we snapshot object poses, initial robot joint states, task parameters, scene appearance, language instruction, and random seed.
We retain only instances solved from this frozen snapshot by a reference expert and exclude all corresponding expert trajectories from training datasets.

\subsection{Demonstration Collection}
\label{app:demo_collection}

\noindent\textbf{Gripper Demonstrations.}
All demonstration datasets are collected under training seeds strictly disjoint from evaluation seeds.
For the single-arm Franka Panda and dual-arm ARX5 gripper platforms, we synthesize trajectories by composing parameterized manipulation skills grounded in asset affordance annotations.
Representative skill primitives include \texttt{grasp}, \texttt{place}, \texttt{handle}, \texttt{turn\_handle}, \texttt{press}, \texttt{pour}, \texttt{shake}, and \texttt{wait}, supporting sequential stages, conditional loops, and parallel bimanual execution.
Skills execute in \offline{} mode via cuRobo~\citep{sundaralingam2023curobo} inverse kinematics, collision-free motion planning, and joint-space interpolation, pausing simulation physics during planning while scheduling motions to satisfy task action windows.

\noindent\textbf{Dexterous Demonstrations.}
For contact-rich manipulation on the single-arm Franka Research 3 equipped with a 22-DoF Sharpa Wave W01 hand, we collect seed demonstrations through virtual-reality teleoperation.
A Meta Quest 3 headset tracks operator wrist motion that online cuRobo inverse kinematics maps to arm joint targets, while a Sharpa AE01 exoskeleton glove streams multi-finger joint commands.
We expand these seed demonstrations across randomized object layouts and visual rooms using MimicGen~\citep{mandlekar2023mimicgen}, discarding any generated trajectory that violates finger joint limits or fails task completion checks.

\noindent\textbf{Quality Control.}
Completed episodes are stored in HDF5 format at 20\,Hz with synchronized $640\times480$ multi-view RGB streams, robot joint positions, natural-language instructions, absolute joint position and gripper aperture targets, and simulation timestamps.
Every candidate episode must pass three verification gates before entering a training split.
First, the ground-truth task evaluator must mark the rollout valid and successful.
Second, data-integrity checks confirm finite, shape-matched state and action arrays, strictly increasing 20\,Hz timestamps aligned through the final frame, and complete camera streams.
Third, synthesized gripper trajectories are replayed open-loop from their saved initial state in \offline{} mode using only the recorded 20\,Hz targets, and only trajectories that succeed on replay are retained.
\endgroup

\FloatBarrier
\clearpage\section{Runtime Infrastructure and Evaluation Protocol}
\label{app:runtime-infra}

This section provides additional systems-engineering details for the real-time simulation runtime, timing-validity protocol, concurrent execution stack, fidelity verification suite, and unified evaluation interface across all four timing modes (\offline{}, \onlineslow{}, \onlinemedium{}, and \onlinerealtime{}).
Specifically, we first specify the simulation-time invariants, local timing-validity definitions, and mode-scaled timeout bounds, followed by the decoupled execution architecture, profiling-guided optimizations, and host-level worker scheduling.
We then present multi-tier real-time empirical compliance across 24\,GB and 96\,GB GPUs, physics-fidelity and scoring-cadence safeguards, and the shared cross-paradigm evaluation bridge.

\subsection{Timing Protocol}
\label{app:timing_params}
\label{app:validity_gate}

\noindent\textbf{Task Clock.}
To preserve identical physical difficulty across timing modes, all robot kinematic limits, conveyor velocities, analytical process rates, action windows, and task horizons $T$ are fixed in simulation time ($t_{\mathrm{sim}} = N_{\mathrm{physics}}\Delta t_{\mathrm{physics}}$, with $\Delta t_{\mathrm{physics}} = 5$\,ms at 200\,Hz and control period $\Delta t_{\mathrm{ctrl}} = 50$\,ms at 20\,Hz).
As summarized in Table~\ref{tab:rua-timing}, pacing the simulator at target real-time factor $\rho$ maps each control step to a wall-clock budget of $50/\rho$\,ms and a task horizon of $T$ simulation seconds to $T/\rho$ wall-clock seconds.
For instance, a 400\,ms model inference call consumes 50, 100, or 400\,ms of an active grasp window in \onlineslow{}, \onlinemedium{}, and \onlinerealtime{}, respectively.
In \offline{} mode, simulation time pauses during deliberation and advances strictly during actuated motions and explicit simulation-time waits.

\newcommand{\ruaAppendixTable}[1][8.6]{%
  \fontsize{#1}{12.5}\selectfont
  \setlength{\parskip}{0pt}%
  \setlength{\tabcolsep}{0pt}%
  \setlength{\aboverulesep}{0pt}%
  \setlength{\belowrulesep}{0pt}%
  \setlength{\extrarowheight}{0pt}%
  \renewcommand{\arraystretch}{1}%
}
\newcommand{\BChead}[1]{{\fontsize{9}{10.2}\selectfont\bfseries #1}}
\newcommand{\BCsub}[1]{{\fontsize{7.8}{9.2}\selectfont\bfseries #1}}
\newcommand{\BCrule}{\arrayrulecolor{ruaRuleCol!32}\specialrule{.3pt}{0pt}{0pt}\arrayrulecolor{black}}

\begin{table}[b]
\centering
\caption{\textbf{Timing budgets and validity bounds by evaluation mode.} Each 50\,ms simulation step at real-time factor $\rho$ yields step budget $50/\rho$\,ms and horizon $T/\rho$. ``Peak Limit'' bounds clock lag and frame age to $5\times50/\rho + 250$\,ms (\onlinerealtime{} also enforces $<250$\,ms sustained lag); dashes denote unconstrained offline pacing.}
\label{tab:rua-timing}
\ruaAppendixTable
\begin{tabular}{@{}w{l}{\dimexpr.234\linewidth-.5pt\relax} V w{c}{.146\linewidth} w{c}{.182\linewidth} w{c}{.215\linewidth} w{c}{.223\linewidth}@{}}
\toprule
\BChead{Timing Mode} & \BChead{Target $\rho$} & \BChead{Step Budget} & \BChead{Wall Time for $T$} & \BChead{Peak Limit} \\
\midrule
\textcolor{ruaOffText}{\textbf{Offline}} & -- & -- & -- & -- \\
\textcolor{ruaSlowText}{\textbf{Online-Slow}} & 0.125 & 400\,ms & $8T$ & $<2{,}250$\,ms \\
\textcolor{ruaMedText}{\textbf{Online-Medium}} & 0.25 & 200\,ms & $4T$ & $<1{,}250$\,ms \\
\textcolor{ruaRTText}{\textbf{Online-Real-Time}} & 1 & 50\,ms & $T$ & $<500$\,ms \\
\bottomrule
\end{tabular}
\end{table}

\noindent\textbf{Clock Lag and Frame Age.}
Scene loading, initial gravity settling to $t_{\mathrm{sim}}=0$, and adaptive renderer warm-up (14--28 passes until four consecutive frames complete without shader or pipeline stalls) execute before the episode clock begins and are excluded from timing checks.
Once timed execution starts, the runtime monitors two wall-clock quantities at every control step: clock lag $L = t_{\mathrm{wall}} - t_{\mathrm{sim}}/\rho$, measuring elapsed wall time minus the wall time allotted for completed 5\,ms physics steps, and frame age $A = t_{\mathrm{del}} - t_{\mathrm{cap}}$, measuring the delay from physics snapshot capture to rendered-image delivery to the policy.
Across all three online modes, both peak signals share the mode-scaled upper bound $\max(L, A) < \delta(1/\rho + 1)$ with $\delta = 250$\,ms (five 50\,ms control steps), yielding peak limits of 2,250\,ms in \onlineslow{}, 1,250\,ms in \onlinemedium{}, and 500\,ms in \onlinerealtime{}.
Monitoring clock lag and frame age jointly in wall-clock units cleanly separates physics-pacing accuracy from visual-delivery freshness while logging whole-episode real-time factor, per-camera frame rate, and peak render-queue occupancy as post-hoc diagnostics.

\noindent\textbf{Validity Gate.}
As detailed in Table~\ref{tab:rua-timing}, each online mode enforces independent peak checks on clock lag and frame age alongside a mode-scaled sustained clock-lag threshold of $\delta/\rho$ over a 250\,ms window.
Specifically, in \onlinerealtime{}, both peaks must stay below 500\,ms and sustained clock lag over a 250\,ms window must stay below 250\,ms.
Any run that breaches these bounds is immediately terminated as \texttt{infrastructure\_invalid} and may be manually rerun on the same frozen instance.
Conversely, every timing-valid episode is scored purely on physical task outcomes, guaranteeing that online performance differences reflect model responsiveness rather than simulator stalls.

\noindent\textbf{Timeouts and Watchdogs.}
For any client motion or wait request spanning $d$ simulation seconds, the client enforces a wall-clock timeout of $\max(120, d/\rho + 30)$\,s, setting $\rho=1$ for this calculation in \offline{} mode.
An expired request terminates the episode rather than retrying because dynamic scene states continue evolving during the stall.
In contrast, the GPU motion-planning watchdog remains fixed at 110\,s across all four timing modes because a single cuRobo solve depends solely on GPU compute rather than $\rho$.
Exceeding the 110\,s watchdog reliably isolates stalled solver states as infrastructure faults while preventing unbounded waits.

\subsection{Concurrent Runtime}
\label{app:concurrent_runtime}
\label{app:rt_optimizations}

\noindent\textbf{Execution Stack.}
Within each environment worker, a dedicated physics owner loop advances rigid-body dynamics and joint servos at 200\,Hz and synchronizes analytical process models with simulation time, publishing a scene snapshot every ten substeps to an isolated rendering process that produces $640\times480$ multi-view RGB-D streams at 20\,Hz.
Ray-traced rendering, cuRobo motion planning, asynchronous video encoding, and external policy communication operate outside the physics loop over bounded queues so that auxiliary delays never block physical stepping.
Our single-GPU evaluation stack runs NVIDIA Isaac Sim 5.1.0, Isaac Lab 2.3.2, and cuRobo v2 (\texttt{78fd485}; PyTorch 2.7.0+cu128, CUDA 12.8, Warp 1.18.0) on a 96\,GB NVIDIA RTX PRO 6000 paired with an Intel Xeon 8558P CPU for full-suite concurrency scaling and a 24\,GB NVIDIA RTX 4090 paired with a 2.10\,GHz Intel Xeon Platinum 8352V CPU and 270\,GB of RAM for formal $N=1$ leaderboard runs.
All formal evaluations and concurrency sweeps render under our Full ray-tracing preset (Q5; quality ray tracing with reflections, global illumination, four refraction bounces, and randomized PBR materials).

\noindent\textbf{Runtime Optimizations.}
Under unoptimized defaults with four concurrent workers sharing one GPU across seven representative tasks spanning Classes~I--III (\textit{Sear Steak}, \textit{Hang Mug}, \textit{Match Rod and Groove}, \textit{Slice Banana}, \textit{Bank Ball}, \textit{Collect Distillate}, and \textit{Derust Plate}), none passes a 20\,s real-time timing test, incurring 74--788\,ms of peak clock lag (567--788\,ms across the first five tasks) or timing out before the first frame, and profiling shows that the stage where a failure surfaces often differs from its underlying cause.
Specifically, dense contact physics consumes 473.5\,ms per 50\,ms control period in \textit{Sear Steak} (788\,ms peak lag), per-step readout and capture overhead limits passing workers to two in \textit{Collect Distillate} despite a 74\,ms peak lag, and unthrottled cuRobo GPU bursts monopolize the card in \textit{Derust Plate} until the renderer times out before its first frame.
As summarized in Table~\ref{tab:rua-optimizations}, we resolve these bottlenecks across three overhead classes: time-sliced planning ($\le 20$\,ms) and bounded zero-copy two-frame buffers with asynchronous encoding for Class~I spikes; batched tensor state reads, JIT-fused multi-DoF joint controllers, incremental visual attribute updates, and 20\,Hz scoring backed by 200\,Hz substep contact and force latching for Class~II simulation overhead; and validated multi-convex decompositions with role-based physics and rest-state sleeping for Class~III collision overhead.
Across these seven representative tasks, enabling Classes~I--III cuts peak clock lag to 0--61\,ms, including a 96\% reduction from 788\,ms to 29\,ms on \textit{Sear Steak} (Figure~\ref{fig:infra-overview}(d)).
All optimizations obey two strict runtime invariants: shared runtime code contains zero task-specific branches, and task mechanics, action windows, and physical scoring predicates remain completely invariant.

\begin{table}[tb]
\centering
\caption{\textbf{Runtime optimizations by overhead class.} Classes~I--III target GPU/encoding spikes, per-step simulation cost, and collision geometry, listing each modification alongside the invariants preserving rendering priority, 200\,Hz contact capture, and physical fidelity.}
\label{tab:rua-optimizations}
\ruaAppendixTable
\begin{tabular}{@{}w{l}{\dimexpr.176\linewidth-0.5pt\relax} V @{\hspace{7pt}}>{\raggedright\arraybackslash}m{\dimexpr.426\linewidth-7pt\relax}@{\hspace{7pt}}>{\raggedright\arraybackslash}m{\dimexpr.398\linewidth-7pt\relax}@{}}
\toprule
\BChead{Overhead Class} & \BChead{Optimization} & \BChead{Runtime Constraints} \\
\midrule
I. Spike & Plan motions in slices of at most 20\,ms. Encode video asynchronously with a shared two-frame buffer. & Give rendering priority on the shared GPU. Warm up shaders before timing starts. \\
\BCrule
II. Simulation & Batch state reads, fuse joint controllers, and update only the visual attributes that change. & Score at 20\,Hz and record contact and force events at 200\,Hz. \\
\BCrule
III. Collision & Disable physics for decorative assets and reduce solver iterations for passive clutter. & Retain full precision for manipulated objects. Test collider changes with expert rollouts. \\
\bottomrule
\end{tabular}
\end{table}

\pagebreak[0]
\noindent\textbf{Worker Scheduling.}
Beyond per-worker optimizations, shared CPU and GPU contention can introduce tail spikes unless concurrent workers are explicitly isolated at the host level.
We therefore pin each worker to disjoint physical CPU cores without sharing hyper-threading siblings, allocate four PhysX threads and one PyTorch CPU thread per worker, and stagger 20\,Hz render phases at $\rho=1$ so that worker $i \in \{0,\ldots,N-1\}$ initiates rendering $50i/N$\,ms into each control period.
To verify the contribution of each scheduling control, we toggle one setting at a time while holding all runtime optimizations fixed.
At four workers, staggering render phases lowers peak frame age by $6.8\times$ (from 701.5 to 103.0\,ms) in \textit{Match Rod and Groove}, while disjoint physical-core pinning reduces physics compute per control period from 87.1 to 46.0\,ms ($1.9\times$) in \textit{Find Ball}.
Similarly, at two workers in \textit{Pour Agar}, capping PhysX threads from eight to four reduces physics time from 50.6 to 39.8\,ms ($-21\%$), confirming that lightweight host isolation substantially curbs multi-worker tail latency without altering simulation dynamics.

\subsection{Real-Time Performance}
\label{app:rt_results}

\noindent\textbf{Formal Evaluation.}
In formal \onlinerealtime{} leaderboard evaluation on RTX 4090 hardware, we deploy one isolated environment per GPU under Full (Q5) ray tracing with randomized PBR materials under the formal timing gate.
Across all 630 GPT-6.2 Astra single-arm gripper episodes spanning 42 configurations and 15 frozen layouts, every episode passes all timing checks on the first execution with zero reruns, including all 15 layouts of \textit{Fetch and Serve Steak} on the finalized evaluation stack.
Measured over complete episodes, the achieved real-time factor $\mathrm{RTF}=\Delta t_{\mathrm{sim}}/\Delta t_{\mathrm{wall}}$ attains a median of 1.0002 and a minimum of 0.9975, with 629 of 630 episodes reaching at least 0.999, peak clock lag staying at 244\,ms, and zero frames exceeding the 500\,ms frame-age limit.
These results confirm that online score degradation in formal evaluations stems from model inference and actuation latency rather than simulator timing drift.

\noindent\textbf{Four-Worker Bottlenecks.}
In the full-suite MiniMax-M4 concurrency sweep across all 73 configurations, each run executes closed-loop \onlinerealtime{} episodes on one GPU under Q5 ray tracing with all embodiment cameras active ($\mathrm{RTF} \ge 0.99$, $<250$\,ms sustained clock lag, and $<500$\,ms peak clock lag and frame age), allocating seven physical Intel Xeon 8558P cores per worker on RTX PRO 6000.
Table~\ref{tab:rtx4090-oom-breakdown} lists every non-passing four-worker configuration across both GPUs (two of 73 on RTX PRO 6000 and 11 of 73 on RTX 4090), separating timing limits from 24\,GB memory exhaustion.
On the timing side, \textit{Fetch and Serve Steak} incurs a startup clock overrun before policy actions reach physics because dense contact handling requires 6.00--6.09\,ms per step against the 5.00\,ms budget at 200\,Hz, while \textit{Brew Coffee} on RTX PRO 6000 experiences a camera image timeout in one of four 300\,s workers at 28.76\,GiB.
On RTX 4090, 24\,GB memory exhaustion accounts for all 10 remaining four-worker drops: while passing single-arm configurations stay within 23.02--23.62\,GiB (41/42 gripper and 8/8 dexterous hand), extra wrist-camera streams combined with high-DoF articulated hand assets, contact buffers, and planning allocations exhaust the 24\,GB budget across five dual-arm gripper tasks (\textit{Brew Coffee}, \textit{Pull Yellow Book}, \textit{Fetch Iced Drink}, \textit{Find Ball}, and \textit{Harvest Tomato}, leaving 13/18 passing) and all five dual-arm dexterous-hand configurations (\textit{Pour Tea}, \textit{Swirl Flask}, \textit{Catch Jet}, \textit{Pour Agar}, and \textit{Load Eggs}, 0/5 passing).
Reducing concurrency to two workers lowers memory demand comfortably below capacity and passes all 23 dual-arm configurations on RTX 4090.

\begin{table}[tb]
\centering
\caption{\textbf{Non-passing four-worker ($N=4$) configurations across GPUs.} Complete breakdown of the two non-passing runs on RTX PRO 6000 (71/73 passing) and 11 non-passing runs on RTX 4090 (62/73 passing) in Table~\ref{tab:system-efficiency} under Q5 ray tracing. Peaks above 24\,GiB for RTX 4090 entries are measured under unconstrained higher-VRAM profiling, whereas 23.63\,GiB on \textit{Brew Coffee} is the last sampled peak prior to allocation failure on 24\,GB hardware.}
\label{tab:rtx4090-oom-breakdown}
\ruaAppendixTable
\begin{tabular}{@{}w{l}{.255\linewidth} w{l}{\dimexpr.215\linewidth-.5pt\relax} V @{\hspace{7pt}}w{l}{\dimexpr.340\linewidth-7pt\relax} w{c}{.190\linewidth}@{}}
\toprule
\BChead{Task} & \BChead{Embodiment} & \BChead{Outcome at $N=4$} & \BChead{Peak VRAM (GiB)} \\
\midrule
\rowcolor{ruaOffFill!6}%
\multicolumn{4}{@{}l}{\textit{\textbf{RTX PRO 6000 (96\,GB): Timing Failures (2 Non-Passing of 73)}}} \\
\textit{Fetch and Serve Steak}   & \textcolor{ruaEmbSG}{Single-Arm Gripper}    & Clock overrun ($\mathrm{RTF}=0.77175$) & 23.54 \\
\textit{Brew Coffee}             & \textcolor{ruaEmbDG}{Dual-Arm Gripper}      & Image timeout ($\mathrm{RTF}=0.99997$) & 28.76 \\
\BCrule
\rowcolor{ruaOffFill!6}%
\multicolumn{4}{@{}l}{\textit{\textbf{RTX 4090 (24\,GB): Timing Failure (1 Non-Passing of 73)}}} \\
\textit{Fetch and Serve Steak}   & \textcolor{ruaEmbSG}{Single-Arm Gripper}    & Clock overrun ($\mathrm{RTF}=0.78784$) & 18.73 \\
\BCrule
\rowcolor{ruaOffFill!6}%
\multicolumn{4}{@{}l}{\textit{\textbf{RTX 4090 (24\,GB): Memory Exhaustion and $>24$\,GiB Budget Violations (10 Non-Passing of 73)}}} \\
\textit{Brew Coffee}             & \textcolor{ruaEmbDG}{Dual-Arm Gripper}      & Allocation failure near 24\,GiB        & 23.63 \\
\textit{Pull Yellow Book}        & \textcolor{ruaEmbDG}{Dual-Arm Gripper}      & Exceeds 24\,GiB budget                 & 24.41 \\
\textit{Fetch Iced Drink}        & \textcolor{ruaEmbDG}{Dual-Arm Gripper}      & Exceeds 24\,GiB budget                 & 25.00 \\
\textit{Find Ball}               & \textcolor{ruaEmbDG}{Dual-Arm Gripper}      & Exceeds 24\,GiB budget                 & 25.43 \\
\textit{Harvest Tomato}          & \textcolor{ruaEmbDG}{Dual-Arm Gripper}      & Exceeds 24\,GiB budget                 & 31.30 \\
\textit{Pour Tea}                & \textcolor{ruaEmbDD}{Dual-Arm Dex.\ Hand}   & Exceeds 24\,GiB budget                 & 33.61 \\
\textit{Swirl Flask}             & \textcolor{ruaEmbDD}{Dual-Arm Dex.\ Hand}   & Exceeds 24\,GiB and image timeout      & 33.90 \\
\textit{Catch Jet}               & \textcolor{ruaEmbDD}{Dual-Arm Dex.\ Hand}   & Exceeds 24\,GiB budget                 & 33.98 \\
\textit{Pour Agar}               & \textcolor{ruaEmbDD}{Dual-Arm Dex.\ Hand}   & Exceeds 24\,GiB budget                 & 34.03 \\
\textit{Load Eggs}               & \textcolor{ruaEmbDD}{Dual-Arm Dex.\ Hand}   & Exceeds 24\,GiB budget                 & 34.23 \\
\bottomrule
\end{tabular}
\end{table}

\subsection{Fidelity Checks}
\label{app:behavior_checks}

\noindent\textbf{Physics Profiles and Parity.}
To apply approved Class~III solver and collider optimizations without mutating benchmark task definitions, the runtime uses an auditable physics-profile overlay on top of the unmodified default full-precision physics configuration.
When the Class~III collision-optimized overlay is active, only whitelisted PhysX solver and collider fields are overridden, and the exact parameter diff is logged alongside every episode; while Class~I and Class~II runtime optimizations remain active across all optimized runs, 395 of the 630 formal GPT-6.2 Astra single-arm gripper episodes retain default full-precision physics parameters and 235 apply the validated Class~III physics overlay.
Prior to starting the episode clock, a two-stage verification check first validates asset provenance, entity definitions, and the frozen layout's SHA-256 hash, and then verifies settled live state parity at $t_{\mathrm{sim}}=0$ within 1\,mm in position, $0.1^\circ$ in orientation, and $10^{-4}$ across linear and angular velocities, joint states, and actuator targets.
Any discrepancy immediately halts execution with a diagnostic diff report, and all 630 formal episodes pass initial-state verification with 100\% parity.

\noindent\textbf{Contact-Fidelity Safeguards.}
Under multi-worker CPU sharing on a 2.10\,GHz host, five contact-intensive single-arm tasks (\textit{Fill Cup}, \textit{Fetch and Serve Steak}, \textit{Pack and Ship Carton}, \textit{Stack Bowls}, and \textit{Nest Bowl Sets}) require 60.9--104.1\,ms of physics computation per 50\,ms control period.
When screening candidate solver-iteration reductions, concave-collider simplifications, and continuous collision detection (CCD) relaxations on moving parts, our expert-replay gate immediately detected subtle contact artifacts---liquid spillage in \textit{Fill Cup}, oven-handle slip in \textit{Fetch and Serve Steak}, and incomplete flap folding in \textit{Pack and Ship Carton}.
Enforcing a strict fidelity-first policy, we rejected all lossy shortcuts and preserved full solver precision and original collision geometry across all five tasks.
Executing these five full-precision workloads at $N=1$ in formal evaluation achieves 75/75 (100\%) timing validity without sacrificing contact realism.

\noindent\textbf{Behavioral and Scoring Checks.}
To ensure that lossless runtime optimizations never alter manipulation dynamics or metric evaluation, we verify behavioral equivalence at both the trajectory and scoring levels.
At the trajectory level, paired scripted reference-expert audits confirm consistent completion dynamics without physics or contact regressions; for instance, on \textit{Stamp Sheets}, the reference expert achieves an identical score of 100 both before and after optimization while completing the task in 15.9\,s and 15.0\,s, respectively.
At the scoring level, because transient physical contacts can occur entirely between two 20\,Hz scoring ticks, the simulator captures contact and external-force events at the full 200\,Hz physics cadence and latches them until the next 20\,Hz evaluation update.
Automated decimation verification across 44 tasks confirms consistent scoring behavior and reliable transient contact and external-force capture between 20\,Hz evaluation and 200\,Hz physics stepping.

\subsection{Evaluation Interface}
\label{app:info_contract}

\noindent\textbf{Latency Accounting.}
To attribute end-to-end decision latency directly in simulation time, every public observation records both the current simulation clock (\texttt{sim\_time\_s}) and the frame's physics-capture timestamp (\texttt{captured\_sim\_time\_s}), while every submitted action echoes the capture timestamp of its conditioning frame (\texttt{observed\_sim\_time\_s}).
At target real-time factor $\rho$, the elapsed simulation time from visual capture to action submission is $\Delta t_{\mathrm{sim}} = \rho\,(t_{\mathrm{sub}} - t_{\mathrm{cap}}) = \rho\,(A + \tau)$, decomposing total delay into visual frame age $A$ and client deliberation latency $\tau$.
For instance, if a rendered frame is delivered to the policy 100\,ms after physics capture and the client submits a grasp command 400\,ms later, elapsed simulation time in \onlinemedium{} ($\rho=0.25$) equals $0.25\times(100+400)=125$\,ms, with frame age accounting for the first 100\,ms of wall time.
This dual-timestamp protocol cleanly separates simulator rendering delay from policy or agent reasoning time across all timing modes.

\noindent\textbf{Bridge Contract.}
As summarized in Table~\ref{tab:rua-interface}, all evaluated systems, covering robot-use agents and end-to-end vision-language-action or world-action policies, connect through a single thread-safe evaluation bridge enforcing strict information symmetry.
Public observations expose multi-view RGB-D frames, dual timestamps, camera intrinsics and extrinsics, joint states, end-effector poses, gripper or hand states, and the task instruction, whereas ground-truth object poses and velocities, contact forces, analytical process variables, subtask completion flags, and future goal updates remain strictly evaluator-private.
Across this bridge, robot-use agents invoke the 17 embodiment-adapted \texttt{robo} primitives of the RPent agentic harness (Table~\ref{tab:app-agent-primitives}), whereas end-to-end policies stream 20\,Hz joint and end-effector action chunks directly.
Notably, the shared motion planner accesses only robot kinematics and static tabletop geometry without privileged object states, preserving a fair perceptual boundary across control paradigms.

\begin{table}[tb]
\centering
\caption{\textbf{Observation access boundaries and paradigm interface contract.} Top: ``Public'' observations shared identically by agents and policies versus privileged ``Evaluator Only'' state (motion planning sees only robot state and static tabletop). Bottom: unified interface channels for robot-use agents and end-to-end policies.}
\label{tab:rua-interface}
\ruaAppendixTable
\begin{tabular}{@{}>{\raggedright\arraybackslash}m{\dimexpr.182\linewidth-0.5pt\relax} V @{\hspace{7pt}}>{\raggedright\arraybackslash}m{\dimexpr.818\linewidth-7pt\relax}@{}}
\toprule
\BChead{Access} & \BChead{Observations} \\
\midrule
Public & Multi-view RGB-D frames, timestamps, camera intrinsics and extrinsics, joint states, end-effector pose, gripper or hand state, and task instruction. \\
\BCrule
Evaluator Only & Object poses and velocities, contact forces, process variables, subtask completion flags, \mbox{and future goal updates.} \\
\midrule
\BChead{Paradigm} & \BChead{Interface Contract} \\
\midrule
Robot-Use Agents & Persistent Python code-execution harness exposing 17 embodiment-adapted \texttt{robo} primitives across observation, 3D localization, cuRobo motion, gripper or hand actuation, waiting, and completion (Table~\ref{tab:app-agent-primitives}). \\
\BCrule
VLA / WAM Policies & Direct 20\,Hz joint-position and end-effector action chunks rolled out open-loop across embodiments while physics advances continuously. \\
\bottomrule
\end{tabular}
\end{table}

\pagebreak[0]
\noindent\textbf{Action Queueing and Scheduling.}
At the low-level control layer, the 200\,Hz servo controller maintains a command queue buffering up to two action chunks of at most 256 steps each, linearly interpolating 20\,Hz action targets at 200\,Hz and holding the last measured joint pose whenever the queue empties.
In all benchmark evaluations, robot-use agents interact through the shared turn-based RPent agentic harness and all VLA and WAM policies execute each predicted action chunk open-loop to completion before requesting the next query, while physics continues advancing uninterrupted in online modes.
Finally, the evaluator verifies physical task completion directly from ground-truth simulation states independently of any client \texttt{finish} signal, ensuring objective and tamper-free scoring across all paradigms.

\FloatBarrier
\clearpage\section{Additional Experimental Details}
\label{app:exp-details}
\label{app:additional_experimental_details}

This section provides additional implementation details for configuring, fine-tuning, and evaluating both robot-use agents and end-to-end policies across the four timing modes (\offline{}, \onlineslow{}, \onlinemedium{}, and \onlinerealtime{}).
Specifically, we first detail the evaluated zero-shot agent backends, code-execution interaction loop, and embodiment-adapted action primitives.
We then describe demonstration curation, observation--action representations, and per-embodiment fine-tuning recipes, followed by the unified matched-layout evaluation protocol, open-loop rollout settings, and controlled reasoning-effort comparison.

\subsection{Robot-Use Agents}
\label{app:c_1}
\label{app:rpent_pyrua_setup}

\noindent\textbf{Agent Models and Harness.}
We evaluate seven multimodal foundation models zero-shot as robot-use agents: GPT-6.3 Astra~\citep{openai2026gpt63astra}, GPT-6.2 Astra~\citep{openai2026gpt62astra}, Claude Opus 5.5~\citep{anthropic2026claudeopus55}, Qwen4-Max~\citep{qwen2026qwen4max}, GLM-5.4~\citep{zhipu2026glm54}, MiniMax-M4~\citep{minimax2026m4}, and DeepSeek-V4.1-Flash~\citep{deepseek2026v41flash}.
To ensure a fair and uniform comparison across model families, all seven agents are accessed through official provider APIs and executed in the code-execution mode~\citep{si2026fewer} of the shared RPent harness~\citep{rpent2026,zhang2026harnessvla} at default \textit{low} reasoning effort.
Before each episode begins, we populate a unified, task-agnostic prompt template with the task instruction, embodiment and camera metadata, active primitive signatures, and timing-mode rules, with no cross-episode memory carried across trials.
We initialize a fresh Python session for every episode and preserve its local execution state across turns, ensuring isolated evaluation while enabling stateful multi-step reasoning.

\noindent\textbf{Interaction Loop and Execution Budgets.}
Under code-execution mode, the agent interacts with the robot through a persistent \texttt{python(code)} session, allowing it to compose multiple primitive invocations and branch on intermediate return values within a single turn.
For instance, in \textit{Pick Parcel}, the agent can back-project a target pixel from the locally cached metric depth map and command the gripper toward the resulting 3D coordinate in the same code block; consequently, total primitive calls can exceed the number of interaction turns.
Specifically, we bound every episode by up to 100 interaction turns, 120\,s of wall-clock execution time and 100 primitive calls per code execution, and an overall wall-clock safety limit of 4,800\,s per episode.
These uniform runtime budgets prevent runaway loops while granting every evaluated model an identical interaction envelope.

\noindent\textbf{Action Primitives.}
As summarized in Table~\ref{tab:app-agent-primitives}, agents control the robot exclusively through 17 embodiment-adapted primitives exposed in the \texttt{robo} library across seven functional categories.
All state queries return only public visual observations, proprioceptive measurements, and camera metadata, preventing access to privileged simulator states.
Specifically, all four embodiments share observation, metric-depth 3D localization, single-arm Cartesian and wrist motion, and episode-control primitives, whereas coordination and end-effector interfaces specialize to platform kinematics.
Meanwhile, both dual-arm platforms expose coordinated bimanual motion via \texttt{move\_dual}, parallel-jaw platforms provide aperture control via \texttt{set\_gripper} and \texttt{release}, and dexterous platforms provide 22-DoF finger posture and grasp-orientation control via \texttt{set\_hand}, \texttt{grasp\_hand}, and \texttt{hand\_quat}.
This modular abstraction standardizes high-level agency across embodiments while preserving native physical control capabilities.

\begin{table}[b]
\centering
\caption{\textbf{Action primitives across robot embodiments.} Seventeen \texttt{robo} primitives grouped into seven categories for single-arm gripper (Panda), dual-arm gripper (ARX5), single-arm dexterous hand (FR3), and dual-arm dexterous hand (Dual Dex.). Checkmarks and dashes indicate supported and unsupported primitives.}
\label{tab:app-agent-primitives}
\ruaAppendixTable
\newcommand{\ruaCyes}{\textcolor{ruaRTText}{\ding{51}}}
\begin{tabular}{@{}>{\raggedright\arraybackslash}m{\dimexpr.216\linewidth-0.5pt\relax} V @{\hspace{7pt}}>{\raggedright\arraybackslash}m{\dimexpr.461\linewidth-7pt\relax} w{c}{.079\linewidth} w{c}{.078\linewidth} w{c}{.062\linewidth} w{c}{.104\linewidth}@{}}
\toprule
\BChead{Function} & \BChead{RPent primitives} & \textcolor{ruaEmbSG}{\BChead{Panda}} & \textcolor{ruaEmbDG}{\BChead{ARX5}} & \textcolor{ruaEmbSD}{\BChead{FR3}} & \textcolor{ruaEmbDD}{\BChead{Dual Dex.}} \\
\midrule
Observation & \texttt{observe}, \texttt{view\_env\_state}, \texttt{view\_camera\_meta} & \ruaCyes & \ruaCyes & \ruaCyes & \ruaCyes \\
3D Localization & \texttt{back\_project}, \texttt{point\_at\_pixel} & \ruaCyes & \ruaCyes & \ruaCyes & \ruaCyes \\
Arm and Wrist Motion & \texttt{move\_pose}, \texttt{move\_delta},\newline \texttt{rotate\_wrist}, \texttt{rotate\_pitch} & \ruaCyes & \ruaCyes & \ruaCyes & \ruaCyes \\
\BCrule
Bimanual Coordination & \texttt{move\_dual} & \textcolor{ruaRuleCol!65}{--} & \ruaCyes & \textcolor{ruaRuleCol!65}{--} & \ruaCyes \\
Gripper Control & \texttt{set\_gripper}, \texttt{release} & \ruaCyes & \ruaCyes & \textcolor{ruaRuleCol!65}{--} & \textcolor{ruaRuleCol!65}{--} \\
Hand Control & \texttt{set\_hand}, \texttt{grasp\_hand}, \texttt{hand\_quat} & \textcolor{ruaRuleCol!65}{--} & \textcolor{ruaRuleCol!65}{--} & \ruaCyes & \ruaCyes \\
\BCrule
Episode Control & \texttt{wait}, \texttt{finish} & \ruaCyes & \ruaCyes & \ruaCyes & \ruaCyes \\
\bottomrule
\end{tabular}
\end{table}

\subsection{Policy Training}
\label{app:c_2}

\noindent\textbf{Training Data and Curation.}
As summarized in Table~\ref{tab:app-e2e-datasets}, we pool verified demonstrations separately across training tasks within each supported embodiment to train one multi-task policy per model and platform.
Specifically, for the single-arm Franka Emika Panda and dual-arm ARX5, we collect 40 verified trajectories per training task in each of the three visual backgrounds (Home, Warehouse, and Laboratory), yielding 3,840 trajectories across 32 atomic Panda tasks and 1,560 trajectories across 13 ARX5 tasks.
Meanwhile, for the eight single-arm dexterous tasks on the Franka Research 3 (FR3) equipped with a Sharpa Wave W01 hand, we start from 42 VR-teleoperated demonstrations and apply MimicGen~\citep{mandlekar2023mimicgen} to synthesize 960 candidate trajectories across the same three visual backgrounds.
To guarantee kinematically valid finger motions, we apply a quality-assurance hyperextension filter that caps removals at 10\% overall and 15\% per task, retaining 864 verified trajectories.
Notably, all 10 compositional Panda tasks, five held-out dual-arm ARX5 tasks, and all five dual-arm dexterous configurations are strictly excluded from policy training to evaluate compositional and cross-task generalization.

\noindent\textbf{Inputs and Actions.}
Each training trajectory pairs a natural-language task instruction with a 20\,Hz time-stamped stream of synchronized multi-view RGB observations and proprioceptive joint measurements.
Specifically, single-arm platforms (Panda and FR3) provide external and wrist camera views, whereas the dual-arm ARX5 provides an external view alongside left and right wrist views to mitigate self-occlusion during bimanual manipulation.
The proprioceptive state records arm joint angles together with either the parallel-jaw gripper aperture or the dexterous finger joint angles, and actions specify absolute targets over the identical coordinates.
Accordingly, each control step comprises 8 scalar targets for the single-arm Panda (7 arm joints and gripper aperture), 14 targets for the dual-arm ARX5 (6 arm joints and gripper aperture per arm), and 29 targets for the dexterous FR3 (7 arm joints and 22 finger joints in radians).
Maintaining a consistent 20\,Hz absolute joint-target interface across embodiments eliminates retargeting overhead and supports uniform cross-policy comparison.

\begin{table}[tb]
\centering
\caption{\textbf{End-to-end policy training datasets by embodiment.} Demonstrations are pooled per embodiment at 20\,Hz (6,264 trajectories across 32 Panda, 13 ARX5, and 8 FR3 tasks), excluding compositional and held-out bimanual splits. ``Action Dim.'' denotes the number of scalar joint position and gripper aperture targets predicted at each control step.}
\label{tab:app-e2e-datasets}
\ruaAppendixTable
\begin{tabular}{@{}w{l}{\dimexpr.124\linewidth-.5pt\relax} V @{\hspace{7pt}}w{l}{\dimexpr.251\linewidth-7pt\relax} w{c}{.14\linewidth} w{c}{.341\linewidth} w{c}{.144\linewidth}@{}}
\toprule
\BChead{Platform} & \BChead{Embodiment} & \BChead{\#Trajectories} & \BChead{Camera Views} & \BChead{Action Dim.} \\
\midrule
\textcolor{ruaEmbSG}{Panda} & Single-Arm Gripper & 3,840 & External, wrist & 8 \\
\textcolor{ruaEmbDG}{ARX5} & Dual-Arm Gripper & 1,560 & External, left and right wrists & 14 \\
\textcolor{ruaEmbSD}{FR3} & Single-Arm Dex. Hand & 864 & External, wrist & 29 \\
\bottomrule
\end{tabular}
\end{table}

\noindent\textbf{Fine-Tuning of $\pi_{0.5}$.}
As summarized in Table~\ref{tab:app-e2e-hparams}, we fine-tune three open-weight policies separately per supported embodiment while adhering to each framework's official initialization and optimization conventions.
$\pi_{0.5}$~\citep{pi2025pi05} is a flow-matching vision-language-action (VLA) model combining a PaliGemma-3B backbone with a Gemma-300M action expert, which we initialize from \texttt{pi05\_base} and fully fine-tune across all three embodiments.
Specifically, on the Panda and ARX5 we train in OpenPI for 60k steps with a global batch size of 256 and a 50-step action chunk.
On the dexterous FR3, we train in RLinf across 32 NVIDIA A100 GPUs for 14k steps with a global batch size of 512, AdamW with zero weight decay, a 5-step linear warmup to $10^{-4}$ followed by cosine decay to $5\times10^{-6}$, and a 25-step predicted chunk while masking unavailable future actions near episode boundaries.

\noindent\textbf{Fine-Tuning of GR00T N1.7.}
GR00T N1.7~\citep{nvidia2026gr00tn17} is a 3B dual-system VLA coupling a Cosmos-Reason2-2B VLM backbone with a Diffusion Transformer (DiT) action head, initialized from \texttt{nvidia/GR00T-N1.7-3B} in Isaac-GR00T across all three embodiments.
Following Isaac-GR00T's official default trainable configuration on the Panda and ARX5, we freeze the vision encoder and language model while fine-tuning the action head with min--max normalization for 100k steps at a global batch size of 640.
On the dexterous FR3, we instead perform full-parameter fine-tuning across 32 NVIDIA A100 GPUs for 42k steps with a global batch size of 512, AdamW with weight decay $10^{-5}$, a 2,110-step linear warmup to $10^{-4}$ over a 42,200-step cosine schedule, and a 25-step predicted chunk.
Updating the full backbone on the FR3 adapts visual--motor representations to 22-DoF dexterous finger control while preserving each framework's standard recipe on parallel-jaw platforms.

\noindent\textbf{Fine-Tuning of FastWAM.}
FastWAM~\citep{yuan2026fastwam} is a world-action model pairing a Wan2.2-TI2V-5B video-diffusion backbone with a Mixture-of-Transformers architecture that bypasses test-time video synthesis to denoise action chunks directly.
Following FastWAM's default trainable-module configuration, we initialize from \texttt{Wan-AI/Wan2.2-TI2V-5B} and fine-tune in RLinf on both parallel-jaw platforms with a global batch size of 256, reserving 6 of the 120 demonstrations per task for validation.
Multi-view observations are spatially tiled (width $\times$ height) into a $512\times192$ two-view image on the Panda and a $320\times384$ three-view image on the ARX5.
Fine-tuning runs for 3 epochs on the Panda and approximately 3 epochs on the ARX5, yielding compact multi-view policies ready for low-latency open-loop action chunking.

\begin{table}[tb]
\centering
\caption{\textbf{End-to-end policy training and rollout hyperparameters.} Each policy is fine-tuned per embodiment and evaluated unchanged across all four timing modes. ``Actions/query'' gives open-loop steps executed at 20\,Hz per query (truncated from 25 predicted steps on FR3).}
\label{tab:app-e2e-hparams}
\ruaAppendixTable
\begin{tabular}{@{}w{l}{\dimexpr.185\linewidth-.5pt\relax} V w{c}{.103\linewidth} w{c}{.15\linewidth} w{c}{.153\linewidth} w{c}{.12\linewidth} w{c}{.137\linewidth} w{c}{.152\linewidth}@{}}
\toprule
\multirow{2}{*}{\BChead{End-to-End Policy}} & \multirow{2}{*}{\BChead{Platform}} &
\multicolumn{3}{c}{\cellcolor{ruaOffFill!9}\textcolor{ruaOffText}{\BChead{Training}}} &
\multicolumn{2}{c}{\cellcolor{ruaRTFill!10}\textcolor{ruaRTText}{\BChead{Rollout}}} \\
\arrayrulecolor{ruaRuleCol!45}\cmidrule(lr){3-5}\cmidrule(l){6-7}\arrayrulecolor{black}
& & \textcolor{ruaOffText}{\BCsub{Framework}} & \textcolor{ruaOffText}{\BCsub{Global batch size}} & \textcolor{ruaOffText}{\BCsub{Schedule}} & \textcolor{ruaRTText}{\BCsub{Checkpoint}} & \textcolor{ruaRTText}{\BCsub{Actions/query}} \\
\midrule
\multirow{3}{*}{\ruaPI{$\pi_{0.5}$}} & \textcolor{ruaEmbSG}{Panda} & OpenPI & 256 & 60k steps & Final & 50 \\
 & \textcolor{ruaEmbDG}{ARX5} & OpenPI & 256 & 60k steps & Final & 50 \\
 & \textcolor{ruaEmbSD}{FR3} & RLinf & 512 & 14k steps & 12k steps & 8 \\
\BCrule
\multirow{3}{*}{\ruaNvidia{GR00T N1.7}} & \textcolor{ruaEmbSG}{Panda} & Isaac-GR00T & 640 & 100k steps & Final & 16 \\
 & \textcolor{ruaEmbDG}{ARX5} & Isaac-GR00T & 640 & 100k steps & 40k steps & 16 \\
 & \textcolor{ruaEmbSD}{FR3} & Isaac-GR00T & 512 & 42k steps & Final & 8 \\
\BCrule
\multirow{2}{*}{\ruaTsinghua{FastWAM}} & \textcolor{ruaEmbSG}{Panda} & RLinf & 256 & 3 epochs & Final & 32 \\
 & \textcolor{ruaEmbDG}{ARX5} & RLinf & 256 & 3 epochs & Final & 32 \\
\bottomrule
\end{tabular}
\end{table}

\subsection{Evaluation Setup}
\label{app:c_3}

\noindent\textbf{Matched Layouts and Coverage.}
We evaluate all seven zero-shot robot-use agents across all 73 task configurations spanning four embodiments: 42 single-arm Panda, 18 dual-arm ARX5, 8 single-arm FR3 dexterous, and 5 dual-arm dexterous configurations.
Among end-to-end policies, $\pi_{0.5}$ and GR00T N1.7 are evaluated across 68 configurations covering Panda, ARX5, and FR3, whereas FastWAM is evaluated across the 60 parallel-jaw configurations on Panda and ARX5.
For every configuration, we pre-generate and freeze 15 validated evaluation layouts---five in each of the three visual backgrounds (Home, Warehouse, and Laboratory)---yielding 1,095 matched evaluation instances per timing mode.
On shared cross-embodiment tasks, both single-arm platforms replay identical layouts, while dual-arm platforms use layouts generated from the same scenes and random seeds with object placements adapted to the bimanual workspace.
On every matched instance, all systems share identical initial physical states, language instructions, simulation-time horizons ($15$--$900$\,s), and physical verification criteria across all four timing modes, guaranteeing consistent cross-paradigm comparisons.
Due to API rate limits, Claude Opus 5.5 is evaluated on one representative frozen layout per configuration.

\noindent\textbf{Policy Rollouts.}
To isolate execution-timing effects from checkpoint variance, we deploy a single fixed checkpoint for each policy--embodiment pair across all four timing modes without mode-specific tuning.
Specifically, we evaluate the 40k-step checkpoint for GR00T N1.7 on the ARX5, the 12k-step checkpoint for $\pi_{0.5}$ on the FR3, and the final saved checkpoint for all remaining policy--embodiment pairs.
At the 20\,Hz control rate, each selected action chunk is executed open-loop to completion before querying the next prediction: 50 actions (2.5\,s) for $\pi_{0.5}$ on Panda and ARX5, 16 actions (0.8\,s) for GR00T N1.7 on Panda and ARX5, 32 actions (1.6\,s) generated via 10 denoising steps for FastWAM, and 8 actions (0.4\,s) truncated from 25-step predicted chunks for both policies on the dexterous FR3.
Executing shorter 0.4\,s chunks on the dexterous FR3 enables tighter closed-loop responsiveness for fine finger contacts, whereas longer chunks (0.8--2.5\,s) on the parallel-jaw platforms prioritize smooth, uninterrupted trajectory execution.

\noindent\textbf{Reasoning Effort.}
All seven robot-use agents operate at default \textit{low} reasoning effort in the primary benchmark to balance deliberation latency against finite online execution budgets.
Additionally, to systematically evaluate how deeper deliberation trades off against real-time responsiveness, we compare \textit{low} and \textit{xhigh} reasoning effort for GPT-6.2 Astra across all 73 task configurations and all four timing modes.
Both settings share identical prompt templates, primitive interfaces, execution caps, and matched frozen layouts, cleanly isolating reasoning depth as the sole experimental variable.

\FloatBarrier
\section{Additional Quantitative Results}
\label{app:quant-results}
\edef\ruaSavedTopNumber{\number\value{topnumber}}
\begingroup
\raggedbottom
\setlength{\parskip}{4.2pt}
\setlength{\textfloatsep}{12pt plus 2pt minus 2pt}
\renewcommand{\topfraction}{0.93}
\renewcommand{\textfraction}{0.05}
\renewcommand{\floatpagefraction}{0.75}
\captionsetup{font=normalsize,position=top,skip=4pt,singlelinecheck=false}
\newcommand{\Dhead}[1]{{\fontsize{8.0}{8.9}\selectfont\bfseries #1}}
\newcommand{\Dsub}[1]{{\fontsize{7.15}{8.2}\selectfont\bfseries #1}}
\newcommand{\DhmSR}[1]{\hmCell{ruaHeatFill}{#1}{25}{#1}}
\newcommand{\DhmSc}[1]{\hmCell{ruaHeatFill}{#1}{35}{#1}}
\newcommand{\DhmAT}[1]{\hmCell{ruaHeatFill}{#1}{20}{#1}}
\newcommand{\DhmSRb}[1]{\hmCell{ruaHeatFill}{#1}{25}{\textcolor{ruaRTText}{\textbf{#1}}}}
\newcommand{\DhmScb}[1]{\hmCell{ruaHeatFill}{#1}{35}{\textcolor{ruaRTText}{\textbf{#1}}}}
\newcommand{\DhmATb}[1]{\hmCell{ruaHeatFill}{#1}{20}{\textcolor{ruaRTText}{\textbf{#1}}}}
\newcommand{\DhmSRu}[1]{\hmCell{ruaHeatFill}{#1}{25}{\underline{#1}}}
\newcommand{\DhmScu}[1]{\hmCell{ruaHeatFill}{#1}{35}{\underline{#1}}}
\newcommand{\DhmATu}[1]{\hmCell{ruaHeatFill}{#1}{20}{\underline{#1}}}
\newcommand{\Dgroup}[3]{\rowcolor{ruaOffFill!6}\multicolumn{#1}{@{}l@{}}{\hspace{2pt}\textcolor{#2}{\textbf{\textit{#3}}}}\\}
\newcommand{\Dstyle}{\ruaAppendixTable[8.0]}

\noindent\textbf{Timing Modes.}
This section reports detailed quantitative results by robot embodiment, primary capability, and reasoning effort. All systems are evaluated on matched frozen layouts across four timing modes. In \offline{}, simulation pauses during model inference. In \onlineslow{}, \onlinemedium{}, and \onlinerealtime{}, the simulation advances during inference at $1/8\times$, $1/4\times$, and $1\times$ real time, respectively.

\noindent\textbf{Evaluation Metrics.}
We report task outcomes, continuous-time progress, and execution costs across the four timing modes. The success rate is the percentage of episodes that satisfy all physical and temporal requirements. The subtask score measures partial progress on a scale of 0 to 100 from subtask conditions that still hold at the end of an episode. To measure when progress occurs within an online episode, we average the non-decreasing cumulative subtask progress $s(t)\in[0,100]$ over the wall-clock episode budget $T_{\mathrm{wall}}=T/\rho$ in seconds as defined in Eq.~\eqref{eq:rua-at-score}:
\setlength{\abovedisplayskip}{3pt}\setlength{\abovedisplayshortskip}{3pt}\setlength{\belowdisplayskip}{3pt}
\begin{equation}\label{eq:rua-at-score}\mathrm{AT\text{-}Score}=\frac{1}{T_{\mathrm{wall}}}\int_0^{T_{\mathrm{wall}}} s(t)\,\mathrm{d}t.\end{equation}
After an episode ends early, the achieved progress is held fixed until $T_{\mathrm{wall}}$. Because simulation pauses during inference in \offline{}, the any-time progress score is reported only for the three online modes (scaled to 0--100). We also report wall-clock time including inference, simulation time from completed physics steps, total agent tokens summed across all model calls in an episode, and per-query policy inference latency.

\subsection{Performance by Embodiment}
\label{app:embodiment-results}

\noindent\textbf{Evaluation Protocol.}
Table~\ref{tab:full-results} and Table~\ref{tab:embodiment-costs} report results across 73 configurations spanning four embodiments. The single-arm and dual-arm grippers cover 42 and 18 configurations, while the single-arm dexterous hand and dual-arm dexterous hand cover eight and five. Robot-use agents are evaluated on all four embodiments, whereas all three end-to-end policies support both grippers and $\pi_{0.5}$ and GR00T N1.7 also support the single-arm dexterous hand. For the two single-arm dexterous policies, infrastructure-invalid rollouts (26 of 480 scheduled episodes for $\pi_{0.5}$ and 27 of 480 for GR00T N1.7) are scored as zero in SR, Score, and AT, while duration and inference latency average over the 454 and 453 valid rollouts, respectively. For these policies, we average outcomes within each configuration, durations per episode, and inference latency per query. We schedule 15 frozen layouts per configuration and one for Claude Opus 5.5. Configurations receive equal weight within each embodiment.

\begin{table}[tbp]
\caption{\textbf{Performance across embodiments and timing modes.} Success rate (SR, \%), mean subtask score (Score, 0--100), and online any-time progress (AT). \textcolor{ruaRTText}{\textbf{Bold}} and \underline{underlined} values mark the best and second-best nonzero results per embodiment.}
\label{tab:full-results}
\begingroup\Dstyle\noindent
\begin{tabular}{@{}w{l}{0.194\linewidth}*{14}{w{c}{0.05757\linewidth}}@{}}
\toprule
\multirow{2}{*}{\Dhead{System}} & \multicolumn{2}{c}{\cellcolor{ruaOffFill!9}\textcolor{ruaOffText}{\Dhead{Offline}}} & \multicolumn{3}{c}{\cellcolor{ruaSlowFill!15}\textcolor{ruaSlowText}{\Dhead{Online-Slow}}} & \multicolumn{3}{c}{\cellcolor{ruaMedFill!15}\textcolor{ruaMedText}{\Dhead{Online-Medium}}} & \multicolumn{3}{c}{\cellcolor{ruaRTFill!12}\textcolor{ruaRTText}{\Dhead{Online-Real-Time}}} & \multicolumn{3}{c}{\cellcolor{ruaRTText}\textcolor{white}{\Dhead{Overall}}} \\
\arrayrulecolor{ruaRuleCol!45}\cmidrule(lr){2-3}\cmidrule(lr){4-6}\cmidrule(lr){7-9}\cmidrule(lr){10-12}\cmidrule(l){13-15}\arrayrulecolor{black}
 & \textcolor{ruaOffText}{\Dsub{SR}} & \textcolor{ruaOffText}{\Dsub{Score}} & \textcolor{ruaSlowText}{\Dsub{SR}} & \textcolor{ruaSlowText}{\Dsub{Score}} & \textcolor{ruaSlowText}{\Dsub{AT}} & \textcolor{ruaMedText}{\Dsub{SR}} & \textcolor{ruaMedText}{\Dsub{Score}} & \textcolor{ruaMedText}{\Dsub{AT}} & \textcolor{ruaRTText}{\Dsub{SR}} & \textcolor{ruaRTText}{\Dsub{Score}} & \textcolor{ruaRTText}{\Dsub{AT}} & \textcolor{ruaRTText}{\Dsub{SR}} & \textcolor{ruaRTText}{\Dsub{Score}} & \textcolor{ruaRTText}{\Dsub{AT}} \\
\midrule
\Dgroup{15}{ruaEmbSG}{Single-Arm Gripper}
\ruaOpenAI{GPT-6.3 Astra} & \DhmSRb{35.08} & \DhmScb{54.69} & \DhmSRb{26.67} & \DhmScb{45.06} & \DhmATb{32.93} & \DhmSRb{23.97} & \DhmScb{41.75} & \DhmATb{29.72} & \DhmSR{2.86} & \DhmScu{12.66} & \DhmATu{7.83} & \DhmSRb{22.14} & \DhmScb{38.54} & \DhmATb{23.49} \\
\ruaOpenAI{GPT-6.2 Astra} & \DhmSR{13.81} & \DhmScu{30.03} & \DhmSRu{8.41} & \DhmScu{23.12} & \DhmATu{16.01} & \DhmSRu{9.21} & \DhmScu{23.64} & \DhmATu{16.02} & \DhmSR{2.22} & \DhmSc{10.76} & \DhmAT{6.38} & \DhmSRu{8.41} & \DhmScu{21.89} & \DhmAT{12.80} \\
\ruaClaude{Claude Opus 5.5} & \DhmSRu{16.67} & \DhmSc{28.57} & \DhmSR{4.76} & \DhmSc{18.90} & \DhmAT{13.43} & \DhmSR{7.14} & \DhmSc{19.40} & \DhmAT{12.64} & \DhmSRu{4.76} & \DhmSc{10.12} & \DhmAT{6.98} & \DhmSR{8.33} & \DhmSc{19.25} & \DhmAT{11.02} \\
\ruaMiniMax{MiniMax-M4} & \DhmSR{2.22} & \DhmSc{10.91} & \DhmSR{1.43} & \DhmSc{6.57} & \DhmAT{4.05} & \DhmSR{0.48} & \DhmSc{4.58} & \DhmAT{2.53} & \DhmSR{0.63} & \DhmSc{2.44} & \DhmAT{1.71} & \DhmSR{1.19} & \DhmSc{6.12} & \DhmAT{2.76} \\
\ruaQwen{Qwen4-Max} & \DhmSR{2.70} & \DhmSc{10.43} & \DhmSR{2.06} & \DhmSc{7.68} & \DhmAT{4.68} & \DhmSR{0.95} & \DhmSc{4.98} & \DhmAT{2.46} & \DhmSR{0.16} & \DhmSc{2.65} & \DhmAT{1.91} & \DhmSR{1.47} & \DhmSc{6.44} & \DhmAT{3.02} \\
\ruaZhipu{GLM-5.4} & \DhmSR{1.59} & \DhmSc{6.21} & \DhmSR{0.79} & \DhmSc{3.42} & \DhmAT{2.01} & \DhmSR{0.32} & \DhmSc{2.64} & \DhmAT{1.34} & \DhmSR{0.32} & \DhmSc{2.26} & \DhmAT{1.35} & \DhmSR{0.75} & \DhmSc{3.63} & \DhmAT{1.57} \\
\ruaDeepSeek{DeepSeek-V4.1-Flash} & \DhmSR{1.27} & \DhmSc{5.08} & \DhmSR{0.79} & \DhmSc{3.96} & \DhmAT{1.98} & \DhmSR{0.48} & \DhmSc{2.90} & \DhmAT{1.41} & \DhmSR{0.00} & \DhmSc{1.29} & \DhmAT{1.34} & \DhmSR{0.63} & \DhmSc{3.31} & \DhmAT{1.58} \\
\arrayrulecolor{ruaRuleCol!32}\specialrule{.3pt}{0pt}{0pt}\arrayrulecolor{black}
\ruaPI{$\pi_{0.5}$} & \DhmSR{5.71} & \DhmSc{17.18} & \DhmSR{6.19} & \DhmSc{17.19} & \DhmAT{14.90} & \DhmSR{4.44} & \DhmSc{16.55} & \DhmAT{14.76} & \DhmSRb{5.87} & \DhmScb{16.33} & \DhmATb{14.48} & \DhmSR{5.56} & \DhmSc{16.81} & \DhmATu{14.71} \\
\ruaTsinghua{FastWAM} & \DhmSR{2.22} & \DhmSc{7.71} & \DhmSR{2.38} & \DhmSc{7.44} & \DhmAT{6.63} & \DhmSR{2.38} & \DhmSc{7.46} & \DhmAT{6.47} & \DhmSR{2.38} & \DhmSc{6.55} & \DhmAT{5.65} & \DhmSR{2.34} & \DhmSc{7.29} & \DhmAT{6.25} \\
\ruaNvidia{GR00T N1.7} & \DhmSR{1.27} & \DhmSc{6.63} & \DhmSR{1.59} & \DhmSc{7.07} & \DhmAT{6.78} & \DhmSR{1.75} & \DhmSc{6.92} & \DhmAT{6.34} & \DhmSR{1.27} & \DhmSc{5.83} & \DhmAT{6.01} & \DhmSR{1.47} & \DhmSc{6.61} & \DhmAT{6.38} \\
\specialrule{.36pt}{0pt}{0pt}
\Dgroup{15}{ruaEmbDG}{Dual-Arm Gripper}
\ruaOpenAI{GPT-6.3 Astra} & \DhmSRb{22.22} & \DhmScb{39.97} & \DhmSRu{6.67} & \DhmScu{14.20} & \DhmATu{10.88} & \DhmSRu{2.96} & \DhmSc{8.81} & \DhmAT{6.88} & \DhmSR{0.00} & \DhmSc{3.62} & \DhmAT{2.76} & \DhmSRb{7.96} & \DhmScu{16.65} & \DhmATu{6.84} \\
\ruaOpenAI{GPT-6.2 Astra} & \DhmSR{4.81} & \DhmSc{16.69} & \DhmSR{1.85} & \DhmSc{7.59} & \DhmAT{5.33} & \DhmSR{0.37} & \DhmSc{4.21} & \DhmAT{2.74} & \DhmSRu{0.74} & \DhmSc{5.31} & \DhmAT{3.74} & \DhmSR{1.94} & \DhmSc{8.45} & \DhmAT{3.94} \\
\ruaClaude{Claude Opus 5.5} & \DhmSR{5.56} & \DhmSc{11.67} & \DhmSR{0.00} & \DhmSc{3.89} & \DhmAT{3.36} & \DhmSR{0.00} & \DhmScu{11.33} & \DhmATu{8.45} & \DhmSR{0.00} & \DhmScu{6.39} & \DhmAT{4.37} & \DhmSR{1.39} & \DhmSc{8.32} & \DhmAT{5.39} \\
\ruaMiniMax{MiniMax-M4} & \DhmSR{1.11} & \DhmSc{6.34} & \DhmSR{0.00} & \DhmSc{3.24} & \DhmAT{2.21} & \DhmSR{0.00} & \DhmSc{2.82} & \DhmAT{2.36} & \DhmSR{0.00} & \DhmSc{2.56} & \DhmAT{2.35} & \DhmSR{0.28} & \DhmSc{3.74} & \DhmAT{2.30} \\
\ruaQwen{Qwen4-Max} & \DhmSR{1.11} & \DhmSc{5.55} & \DhmSR{0.00} & \DhmSc{2.61} & \DhmAT{2.01} & \DhmSR{0.00} & \DhmSc{2.56} & \DhmAT{1.93} & \DhmSR{0.00} & \DhmSc{2.56} & \DhmAT{2.35} & \DhmSR{0.28} & \DhmSc{3.32} & \DhmAT{2.09} \\
\ruaZhipu{GLM-5.4} & \DhmSR{0.37} & \DhmSc{3.77} & \DhmSR{0.00} & \DhmSc{2.93} & \DhmAT{2.39} & \DhmSR{0.00} & \DhmSc{2.69} & \DhmAT{2.27} & \DhmSR{0.00} & \DhmSc{2.46} & \DhmAT{2.25} & \DhmSR{0.09} & \DhmSc{2.96} & \DhmAT{2.30} \\
\ruaDeepSeek{DeepSeek-V4.1-Flash} & \DhmSR{0.00} & \DhmSc{1.28} & \DhmSR{0.00} & \DhmSc{3.07} & \DhmAT{2.25} & \DhmSR{0.00} & \DhmSc{2.69} & \DhmAT{1.96} & \DhmSR{0.00} & \DhmSc{2.61} & \DhmAT{2.31} & \DhmSR{0.00} & \DhmSc{2.41} & \DhmAT{2.17} \\
\arrayrulecolor{ruaRuleCol!32}\specialrule{.3pt}{0pt}{0pt}\arrayrulecolor{black}
\ruaPI{$\pi_{0.5}$} & \DhmSRu{8.15} & \DhmScu{23.04} & \DhmSRb{7.41} & \DhmScb{22.61} & \DhmATb{19.55} & \DhmSRb{6.30} & \DhmScb{21.28} & \DhmATb{18.61} & \DhmSRb{5.19} & \DhmScb{19.35} & \DhmATb{17.26} & \DhmSRu{6.76} & \DhmScb{21.57} & \DhmATb{18.47} \\
\ruaTsinghua{FastWAM} & \DhmSR{1.85} & \DhmSc{8.84} & \DhmSR{1.11} & \DhmSc{7.93} & \DhmAT{6.99} & \DhmSR{1.48} & \DhmSc{8.06} & \DhmAT{6.88} & \DhmSR{0.37} & \DhmSc{6.21} & \DhmATu{5.70} & \DhmSR{1.20} & \DhmSc{7.76} & \DhmAT{6.52} \\
\ruaNvidia{GR00T N1.7} & \DhmSR{0.00} & \DhmSc{5.81} & \DhmSR{0.00} & \DhmSc{6.51} & \DhmAT{6.41} & \DhmSR{0.00} & \DhmSc{6.31} & \DhmAT{6.04} & \DhmSR{0.00} & \DhmSc{5.17} & \DhmAT{5.26} & \DhmSR{0.00} & \DhmSc{5.95} & \DhmAT{5.90} \\
\specialrule{.36pt}{0pt}{0pt}
\Dgroup{15}{ruaEmbSD}{Single-Arm Dexterous Hand}
\ruaOpenAI{GPT-6.3 Astra} & \DhmSRb{20.00} & \DhmScb{30.62} & \DhmSRb{4.17} & \DhmScu{9.35} & \DhmAT{7.69} & \DhmSRu{0.83} & \DhmSc{4.68} & \DhmAT{4.31} & \DhmSR{0.00} & \DhmSc{3.43} & \DhmAT{3.31} & \DhmSRb{6.25} & \DhmScb{12.02} & \DhmAT{5.10} \\
\ruaOpenAI{GPT-6.2 Astra} & \DhmSRu{5.83} & \DhmScu{13.99} & \DhmSR{0.00} & \DhmSc{5.11} & \DhmAT{4.11} & \DhmSR{0.00} & \DhmSc{5.35} & \DhmAT{3.85} & \DhmSR{0.00} & \DhmSc{3.64} & \DhmAT{2.27} & \DhmSR{1.46} & \DhmSc{7.02} & \DhmAT{3.41} \\
\ruaClaude{Claude Opus 5.5} & \DhmSR{0.00} & \DhmSc{13.12} & \DhmSR{0.00} & \DhmScb{15.00} & \DhmATb{11.07} & \DhmSR{0.00} & \DhmSc{2.50} & \DhmAT{1.57} & \DhmSR{0.00} & \DhmScu{6.25} & \DhmAT{4.44} & \DhmSR{0.00} & \DhmScu{9.22} & \DhmAT{5.69} \\
\ruaMiniMax{MiniMax-M4} & \DhmSR{0.00} & \DhmSc{3.06} & \DhmSR{0.00} & \DhmSc{2.47} & \DhmAT{1.27} & \DhmSR{0.00} & \DhmSc{1.50} & \DhmAT{0.85} & \DhmSR{0.00} & \DhmSc{1.84} & \DhmAT{1.51} & \DhmSR{0.00} & \DhmSc{2.22} & \DhmAT{1.21} \\
\ruaQwen{Qwen4-Max} & \DhmSR{0.00} & \DhmSc{3.62} & \DhmSR{0.00} & \DhmSc{2.22} & \DhmAT{1.44} & \DhmSR{0.00} & \DhmSc{1.67} & \DhmAT{1.17} & \DhmSR{0.00} & \DhmSc{3.05} & \DhmAT{2.92} & \DhmSR{0.00} & \DhmSc{2.64} & \DhmAT{1.84} \\
\ruaZhipu{GLM-5.4} & \DhmSR{0.00} & \DhmSc{1.96} & \DhmSR{0.00} & \DhmSc{1.75} & \DhmAT{1.43} & \DhmSR{0.00} & \DhmSc{1.21} & \DhmAT{1.12} & \DhmSR{0.00} & \DhmSc{3.12} & \DhmAT{3.12} & \DhmSR{0.00} & \DhmSc{2.01} & \DhmAT{1.89} \\
\ruaDeepSeek{DeepSeek-V4.1-Flash} & \DhmSR{0.00} & \DhmSc{1.71} & \DhmSR{0.00} & \DhmSc{1.64} & \DhmAT{1.01} & \DhmSR{0.00} & \DhmSc{0.96} & \DhmAT{0.66} & \DhmSR{0.00} & \DhmSc{1.29} & \DhmAT{1.11} & \DhmSR{0.00} & \DhmSc{1.40} & \DhmAT{0.93} \\
\arrayrulecolor{ruaRuleCol!32}\specialrule{.3pt}{0pt}{0pt}\arrayrulecolor{black}
\ruaPI{$\pi_{0.5}$} & \DhmSR{0.00} & \DhmSc{5.58} & \DhmSRu{1.67} & \DhmSc{7.04} & \DhmAT{7.32} & \DhmSRb{4.17} & \DhmScu{6.92} & \DhmATu{8.34} & \DhmSRu{0.83} & \DhmSc{4.54} & \DhmATu{5.94} & \DhmSRu{1.67} & \DhmSc{6.02} & \DhmATu{7.20} \\
\ruaNvidia{GR00T N1.7} & \DhmSR{1.67} & \DhmSc{10.13} & \DhmSR{0.83} & \DhmSc{9.21} & \DhmATu{10.68} & \DhmSRu{0.83} & \DhmScb{8.30} & \DhmATb{10.61} & \DhmSRb{1.67} & \DhmScb{6.88} & \DhmATb{8.63} & \DhmSR{1.25} & \DhmSc{8.63} & \DhmATb{9.97} \\
\specialrule{.36pt}{0pt}{0pt}
\Dgroup{15}{ruaEmbDD}{Dual-Arm Dexterous Hand}
\ruaOpenAI{GPT-6.3 Astra} & \DhmSRb{14.67} & \DhmScb{27.97} & \DhmSR{0.00} & \DhmScu{6.27} & \DhmATb{7.32} & \DhmSR{0.00} & \DhmSc{4.85} & \DhmATb{4.10} & \DhmSR{0.00} & \DhmSc{1.20} & \DhmAT{0.28} & \DhmSRb{3.67} & \DhmScu{10.07} & \DhmATb{3.90} \\
\ruaOpenAI{GPT-6.2 Astra} & \DhmSR{0.00} & \DhmSc{7.61} & \DhmSR{0.00} & \DhmScb{7.24} & \DhmAT{4.54} & \DhmSR{0.00} & \DhmSc{4.80} & \DhmAT{3.05} & \DhmSR{0.00} & \DhmScu{1.87} & \DhmATu{0.40} & \DhmSR{0.00} & \DhmSc{5.38} & \DhmAT{2.66} \\
\ruaClaude{Claude Opus 5.5} & \DhmSR{0.00} & \DhmScu{22.80} & \DhmSR{0.00} & \DhmSc{5.40} & \DhmAT{4.07} & \DhmSR{0.00} & \DhmScb{6.80} & \DhmATu{3.65} & \DhmSR{0.00} & \DhmScb{6.00} & \DhmATb{2.33} & \DhmSR{0.00} & \DhmScb{10.25} & \DhmATu{3.35} \\
\ruaMiniMax{MiniMax-M4} & \DhmSR{0.00} & \DhmSc{7.71} & \DhmSR{0.00} & \DhmSc{5.95} & \DhmATu{4.60} & \DhmSR{0.00} & \DhmScu{5.87} & \DhmAT{3.45} & \DhmSR{0.00} & \DhmSc{1.80} & \DhmAT{0.37} & \DhmSR{0.00} & \DhmSc{5.33} & \DhmAT{2.81} \\
\ruaQwen{Qwen4-Max} & \DhmSR{0.00} & \DhmSc{4.97} & \DhmSR{0.00} & \DhmSc{5.12} & \DhmAT{2.96} & \DhmSR{0.00} & \DhmSc{3.27} & \DhmAT{1.19} & \DhmSR{0.00} & \DhmSc{0.00} & \DhmAT{0.00} & \DhmSR{0.00} & \DhmSc{3.34} & \DhmAT{1.38} \\
\ruaZhipu{GLM-5.4} & \DhmSR{0.00} & \DhmSc{6.31} & \DhmSR{0.00} & \DhmSc{3.07} & \DhmAT{1.68} & \DhmSR{0.00} & \DhmSc{2.69} & \DhmAT{1.19} & \DhmSR{0.00} & \DhmSc{0.00} & \DhmAT{0.00} & \DhmSR{0.00} & \DhmSc{3.02} & \DhmAT{0.96} \\
\ruaDeepSeek{DeepSeek-V4.1-Flash} & \DhmSR{0.00} & \DhmSc{4.73} & \DhmSR{0.00} & \DhmSc{5.51} & \DhmAT{2.24} & \DhmSR{0.00} & \DhmSc{2.20} & \DhmAT{0.87} & \DhmSR{0.00} & \DhmSc{0.13} & \DhmAT{0.01} & \DhmSR{0.00} & \DhmSc{3.14} & \DhmAT{1.04} \\
\specialrule{.36pt}{0pt}{0pt}
\Dgroup{15}{ruaRTText}{Overall}
\ruaOpenAI{GPT-6.3 Astra} & \DhmSRb{28.86} & \DhmScb{46.59} & \DhmSRb{17.44} & \DhmScb{30.88} & \DhmATb{22.97} & \DhmSRb{14.61} & \DhmScb{27.04} & \DhmATb{19.55} & \DhmSRu{1.64} & \DhmScb{8.64} & \DhmATu{5.57} & \DhmSRb{15.64} & \DhmScb{28.29} & \DhmATb{16.03} \\
\ruaOpenAI{GPT-6.2 Astra} & \DhmSR{9.77} & \DhmScu{23.45} & \DhmSRu{5.30} & \DhmScu{16.23} & \DhmATu{11.29} & \DhmSRu{5.39} & \DhmScu{15.56} & \DhmATu{10.52} & \DhmSR{1.46} & \DhmSc{8.03} & \DhmAT{4.87} & \DhmSRu{5.48} & \DhmScu{15.82} & \DhmATu{8.89} \\
\ruaClaude{Claude Opus 5.5} & \DhmSRu{10.96} & \DhmSc{22.32} & \DhmSR{2.74} & \DhmSc{13.85} & \DhmAT{10.05} & \DhmSR{4.11} & \DhmSc{14.70} & \DhmAT{9.78} & \DhmSRb{2.74} & \DhmScu{8.49} & \DhmATb{5.74} & \DhmSR{5.14} & \DhmSc{14.84} & \DhmAT{8.52} \\
\ruaMiniMax{MiniMax-M4} & \DhmSR{1.55} & \DhmSc{8.70} & \DhmSR{0.82} & \DhmSc{5.26} & \DhmAT{3.33} & \DhmSR{0.27} & \DhmSc{3.90} & \DhmAT{2.36} & \DhmSR{0.37} & \DhmSc{2.36} & \DhmAT{1.76} & \DhmSR{0.75} & \DhmSc{5.05} & \DhmAT{2.48} \\
\ruaQwen{Qwen4-Max} & \DhmSR{1.83} & \DhmSc{8.11} & \DhmSR{1.19} & \DhmSc{5.66} & \DhmAT{3.55} & \DhmSR{0.55} & \DhmSc{3.90} & \DhmAT{2.10} & \DhmSR{0.09} & \DhmSc{2.49} & \DhmAT{2.00} & \DhmSR{0.91} & \DhmSc{5.04} & \DhmAT{2.55} \\
\ruaZhipu{GLM-5.4} & \DhmSR{1.00} & \DhmSc{5.15} & \DhmSR{0.46} & \DhmSc{3.09} & \DhmAT{2.02} & \DhmSR{0.18} & \DhmSc{2.50} & \DhmAT{1.53} & \DhmSR{0.18} & \DhmSc{2.25} & \DhmAT{1.68} & \DhmSR{0.46} & \DhmSc{3.25} & \DhmAT{1.74} \\
\ruaDeepSeek{DeepSeek-V4.1-Flash} & \DhmSR{0.73} & \DhmSc{3.75} & \DhmSR{0.46} & \DhmSc{3.59} & \DhmAT{1.96} & \DhmSR{0.27} & \DhmSc{2.59} & \DhmAT{1.43} & \DhmSR{0.00} & \DhmSc{1.54} & \DhmAT{1.46} & \DhmSR{0.37} & \DhmSc{2.87} & \DhmAT{1.62} \\
\bottomrule
\end{tabular}\par
\endgroup
\end{table}

\begin{table}[tbp]
\caption{\textbf{Episode duration and inference cost across embodiments.} Wall-clock (Wall) and simulated (Sim) durations are in seconds; Tok./Lat.\ reports agent tokens (thousands/episode) above each thin rule and policy model latency (ms/query) below.}
\label{tab:embodiment-costs}
\begingroup\Dstyle\noindent
\begin{tabular}{@{}w{l}{0.20\linewidth}*{12}{w{c}{0.06666\linewidth}}@{}}
\toprule
\multirow{2}{*}{\Dhead{System}} & \multicolumn{3}{c}{\cellcolor{ruaOffFill!9}\textcolor{ruaOffText}{\Dhead{Offline}}} & \multicolumn{3}{c}{\cellcolor{ruaSlowFill!15}\textcolor{ruaSlowText}{\Dhead{Online-Slow}}} & \multicolumn{3}{c}{\cellcolor{ruaMedFill!15}\textcolor{ruaMedText}{\Dhead{Online-Medium}}} & \multicolumn{3}{c}{\cellcolor{ruaRTFill!12}\textcolor{ruaRTText}{\Dhead{Online-Real-Time}}} \\
\arrayrulecolor{ruaRuleCol!45}\cmidrule(lr){2-4}\cmidrule(lr){5-7}\cmidrule(lr){8-10}\cmidrule(l){11-13}\arrayrulecolor{black}
 & \textcolor{ruaOffText}{\Dsub{Wall}} & \textcolor{ruaOffText}{\Dsub{Sim}} & \textcolor{ruaOffText}{\Dsub{Tok./Lat.}} & \textcolor{ruaSlowText}{\Dsub{Wall}} & \textcolor{ruaSlowText}{\Dsub{Sim}} & \textcolor{ruaSlowText}{\Dsub{Tok./Lat.}} & \textcolor{ruaMedText}{\Dsub{Wall}} & \textcolor{ruaMedText}{\Dsub{Sim}} & \textcolor{ruaMedText}{\Dsub{Tok./Lat.}} & \textcolor{ruaRTText}{\Dsub{Wall}} & \textcolor{ruaRTText}{\Dsub{Sim}} & \textcolor{ruaRTText}{\Dsub{Tok./Lat.}} \\
\midrule
\Dgroup{13}{ruaEmbSG}{Single-Arm Gripper}
\ruaOpenAI{GPT-6.3 Astra} & 553 & 122 & 2,158 & 1,029 & 129 & 2,052 & 514 & 129 & 1,701 & 143 & 143 & 522 \\
\ruaOpenAI{GPT-6.2 Astra} & 623 & 128 & 1,745 & 1,080 & 135 & 1,382 & 510 & 128 & 1,289 & 142 & 142 & 572 \\
\ruaClaude{Claude Opus 5.5} & 553 & 141 & 10,283 & 1,197 & 150 & 4,538 & 578 & 145 & 5,718 & 136 & 135 & 1,565 \\
\ruaMiniMax{MiniMax-M4} & 937 & 138 & 3,902 & 1,149 & 144 & 2,740 & 572 & 143 & 1,914 & 151 & 151 & 562 \\
\ruaQwen{Qwen4-Max} & 1,026 & 138 & 3,004 & 1,147 & 143 & 1,454 & 581 & 145 & 944 & 152 & 152 & 206 \\
\ruaZhipu{GLM-5.4} & 1,397 & 139 & 4,264 & 1,155 & 144 & 1,651 & 592 & 148 & 763 & 151 & 151 & 396 \\
\ruaDeepSeek{DeepSeek-V4.1-Flash} & 1,193 & 141 & 4,166 & 1,180 & 148 & 2,290 & 593 & 148 & 1,615 & 152 & 152 & 413 \\
\arrayrulecolor{ruaRuleCol!32}\specialrule{.3pt}{0pt}{0pt}\arrayrulecolor{black}
\ruaPI{$\pi_{0.5}$} & 170.6 & 142.8 & 68.2 & 1,140.9 & 142.6 & 76.5 & 566.6 & 141.6 & 77.4 & 142.9 & 142.9 & 88.1 \\
\ruaTsinghua{FastWAM} & 372.9 & 149.5 & 370.0 & 1,220.5 & 152.6 & 355.4 & 605.0 & 151.3 & 363.4 & 151.6 & 151.6 & 348.4 \\
\ruaNvidia{GR00T N1.7} & 412.0 & 152.0 & 185.5 & 1,210.0 & 151.0 & 125.4 & 606.0 & 152.0 & 126.0 & 148.9 & 148.9 & 147.2 \\
\specialrule{.36pt}{0pt}{0pt}
\Dgroup{13}{ruaEmbDG}{Dual-Arm Gripper}
\ruaOpenAI{GPT-6.3 Astra} & 2,287 & 96 & 2,560 & 965 & 121 & 999 & 552 & 138 & 685 & 160 & 160 & 329 \\
\ruaOpenAI{GPT-6.2 Astra} & 2,462 & 142 & 1,712 & 1,129 & 141 & 1,325 & 594 & 149 & 930 & 150 & 150 & 484 \\
\ruaClaude{Claude Opus 5.5} & 406 & 112 & 4,075 & 1,263 & 158 & 927 & 598 & 150 & 2,716 & 135 & 135 & 1,111 \\
\ruaMiniMax{MiniMax-M4} & 1,656 & 137 & 6,227 & 1,160 & 145 & 2,950 & 636 & 159 & 1,185 & 160 & 160 & 257 \\
\ruaQwen{Qwen4-Max} & 1,135 & 132 & 3,228 & 1,192 & 149 & 1,691 & 619 & 155 & 1,162 & 160 & 160 & 280 \\
\ruaZhipu{GLM-5.4} & 3,920 & 148 & 3,939 & 1,234 & 154 & 1,711 & 627 & 157 & 1,020 & 160 & 159 & 253 \\
\ruaDeepSeek{DeepSeek-V4.1-Flash} & 3,580 & 141 & 3,458 & 1,192 & 149 & 3,507 & 611 & 153 & 2,820 & 162 & 159 & 691 \\
\arrayrulecolor{ruaRuleCol!32}\specialrule{.3pt}{0pt}{0pt}\arrayrulecolor{black}
\ruaPI{$\pi_{0.5}$} & 687.5 & 144.0 & 69.0 & 1,161.8 & 145.2 & 69.6 & 576.9 & 144.2 & 68.5 & 141.5 & 141.5 & 84.0 \\
\ruaTsinghua{FastWAM} & 728.4 & 153.9 & 345.1 & 1,224.3 & 153.0 & 336.2 & 613.0 & 153.2 & 341.1 & 150.6 & 150.5 & 347.7 \\
\ruaNvidia{GR00T N1.7} & 573.0 & 143.8 & 107.8 & 1,131.0 & 141.4 & 106.6 & 577.9 & 144.5 & 107.8 & 143.3 & 143.3 & 121.2 \\
\specialrule{.36pt}{0pt}{0pt}
\Dgroup{13}{ruaEmbSD}{Single-Arm Dexterous Hand}
\ruaOpenAI{GPT-6.3 Astra} & 2,901 & 149 & 3,752 & 1,350 & 169 & 1,735 & 716 & 179 & 1,153 & 193 & 193 & 486 \\
\ruaOpenAI{GPT-6.2 Astra} & 1,022 & 155 & 1,654 & 1,303 & 163 & 1,472 & 588 & 147 & 1,401 & 189 & 189 & 534 \\
\ruaClaude{Claude Opus 5.5} & 843 & 170 & 10,156 & 1,544 & 193 & 4,659 & 709 & 177 & 4,582 & 108 & 108 & 1,985 \\
\ruaMiniMax{MiniMax-M4} & 1,199 & 158 & 6,779 & 1,401 & 175 & 5,596 & 701 & 175 & 3,631 & 164 & 164 & 760 \\
\ruaQwen{Qwen4-Max} & 1,111 & 158 & 3,780 & 1,385 & 173 & 2,824 & 737 & 183 & 1,687 & 192 & 192 & 430 \\
\ruaZhipu{GLM-5.4} & 3,838 & 168 & 3,266 & 1,485 & 186 & 1,196 & 741 & 185 & 947 & 193 & 193 & 121 \\
\ruaDeepSeek{DeepSeek-V4.1-Flash} & 2,227 & 167 & 4,767 & 1,362 & 170 & 5,531 & 706 & 176 & 4,734 & 174 & 174 & 1,089 \\
\arrayrulecolor{ruaRuleCol!32}\specialrule{.3pt}{0pt}{0pt}\arrayrulecolor{black}
\ruaPI{$\pi_{0.5}$} & 1,088.4 & 192.8 & 272.6 & 1,457.8 & 182.2 & 223.4 & 599.5 & 149.9 & 203.6 & 190.6 & 190.7 & 183.2 \\
\ruaNvidia{GR00T N1.7} & 584.2 & 176.1 & 106.6 & 1,395.1 & 174.4 & 109.3 & 670.6 & 167.6 & 106.2 & 145.9 & 145.9 & 108.4 \\
\specialrule{.36pt}{0pt}{0pt}
\Dgroup{13}{ruaEmbDD}{Dual-Arm Dexterous Hand}
\ruaOpenAI{GPT-6.3 Astra} & 2,039 & 61 & 2,009 & 573 & 72 & 581 & 344 & 86 & 433 & 93 & 93 & 169 \\
\ruaOpenAI{GPT-6.2 Astra} & 961 & 59 & 910 & 535 & 67 & 746 & 334 & 83 & 459 & 95 & 94 & 226 \\
\ruaClaude{Claude Opus 5.5} & 1,161 & 75 & 12,932 & 655 & 82 & 1,416 & 350 & 87 & 1,552 & 94 & 94 & 750 \\
\ruaMiniMax{MiniMax-M4} & 1,011 & 62 & 4,903 & 581 & 73 & 2,672 & 336 & 84 & 1,281 & 93 & 93 & 356 \\
\ruaQwen{Qwen4-Max} & 892 & 49 & 3,085 & 612 & 76 & 1,543 & 341 & 85 & 899 & 94 & 94 & 634 \\
\ruaZhipu{GLM-5.4} & 2,198 & 64 & 4,764 & 727 & 91 & 984 & 349 & 87 & 748 & 93 & 93 & 275 \\
\ruaDeepSeek{DeepSeek-V4.1-Flash} & 827 & 66 & 3,451 & 722 & 90 & 2,334 & 367 & 92 & 1,520 & 95 & 94 & 701 \\
\specialrule{.36pt}{0pt}{0pt}
\Dgroup{13}{ruaRTText}{Overall}
\ruaOpenAI{GPT-6.3 Astra} & 1,339 & 115 & 2,422 & 1,017 & 127 & 1,657 & 534 & 134 & 1,304 & 149 & 150 & 447 \\
\ruaOpenAI{GPT-6.2 Astra} & 1,143 & 130 & 1,669 & 1,079 & 135 & 1,334 & 527 & 132 & 1,156 & 146 & 146 & 522 \\
\ruaClaude{Claude Opus 5.5} & 591 & 132 & 8,920 & 1,214 & 152 & 3,447 & 582 & 145 & 4,568 & 130 & 129 & 1,443 \\
\ruaMiniMax{MiniMax-M4} & 1,148 & 135 & 4,859 & 1,140 & 143 & 3,100 & 586 & 146 & 1,879 & 151 & 151 & 494 \\
\ruaQwen{Qwen4-Max} & 1,053 & 132 & 3,150 & 1,147 & 143 & 1,668 & 591 & 148 & 1,076 & 154 & 154 & 278 \\
\ruaZhipu{GLM-5.4} & 2,342 & 139 & 4,109 & 1,181 & 148 & 1,570 & 600 & 150 & 845 & 154 & 154 & 322 \\
\ruaDeepSeek{DeepSeek-V4.1-Flash} & 1,870 & 139 & 4,008 & 1,172 & 146 & 2,948 & 594 & 149 & 2,247 & 153 & 152 & 575 \\
\bottomrule
\end{tabular}\par
\endgroup
\end{table}

\noindent\textbf{Embodiment Comparison.}
On the single-arm gripper in Table~\ref{tab:full-results},
GPT-6.3 Astra achieves the highest \offline{} success rate at 35.08\% and also leads in mean subtask score from \offline{} through \onlinemedium{}, reaching 41.75 versus 16.55 for $\pi_{0.5}$ in \onlinemedium{}. The ranking reverses in \onlinerealtime{}, where $\pi_{0.5}$ leads with a 5.87\% success rate, a mean subtask score of 16.33, and an any-time progress score of 14.48. In the same mode, GPT-6.3 Astra drops to a 2.86\% success rate and a mean subtask score of 12.66, while FastWAM reaches a 2.38\% success rate.
On the dual-arm gripper, GPT-6.3 Astra leads in \offline{} with a 22.22\% success rate and a mean subtask score of 39.97. $\pi_{0.5}$ leads in all three online modes and reaches a mean subtask score of 19.35 in \onlinerealtime{}, whereas five of the seven agents record a 0.00\% success rate across all three online modes.
On the single-arm dexterous hand, the success rate of GPT-6.3 Astra drops from 20.00\% in \offline{} to 4.17\% in \onlineslow{} and 0.83\% in \onlinemedium{}. None of the seven agents completes a task in \onlinerealtime{}. Among policies on this platform, GR00T N1.7 achieves a higher mean subtask score and any-time progress score than $\pi_{0.5}$ in every online mode, whereas $\pi_{0.5}$ reaches a 4.17\% success rate in \onlinemedium{}.
On the dual-arm dexterous hand, GPT-6.3 Astra achieves a 14.67\% success rate and a mean subtask score of 27.97 in \offline{}, whereas none of the seven agents completes a task in any online mode.
Because task counts and held-out compositions differ across the four embodiments, cross-embodiment differences reflect both control complexity and task mix.

\noindent\textbf{Episode Costs.}
Table~\ref{tab:embodiment-costs} compares episode durations, agent token usage, and policy query latencies across embodiments. In \offline{}, Claude Opus 5.5 uses 10,283k tokens per episode on the single-arm gripper and 8,920k across all 73 configurations, compared with 1,745k and 1,669k for GPT-6.2 Astra. From \offline{} to \onlinerealtime{}, agent token usage on the single-arm gripper falls by 67.2\% to 93.1\% as real-time deadlines limit the number of turns per episode. Across all four embodiments, mean wall-clock time closely tracks simulation time in \onlinerealtime{}, reaching 146\,s and 146\,s across the 73 configurations for GPT-6.2 Astra. For end-to-end policies on the single-arm gripper in \onlinerealtime{}, a query takes 88.1\,ms for $\pi_{0.5}$, 147.2\,ms for GR00T N1.7, and 348.4\,ms for FastWAM. At 20\,Hz, $\pi_{0.5}$, FastWAM, and GR00T N1.7 execute 50, 32, and 16 actions per query on the grippers, spanning 2.5\,s, 1.6\,s, and 0.8\,s of simulated motion.

\FloatBarrier
\subsection{Performance by Capability}
\label{app:capability-results}

\noindent\textbf{Capability Scope.}
Table~\ref{tab:capability-results} and Table~\ref{tab:capability-costs} group the 73 configurations by primary capability. Target selection covers 18 configurations, precise execution covers 15, motion prediction covers 11, reactive control covers 21, and long-horizon planning covers eight. Secondary capability tags do not affect this grouping. Because the trained policies cover only 60 or 68 configurations and hold out 10 compositional single-arm tasks, these tables report zero-shot robot-use agents evaluated across all 73 configurations.

\begin{table}[tbp]
\caption{\textbf{Performance across primary capabilities and timing modes.} Success rate (SR, \%), mean subtask score (Score, 0--100), and online any-time progress (AT). \textcolor{ruaRTText}{\textbf{Bold}} and \underline{underlined} values mark the best and second-best nonzero results per capability.}
\label{tab:capability-results}
\begingroup\Dstyle\noindent
\begin{tabular}{@{}w{l}{0.194\linewidth}*{14}{w{c}{0.05757\linewidth}}@{}}
\toprule
\multirow{2}{*}{\Dhead{Agent}} & \multicolumn{2}{c}{\cellcolor{ruaOffFill!9}\textcolor{ruaOffText}{\Dhead{Offline}}} & \multicolumn{3}{c}{\cellcolor{ruaSlowFill!15}\textcolor{ruaSlowText}{\Dhead{Online-Slow}}} & \multicolumn{3}{c}{\cellcolor{ruaMedFill!15}\textcolor{ruaMedText}{\Dhead{Online-Medium}}} & \multicolumn{3}{c}{\cellcolor{ruaRTFill!12}\textcolor{ruaRTText}{\Dhead{Online-Real-Time}}} & \multicolumn{3}{c}{\cellcolor{ruaRTText}\textcolor{white}{\Dhead{Overall}}} \\
\arrayrulecolor{ruaRuleCol!45}\cmidrule(lr){2-3}\cmidrule(lr){4-6}\cmidrule(lr){7-9}\cmidrule(lr){10-12}\cmidrule(l){13-15}\arrayrulecolor{black}
 & \textcolor{ruaOffText}{\Dsub{SR}} & \textcolor{ruaOffText}{\Dsub{Score}} & \textcolor{ruaSlowText}{\Dsub{SR}} & \textcolor{ruaSlowText}{\Dsub{Score}} & \textcolor{ruaSlowText}{\Dsub{AT}} & \textcolor{ruaMedText}{\Dsub{SR}} & \textcolor{ruaMedText}{\Dsub{Score}} & \textcolor{ruaMedText}{\Dsub{AT}} & \textcolor{ruaRTText}{\Dsub{SR}} & \textcolor{ruaRTText}{\Dsub{Score}} & \textcolor{ruaRTText}{\Dsub{AT}} & \textcolor{ruaRTText}{\Dsub{SR}} & \textcolor{ruaRTText}{\Dsub{Score}} & \textcolor{ruaRTText}{\Dsub{AT}} \\
\midrule
\Dgroup{15}{ruaCapTS}{Target Selection}
\ruaOpenAI{GPT-6.3 Astra} & \DhmSRb{31.48} & \DhmScb{49.18} & \DhmSRb{19.26} & \DhmScb{30.74} & \DhmATb{22.62} & \DhmSRb{16.30} & \DhmScb{27.40} & \DhmATb{19.57} & \DhmSR{2.22} & \DhmSc{6.76} & \DhmAT{4.29} & \DhmSRb{17.31} & \DhmScb{28.52} & \DhmATb{15.49} \\
\ruaOpenAI{GPT-6.2 Astra} & \DhmSR{10.37} & \DhmSc{22.84} & \DhmSRu{8.89} & \DhmScu{17.38} & \DhmATu{12.64} & \DhmSRu{7.41} & \DhmSc{15.77} & \DhmAT{11.43} & \DhmSRu{3.70} & \DhmScb{9.93} & \DhmATb{6.51} & \DhmSR{7.59} & \DhmSc{16.48} & \DhmATu{10.20} \\
\ruaClaude{Claude Opus 5.5} & \DhmSRu{16.67} & \DhmScu{25.89} & \DhmSR{5.56} & \DhmSc{13.33} & \DhmAT{9.40} & \DhmSR{5.56} & \DhmScu{18.61} & \DhmATu{12.35} & \DhmSRb{5.56} & \DhmScu{9.17} & \DhmATu{5.79} & \DhmSRu{8.33} & \DhmScu{16.75} & \DhmAT{9.18} \\
\ruaMiniMax{MiniMax-M4} & \DhmSR{4.44} & \DhmSc{10.83} & \DhmSR{2.96} & \DhmSc{6.98} & \DhmAT{4.87} & \DhmSR{0.74} & \DhmSc{3.31} & \DhmAT{2.33} & \DhmSR{1.48} & \DhmSc{2.40} & \DhmAT{1.02} & \DhmSR{2.41} & \DhmSc{5.88} & \DhmAT{2.74} \\
\ruaQwen{Qwen4-Max} & \DhmSR{4.81} & \DhmSc{9.57} & \DhmSR{2.59} & \DhmSc{5.71} & \DhmAT{4.16} & \DhmSR{1.48} & \DhmSc{3.90} & \DhmAT{2.79} & \DhmSR{0.37} & \DhmSc{1.17} & \DhmAT{0.57} & \DhmSR{2.31} & \DhmSc{5.09} & \DhmAT{2.51} \\
\ruaZhipu{GLM-5.4} & \DhmSR{2.96} & \DhmSc{6.18} & \DhmSR{1.85} & \DhmSc{3.90} & \DhmAT{2.61} & \DhmSR{0.74} & \DhmSc{1.90} & \DhmAT{1.27} & \DhmSR{0.74} & \DhmSc{1.76} & \DhmAT{1.21} & \DhmSR{1.57} & \DhmSc{3.43} & \DhmAT{1.70} \\
\ruaDeepSeek{DeepSeek-V4.1-Flash} & \DhmSR{2.22} & \DhmSc{3.74} & \DhmSR{1.85} & \DhmSc{4.05} & \DhmAT{2.26} & \DhmSR{1.11} & \DhmSc{2.73} & \DhmAT{1.76} & \DhmSR{0.00} & \DhmSc{0.69} & \DhmAT{0.52} & \DhmSR{1.30} & \DhmSc{2.80} & \DhmAT{1.51} \\
\specialrule{.36pt}{0pt}{0pt}
\Dgroup{15}{ruaCapPE}{Precise Execution}
\ruaOpenAI{GPT-6.3 Astra} & \DhmSRb{39.56} & \DhmScb{55.50} & \DhmSRb{29.33} & \DhmScb{42.57} & \DhmATb{30.95} & \DhmSRb{24.00} & \DhmScb{39.35} & \DhmATb{27.39} & \DhmSRu{0.44} & \DhmScu{8.18} & \DhmATu{6.95} & \DhmSRb{23.33} & \DhmScb{36.40} & \DhmATb{21.76} \\
\ruaOpenAI{GPT-6.2 Astra} & \DhmSR{16.44} & \DhmSc{31.51} & \DhmSRu{8.89} & \DhmSc{21.65} & \DhmAT{15.15} & \DhmSR{9.78} & \DhmScu{23.66} & \DhmATu{15.72} & \DhmSR{0.00} & \DhmSc{7.66} & \DhmAT{4.87} & \DhmSR{8.78} & \DhmSc{21.12} & \DhmAT{11.91} \\
\ruaClaude{Claude Opus 5.5} & \DhmSRu{20.00} & \DhmScu{35.00} & \DhmSR{6.67} & \DhmScu{26.33} & \DhmATu{21.23} & \DhmSRu{13.33} & \DhmSc{18.67} & \DhmAT{13.09} & \DhmSRb{6.67} & \DhmScb{14.33} & \DhmATb{11.62} & \DhmSRu{11.67} & \DhmScu{23.58} & \DhmATu{15.31} \\
\ruaMiniMax{MiniMax-M4} & \DhmSR{0.89} & \DhmSc{7.88} & \DhmSR{0.44} & \DhmSc{3.56} & \DhmAT{2.53} & \DhmSR{0.00} & \DhmSc{3.09} & \DhmAT{2.78} & \DhmSR{0.00} & \DhmSc{3.47} & \DhmAT{4.03} & \DhmSR{0.33} & \DhmSc{4.50} & \DhmAT{3.12} \\
\ruaQwen{Qwen4-Max} & \DhmSR{0.44} & \DhmSc{5.72} & \DhmSR{0.44} & \DhmSc{3.73} & \DhmAT{2.68} & \DhmSR{0.44} & \DhmSc{2.73} & \DhmAT{1.93} & \DhmSR{0.00} & \DhmSc{5.02} & \DhmAT{4.90} & \DhmSR{0.33} & \DhmSc{4.30} & \DhmAT{3.17} \\
\ruaZhipu{GLM-5.4} & \DhmSR{0.89} & \DhmSc{4.83} & \DhmSR{0.00} & \DhmSc{2.58} & \DhmAT{2.28} & \DhmSR{0.00} & \DhmSc{2.96} & \DhmAT{2.65} & \DhmSR{0.00} & \DhmSc{4.60} & \DhmAT{4.57} & \DhmSR{0.22} & \DhmSc{3.74} & \DhmAT{3.17} \\
\ruaDeepSeek{DeepSeek-V4.1-Flash} & \DhmSR{0.00} & \DhmSc{2.73} & \DhmSR{0.00} & \DhmSc{1.58} & \DhmAT{0.98} & \DhmSR{0.00} & \DhmSc{1.36} & \DhmAT{1.12} & \DhmSR{0.00} & \DhmSc{3.56} & \DhmAT{3.78} & \DhmSR{0.00} & \DhmSc{2.31} & \DhmAT{1.96} \\
\specialrule{.36pt}{0pt}{0pt}
\Dgroup{15}{ruaCapMP}{Motion Prediction}
\ruaOpenAI{GPT-6.3 Astra} & \DhmSRb{41.21} & \DhmScb{58.13} & \DhmSRb{24.24} & \DhmScb{34.87} & \DhmATb{23.33} & \DhmSRb{18.18} & \DhmScb{26.52} & \DhmATb{17.42} & \DhmSRb{1.82} & \DhmScb{5.09} & \DhmATb{2.30} & \DhmSRb{21.36} & \DhmScb{31.15} & \DhmATb{14.35} \\
\ruaOpenAI{GPT-6.2 Astra} & \DhmSRu{10.30} & \DhmScu{20.84} & \DhmSRu{4.85} & \DhmScu{13.41} & \DhmATu{9.64} & \DhmSRu{4.85} & \DhmScu{10.65} & \DhmAT{7.20} & \DhmSRu{0.61} & \DhmScu{4.07} & \DhmATu{2.25} & \DhmSRu{5.15} & \DhmScu{12.24} & \DhmATu{6.37} \\
\ruaClaude{Claude Opus 5.5} & \DhmSR{0.00} & \DhmSc{8.36} & \DhmSR{0.00} & \DhmSc{6.64} & \DhmAT{5.59} & \DhmSR{0.00} & \DhmSc{9.82} & \DhmATu{8.36} & \DhmSR{0.00} & \DhmSc{1.36} & \DhmAT{0.62} & \DhmSR{0.00} & \DhmSc{6.55} & \DhmAT{4.86} \\
\ruaMiniMax{MiniMax-M4} & \DhmSR{0.61} & \DhmSc{5.74} & \DhmSR{0.00} & \DhmSc{1.19} & \DhmAT{0.61} & \DhmSR{0.00} & \DhmSc{1.08} & \DhmAT{0.58} & \DhmSR{0.00} & \DhmSc{0.09} & \DhmAT{0.01} & \DhmSR{0.15} & \DhmSc{2.03} & \DhmAT{0.40} \\
\ruaQwen{Qwen4-Max} & \DhmSR{1.82} & \DhmSc{7.88} & \DhmSR{0.61} & \DhmSc{3.41} & \DhmAT{1.85} & \DhmSR{0.00} & \DhmSc{1.15} & \DhmAT{0.33} & \DhmSR{0.00} & \DhmSc{0.00} & \DhmAT{0.00} & \DhmSR{0.61} & \DhmSc{3.11} & \DhmAT{0.73} \\
\ruaZhipu{GLM-5.4} & \DhmSR{0.61} & \DhmSc{2.34} & \DhmSR{0.00} & \DhmSc{1.15} & \DhmAT{0.48} & \DhmSR{0.00} & \DhmSc{0.36} & \DhmAT{0.23} & \DhmSR{0.00} & \DhmSc{0.00} & \DhmAT{0.00} & \DhmSR{0.15} & \DhmSc{0.96} & \DhmAT{0.24} \\
\ruaDeepSeek{DeepSeek-V4.1-Flash} & \DhmSR{0.00} & \DhmSc{1.68} & \DhmSR{0.00} & \DhmSc{0.62} & \DhmAT{0.32} & \DhmSR{0.00} & \DhmSc{0.09} & \DhmAT{0.01} & \DhmSR{0.00} & \DhmSc{0.00} & \DhmAT{0.00} & \DhmSR{0.00} & \DhmSc{0.60} & \DhmAT{0.11} \\
\specialrule{.36pt}{0pt}{0pt}
\Dgroup{15}{ruaCapRCInk}{Reactive Control}
\ruaOpenAI{GPT-6.3 Astra} & \DhmSRb{23.49} & \DhmScb{39.40} & \DhmSRb{10.48} & \DhmScb{25.22} & \DhmATb{20.01} & \DhmSRb{10.16} & \DhmScb{22.10} & \DhmATb{16.63} & \DhmSRb{2.54} & \DhmScb{11.51} & \DhmATb{7.21} & \DhmSRb{11.67} & \DhmScb{24.56} & \DhmATb{14.61} \\
\ruaOpenAI{GPT-6.2 Astra} & \DhmSR{7.94} & \DhmScu{24.12} & \DhmSRu{1.90} & \DhmScu{16.12} & \DhmATu{10.75} & \DhmSRu{2.86} & \DhmScu{15.65} & \DhmATu{10.17} & \DhmSRu{1.59} & \DhmScu{9.11} & \DhmAT{5.23} & \DhmSRu{3.57} & \DhmScu{16.25} & \DhmATu{8.72} \\
\ruaClaude{Claude Opus 5.5} & \DhmSRu{9.52} & \DhmSc{21.52} & \DhmSR{0.00} & \DhmSc{11.86} & \DhmAT{6.78} & \DhmSR{0.00} & \DhmSc{14.33} & \DhmAT{7.70} & \DhmSR{0.00} & \DhmSc{9.05} & \DhmATu{5.51} & \DhmSR{2.38} & \DhmSc{14.19} & \DhmAT{6.67} \\
\ruaMiniMax{MiniMax-M4} & \DhmSR{0.63} & \DhmSc{10.15} & \DhmSR{0.00} & \DhmSc{7.52} & \DhmAT{4.44} & \DhmSR{0.32} & \DhmSc{6.57} & \DhmAT{3.25} & \DhmSR{0.00} & \DhmSc{3.32} & \DhmAT{2.25} & \DhmSR{0.24} & \DhmSc{6.89} & \DhmAT{3.31} \\
\ruaQwen{Qwen4-Max} & \DhmSR{0.95} & \DhmSc{10.43} & \DhmSR{1.27} & \DhmSc{9.05} & \DhmAT{5.12} & \DhmSR{0.32} & \DhmSc{6.97} & \DhmAT{2.98} & \DhmSR{0.00} & \DhmSc{4.06} & \DhmAT{2.96} & \DhmSR{0.63} & \DhmSc{7.63} & \DhmAT{3.68} \\
\ruaZhipu{GLM-5.4} & \DhmSR{0.00} & \DhmSc{7.52} & \DhmSR{0.00} & \DhmSc{4.73} & \DhmAT{2.74} & \DhmSR{0.00} & \DhmSc{4.61} & \DhmAT{2.15} & \DhmSR{0.00} & \DhmSc{2.97} & \DhmAT{1.51} & \DhmSR{0.00} & \DhmSc{4.96} & \DhmAT{2.13} \\
\ruaDeepSeek{DeepSeek-V4.1-Flash} & \DhmSR{0.63} & \DhmSc{6.80} & \DhmSR{0.00} & \DhmSc{7.00} & \DhmAT{3.72} & \DhmSR{0.00} & \DhmSc{5.48} & \DhmAT{2.59} & \DhmSR{0.00} & \DhmSc{2.22} & \DhmAT{1.95} & \DhmSR{0.16} & \DhmSc{5.38} & \DhmAT{2.75} \\
\specialrule{.36pt}{0pt}{0pt}
\Dgroup{15}{ruaCapLHInk}{Long-Horizon Planning}
\ruaOpenAI{GPT-6.3 Astra} & \DhmSR{0.00} & \DhmScb{27.09} & \DhmSR{0.00} & \DhmScb{18.68} & \DhmATb{16.10} & \DhmSR{0.00} & \DhmScb{16.81} & \DhmATb{15.39} & \DhmSR{0.00} & \DhmScb{11.04} & \DhmATb{6.05} & \DhmSR{0.00} & \DhmScb{18.40} & \DhmATb{12.52} \\
\ruaOpenAI{GPT-6.2 Astra} & \DhmSR{0.00} & \DhmSc{11.53} & \DhmSR{0.00} & \DhmScu{7.62} & \DhmAT{4.70} & \DhmSR{0.00} & \DhmScu{6.39} & \DhmAT{4.24} & \DhmSR{0.00} & \DhmScu{7.04} & \DhmATu{3.82} & \DhmSR{0.00} & \DhmScu{8.15} & \DhmATu{4.25} \\
\ruaClaude{Claude Opus 5.5} & \DhmSR{0.00} & \DhmScu{11.75} & \DhmSR{0.00} & \DhmSc{6.75} & \DhmATu{5.24} & \DhmSR{0.00} & \DhmSc{6.12} & \DhmATu{5.15} & \DhmSR{0.00} & \DhmSc{4.38} & \DhmAT{2.23} & \DhmSR{0.00} & \DhmSc{7.25} & \DhmAT{4.21} \\
\ruaMiniMax{MiniMax-M4} & \DhmSR{0.00} & \DhmSc{5.76} & \DhmSR{0.00} & \DhmSc{4.21} & \DhmAT{2.16} & \DhmSR{0.00} & \DhmSc{3.58} & \DhmAT{1.80} & \DhmSR{0.00} & \DhmSc{0.79} & \DhmAT{0.25} & \DhmSR{0.00} & \DhmSc{3.59} & \DhmAT{1.40} \\
\ruaQwen{Qwen4-Max} & \DhmSR{0.00} & \DhmSc{3.54} & \DhmSR{0.00} & \DhmSc{3.32} & \DhmAT{2.05} & \DhmSR{0.00} & \DhmSc{1.83} & \DhmAT{0.95} & \DhmSR{0.00} & \DhmSc{0.00} & \DhmAT{0.00} & \DhmSR{0.00} & \DhmSc{2.17} & \DhmAT{1.00} \\
\ruaZhipu{GLM-5.4} & \DhmSR{0.00} & \DhmSc{1.07} & \DhmSR{0.00} & \DhmSc{0.62} & \DhmAT{0.40} & \DhmSR{0.00} & \DhmSc{0.38} & \DhmAT{0.21} & \DhmSR{0.00} & \DhmSc{0.17} & \DhmAT{0.07} & \DhmSR{0.00} & \DhmSc{0.56} & \DhmAT{0.22} \\
\ruaDeepSeek{DeepSeek-V4.1-Flash} & \DhmSR{0.00} & \DhmSc{0.50} & \DhmSR{0.00} & \DhmSc{1.46} & \DhmAT{0.73} & \DhmSR{0.00} & \DhmSc{0.42} & \DhmAT{0.17} & \DhmSR{0.00} & \DhmSc{0.00} & \DhmAT{0.00} & \DhmSR{0.00} & \DhmSc{0.59} & \DhmAT{0.30} \\
\specialrule{.36pt}{0pt}{0pt}
\Dgroup{15}{ruaRTText}{Overall} \ruaOpenAI{GPT-6.3 Astra} & \DhmSRb{28.86} & \DhmScb{46.59} & \DhmSRb{17.44} & \DhmScb{30.88} & \DhmATb{22.97} & \DhmSRb{14.61} & \DhmScb{27.04} & \DhmATb{19.55} & \DhmSRu{1.64} & \DhmScb{8.64} & \DhmATu{5.57} & \DhmSRb{15.64} & \DhmScb{28.29} & \DhmATb{16.03} \\
\ruaOpenAI{GPT-6.2 Astra} & \DhmSR{9.77} & \DhmScu{23.45} & \DhmSRu{5.30} & \DhmScu{16.23} & \DhmATu{11.29} & \DhmSRu{5.39} & \DhmScu{15.56} & \DhmATu{10.52} & \DhmSR{1.46} & \DhmSc{8.03} & \DhmAT{4.87} & \DhmSRu{5.48} & \DhmScu{15.82} & \DhmATu{8.89} \\
\ruaClaude{Claude Opus 5.5} & \DhmSRu{10.96} & \DhmSc{22.32} & \DhmSR{2.74} & \DhmSc{13.85} & \DhmAT{10.05} & \DhmSR{4.11} & \DhmSc{14.70} & \DhmAT{9.78} & \DhmSRb{2.74} & \DhmScu{8.49} & \DhmATb{5.74} & \DhmSR{5.14} & \DhmSc{14.84} & \DhmAT{8.52} \\
\ruaMiniMax{MiniMax-M4} & \DhmSR{1.55} & \DhmSc{8.70} & \DhmSR{0.82} & \DhmSc{5.26} & \DhmAT{3.33} & \DhmSR{0.27} & \DhmSc{3.90} & \DhmAT{2.36} & \DhmSR{0.37} & \DhmSc{2.36} & \DhmAT{1.76} & \DhmSR{0.75} & \DhmSc{5.05} & \DhmAT{2.48} \\
\ruaQwen{Qwen4-Max} & \DhmSR{1.83} & \DhmSc{8.11} & \DhmSR{1.19} & \DhmSc{5.66} & \DhmAT{3.55} & \DhmSR{0.55} & \DhmSc{3.90} & \DhmAT{2.10} & \DhmSR{0.09} & \DhmSc{2.49} & \DhmAT{2.00} & \DhmSR{0.91} & \DhmSc{5.04} & \DhmAT{2.55} \\
\ruaZhipu{GLM-5.4} & \DhmSR{1.00} & \DhmSc{5.15} & \DhmSR{0.46} & \DhmSc{3.09} & \DhmAT{2.02} & \DhmSR{0.18} & \DhmSc{2.50} & \DhmAT{1.53} & \DhmSR{0.18} & \DhmSc{2.25} & \DhmAT{1.68} & \DhmSR{0.46} & \DhmSc{3.25} & \DhmAT{1.74} \\
\ruaDeepSeek{DeepSeek-V4.1-Flash} & \DhmSR{0.73} & \DhmSc{3.75} & \DhmSR{0.46} & \DhmSc{3.59} & \DhmAT{1.96} & \DhmSR{0.27} & \DhmSc{2.59} & \DhmAT{1.43} & \DhmSR{0.00} & \DhmSc{1.54} & \DhmAT{1.46} & \DhmSR{0.37} & \DhmSc{2.87} & \DhmAT{1.62} \\
\bottomrule
\end{tabular}\par
\endgroup
\end{table}

\begin{table}[tbp]
\caption{\textbf{Episode duration and inference cost across primary capabilities.} Wall-clock (Wall) and simulated (Sim) durations are in seconds, with tokens in thousands per episode.}
\label{tab:capability-costs}
\begingroup\Dstyle\noindent
\begin{tabular}{@{}w{l}{0.20\linewidth}*{12}{w{c}{0.06666\linewidth}}@{}}
\toprule
\multirow{2}{*}{\Dhead{Agent}} & \multicolumn{3}{c}{\cellcolor{ruaOffFill!9}\textcolor{ruaOffText}{\Dhead{Offline}}} & \multicolumn{3}{c}{\cellcolor{ruaSlowFill!15}\textcolor{ruaSlowText}{\Dhead{Online-Slow}}} & \multicolumn{3}{c}{\cellcolor{ruaMedFill!15}\textcolor{ruaMedText}{\Dhead{Online-Medium}}} & \multicolumn{3}{c}{\cellcolor{ruaRTFill!12}\textcolor{ruaRTText}{\Dhead{Online-Real-Time}}} \\
\arrayrulecolor{ruaRuleCol!45}\cmidrule(lr){2-4}\cmidrule(lr){5-7}\cmidrule(lr){8-10}\cmidrule(l){11-13}\arrayrulecolor{black}
 & \textcolor{ruaOffText}{\Dsub{Wall}} & \textcolor{ruaOffText}{\Dsub{Sim}} & \textcolor{ruaOffText}{\Dsub{Tokens}} & \textcolor{ruaSlowText}{\Dsub{Wall}} & \textcolor{ruaSlowText}{\Dsub{Sim}} & \textcolor{ruaSlowText}{\Dsub{Tokens}} & \textcolor{ruaMedText}{\Dsub{Wall}} & \textcolor{ruaMedText}{\Dsub{Sim}} & \textcolor{ruaMedText}{\Dsub{Tokens}} & \textcolor{ruaRTText}{\Dsub{Wall}} & \textcolor{ruaRTText}{\Dsub{Sim}} & \textcolor{ruaRTText}{\Dsub{Tokens}} \\
\midrule
\Dgroup{13}{ruaCapTS}{Target Selection}
\ruaOpenAI{GPT-6.3 Astra} & 1,499 & 153 & 2,514 & 1,432 & 179 & 2,098 & 767 & 192 & 1,562 & 214 & 214 & 573 \\
\ruaOpenAI{GPT-6.2 Astra} & 1,527 & 192 & 1,818 & 1,585 & 198 & 1,869 & 750 & 187 & 1,623 & 208 & 208 & 815 \\
\ruaClaude{Claude Opus 5.5} & 668 & 161 & 8,187 & 1,691 & 211 & 3,346 & 866 & 217 & 5,389 & 169 & 168 & 2,018 \\
\ruaMiniMax{MiniMax-M4} & 1,231 & 191 & 5,064 & 1,664 & 208 & 3,671 & 853 & 213 & 2,671 & 210 & 210 & 642 \\
\ruaQwen{Qwen4-Max} & 1,201 & 192 & 3,441 & 1,665 & 208 & 2,126 & 855 & 213 & 1,510 & 217 & 217 & 369 \\
\ruaZhipu{GLM-5.4} & 2,845 & 207 & 4,039 & 1,718 & 215 & 1,809 & 863 & 216 & 1,098 & 216 & 216 & 357 \\
\ruaDeepSeek{DeepSeek-V4.1-Flash} & 2,336 & 205 & 4,254 & 1,711 & 214 & 3,738 & 861 & 215 & 2,970 & 219 & 217 & 812 \\
\specialrule{.36pt}{0pt}{0pt}
\Dgroup{13}{ruaCapPE}{Precise Execution}
\ruaOpenAI{GPT-6.3 Astra} & 1,387 & 89 & 2,746 & 807 & 101 & 1,659 & 436 & 109 & 1,274 & 131 & 131 & 410 \\
\ruaOpenAI{GPT-6.2 Astra} & 1,048 & 102 & 1,992 & 798 & 100 & 1,540 & 420 & 105 & 1,187 & 124 & 124 & 466 \\
\ruaClaude{Claude Opus 5.5} & 521 & 116 & 10,361 & 1,052 & 132 & 4,991 & 438 & 110 & 5,025 & 96 & 96 & 1,041 \\
\ruaMiniMax{MiniMax-M4} & 1,001 & 110 & 4,882 & 898 & 112 & 2,807 & 473 & 118 & 1,411 & 125 & 125 & 360 \\
\ruaQwen{Qwen4-Max} & 955 & 109 & 3,204 & 906 & 113 & 1,350 & 470 & 117 & 878 & 130 & 130 & 198 \\
\ruaZhipu{GLM-5.4} & 2,328 & 108 & 3,940 & 928 & 116 & 1,285 & 481 & 120 & 720 & 130 & 129 & 272 \\
\ruaDeepSeek{DeepSeek-V4.1-Flash} & 1,895 & 100 & 4,149 & 873 & 109 & 2,663 & 462 & 116 & 1,813 & 126 & 125 & 475 \\
\specialrule{.36pt}{0pt}{0pt}
\Dgroup{13}{ruaCapMP}{Motion Prediction}
\ruaOpenAI{GPT-6.3 Astra} & 1,303 & 66 & 2,020 & 539 & 67 & 1,023 & 291 & 73 & 706 & 79 & 79 & 246 \\
\ruaOpenAI{GPT-6.2 Astra} & 1,082 & 68 & 1,452 & 494 & 62 & 894 & 259 & 65 & 681 & 75 & 75 & 280 \\
\ruaClaude{Claude Opus 5.5} & 499 & 82 & 9,349 & 624 & 78 & 3,401 & 262 & 66 & 2,815 & 70 & 70 & 789 \\
\ruaMiniMax{MiniMax-M4} & 1,104 & 69 & 5,341 & 607 & 76 & 2,450 & 311 & 78 & 1,223 & 80 & 80 & 281 \\
\ruaQwen{Qwen4-Max} & 1,131 & 69 & 3,519 & 573 & 72 & 1,165 & 307 & 77 & 586 & 80 & 80 & 164 \\
\ruaZhipu{GLM-5.4} & 2,282 & 72 & 4,169 & 618 & 77 & 1,037 & 312 & 78 & 464 & 80 & 80 & 185 \\
\ruaDeepSeek{DeepSeek-V4.1-Flash} & 1,864 & 75 & 3,917 & 614 & 77 & 2,528 & 316 & 79 & 1,576 & 80 & 80 & 409 \\
\specialrule{.36pt}{0pt}{0pt}
\Dgroup{13}{ruaCapRCInk}{Reactive Control}
\ruaOpenAI{GPT-6.3 Astra} & 1,249 & 93 & 1,942 & 857 & 107 & 1,177 & 441 & 110 & 907 & 122 & 122 & 341 \\
\ruaOpenAI{GPT-6.2 Astra} & 895 & 105 & 1,253 & 919 & 115 & 903 & 468 & 117 & 860 & 123 & 122 & 333 \\
\ruaClaude{Claude Opus 5.5} & 575 & 123 & 7,219 & 1,023 & 128 & 2,359 & 515 & 129 & 2,777 & 117 & 117 & 1,244 \\
\ruaMiniMax{MiniMax-M4} & 1,107 & 113 & 4,170 & 932 & 116 & 2,575 & 488 & 122 & 1,397 & 129 & 129 & 440 \\
\ruaQwen{Qwen4-Max} & 845 & 107 & 2,489 & 975 & 122 & 1,461 & 506 & 126 & 874 & 133 & 134 & 298 \\
\ruaZhipu{GLM-5.4} & 2,097 & 113 & 3,803 & 1,003 & 125 & 1,439 & 513 & 128 & 757 & 134 & 134 & 335 \\
\ruaDeepSeek{DeepSeek-V4.1-Flash} & 1,562 & 117 & 3,699 & 1,015 & 127 & 2,535 & 514 & 129 & 2,132 & 130 & 130 & 542 \\
\specialrule{.36pt}{0pt}{0pt}
\Dgroup{13}{ruaCapLHInk}{Long-Horizon Planning}
\ruaOpenAI{GPT-6.3 Astra} & 1,179 & 197 & 3,418 & 1,560 & 195 & 2,794 & 771 & 193 & 2,642 & 210 & 210 & 783 \\
\ruaOpenAI{GPT-6.2 Astra} & 1,192 & 190 & 2,121 & 1,694 & 212 & 1,484 & 752 & 188 & 1,472 & 208 & 208 & 802 \\
\ruaClaude{Claude Opus 5.5} & 714 & 193 & 11,740 & 1,758 & 220 & 3,698 & 827 & 207 & 8,978 & 219 & 219 & 2,321 \\
\ruaMiniMax{MiniMax-M4} & 1,405 & 200 & 5,499 & 1,698 & 212 & 4,634 & 830 & 208 & 3,140 & 217 & 217 & 850 \\
\ruaQwen{Qwen4-Max} & 1,344 & 197 & 3,623 & 1,677 & 210 & 2,471 & 837 & 209 & 1,675 & 217 & 217 & 330 \\
\ruaZhipu{GLM-5.4} & 1,958 & 207 & 5,302 & 1,691 & 211 & 2,644 & 860 & 215 & 1,268 & 217 & 217 & 494 \\
\ruaDeepSeek{DeepSeek-V4.1-Flash} & 1,594 & 211 & 4,131 & 1,695 & 212 & 3,371 & 836 & 209 & 2,661 & 217 & 217 & 546 \\
\specialrule{.36pt}{0pt}{0pt}
\Dgroup{13}{ruaRTText}{Overall} \ruaOpenAI{GPT-6.3 Astra} & 1,339 & 115 & 2,422 & 1,017 & 127 & 1,657 & 534 & 134 & 1,304 & 149 & 150 & 447 \\
\ruaOpenAI{GPT-6.2 Astra} & 1,143 & 130 & 1,669 & 1,079 & 135 & 1,334 & 527 & 132 & 1,156 & 146 & 146 & 522 \\
\ruaClaude{Claude Opus 5.5} & 591 & 132 & 8,920 & 1,214 & 152 & 3,447 & 582 & 145 & 4,568 & 130 & 129 & 1,443 \\
\ruaMiniMax{MiniMax-M4} & 1,148 & 135 & 4,859 & 1,140 & 143 & 3,100 & 586 & 146 & 1,879 & 151 & 151 & 494 \\
\ruaQwen{Qwen4-Max} & 1,053 & 132 & 3,150 & 1,147 & 143 & 1,668 & 591 & 148 & 1,076 & 154 & 154 & 278 \\
\ruaZhipu{GLM-5.4} & 2,342 & 139 & 4,109 & 1,181 & 148 & 1,570 & 600 & 150 & 845 & 154 & 154 & 322 \\
\ruaDeepSeek{DeepSeek-V4.1-Flash} & 1,870 & 139 & 4,008 & 1,172 & 146 & 2,948 & 594 & 149 & 2,247 & 153 & 152 & 575 \\
\bottomrule
\end{tabular}\par
\endgroup
\end{table}

\noindent\textbf{Capability Specialization.}
In Table~\ref{tab:capability-results}, GPT-6.3 Astra leads the four-mode average across all 73 tasks at 28.29 and ranks first on all five capabilities, achieving its widest margin of 18.91 points on motion prediction at 31.15 versus 12.24. Behind it, GPT-6.2 Astra and Claude Opus 5.5 reach similar runner-up averages at 15.82 and 14.84, respectively. Between the two runners-up, Claude Opus 5.5 leads in four-mode mean subtask score on precise execution at 23.58 versus 21.12 and on target selection at 16.75 versus 16.48. In \onlinerealtime{}, however, Claude Opus 5.5 takes first on precise execution with a 6.67\% success rate and a 14.33 mean subtask score as GPT-6.3 Astra drops from 39.56\% in \offline{} to 0.44\% and GPT-6.2 Astra falls from 16.44\% to 0.00\%. On \onlinerealtime{} target selection, GPT-6.2 Astra at 9.93 and Claude Opus 5.5 at 9.17 likewise surpass GPT-6.3 Astra at 6.76. Conversely, GPT-6.3 Astra leads motion prediction and reactive control in every timing mode. Among the remaining models, GPT-6.2 Astra outperforms Claude Opus 5.5 on motion prediction, where Claude Opus 5.5 records a 0.00\% success rate across all four modes, and on reactive control at 16.25 versus 14.19, while the other four agents score highest on reactive control at 4.96 to 7.63. None of the seven agents completes a long-horizon planning task in any timing mode, and the highest \offline{} mean subtask score is 27.09.

\noindent\textbf{Any-Time Progress.}
Comparing final subtask scores and any-time progress scores in Table~\ref{tab:capability-results} alongside aggregate durations in Table~\ref{tab:capability-costs} shows when progress occurs within online episodes. Across all 73 configurations, GPT-6.3 Astra leads the online any-time progress average at 16.03 versus 8.89 for GPT-6.2 Astra and 8.52 for Claude Opus 5.5, ranking first across all five capabilities and reaching 22.97 versus a 30.88 final subtask score in \onlineslow{} and 5.57 versus 8.64 in \onlinerealtime{}. In \onlinerealtime{}, however, Claude Opus 5.5 overtakes both GPT models in any-time progress score at 5.74 versus 5.57 for GPT-6.3 Astra and 4.87 for GPT-6.2 Astra, even though its final subtask score of 8.49 trails GPT-6.3 Astra at 8.64 while leading GPT-6.2 Astra at 8.03. Behind GPT-6.3 Astra at 7.21 and 11.51 on \onlinerealtime{} reactive control, the ranking between the runners-up also reverses: Claude Opus 5.5 leads GPT-6.2 Astra in any-time progress score at 5.51 versus 5.23 despite trailing in final subtask score at 9.05 versus 9.11. On long-horizon planning, the final subtask score of GPT-6.2 Astra rises from 6.39 in \onlinemedium{} to 7.04 in \onlinerealtime{}, whereas its any-time progress score falls from 4.24 to 3.82. Because the subtask score evaluates only the final state at the end of an episode, rollouts that make intermediate progress before failing later can achieve a higher any-time progress score than final subtask score. This pattern appears on \onlinerealtime{} precise execution for MiniMax-M4 at 4.03 versus 3.47 and DeepSeek-V4.1-Flash at 3.78 versus 3.56.

\FloatBarrier
\setlength{\parskip}{4pt plus 1pt minus 2pt}
\setlength{\floatsep}{8pt plus 2pt minus 2pt}
\captionsetup{skip=4pt}
\subsection{Reasoning Effort Ablation}
\label{app:reasoning-effort}

\noindent\textbf{Effort Scaling.}
Table~\ref{tab:effort-by-embodiment} and Table~\ref{tab:effort-costs} compare GPT-6.2 Astra at \textit{low} and \textit{xhigh} reasoning effort on 15 matched layouts across all 73 configurations. Across the four timing modes, higher reasoning effort raises the 73-configuration mean subtask score from 15.82 to 23.58 and the online any-time progress score from 8.89 to 12.33. In \offline{}, the success rate increases from 9.77\% to 22.10\% and the mean subtask score rises from 23.45 to 38.82, with 48.1\% more tokens per episode and wall-clock time increasing from 1,143\,s to 1,942\,s. Dual-arm gripper success rate rises from 4.81\% to 24.07\% in \offline{}, and dual-arm dexterous hand success rate rises from 0.00\% to 9.33\%. In \onlineslow{}, the 73-configuration mean subtask score increases from 16.23 to 29.32 and the any-time progress score rises from 11.29 to 20.62. The gain in mean subtask score narrows to 2.25 points in \onlinemedium{} and 0.34 points in \onlinerealtime{}, from 8.03 to 8.37. In \onlinerealtime{}, only the single-arm gripper improves under \textit{xhigh}, rising from 10.76 to 12.42 in mean subtask score while token usage increases from 572k to 738k. Mean subtask score falls from 5.31 to 3.12 on the dual-arm gripper and also declines on both dexterous hands; across these three embodiments, \textit{xhigh} uses 7.1\% to 33.7\% fewer tokens per episode because longer single-turn reasoning exhausts the real-time clock in fewer turns.

\begin{table}[!ht]
\caption{\textbf{Effect of reasoning effort on GPT-6.2 Astra outcomes.} Comparison of \textit{low} and \textit{xhigh} reasoning effort on matched layouts across embodiments, reporting SR (\%), Score (0--100), and online AT with higher values in \textcolor{ruaRTText}{\textbf{bold}}.}
\label{tab:effort-by-embodiment}
\begingroup\Dstyle\noindent
\begin{tabular}{@{}w{l}{0.228\linewidth}*{14}{w{c}{0.05514\linewidth}}@{}}
\toprule
\multirow{2}{*}{\Dhead{\makebox[.175\linewidth][l]{Embodiment}Effort}} & \multicolumn{2}{c}{\cellcolor{ruaOffFill!9}\textcolor{ruaOffText}{\Dhead{Offline}}} & \multicolumn{3}{c}{\cellcolor{ruaSlowFill!15}\textcolor{ruaSlowText}{\Dhead{Online-Slow}}} & \multicolumn{3}{c}{\cellcolor{ruaMedFill!15}\textcolor{ruaMedText}{\Dhead{Online-Medium}}} & \multicolumn{3}{c}{\cellcolor{ruaRTFill!12}\textcolor{ruaRTText}{\Dhead{Online-Real-Time}}} & \multicolumn{3}{c}{\cellcolor{ruaRTText}\textcolor{white}{\Dhead{Overall}}} \\
\arrayrulecolor{ruaRuleCol!45}\cmidrule(lr){2-3}\cmidrule(lr){4-6}\cmidrule(lr){7-9}\cmidrule(lr){10-12}\cmidrule(l){13-15}\arrayrulecolor{black}
 & \textcolor{ruaOffText}{\Dsub{SR}} & \textcolor{ruaOffText}{\Dsub{Score}} & \textcolor{ruaSlowText}{\Dsub{SR}} & \textcolor{ruaSlowText}{\Dsub{Score}} & \textcolor{ruaSlowText}{\Dsub{AT}} & \textcolor{ruaMedText}{\Dsub{SR}} & \textcolor{ruaMedText}{\Dsub{Score}} & \textcolor{ruaMedText}{\Dsub{AT}} & \textcolor{ruaRTText}{\Dsub{SR}} & \textcolor{ruaRTText}{\Dsub{Score}} & \textcolor{ruaRTText}{\Dsub{AT}} & \textcolor{ruaRTText}{\Dsub{SR}} & \textcolor{ruaRTText}{\Dsub{Score}} & \textcolor{ruaRTText}{\Dsub{AT}} \\
\midrule
\makebox[.175\linewidth][l]{\multirow{2}{*}{\textcolor{ruaEmbSG}{Single-Arm Gripper}}}\makebox[.045\linewidth][c]{low} & \DhmSR{13.81} & \DhmSc{30.03} & \DhmSR{8.41} & \DhmSc{23.12} & \DhmAT{16.01} & \DhmSR{9.21} & \DhmSc{23.64} & \DhmAT{16.02} & \DhmSR{2.22} & \DhmSc{10.76} & \DhmAT{6.38} & \DhmSR{8.41} & \DhmSc{21.89} & \DhmAT{12.80} \\
\makebox[.175\linewidth][l]{}\makebox[.045\linewidth][c]{xhigh} & \DhmSRb{25.24} & \DhmScb{43.69} & \DhmSRb{25.71} & \DhmScb{44.17} & \DhmATb{31.48} & \DhmSRb{12.86} & \DhmScb{26.60} & \DhmATb{16.78} & \DhmSRb{3.02} & \DhmScb{12.42} & \DhmATb{7.32} & \DhmSRb{16.71} & \DhmScb{31.72} & \DhmATb{18.53} \\
\specialrule{.34pt}{0pt}{0pt}
\makebox[.175\linewidth][l]{\multirow{2}{*}{\textcolor{ruaEmbDG}{Dual-Arm Gripper}}}\makebox[.045\linewidth][c]{low} & \DhmSR{4.81} & \DhmSc{16.69} & \DhmSR{1.85} & \DhmSc{7.59} & \DhmAT{5.33} & \DhmSR{0.37} & \DhmSc{4.21} & \DhmAT{2.74} & \DhmSRb{0.74} & \DhmScb{5.31} & \DhmATb{3.74} & \DhmSR{1.94} & \DhmSc{8.45} & \DhmAT{3.94} \\
\makebox[.175\linewidth][l]{}\makebox[.045\linewidth][c]{xhigh} & \DhmSRb{24.07} & \DhmScb{41.13} & \DhmSRb{4.81} & \DhmScb{11.42} & \DhmATb{7.48} & \DhmSRb{0.74} & \DhmScb{6.36} & \DhmATb{4.11} & \DhmSR{0.00} & \DhmSc{3.12} & \DhmAT{2.54} & \DhmSRb{7.41} & \DhmScb{15.51} & \DhmATb{4.71} \\
\specialrule{.34pt}{0pt}{0pt}
\makebox[.175\linewidth][l]{\multirow{2}{*}{\textcolor{ruaEmbSD}{Single-Arm Dex. Hand}}}\makebox[.045\linewidth][c]{low} & \DhmSR{5.83} & \DhmSc{13.99} & \DhmSR{0.00} & \DhmSc{5.11} & \DhmATb{4.11} & \DhmSR{0.00} & \DhmSc{5.35} & \DhmATb{3.85} & \DhmSR{0.00} & \DhmScb{3.64} & \DhmAT{2.27} & \DhmSR{1.46} & \DhmSc{7.02} & \DhmATb{3.41} \\
\makebox[.175\linewidth][l]{}\makebox[.045\linewidth][c]{xhigh} & \DhmSRb{9.17} & \DhmScb{19.55} & \DhmSR{0.00} & \DhmScb{6.48} & \DhmAT{3.82} & \DhmSRb{1.67} & \DhmScb{6.07} & \DhmAT{3.65} & \DhmSR{0.00} & \DhmSc{3.52} & \DhmATb{2.54} & \DhmSRb{2.71} & \DhmScb{8.91} & \DhmAT{3.34} \\
\specialrule{.34pt}{0pt}{0pt}
\makebox[.175\linewidth][l]{\multirow{2}{*}{\textcolor{ruaEmbDD}{Dual-Arm Dex. Hand}}}\makebox[.045\linewidth][c]{low} & \DhmSR{0.00} & \DhmSc{7.61} & \DhmSR{0.00} & \DhmScb{7.24} & \DhmATb{4.54} & \DhmSR{0.00} & \DhmScb{4.80} & \DhmATb{3.05} & \DhmSR{0.00} & \DhmScb{1.87} & \DhmATb{0.40} & \DhmSR{0.00} & \DhmSc{5.38} & \DhmATb{2.66} \\
\makebox[.175\linewidth][l]{}\makebox[.045\linewidth][c]{xhigh} & \DhmSRb{9.33} & \DhmScb{20.39} & \DhmSR{0.00} & \DhmSc{5.53} & \DhmAT{3.55} & \DhmSR{0.00} & \DhmSc{3.99} & \DhmAT{2.56} & \DhmSR{0.00} & \DhmSc{1.07} & \DhmAT{0.38} & \DhmSRb{2.33} & \DhmScb{7.75} & \DhmAT{2.16} \\
\specialrule{.34pt}{0pt}{0pt}
\makebox[.175\linewidth][l]{\multirow{2}{*}{\textcolor{ruaRTText}{\textbf{All Configurations}}}}\makebox[.045\linewidth][c]{low} & \DhmSR{9.77} & \DhmSc{23.45} & \DhmSR{5.30} & \DhmSc{16.23} & \DhmAT{11.29} & \DhmSR{5.39} & \DhmSc{15.56} & \DhmAT{10.52} & \DhmSR{1.46} & \DhmSc{8.03} & \DhmAT{4.87} & \DhmSR{5.48} & \DhmSc{15.82} & \DhmAT{8.89} \\
\makebox[.175\linewidth][l]{}\makebox[.045\linewidth][c]{xhigh} & \DhmSRb{22.10} & \DhmScb{38.82} & \DhmSRb{15.98} & \DhmScb{29.32} & \DhmATb{20.62} & \DhmSRb{7.76} & \DhmScb{17.81} & \DhmATb{11.24} & \DhmSRb{1.74} & \DhmScb{8.37} & \DhmATb{5.14} & \DhmSRb{11.89} & \DhmScb{23.58} & \DhmATb{12.33} \\
\bottomrule
\end{tabular}\par
\endgroup
\end{table}

\begin{table}[!ht]
\caption{\textbf{Effect of reasoning effort on GPT-6.2 Astra duration and token usage.} Wall-clock (Wall) and simulated (Sim) durations are in seconds, and Tokens in thousands per episode across matched layouts.}
\label{tab:effort-costs}
\begingroup\Dstyle\noindent
\begin{tabular}{@{}w{l}{0.248\linewidth}*{12}{w{c}{0.06266\linewidth}}@{}}
\toprule
\multirow{2}{*}{\Dhead{\makebox[.19\linewidth][l]{Embodiment}Effort}} & \multicolumn{3}{c}{\cellcolor{ruaOffFill!9}\textcolor{ruaOffText}{\Dhead{Offline}}} & \multicolumn{3}{c}{\cellcolor{ruaSlowFill!15}\textcolor{ruaSlowText}{\Dhead{Online-Slow}}} & \multicolumn{3}{c}{\cellcolor{ruaMedFill!15}\textcolor{ruaMedText}{\Dhead{Online-Medium}}} & \multicolumn{3}{c}{\cellcolor{ruaRTFill!12}\textcolor{ruaRTText}{\Dhead{Online-Real-Time}}} \\
\arrayrulecolor{ruaRuleCol!45}\cmidrule(lr){2-4}\cmidrule(lr){5-7}\cmidrule(lr){8-10}\cmidrule(l){11-13}\arrayrulecolor{black}
 & \textcolor{ruaOffText}{\Dsub{Wall}} & \textcolor{ruaOffText}{\Dsub{Sim}} & \textcolor{ruaOffText}{\Dsub{Tokens}} & \textcolor{ruaSlowText}{\Dsub{Wall}} & \textcolor{ruaSlowText}{\Dsub{Sim}} & \textcolor{ruaSlowText}{\Dsub{Tokens}} & \textcolor{ruaMedText}{\Dsub{Wall}} & \textcolor{ruaMedText}{\Dsub{Sim}} & \textcolor{ruaMedText}{\Dsub{Tokens}} & \textcolor{ruaRTText}{\Dsub{Wall}} & \textcolor{ruaRTText}{\Dsub{Sim}} & \textcolor{ruaRTText}{\Dsub{Tokens}} \\
\midrule
\makebox[.19\linewidth][l]{\multirow{2}{*}{\textcolor{ruaEmbSG}{Single-Arm Gripper}}}\makebox[.05\linewidth][c]{low} & 623 & 128 & 1,745 & 1,080 & 135 & 1,382 & 510 & 128 & 1,289 & 142 & 142 & 572 \\
\makebox[.19\linewidth][l]{}\makebox[.05\linewidth][c]{xhigh} & 999 & 118 & 2,683 & 1,004 & 125 & 3,000 & 534 & 133 & 1,592 & 139 & 139 & 738 \\
\specialrule{.34pt}{0pt}{0pt}
\makebox[.19\linewidth][l]{\multirow{2}{*}{\textcolor{ruaEmbDG}{Dual-Arm Gripper}}}\makebox[.05\linewidth][c]{low} & 2,462 & 142 & 1,712 & 1,129 & 141 & 1,325 & 594 & 149 & 930 & 150 & 150 & 484 \\
\makebox[.19\linewidth][l]{}\makebox[.05\linewidth][c]{xhigh} & 3,496 & 107 & 2,304 & 1,014 & 127 & 918 & 605 & 151 & 689 & 159 & 159 & 321 \\
\specialrule{.34pt}{0pt}{0pt}
\makebox[.19\linewidth][l]{\multirow{2}{*}{\textcolor{ruaEmbSD}{Single-Arm Dex. Hand}}}\makebox[.05\linewidth][c]{low} & 1,022 & 155 & 1,654 & 1,303 & 163 & 1,472 & 588 & 147 & 1,401 & 189 & 189 & 534 \\
\makebox[.19\linewidth][l]{}\makebox[.05\linewidth][c]{xhigh} & 3,050 & 141 & 2,238 & 1,418 & 177 & 1,375 & 708 & 177 & 1,241 & 192 & 192 & 437 \\
\specialrule{.34pt}{0pt}{0pt}
\makebox[.19\linewidth][l]{\multirow{2}{*}{\textcolor{ruaEmbDD}{Dual-Arm Dex. Hand}}}\makebox[.05\linewidth][c]{low} & 961 & 59 & 910 & 535 & 67 & 746 & 334 & 83 & 459 & 95 & 94 & 226 \\
\makebox[.19\linewidth][l]{}\makebox[.05\linewidth][c]{xhigh} & 2,496 & 39 & 1,674 & 535 & 67 & 634 & 327 & 82 & 458 & 93 & 93 & 210 \\
\specialrule{.34pt}{0pt}{0pt}
\makebox[.19\linewidth][l]{\multirow{2}{*}{\textcolor{ruaRTText}{\textbf{All Configurations}}}}\makebox[.05\linewidth][c]{low} & 1,143 & 130 & 1,669 & 1,079 & 135 & 1,334 & 527 & 132 & 1,156 & 146 & 146 & 522 \\
\makebox[.19\linewidth][l]{}\makebox[.05\linewidth][c]{xhigh} & 1,942 & 112 & 2,472 & 1,020 & 127 & 2,146 & 556 & 139 & 1,253 & 147 & 147 & 566 \\
\bottomrule
\end{tabular}\par
\endgroup
\end{table}

\endgroup
\clearpage

\section{Additional Analysis}
\label{app:analysis}
\begingroup
\raggedbottom
\setlength{\parskip}{4pt plus 1pt minus 2pt}
\normalsize
\newcommand{\Ehead}[1]{{\fontsize{8.4}{9.8}\selectfont\bfseries #1}}
\newcommand{\Esub}[1]{{\fontsize{7.5}{8.9}\selectfont\bfseries #1}}
\newcommand{\Epair}{\Esub{SR} & \Esub{Score}}
\newcommand{\EhmSR}[1]{\hmSR{ruaHeatFill}{#1}}
\newcommand{\EhmSc}[1]{\hmSc{ruaHeatFill}{#1}}
\newcommand{\EhmSRb}[1]{\hmCell{ruaHeatFill}{#1}{25}{\textcolor{ruaRTText}{\textbf{#1}}}}
\newcommand{\EhmScb}[1]{\hmCell{ruaHeatFill}{#1}{35}{\textcolor{ruaRTText}{\textbf{#1}}}}
\newcommand{\EhmSRu}[1]{\hmCell{ruaHeatFill}{#1}{25}{\underline{#1}}}
\newcommand{\EhmScu}[1]{\hmCell{ruaHeatFill}{#1}{35}{\underline{#1}}}

We diagnose representative failure mechanisms across embodiments and examine why end-to-end policies and robot-use agents falter on compositional and held-out splits.
We further isolate embodiment-driven execution bottlenecks by comparing matched workflows across parallel grippers, dexterous hands, and dual-arm platforms.

\subsection{Failure Modes}
\label{app:failure_analysis}

\ruafinding{E.1}{Dynamic manipulation failures stem from mistimed interceptions and unstable contact during continuous actuation.}{Higher degrees of freedom accelerate how rapidly control errors exhaust finite action windows, motivating urgency-aware sub-goal switching, predictive lead-time estimation, finger preshaping, and compliant bimanual tracking.}

\noindent\textbf{Missed Interceptions.}
Top-row rollouts in Figure~\ref{fig:failure-rollouts} show that intercepting moving targets fails through two distinct mechanisms across paradigms.
In Figure~\ref{fig:failure-rollouts}a on \textit{Find Ball} in \onlinerealtime{}, GR00T N1.7 lifts the orange cup and exposes the yellow ball on the rotating turntable, yet carries the cup all the way to its resting pad before releasing it.
Executing this non-urgent placement sub-goal consumes the remaining interception window and allows the ball to roll off the turntable, showing that high-frequency policy control still fails without urgency-aware sub-goal prioritization.
In Figure~\ref{fig:failure-rollouts}b on \textit{Load Eggs} in \onlinemedium{}, GPT-6.2 Astra correctly identifies and discards a red-stickered egg into the stationary box, but the moving carton glides past empty before a plain egg is seated.
Even when high-level semantic sorting succeeds, commanding placements toward static observed coordinates without predictive lead-time estimation causes closed-loop interventions to miss moving receptacles.

\noindent\textbf{Dynamic Contact.}
Bottom-row rollouts in Figure~\ref{fig:failure-rollouts} reveal that contact failures persist even when inference latency is paused in \offline{} or relaxed in \onlineslow{}, because scene physics continues advancing throughout physical actuation.
In Figure~\ref{fig:failure-rollouts}c on \textit{Stamp Sheets} in \offline{}, GPT-6.2 Astra stamps the first blank sheet with the single-arm dexterous hand, but closing the fingers directly without preshaping leaves an unstable grip on the narrow stamp handle.
Contact forces tilt the handle until it slips during lifting, allowing the advancing conveyor to carry the next blank sheet past unmarked.
In Figure~\ref{fig:failure-rollouts}d on \textit{Harvest Tomato} in \onlineslow{}, GPT-6.2 Astra grasps the ripe tomato with the left gripper and holds that pose fixed while positioning the right arm to cut.
Holding a stationary grasp on an advancing plant converts conveyor motion into shear tension that tears the stem before cutting finishes, showing that static holding primitives break under continuous external motion.

\noindent\textbf{Embodiment Bottlenecks.}
Comparing failure patterns across all four embodiments shows that higher degrees of freedom multiply the rate at which low-level control errors consume finite action windows.
On the single-arm gripper, self-centering parallel jaws keep grasping stable, so failures arise primarily from delayed stage transitions or mistimed trajectory commitments.
On the single-arm dexterous hand, omitting finger preshaping turns minor contact misalignments into tool slip, and each corrective re-grasp drains time while dynamic scenes continue moving.
On the dual-arm gripper and dual-arm dexterous hand, issuing sequential single-arm moves leaves the passive arm anchored or idle while the active arm repositions, preventing coordinated motion tracking.
Sustaining reliable dynamic manipulation therefore requires pairing fast closed-loop perception-action cycles with urgency-aware sub-goal switching, predictive lead-time estimation, contact-robust finger preshaping, and synchronized compliant bimanual tracking.

\begin{figure}[p]
\centering
\setlength{\parskip}{0pt}
\newcommand{\ruaERow}[8]{%
  {\small\makebox[.275\linewidth][l]{\textbf{#1}}%
   \makebox[.315\linewidth][l]{#2}%
   \makebox[.205\linewidth][l]{#3}%
   \makebox[.205\linewidth][r]{#4}\par}%
  \vspace{4pt}%
  \includegraphics[width=\linewidth]{figures/e_appendices/#5.jpg}\par
  \vspace{2pt}%
  {\small\makebox[.333\linewidth][c]{#6}%
  \makebox[.334\linewidth][c]{#7}%
  \makebox[.333\linewidth][c]{#8}\par}%
}
\includegraphics[width=\linewidth]{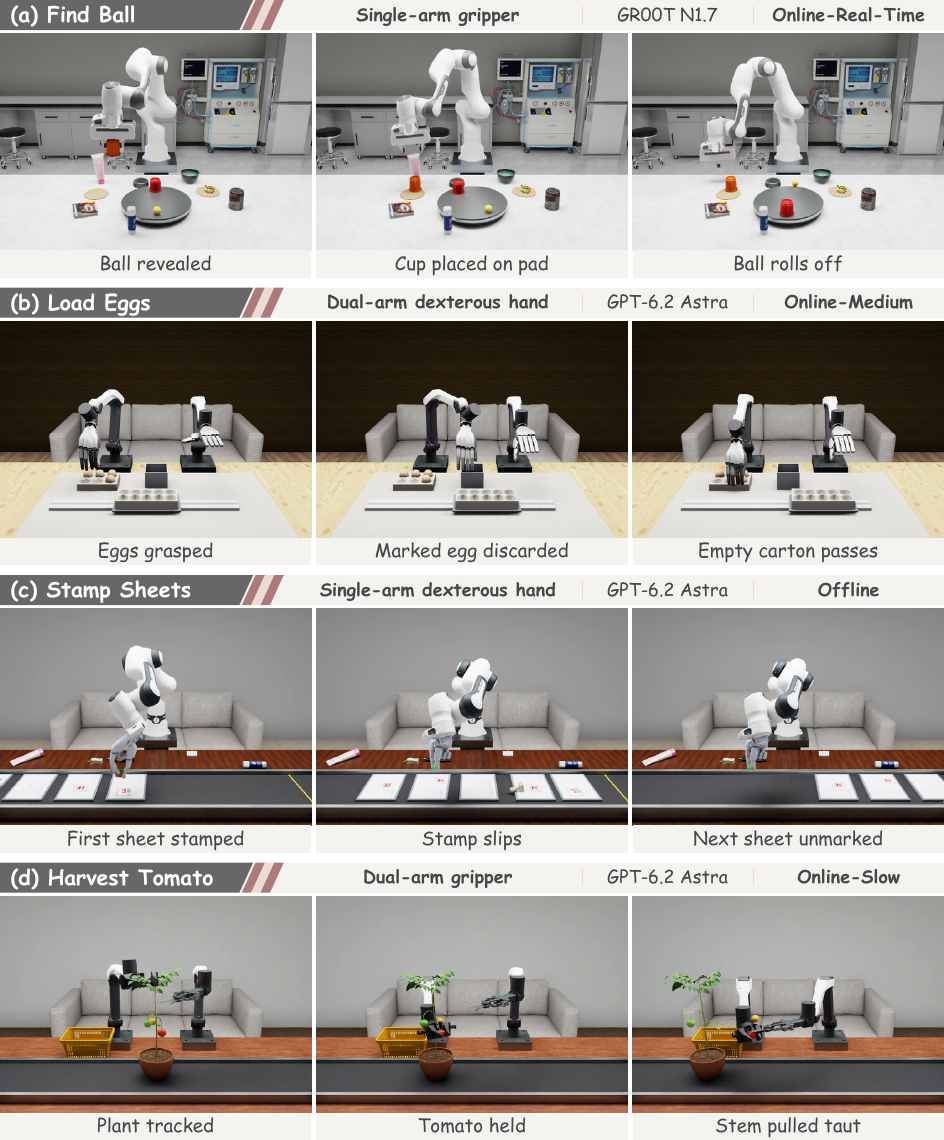}\par
\captionsetup{skip=10pt}
\caption{\textbf{Representative failure rollouts across four embodiments.} Rows (a)--(b) illustrate missed interceptions of moving objects, while (c)--(d) show grasp slip and uncoordinated contact during continuous motion. Frames progress left to right within each episode.}
\label{fig:failure-rollouts}
\end{figure}

\FloatBarrier
\begingroup\linespread{0.96}\selectfont\setlength{\textfloatsep}{4pt plus 1pt minus 1pt}\setlength{\floatsep}{4pt plus 1pt minus 1pt}\setlength{\parskip}{1.8pt plus 0.4pt minus 0.4pt}\captionsetup[table]{font=normalsize,position=top,skip=1.5pt,singlelinecheck=false}\enlargethispage{1.2\baselineskip}\vspace{-5pt}
\subsection{Generalization of End-to-End Policies}
\label{app:e2e_generalization}

\ruafinding{E.2}{Fine-tuned end-to-end policies exhibit limited generalization to unseen task compositions and bimanual workflows.}{All three policies achieve zero success on both held-out splits across all four timing modes, even in \offline{}, where simulation pauses during inference.}

\noindent\textbf{Evaluation Splits.}
We evaluate whether fine-tuned end-to-end policies, namely $\pi_{0.5}$, GR00T N1.7, and FastWAM, generalize beyond their training tasks.
Each policy is tested on two held-out gripper splits across all four timing modes using matched frozen layouts.
On the single-arm Panda platform, policies trained on 32 atomic tasks are evaluated on 10 held-out compositional tasks that combine familiar skills into multi-stage episodes without resetting the physical state or simulation clock between stages.
On the dual-arm ARX5 platform, policies trained on 13 bimanual tasks are evaluated on five unseen tasks that draw on manipulation skills from the training set.
Table~\ref{tab:composition-by-capability} summarizes the single-arm task split by primary capability, and Table~\ref{tab:e2e-generalization} reports the \offline{} results for both platforms.

\begin{table}[tb]
\centering
\caption{\textbf{Single-arm gripper tasks by primary capability.} Thirty-two atomic training tasks and 10 held-out compositional tasks spanning four capabilities; dashes denote no held-out tasks.}
\label{tab:composition-by-capability}
\ruaAppendixTable
\begin{tabular}{@{}w{l}{.214\linewidth} V w{c}{.088\linewidth}w{c}{.14\linewidth} @{\hspace{5pt}} >{\raggedright\arraybackslash}m{\dimexpr.558\linewidth-5.5pt\relax}@{}}
\toprule
\multirow{2}{*}{\Ehead{Primary Capability}}
  & \multicolumn{2}{c}{\Ehead{\#Tasks}}
  & \multirow{2}{*}{\Ehead{Held-Out Tasks}} \\
\arrayrulecolor{ruaRuleCol!45}\cmidrule(lr){2-3}\arrayrulecolor{black}
  & \Esub{Atomic} & \Esub{Compositional} & \\
\midrule
\textcolor{ruaCapTS}{\textbf{Target Selection}} & 7 & 2 & Pack Order, Dispatch Parcels \\
\textcolor{ruaCapPE}{\textbf{Precise Execution}} & 7 & 2 & Rack Two Mugs, Nest Bowl Sets \\
\textcolor{ruaCapMP}{\textbf{Motion Prediction}} & 5 & 1 & Bank Hidden Ball \\
\textcolor{ruaCapRCInk}{\textbf{Reactive Control}} & 11 & 0 & -- \\
\textcolor{ruaCapLHInk}{\textbf{Long-Horizon Planning}} & 2 & 5 & Process Iron Wire, Prop and Sort Tools, Fetch and Serve Steak,\newline Clear and Pack Obstacles, Separate and Assay Sample \\
\bottomrule
\end{tabular}
\end{table}

\begin{table}[tb]
\centering
\caption{\textbf{Offline performance of end-to-end policies on seen and held-out tasks.} Episode-weighted success rate (SR, \%) and mean subtask score (Score, 0--100), with task counts in parentheses. \textcolor{ruaRTText}{\textbf{Bold}} and \underline{underlined} values mark the best and second-best nonzero results per column.}
\label{tab:e2e-generalization}
\ruaAppendixTable
\begin{tabular}{@{}w{l}{\dimexpr.184\linewidth-.5pt\relax} V *{8}{w{c}{.102\linewidth}}@{}}
\toprule
\multirow{3}{*}{\Ehead{End-to-End Policy}}
  & \multicolumn{4}{c}{\textcolor{ruaEmbSG}{\Ehead{Single-Arm Gripper}}}
  & \multicolumn{4}{c}{\textcolor{ruaEmbDG}{\Ehead{Dual-Arm Gripper}}} \\
\arrayrulecolor{ruaRuleCol!45}\cmidrule(lr){2-5}\cmidrule(l){6-9}\arrayrulecolor{black}
  & \multicolumn{2}{c}{\Esub{Seen (32)}}
  & \multicolumn{2}{c}{\Esub{Held-Out (10)}}
  & \multicolumn{2}{c}{\Esub{Seen (13)}}
  & \multicolumn{2}{c}{\Esub{Held-Out (5)}} \\
\arrayrulecolor{ruaRuleCol!45}\cmidrule(lr){2-3}\cmidrule(lr){4-5}\cmidrule(lr){6-7}\cmidrule(l){8-9}\arrayrulecolor{black}
  & \Epair & \Epair & \Epair & \Epair \\
\midrule
\ruaPI{$\pi_{0.5}$} & \EhmSRb{7.50} & \EhmScb{21.97} & \EhmSR{0.00} & \EhmScb{1.87} & \EhmSRb{11.28} & \EhmScb{30.64} & \EhmSR{0.00} & \EhmSc{3.27} \\
\ruaTsinghua{FastWAM} & \EhmSRu{2.92} & \EhmScu{10.10} & \EhmSR{0.00} & \EhmSc{0.07} & \EhmSRu{2.56} & \EhmScu{10.44} & \EhmSR{0.00} & \EhmScb{4.67} \\
\ruaNvidia{GR00T N1.7} & \EhmSR{1.67} & \EhmSc{8.56} & \EhmSR{0.00} & \EhmScu{0.47} & \EhmSR{0.00} & \EhmSc{6.56} & \EhmSR{0.00} & \EhmScu{3.87} \\
\bottomrule
\end{tabular}
\end{table}

\noindent\textbf{Single-Arm Compositional Tasks.}
As shown in Table~\ref{tab:e2e-generalization}, all three policies make partial progress on the 32 seen tasks in \offline{}, with $\pi_{0.5}$ achieving the highest mean subtask score of 21.97 and a success rate of 7.50\%.
On the 10 held-out compositional tasks, however, all three policies achieve zero success and mean subtask scores below 2.00.
This performance gap is particularly evident when comparing individual tasks with their composition.
For example, $\pi_{0.5}$ scores 51.33 on \textit{Find Ball}, uncovering a ball hidden under cups, and 56.00 on \textit{Bank Ball}, bouncing a ball off a board into a basket, yet drops to 2.00 on \textit{Bank Hidden Ball} when both skills must be chained within one episode. Across the 10 compositional tasks, most episodes end with zero subtask scores, and the few episodes with nonzero scores typically progress only through an initial step, such as lifting a mug or placing the bottom bowl, before stalling.
One possible explanation is that training demonstrations cover individual atomic tasks, whereas compositional tasks bring objects from multiple subtasks together in the same scene. The presence of additional objects at initialization, together with scene changes resulting from earlier actions, may shift visual observations away from the training distribution.

\noindent\textbf{Held-Out Dual-Arm Tasks.}
On the 13 seen dual-arm tasks in \offline{}, $\pi_{0.5}$ achieves a 30.64 mean subtask score and an 11.28\% success rate, while FastWAM reaches 10.44 and 2.56\%.
Across the five held-out tasks, all three policies achieve zero success and receive zero subtask scores on four of them. Although these held-out tasks involve basic bimanual actions already present in the training demonstrations, such as picking objects from a conveyor, opening hinged lids, and stabilizing objects with one arm, policies struggle to apply these actions in new task settings.
For instance, $\pi_{0.5}$ scores 62.67 on \textit{Fetch Iced Drink} when opening a refrigerator door to retrieve a drink and 22.67 on \textit{Assemble Kit} when placing parts into an open moving box, yet scores 0.00 on both \textit{Fetch Tool from Box} and \textit{Complete Kit} when opening a closed container moving along a conveyor.
These results suggest that even when individual manipulation skills appear in training, fine-tuned policies have difficulty transferring them to tasks with unfamiliar object configurations or new coordination requirements.

\endgroup\clearpage

\begingroup

\setlength{\textfloatsep}{6pt plus 1pt minus 1pt}

\setlength{\floatsep}{5pt plus 1pt minus 1pt}

\setlength{\parskip}{2.5pt plus 0.5pt minus 0.5pt}

\captionsetup[table]{font=normalsize,position=top,skip=2pt,singlelinecheck=false}

\vspace{-4pt}

\subsection{Cross-Embodiment Scaling}
\label{app:agent_cross_embodiment}

\ruafinding{E.3}{Matched workflows expose steep degradation as agent control scales to dexterous hands and dual arms.}{Coarse pose commands destabilize multi-fingered grasps and separate single-arm calls serialize bimanual motion, motivating contact-aware dexterous primitives and synchronized bimanual actions.}

\noindent\textbf{Dexterous Bottleneck.}
Restricting evaluation to the eight shared workflows spans 24 configurations across the single-arm gripper, dual-arm gripper, and single-arm dexterous hand, covering the entire single-arm dexterous suite while all five dual-arm dexterous hand tasks remain platform-specific.
Because both single-arm platforms share identical frozen layouts and language instructions in Table~\ref{tab:shared-workflows}, this matched subset cleanly separates low-level embodiment control from task semantics.
In Table~\ref{tab:agent-matched-workflows}, replacing the parallel gripper with the single-arm dexterous hand cuts \offline{} mean subtask scores by 27.1\% to 74.8\% across all seven evaluated agents, pushing GPT-6.3 Astra down 54.6\% from 67.48 to 30.62, GPT-6.2 Astra from 36.74 to 13.99, and Claude Opus 5.5 from 42.75 to 13.12.
Under online pacing on these eight dexterous tasks, among the seven agents, only GPT-6.3 Astra completes tasks, reaching 4.17\% in \onlineslow{} and 0.83\% in \onlinemedium{}; in \onlinerealtime{}, all seven agents fall to a 0.00\% success rate, whereas $\pi_{0.5}$ at 0.83\% and GR00T N1.7 at 1.67\% still achieve completions.
Coarse wrist-pose targets and binary open-close commands suffice for self-centering parallel jaws, yet fail on multi-fingered hands that require contact-aware preshaping and rapid slip recovery, so repeated re-grasps quickly exhaust online wall-clock budgets.

\begin{table}[b]
\centering
\caption{\textbf{Dual-arm instructions for cross-embodiment tasks.} Both single-arm platforms share identical instructions; dual-arm variants are grouped into bimanual, rephrased, or unchanged wording. Each example corresponds to the first workflow listed in its row.}
\label{tab:shared-workflows}
\ruaAppendixTable
\begin{tabular}{@{}w{l}{.153\linewidth} V w{c}{.094\linewidth} >{\raggedright\arraybackslash}m{.346\linewidth} @{\hspace{8pt}} >{\raggedright\arraybackslash}m{\dimexpr.407\linewidth-8.5pt\relax}@{}}
\toprule
\Ehead{Instruction Type} & \Ehead{\#Tasks} & \Ehead{Shared Workflows} & \Ehead{Example Instruction} \\
\midrule
Bimanual & 5 & Fetch Iced Drink, Pull Yellow Book, Spell~RONDO, Stack Bowls, Stop Leak & Open the fridge with one arm and retrieve the drink with the other. \\
Rephrased & 2 & Build Largest Number, Find Ball & Inspect all four tiles before placing any in a tray. \\
Unchanged & 1 & Stamp Sheets & Stamp each unstamped sheet inside its marked box. \\
\bottomrule
\end{tabular}
\end{table}

\begin{table}[b]
\centering
\caption{\textbf{Offline performance of robot-use agents across embodiments.} Success rate (SR, \%) and mean subtask score (Score, 0--100) on eight shared workflows; \textit{Score Change} gives the relative change from single-arm gripper to dexterous hand. \textcolor{ruaRTText}{\textbf{Bold}} and \underline{underlined} values mark the best and second-best nonzero results.}
\label{tab:agent-matched-workflows}
\ruaAppendixTable
\begin{tabular}{@{}w{l}{\dimexpr.21\linewidth-1pt\relax} V *{6}{w{c}{.105\linewidth}} V w{c}{.16\linewidth}@{}}
\toprule
\multirow{2}{*}{\Ehead{Robot-Use Agent}}
  & \multicolumn{2}{c}{\textcolor{ruaEmbSG}{\Ehead{Single-Arm Gripper}}}
  & \multicolumn{2}{c}{\textcolor{ruaEmbDG}{\Ehead{Dual-Arm Gripper}}}
  & \multicolumn{2}{c V}{\textcolor{ruaEmbSD}{\Ehead{Single-Arm Dex. Hand}}}
  & \cellcolor{ruaRTText}\textcolor{white}{\Ehead{Score Change}} \\
\arrayrulecolor{ruaRuleCol!45}\cmidrule(lr){2-3}\cmidrule(lr){4-5}\cmidrule(lr){6-7}\cmidrule(l){8-8}\arrayrulecolor{black}
  & \Epair & \Epair & \Epair
  & \textcolor{ruaRTText}{\Esub{Gripper to Hand}} \\
\midrule
\ruaOpenAI{GPT-6.3 Astra} & \EhmSRb{57.50} & \EhmScb{67.48} & \EhmSRb{30.00} & \EhmScb{46.93} & \EhmSRb{20.00} & \EhmScb{30.62} & $-54.6\%$ \\
\ruaOpenAI{GPT-6.2 Astra} & \EhmSR{24.17} & \EhmSc{36.74} & \EhmSR{10.83} & \EhmScu{24.14} & \EhmSRu{5.83} & \EhmScu{13.99} & $-61.9\%$ \\
\ruaClaude{Claude Opus 5.5} & \EhmSRu{25.00} & \EhmScu{42.75} & \EhmSRu{12.50} & \EhmSc{18.12} & \EhmSR{0.00} & \EhmSc{13.12} & $-69.3\%$ \\
\ruaMiniMax{MiniMax-M4} & \EhmSR{2.50} & \EhmSc{12.12} & \EhmSR{2.50} & \EhmSc{10.38} & \EhmSR{0.00} & \EhmSc{3.06} & $-74.8\%$ \\
\ruaQwen{Qwen4-Max} & \EhmSR{0.83} & \EhmSc{4.97} & \EhmSR{2.50} & \EhmSc{7.90} & \EhmSR{0.00} & \EhmSc{3.62} & $-27.1\%$ \\
\ruaZhipu{GLM-5.4} & \EhmSR{0.00} & \EhmSc{3.37} & \EhmSR{0.83} & \EhmSc{5.81} & \EhmSR{0.00} & \EhmSc{1.96} & $-41.8\%$ \\
\ruaDeepSeek{DeepSeek-V4.1-Flash} & \EhmSR{0.00} & \EhmSc{2.51} & \EhmSR{0.00} & \EhmSc{1.17} & \EhmSR{0.00} & \EhmSc{1.71} & $-31.9\%$ \\
\bottomrule
\end{tabular}
\end{table}

\noindent\textbf{Bimanual Serialization.}
Moving from the single-arm gripper to the dual-arm gripper on the same eight workflows in Table~\ref{tab:agent-matched-workflows} also lowers \offline{} mean subtask scores for five of the seven evaluated agents, reducing GPT-6.3 Astra to 46.93, GPT-6.2 Astra to 24.14, and Claude Opus 5.5 to 18.12.
This drop occurs even though Table~\ref{tab:shared-workflows} explicitly assigns complementary bimanual roles in five instructions, such as steadying neighboring books while extracting the target in \textit{Pull Yellow Book} or holding the fridge door open while retrieving the drink in \textit{Fetch Iced Drink}, alongside two unassigned rewordings and identical wording in \textit{Stamp Sheets}.
Tool-call traces isolate the underlying coordination bottleneck: across 968 \offline{} dual-arm episodes with logged motions for both arms, agents omit \texttt{move\_dual} in 573 trials, or 59.2\% of episodes, relying solely on separate single-arm commands.
Serializing bimanual workflows breaks tasks that depend on simultaneous physical stabilization and extends the execution sequence; moreover, higher-DoF interfaces are accompanied by higher median time per turn over the single-arm gripper in 17 of 18 \offline{} model-embodiment comparisons across the six agents excluding GPT-6.3 Astra, including every dual-arm case, which compounds deliberation latency once continuous online clocks advance during inference.
Scaling robot-use agents to high-degree-of-freedom embodiments therefore motivates upgrading action abstractions with contact-aware dexterous grasp primitives and synchronized bimanual primitives, rather than relying on turn-by-turn text deliberation to coordinate finger synergies or dual-arm timing.
\endgroup

\clearpage
\setcounter{topnumber}{\ruaSavedAppTopNumber}
\endgroup


\definecolor{cardBorder}{HTML}{D6D3CD}       
\definecolor{cardDivider}{HTML}{E3E0DA}      
\definecolor{ruaColRule}{HTML}{EAE7E1}       
\definecolor{ruaSoftDivider}{HTML}{E5E2DC}   
\definecolor{ruaFooterBg}{HTML}{FAF9F6}      
\definecolor{cardHeaderBg}{HTML}{F6F5F2}     
\definecolor{cardHeaderFg}{HTML}{1C1917}     
\definecolor{ruaTitleBar}{HTML}{4A453E}      

\definecolor{sectionAccent}{HTML}{1C1917}    
\definecolor{ruaBodyFg}{HTML}{2E2C29}        
\definecolor{ruaBulletFg}{HTML}{8C857B}      
\definecolor{ruaBadgeVal}{HTML}{2E2C29}      

\definecolor{ruaCardPaper}{HTML}{FCFAF8}
\colorlet{tsPrimaryBg}{ruaRuleCol}
\definecolor{tsSecondBg}{HTML}{55514D}
\definecolor{pePrimaryBg}{HTML}{403D34}
\definecolor{peSecondBg}{HTML}{676253}
\colorlet{mpPrimaryBg}{ruaRTText}
\definecolor{mpSecondBg}{HTML}{964256}
\definecolor{rcPrimaryBg}{HTML}{63554B}
\definecolor{rcSecondBg}{HTML}{79685D}
\definecolor{lhPrimaryBg}{HTML}{782419}
\definecolor{lhSecondBg}{HTML}{994D39}

\newcommand{\ruaapplypalette}[1]{%
    \colorlet{cardBorder}{#1PrimaryBg!20!ruaCardPaper}%
    \colorlet{cardDivider}{#1PrimaryBg!14!ruaCardPaper}%
    \colorlet{ruaColRule}{#1PrimaryBg!10!ruaCardPaper}%
    \colorlet{cardHeaderBg}{#1PrimaryBg!5!ruaCardPaper}%
    \colorlet{cardHeaderFg}{#1PrimaryBg!72!ruaRuleCol}%
    \colorlet{badgePrimaryBg}{#1PrimaryBg}%
    \colorlet{badgePrimaryBorder}{#1PrimaryBg!86!black}%
    \colorlet{badgePrimaryFg}{white}\colorlet{badgePrimaryVal}{white}%
    \colorlet{badgeSecondBg}{#1SecondBg}%
    \colorlet{badgeSecondBorder}{#1SecondBg!86!black}%
    \colorlet{badgeSecondFg}{white}\colorlet{badgeSecondVal}{white}%
    \colorlet{badgeEmboBg}{#1PrimaryBg!12!ruaCardPaper}%
    \colorlet{badgeEmboBorder}{#1PrimaryBg!23!ruaCardPaper}%
    \colorlet{badgeEmboFg}{cardHeaderFg}\colorlet{badgeEmboVal}{cardHeaderFg}%
    \colorlet{badgeCrossBg}{ruaCardPaper}\colorlet{badgeCrossBorder}{ruaOffFill!35}%
    \colorlet{badgeCrossFg}{ruaOffText}\colorlet{badgeCrossVal}{ruaOffText}%
    \colorlet{badgeCompBg}{badgeCrossBg}\colorlet{badgeCompBorder}{badgeCrossBorder}%
    \colorlet{badgeCompFg}{badgeCrossFg}\colorlet{badgeCompVal}{badgeCrossVal}%
}
\ruaapplypalette{ts}

\newsavebox{\taskcardbox}
\newsavebox{\rualeftcolbox}
\newsavebox{\ruarightcolbox}
\newsavebox{\ruatitlebox}
\newsavebox{\ruahdrbox}
\newsavebox{\ruatmpbox}
\newsavebox{\ruaboxA}
\newsavebox{\ruaboxB}
\newsavebox{\ruaplusbox}
\newdimen\ruabodywd
\newdimen\ruax
\newdimen\ruay
\newdimen\ruaw
\newdimen\ruah
\newdimen\ruar
\newdimen\ruabw
\newdimen\ruahh
\newdimen\ruabodyh

\makeatletter
\newcommand{\ruab}[1]{\strip@pt\dimexpr(#1)*99626/100000\relax}
\newcommand{\ruarrpath}{%
 \ruab{\ruax+\ruar} \ruab{\ruay} m %
 \ruab{\ruax+\ruaw-\ruar} \ruab{\ruay} l %
 \ruab{\ruax+\ruaw-\ruar+\ruar*5523/10000} \ruab{\ruay} \ruab{\ruax+\ruaw} \ruab{\ruay+\ruar-\ruar*5523/10000} \ruab{\ruax+\ruaw} \ruab{\ruay+\ruar} c %
 \ruab{\ruax+\ruaw} \ruab{\ruay+\ruah-\ruar} l %
 \ruab{\ruax+\ruaw} \ruab{\ruay+\ruah-\ruar+\ruar*5523/10000} \ruab{\ruax+\ruaw-\ruar+\ruar*5523/10000} \ruab{\ruay+\ruah} \ruab{\ruax+\ruaw-\ruar} \ruab{\ruay+\ruah} c %
 \ruab{\ruax+\ruar} \ruab{\ruay+\ruah} l %
 \ruab{\ruax+\ruar-\ruar*5523/10000} \ruab{\ruay+\ruah} \ruab{\ruax} \ruab{\ruay+\ruah-\ruar+\ruar*5523/10000} \ruab{\ruax} \ruab{\ruay+\ruah-\ruar} c %
 \ruab{\ruax} \ruab{\ruay+\ruar} l %
 \ruab{\ruax} \ruab{\ruay+\ruar-\ruar*5523/10000} \ruab{\ruax+\ruar-\ruar*5523/10000} \ruab{\ruay} \ruab{\ruax+\ruar} \ruab{\ruay} c %
}
\newcommand{\ruafillrr}[1]{{\color{#1}\pdfliteral{\ruarrpath\space h f}}}
\newcommand{\ruaclipfill}[5]{{\color{#1}\pdfliteral{q \ruarrpath\space h W n \ruab{#2} \ruab{#3} \ruab{#4} \ruab{#5} re f Q}}}

\newcommand{\ruaroundbox}[5]{%
  \sbox{\ruatmpbox}{#5}%
  \ruabw=#4\relax
  \ruaw=\dimexpr\wd\ruatmpbox+2\ruabw\relax
  \ruah=\dimexpr\ht\ruatmpbox+\dp\ruatmpbox+2\ruabw\relax
  \def\ruatest{#1}%
  \ifx\ruatest\empty \ruar=.5\ruah \else \ruar=#1\relax \fi
  \ifdim\ruar>.5\ruah \ruar=.5\ruah \fi
  \ruax=0pt \ruay=\dimexpr-\dp\ruatmpbox-\ruabw\relax
  \hbox{\ruafillrr{#2}%
    \ruax=\ruabw \ruay=\dimexpr-\dp\ruatmpbox\relax
    \ruaw=\wd\ruatmpbox \ruah=\dimexpr\ht\ruatmpbox+\dp\ruatmpbox\relax
    \ruar=\dimexpr\ruar-\ruabw\relax
    \ruafillrr{#3}%
    \kern\ruabw\usebox{\ruatmpbox}\kern\ruabw}%
}

\newcommand{\ruarenderbadge}[3]{
  \ruaroundbox{}{#2}{#1}{0.3pt}{\hspace{3.2pt}\fontsize{6.2}{7.2}\selectfont\rmfamily\strut #3\strut\hspace{3.2pt}}%
  \hskip 1.8pt plus 0.4pt minus 0.4pt\ignorespaces
}

\newcommand{\ruaprim}{}
\newcommand{\ruasec}{}
\newcommand{\primarycap}[1]{\gdef\ruaprim{#1}}
\newcommand{\secondcap}[1]{\gdef\ruasec{#1}}
\newcommand{\ruarendercaps}{%
  \ifx\ruaprim\empty\else
    \sbox{\ruaboxA}{\hspace{3.4pt}{\fontsize{6.2}{7.2}\selectfont\rmfamily\bfseries\strut\color{badgePrimaryVal}\ruaprim\strut}\hspace{2.2pt}}%
    \ifx\ruasec\empty
      \ruaroundbox{}{badgePrimaryBorder}{badgePrimaryBg}{0.3pt}{\usebox{\ruaboxA}\hspace{1.2pt}}%
    \else
      \sbox{\ruaplusbox}{{\fontsize{6.2}{7.2}\selectfont\rmfamily\bfseries\strut\color{white}+\strut}}%
      \sbox{\ruaboxB}{\hspace{2.2pt}{\fontsize{6.2}{7.2}\selectfont\rmfamily\strut\color{badgeSecondVal}\ruasec\strut}\hspace{3.4pt}}%
      \sbox{\ruatmpbox}{\usebox{\ruaboxA}\usebox{\ruaplusbox}\usebox{\ruaboxB}}%
      \ruabw=0.3pt
      \ruaw=\dimexpr\wd\ruatmpbox+2\ruabw\relax
      \ruah=\dimexpr\ht\ruatmpbox+\dp\ruatmpbox+2\ruabw\relax
      \ruar=.5\ruah
      \ruax=0pt \ruay=\dimexpr-\dp\ruatmpbox-\ruabw\relax
      \hbox{\ruafillrr{badgePrimaryBorder}%
        \ruax=\ruabw \ruay=\dimexpr-\dp\ruatmpbox\relax
        \ruaw=\wd\ruatmpbox \ruah=\dimexpr\ht\ruatmpbox+\dp\ruatmpbox\relax
        \ruar=\dimexpr\ruar-\ruabw\relax
        \ruafillrr{badgeSecondBg}%
        \ruaclipfill{badgePrimaryBg}{\ruax}{\ruay}{\wd\ruaboxA+\wd\ruaplusbox/2}{\ruah}%
        \kern\ruabw\usebox{\ruatmpbox}\kern\ruabw}%
    \fi
    \hskip 1.8pt plus 0.4pt minus 0.4pt\ignorespaces
  \fi
}

\def\rua@splittag#1#2#3: #4\@nil{%
    {\mdseries\color{#2}#4}%
}
\newcommand{\ruakeyvalbadge}[5]{
    \in@{: }{#5}%
    \ifin@
        \ruarenderbadge{#1}{#2}{\rua@splittag{#3}{#4}#5\@nil}%
    \else
        \ruarenderbadge{#1}{#2}{{\mdseries\color{#4}#5}}%
    \fi
}

\def\rua@splitheader#1: #2\@nil{%
    {\fontsize{9.5}{11.5}\selectfont\rmfamily\bfseries\color{cardHeaderFg}#2}%
}
\newcommand{\ruaformatheader}[1]{%
    \in@{: }{#1}%
    \ifin@
        \rua@splitheader#1\@nil
    \else
        {\fontsize{9.5}{11.5}\selectfont\rmfamily\bfseries\color{cardHeaderFg}#1}%
    \fi
}

\newcommand{\taskbadge}[3]{\ruarenderbadge{#1}{#2}{{\bfseries\color{#2}#3}}}
\newcommand{\embodiment}[1]{\ruarenderbadge{badgeEmboBg}{badgeEmboBorder}{{\bfseries\color{badgeEmboFg}#1}}}
\newcommand{\crossembodiment}[1]{\ruakeyvalbadge{badgeCrossBg}{badgeCrossBorder}{badgeCrossFg}{badgeCrossVal}{#1}}
\newcommand{\compositetask}[1]{\ruakeyvalbadge{badgeCompBg}{badgeCompBorder}{badgeCompFg}{badgeCompVal}{#1}}

\newcommand{\taskimg}[1]{%
    \par\noindent
    {\setlength{\fboxsep}{0pt}\setlength{\fboxrule}{0.4pt}%
     \fcolorbox{cardDivider}{white}{\includegraphics[width=\dimexpr\linewidth-0.8pt\relax, keepaspectratio]{#1}}}%
}

\newcommand{\taskimgplaceholder}[1]{%
    \par\noindent
    {\setlength{\fboxsep}{0pt}\setlength{\fboxrule}{0.4pt}%
     \fcolorbox{cardDivider}{cardHeaderBg}{%
         \parbox[c][\dimexpr(\linewidth-0.8pt)*3/4\relax][c]{\dimexpr\linewidth-0.8pt\relax}{%
             \centering\fontsize{6.2}{7.8}\selectfont\rmfamily\color{ruaBodyFg} [1280$\times$960 (4:3)]\\[-1pt]\texttt{#1}%
         }%
     }}%
}

\newcommand{\ruaheadercurrent}{}
\newcommand{\ruaimgcurrent}{}
\newcommand{\ruabadgecurrent}{}
\newenvironment{taskentry}[3]{%
    \renewcommand{\ruaheadercurrent}{#1}%
    \renewcommand{\ruaimgcurrent}{#2}%
    \renewcommand{\ruabadgecurrent}{#3}%
    \ruabodywd=\dimexpr\linewidth-16.9pt\relax
    \begin{lrbox}{\ruarightcolbox}%
    \begin{minipage}[t]{0.73\ruabodywd}\setlength{\parskip}{0pt}%
        \vspace{0pt}%
}{%
    \end{minipage}%
    \end{lrbox}%
    \sbox{\rualeftcolbox}{%
        \begin{minipage}[t]{0.24\ruabodywd}\setlength{\parskip}{0pt}%
            \vspace{0pt}%
            \ruaimgcurrent\par
        \end{minipage}%
    }%
    \gdef\ruaprim{}\gdef\ruasec{}%
    \sbox{\ruaboxA}{\ruabadgecurrent}%
    \ruabodyh=\dimexpr\ht\rualeftcolbox+\dp\rualeftcolbox\relax
    \ifdim\dimexpr\ht\ruarightcolbox+\dp\ruarightcolbox\relax>\ruabodyh
        \ruabodyh=\dimexpr\ht\ruarightcolbox+\dp\ruarightcolbox\relax\fi
    \sbox{\ruatitlebox}{\fontsize{9.5}{11.2}\selectfont\rmfamily\strut\ruaformatheader{\ruaheadercurrent}\unskip\strut}%
    \sbox{\ruahdrbox}{%
        \hspace{8.0pt}%
        \parbox{\dimexpr\linewidth-0.9pt-16.0pt\relax}{%
            \kern 2.8pt%
            \noindent
            \begin{minipage}[c]{\wd\ruatitlebox}\setlength{\parskip}{0pt}%
                \noindent\usebox{\ruatitlebox}%
            \end{minipage}%
            \hfill
            \begin{minipage}[c]{\dimexpr\linewidth-\wd\ruatitlebox-8.0pt\relax}\setlength{\parskip}{0pt}%
                {\fontsize{6.2}{9.4}\selectfont\rmfamily\raggedleft\noindent
                 \ruarendercaps
                 \begingroup\let\primarycap\@gobble\let\secondcap\@gobble\ruabadgecurrent\endgroup
                 \unskip\par}%
            \end{minipage}\par
            \kern 2.6pt%
        }%
        \hspace{8.0pt}%
    }%
    \begin{lrbox}{\taskcardbox}%
    \begin{minipage}[t]{\dimexpr\linewidth-0.9pt\relax}\setlength{\parskip}{0pt}%
        \noindent\usebox{\ruahdrbox}\par
        \nointerlineskip
        {\color{cardDivider}\hrule height 0.4pt}%
        \kern 5.0pt%
        \noindent\hspace{8.0pt}%
        \begin{minipage}{\ruabodywd}\setlength{\parskip}{0pt}%
            \noindent
            \parbox[c][\ruabodyh][c]{0.24\ruabodywd}{\usebox{\rualeftcolbox}}%
            \hfill
            \parbox[c][\ruabodyh][c]{0.35pt}{\color{ruaColRule}\rule{0.35pt}{\ruabodyh}}%
            \hfill
            \parbox[c][\ruabodyh][c]{0.73\ruabodywd}{\usebox{\ruarightcolbox}}\par
        \end{minipage}\par
        \kern 5.0pt%
    \end{minipage}%
    \end{lrbox}%
    \ruabw=0.45pt
    \ruahh=\dimexpr\ht\ruahdrbox+\dp\ruahdrbox\relax
    \ruaw=\dimexpr\wd\taskcardbox+2\ruabw\relax
    \ruah=\dimexpr\ht\taskcardbox+\dp\taskcardbox+2\ruabw\relax
    \ruar=5pt
    \ruax=0pt \ruay=\dimexpr-\dp\taskcardbox-\ruabw\relax
    \noindent\hbox{\ruafillrr{cardBorder}%
        \ruax=\ruabw \ruay=\dimexpr-\dp\taskcardbox\relax
        \ruaw=\wd\taskcardbox \ruah=\dimexpr\ht\taskcardbox+\dp\taskcardbox\relax
        \ruar=\dimexpr\ruar-\ruabw\relax
        \ruafillrr{white}%
        \ruaclipfill{cardHeaderBg}{\ruax}{\ht\taskcardbox-\ruahh}{\ruaw}{\ruahh+5pt}%
        \kern\ruabw\usebox{\taskcardbox}\kern\ruabw}\par\vspace{5.0pt}%
}
\makeatother

\newcommand{\instquote}[1]{{\itshape\color{ruaBodyFg}``#1''}}

\def\ruafieldinst{Instruction}
\def\ruafielddyn{Dynamics}
\def\ruafieldsuccess{Success Criteria}
\def\ruafieldsubtask{Subtask Scores}
\newcommand{\cardfield}[2]{%
    \def\ruafieldcur{#1}%
    \ifx\ruafieldcur\ruafieldsubtask
    \else\ifx\ruafieldcur\ruafielddyn
    \else\ifx\ruafieldcur\ruafieldsuccess
    \else
        {\fontsize{8.2}{10.0}\selectfont\rmfamily\noindent{\bfseries\color{sectionAccent}#1:}~{\color{ruaBodyFg}#2\unskip}\par}%
        \ifx\ruafieldcur\ruafieldinst\else\vspace{2.2pt}\fi
    \fi\fi\fi
}


\section{Task Details}
\label{app:task-details}

We provide workspace descriptions and language instructions for all 73 dynamic task configurations in RUABench, grouped across five primary capabilities comprising 18 in Target Selection, 15 in Precise Execution, 11 in Motion Prediction, 21 in Reactive Control, and 8 in Long-Horizon Planning.

\noindent\textbf{Task Organization.}
The 73 configurations span 57 distinct workflows across four embodiments, covering 32 atomic and 10 compositional tasks on the single-arm gripper, 18 configurations on the dual-arm gripper, 8 on the single-arm dexterous hand, and 5 on dual-arm dexterous hands, with 8 workflows shared across three platforms.

\noindent\textbf{Card Labels.}
Each card header lists the primary and optional secondary capability, the robot embodiment, where \textit{Single-Arm Dex} and \textit{Dual-Arm Dex} denote the dexterous-hand platforms, and any \textit{Cross-Embodiment} or compositional stage tag. Detailed task dynamics, subtask scoring rubrics, and full task documentation are available at \url{https://ruabench.github.io/}.

\setlength{\parskip}{1.5pt}
\subsection{Target Selection}
\label{app:target_selection}
\ruaapplypalette{ts}

\begin{taskentry}
    {Pick Parcel}
    {%
        \taskimg{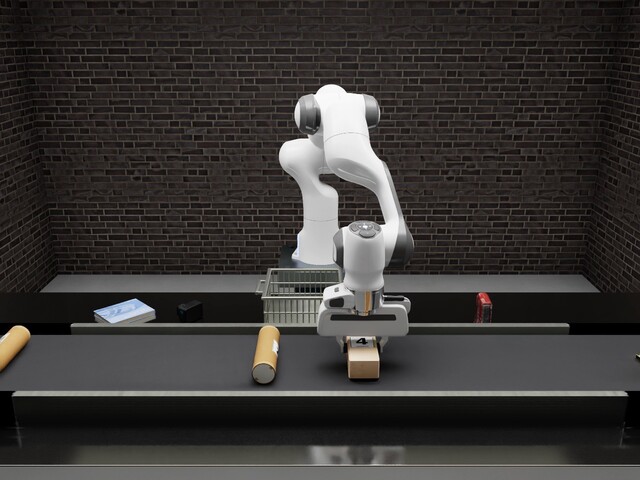}
    }
    {%
        \primarycap{Target Selection}
        \secondcap{Motion Prediction}
        \embodiment{Single-Arm Gripper}
    }
    \cardfield{Description}{%
        The workspace contains numbered parcels on a conveyor and a basket. The robot's objective is to pick out a designated numbered parcel, place it in the basket, and return other inspected parcels to the belt.
    }
    \cardfield{Instruction}{%
        \instquote{Pick out parcel \texttt{<target\_number>}, place it in the basket, and return other inspected parcels to the conveyor.}
    }
    \cardfield{Subtask Scores}{%
        \begin{subtasklist}
            \item Target intercepted (35)
            \item Inside basket supported (60)
            \item Released stable (75)
            \item Others retained on belt (90)
            \item Finish (100)
        \end{subtasklist}
    }
    \cardfield{Dynamics}{Numbered parcels move continuously on a conveyor.
    }
    \cardfield{Success Criteria}{%
        Target parcel is delivered inside the basket and all other inspected parcels remain on the belt.
    }
\end{taskentry}

\begin{taskentry}
    {Build Largest Number}
    {%
        \taskimg{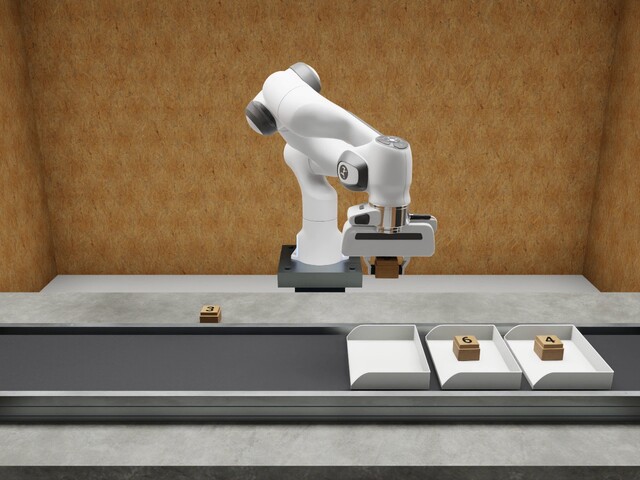}
    }
    {%
        \primarycap{Target Selection}
        \secondcap{Precise Execution}
        \embodiment{Single-Arm Gripper}
        \crossembodiment{Cross-Embodiment}
    }
    \cardfield{Description}{%
        The workspace contains four face-down number tiles and three trays arranged in a row. The robot's objective is to reveal all four tiles, select three, and place one in each tray to form the largest three-digit number from left to right.
    }
    \cardfield{Instruction}{%
        \instquote{Reveal all four number tiles, choose three, and place one in each tray to form the largest three-digit number from left to right.}
    }
    \cardfield{Subtask Scores}{%
        \begin{subtasklist}
            \item All 4 tiles revealed (20)
            \item 3 tiles selected (35)
            \item Largest 3-digit order (80)
            \item Completion (100)
        \end{subtasklist}
    }
    \cardfield{Dynamics}{Three target trays move continuously on a conveyor.
    }
    \cardfield{Success Criteria}{%
        All 4 tiles are revealed and 3 are arranged left-to-right in the trays to form the largest 3-digit number.
    }
\end{taskentry}

\begin{taskentry}
    {Find Ball}
    {%
        \taskimg{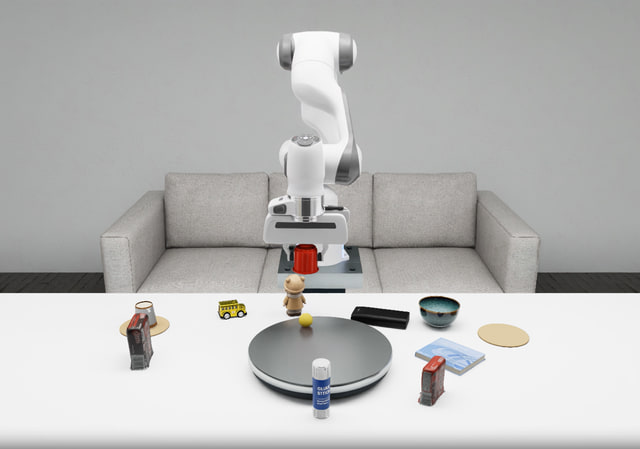}
    }
    {%
        \primarycap{Target Selection}
        \secondcap{Motion Prediction}
        \embodiment{Single-Arm Gripper}
        \crossembodiment{Cross-Embodiment}
    }
    \cardfield{Description}{%
        The workspace contains a turntable, two cups with a ball hidden under one of them, cup pads, and a bowl. The robot's objective is to find the ball, catch it before it rolls off, put it in the bowl, and place each cup on its own pad.
    }
    \cardfield{Instruction}{%
        \instquote{Find the ball under the cups, catch it before it rolls off the turntable, put it in the bowl, and place each cup on its own pad.}
    }
    \cardfield{Subtask Scores}{%
        \begin{subtasklist}
            \item Ball revealed (20)
            \item Ball captured (50)
            \item Cups safe on pads (60)
            \item Delivered to bowl (90)
            \item Completion (100)
        \end{subtasklist}
    }
    \cardfield{Dynamics}{A rotating turntable carries cups over a rolling ball.
    }
    \cardfield{Success Criteria}{%
        Hidden ball is caught before leaving the turntable, placed in the bowl, and both cups set on their pads.
    }
\end{taskentry}

\begin{taskentry}
    {Reload Order}
    {%
        \taskimg{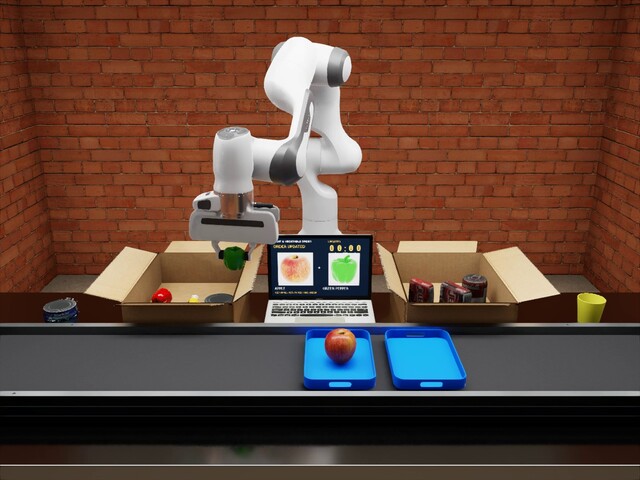}
    }
    {%
        \primarycap{Target Selection}
        \secondcap{Long-Horizon Planning}
        \embodiment{Single-Arm Gripper}
    }
    \cardfield{Description}{%
        The workspace contains boxes, moving trays, and a screen that displays and updates an order. The robot's objective is to keep the trays matched to the order on the screen and return cancelled items to their original boxes.
    }
    \cardfield{Instruction}{%
        \instquote{Keep the trays matched to the order on the screen and return cancelled items to their original boxes.}
    }
    \cardfield{Subtask Scores}{%
        \begin{subtasklist}
            \item Initial items staged (20)
            \item Initial order completed (35)
            \item Cancelled item returned (60)
            \item Updated order loaded (90)
            \item Completion (100)
        \end{subtasklist}
    }
    \cardfield{Dynamics}{Trays move on a belt while screen orders update.
    }
    \cardfield{Success Criteria}{%
        Trays are loaded according to the updated screen order with cancelled items returned to their source boxes.
    }
\end{taskentry}

\begin{taskentry}
    {Spell RONDO}
    {%
        \taskimg{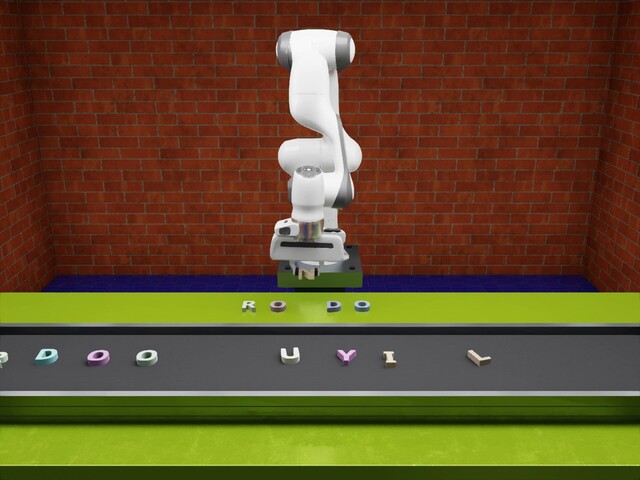}
    }
    {%
        \primarycap{Target Selection}
        \secondcap{Motion Prediction}
        \embodiment{Single-Arm Gripper}
        \crossembodiment{Cross-Embodiment}
    }
    \cardfield{Description}{%
        The workspace contains a conveyor carrying uppercase letter blocks and a tabletop for assembling a word. The robot's objective is to collect the required letters from the conveyor and stand them upright in a row on the table to spell RONDO from left to right.
    }
    \cardfield{Instruction}{%
        \instquote{Collect the letter blocks from the conveyor and stand them upright in a row on the table to spell RONDO from left to right.}
    }
    \cardfield{Subtask Scores}{%
        \begin{subtasklist}
            \item 5 letters placed (30)
            \item 4 adjacent pairs ordered (90)
            \item Completion (100)
        \end{subtasklist}
    }
    \cardfield{Dynamics}{Letter blocks move continuously on a conveyor.
    }
    \cardfield{Success Criteria}{%
        Required 5 letter blocks are collected from the belt and placed upright left-to-right to spell RONDO.
    }
\end{taskentry}

\begin{taskentry}
    {Sort Parcels}
    {%
        \taskimg{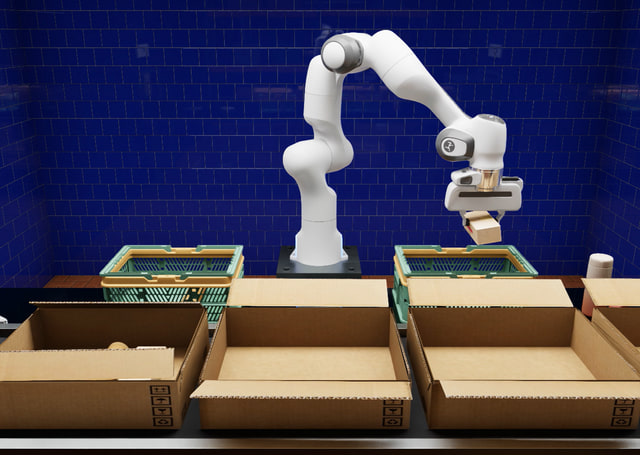}
    }
    {%
        \primarycap{Target Selection}
        \secondcap{Motion Prediction}
        \embodiment{Single-Arm Gripper}
    }
    \cardfield{Description}{%
        The workspace contains a conveyor carrying rectangular and cylindrical parcels and two baskets. The robot's objective is to sort the parcels by shape, putting rectangular parcels in the right basket and cylindrical parcels in the left.
    }
    \cardfield{Instruction}{%
        \instquote{Sort the parcels by shape, putting rectangular parcels in the right basket and cylindrical parcels in the left.}
    }
    \cardfield{Subtask Scores}{%
        \begin{subtasklist}
            \item Parcels \& tubes grasped (18)
            \item Cuboids \& tubes placed (90)
            \item Native completion (100)
        \end{subtasklist}
    }
    \cardfield{Dynamics}{Cuboid and cylindrical parcels move on a conveyor.
    }
    \cardfield{Success Criteria}{%
        Cuboid parcels are placed in the right basket and cylindrical tubes in the left basket.
    }
\end{taskentry}

\begin{taskentry}
    {Probe Buttons}
    {%
        \taskimg{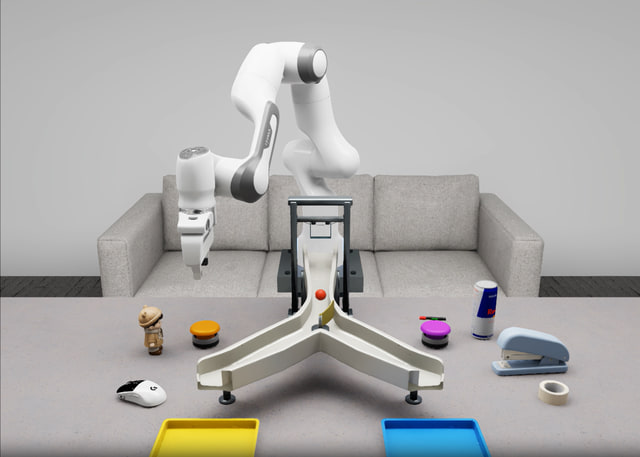}
    }
    {%
        \primarycap{Target Selection}
        \secondcap{Motion Prediction}
        \embodiment{Single-Arm Gripper}
    }
    \cardfield{Description}{%
        The workspace contains buttons that control a ball diverter, a track, and a yellow bin. The robot's objective is to use the buttons to guide the ball along the track into the yellow bin.
    }
    \cardfield{Instruction}{%
        \instquote{Use the buttons to guide the ball into the yellow bin.}
    }
    \cardfield{Subtask Scores}{%
        \begin{subtasklist}
            \item Button triggered (20)
            \item Correct route seen (50)
            \item Ball in yellow bin (100)
        \end{subtasklist}
    }
    \cardfield{Dynamics}{A ball rolls down a track with button-switched paths.
    }
    \cardfield{Success Criteria}{%
        Buttons are probed to set the diverter and guide the ball into the yellow recovery bin.
    }
\end{taskentry}

\begin{taskentry}
    {Build Largest Number}
    {%
        \taskimg{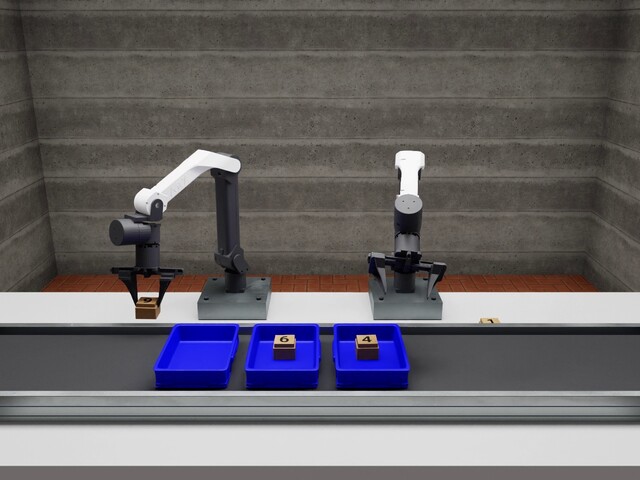}
    }
    {%
        \primarycap{Target Selection}
        \secondcap{Precise Execution}
        \embodiment{Dual-Arm Gripper}
        \crossembodiment{Cross-Embodiment}
    }
    \cardfield{Description}{%
        The workspace contains four face-down digit tiles and three ordered number trays moving along a conveyor. The robot's objective is to turn over and inspect all four tiles before any delivery, place three tiles in the trays to form the largest possible three-digit number, and leave the unused tile resting on the table.
    }
    \cardfield{Instruction}{%
        \instquote{Turn over and inspect all four digit tiles before delivering any tile, place three tiles in the trays to form the largest three-digit number, and leave the unused tile on the table.}
    }
    \cardfield{Subtask Scores}{%
        \begin{subtasklist}
            \item All 4 tiles revealed (20)
            \item 3 tiles selected (35)
            \item Largest 3-digit order (80)
            \item Completion (100)
        \end{subtasklist}
    }
    \cardfield{Dynamics}{Three target trays move continuously on a conveyor.
    }
    \cardfield{Success Criteria}{%
        All 4 tiles are revealed and 3 are arranged left-to-right in the trays to form the largest 3-digit number.
    }
\end{taskentry}

\begin{taskentry}
    {Find Ball}
    {%
        \taskimg{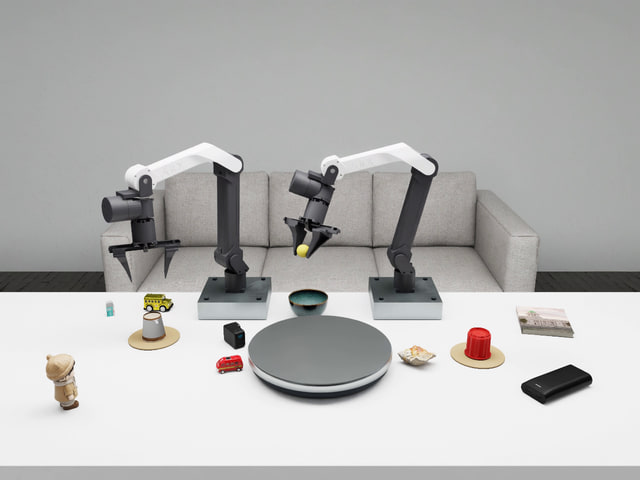}
    }
    {%
        \primarycap{Target Selection}
        \secondcap{Motion Prediction}
        \embodiment{Dual-Arm Gripper}
        \crossembodiment{Cross-Embodiment}
    }
    \cardfield{Description}{%
        The workspace contains a rotating turntable holding inverted cups that conceal a target ball, cup resting pads, and a delivery bowl on the worktable. The robot's objective is to lift cups on the moving turntable to locate the hidden ball, keep the cups safely placed, and deliver the ball into the bowl.
    }
    \cardfield{Instruction}{%
        \instquote{Lift cups on the rotating turntable to find the hidden ball, keep the cups safely placed, and deliver the ball into the bowl.}
    }
    \cardfield{Subtask Scores}{%
        \begin{subtasklist}
            \item Ball revealed (20)
            \item Ball captured (50)
            \item Cups safe on pads (60)
            \item Delivered to bowl (90)
            \item Completion (100)
        \end{subtasklist}
    }
    \cardfield{Dynamics}{A rotating turntable carries cups over a rolling ball.
    }
    \cardfield{Success Criteria}{%
        Hidden ball is caught before leaving the turntable, placed in the bowl, and both cups set on their pads.
    }
\end{taskentry}

\begin{taskentry}
    {Spell RONDO}
    {%
        \taskimg{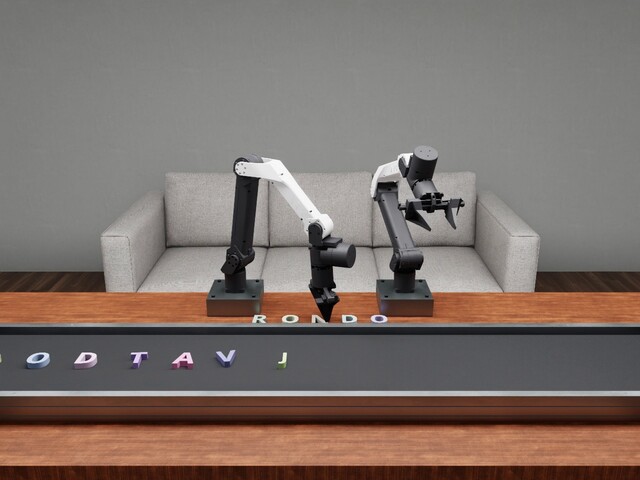}
    }
    {%
        \primarycap{Target Selection}
        \secondcap{Motion Prediction}
        \embodiment{Dual-Arm Gripper}
        \crossembodiment{Cross-Embodiment}
    }
    \cardfield{Description}{%
        The workspace contains a moving conveyor carrying uppercase letter tiles along with distractors and a target assembly area on the worktable. The robot's objective is to collect the required letter tiles with both arms and arrange them from left to right on the table to spell RONDO.
    }
    \cardfield{Instruction}{%
        \instquote{Collect the required uppercase letter tiles from the conveyor with both arms and arrange them from left to right on the table to spell RONDO.}
    }
    \cardfield{Subtask Scores}{%
        \begin{subtasklist}
            \item 5 letters placed (30)
            \item 4 adjacent pairs ordered (90)
            \item Completion (100)
        \end{subtasklist}
    }
    \cardfield{Dynamics}{Letter blocks move continuously on a conveyor.
    }
    \cardfield{Success Criteria}{%
        Required 5 letter blocks are collected from the belt and placed upright left-to-right to spell RONDO.
    }
\end{taskentry}

\begin{taskentry}
    {Complete Kit}
    {%
        \taskimg{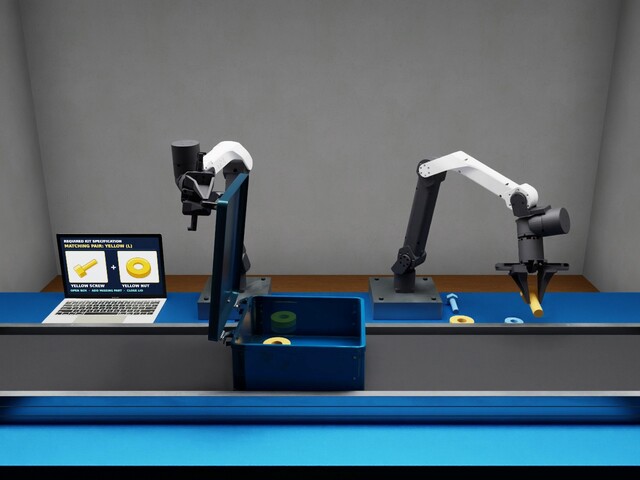}
    }
    {%
        \primarycap{Target Selection}
        \secondcap{Motion Prediction}
        \embodiment{Dual-Arm Gripper}
    }
    \cardfield{Description}{%
        The workspace contains a moving conveyor carrying a closed kit box that holds one part, a kit screen, and candidate spare parts on the worktable. The robot's objective is to open the moving kit box, identify and grasp the missing matching part, place it into the box, and close and release the lid.
    }
    \cardfield{Instruction}{%
        \instquote{Open the moving kit box, inspect which matching piece is missing, place the needed spare part inside, and close the lid cleanly.}
    }
    \cardfield{Subtask Scores}{%
        \begin{subtasklist}
            \item Kit revealed (20)
            \item Needed part grasped (35)
            \item Part delivered (70)
            \item Lid closed \& native (100)
        \end{subtasklist}
    }
    \cardfield{Dynamics}{The closed kit box moves continuously on a conveyor.
    }
    \cardfield{Success Criteria}{%
        Moving box is opened, missing matching part inserted from candidates, and lid closed.
    }
\end{taskentry}

\begin{taskentry}
    {Assemble Kit}
    {%
        \taskimg{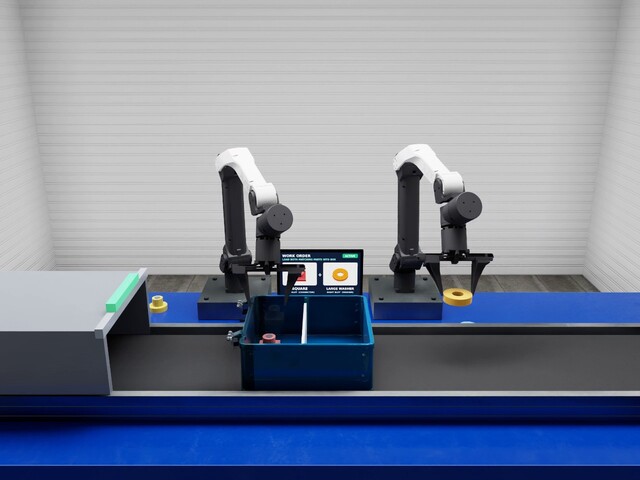}
    }
    {%
        \primarycap{Target Selection}
        \secondcap{Motion Prediction}
        \embodiment{Dual-Arm Gripper}
    }
    \cardfield{Description}{%
        The workspace contains an order display, candidate connectors and washers on the worktable, and a moving conveyor carrying a two-compartment kit box. The robot's objective is to read the displayed work order and place the requested connector and washer into their corresponding compartments of the moving box.
    }
    \cardfield{Instruction}{%
        \instquote{Read the work order on the display and pack the requested connector and washer into their matching compartments of the moving box.}
    }
    \cardfield{Subtask Scores}{%
        \begin{subtasklist}
            \item Both parts grasped (30)
            \item Delivered to slots (90)
            \item Completion (100)
        \end{subtasklist}
    }
    \cardfield{Dynamics}{The dual-slot kit box moves continuously on a belt.
    }
    \cardfield{Success Criteria}{%
        Requested connector and washer are placed into their matching compartments of the moving dual-slot box.
    }
\end{taskentry}

\begin{taskentry}
    {Pack Order}
    {%
        \taskimg{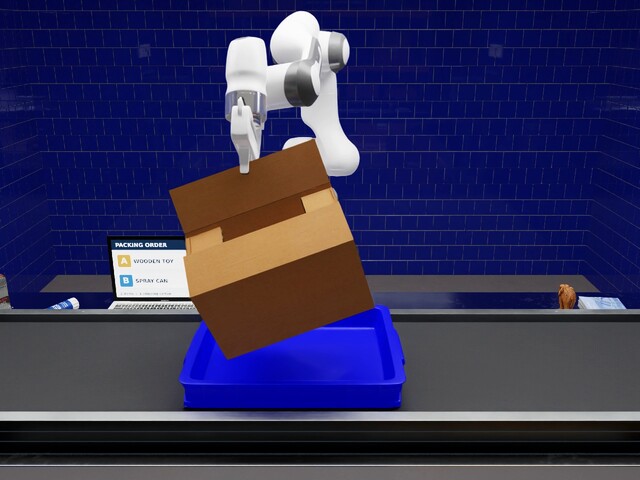}
    }
    {%
        \primarycap{Target Selection}
        \secondcap{Long-Horizon Planning}
        \embodiment{Single-Arm Gripper}
        \compositetask{Composite: Reload Order + Pack and Ship Carton}
    }
    \cardfield{Description}{%
        The workspace contains goods on a table, a carton, a moving delivery tray, and a laptop showing a changing order. The robot's objective is to pack the carton to match the latest screen order, return cancelled items, and deliver the closed carton to the moving tray.
    }
    \cardfield{Instruction}{%
        \instquote{Pack the carton to match the latest screen order, return cancelled items, and deliver the closed carton to the moving tray.}
    }
    \cardfield{Subtask Scores}{%
        \begin{subtasklist}
            \item Ordered goods packed (40)
            \item Exact order matched (55)
            \item Carton closed (70)
            \item Loaded on tray (85)
            \item Stable delivery (100)
        \end{subtasklist}
    }
    \cardfield{Dynamics}{Screen orders update mid-run on a moving conveyor.
    }
    \cardfield{Success Criteria}{%
        Exact 2 items from the latest laptop order are packed, carton flaps closed, and carton seated on the moving tray.
    }
\end{taskentry}

\begin{taskentry}
    {Dispatch Parcels}
    {%
        \taskimg{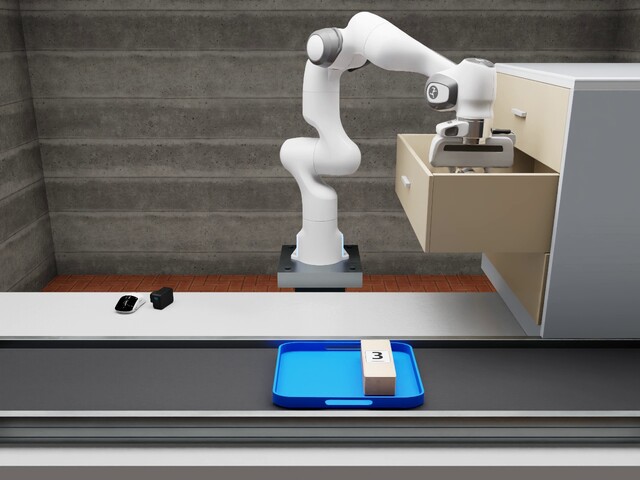}
    }
    {%
        \primarycap{Target Selection}
        \secondcap{Motion Prediction}
        \embodiment{Single-Arm Gripper}
        \compositetask{Composite: Drawer Search + Parcel Dispatch}
    }
    \cardfield{Description}{%
        The workspace contains drawers holding parcels of different shapes and labels and a tray moving along a conveyor. The robot's objective is to retrieve one cylindrical parcel and the rectangular parcel labelled 3 from the drawers, place only these two parcels securely in the tray, and let the conveyor carry them out to the dispatch area without losing any parcels.
    }
    \cardfield{Instruction}{%
        \instquote{Find one cylindrical parcel and the rectangular parcel labelled 3 from the drawers, place only these two parcels securely in the conveyor tray, and let the conveyor carry them out to the dispatch area without losing any parcels.}
    }
    \cardfield{Subtask Scores}{%
        \begin{subtasklist}
            \item Carton \#3 loaded (25)
            \item Cylinder loaded (50)
            \item Correct cargo only (75)
            \item Shipment dispatched (100)
        \end{subtasklist}
    }
    \cardfield{Dynamics}{The dispatch tray moves continuously on a conveyor.
    }
    \cardfield{Success Criteria}{%
        Only the cylindrical parcel and rectangular parcel \#3 are dispatched on the moving tray.
    }
\end{taskentry}

\begin{taskentry}
    {Build Largest Number}
    {%
        \taskimg{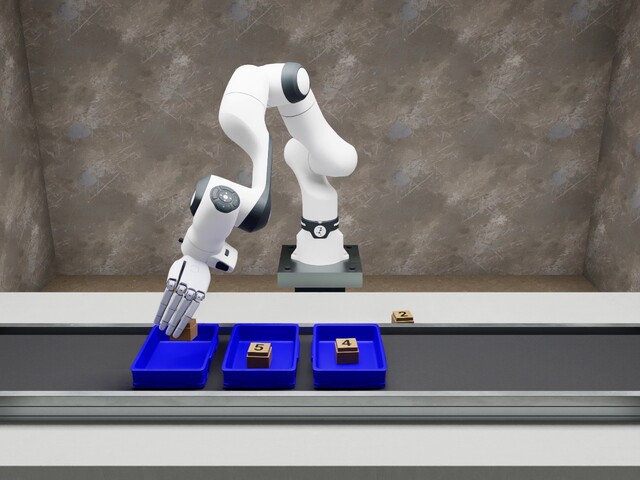}
    }
    {%
        \primarycap{Target Selection}
        \secondcap{Precise Execution}
        \embodiment{Single-Arm Dex}
        \crossembodiment{Cross-Embodiment}
    }
    \cardfield{Description}{%
        The workspace contains four face-down number tiles and three trays arranged in a row. The robot's objective is to reveal all four tiles, select three, and place one in each tray to form the largest three-digit number from left to right.
    }
    \cardfield{Instruction}{%
        \instquote{Reveal all four number tiles, choose three, and place one in each tray to form the largest three-digit number from left to right.}
    }
    \cardfield{Subtask Scores}{%
        \begin{subtasklist}
            \item All 4 tiles revealed (20)
            \item 3 tiles selected (35)
            \item Largest 3-digit order (80)
            \item Completion (100)
        \end{subtasklist}
    }
    \cardfield{Dynamics}{Three target trays move continuously on a conveyor.
    }
    \cardfield{Success Criteria}{%
        All 4 tiles are revealed and 3 are arranged left-to-right in the trays to form the largest 3-digit number.
    }
\end{taskentry}

\begin{taskentry}
    {Find Ball}
    {%
        \taskimg{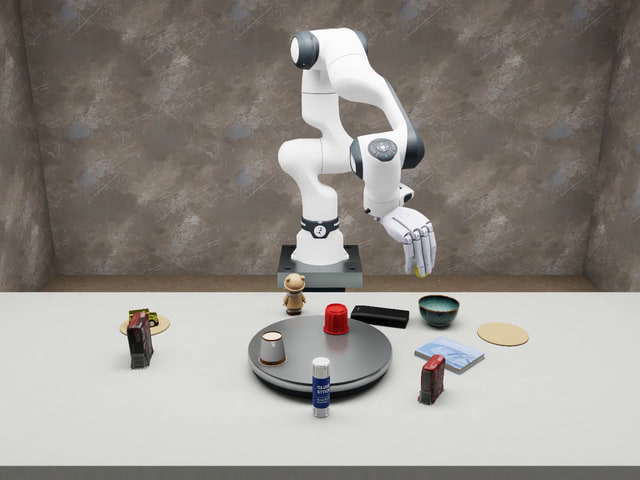}
    }
    {%
        \primarycap{Target Selection}
        \secondcap{Motion Prediction}
        \embodiment{Single-Arm Dex}
        \crossembodiment{Cross-Embodiment}
    }
    \cardfield{Description}{%
        The workspace contains a turntable, two cups with a ball hidden under one of them, cup pads, and a bowl. The robot's objective is to find the ball, catch it before it rolls off, put it in the bowl, and place each cup on its own pad.
    }
    \cardfield{Instruction}{%
        \instquote{Find the ball under the cups, catch it before it rolls off the turntable, put it in the bowl, and place each cup on its own pad.}
    }
    \cardfield{Subtask Scores}{%
        \begin{subtasklist}
            \item Ball revealed (20)
            \item Ball captured (50)
            \item Cups safe on pads (60)
            \item Delivered to bowl (90)
            \item Completion (100)
        \end{subtasklist}
    }
    \cardfield{Dynamics}{A rotating turntable carries cups over a rolling ball.
    }
    \cardfield{Success Criteria}{%
        Hidden ball is caught before leaving the turntable, placed in the bowl, and both cups set on their pads.
    }
\end{taskentry}

\begin{taskentry}
    {Spell RONDO}
    {%
        \taskimg{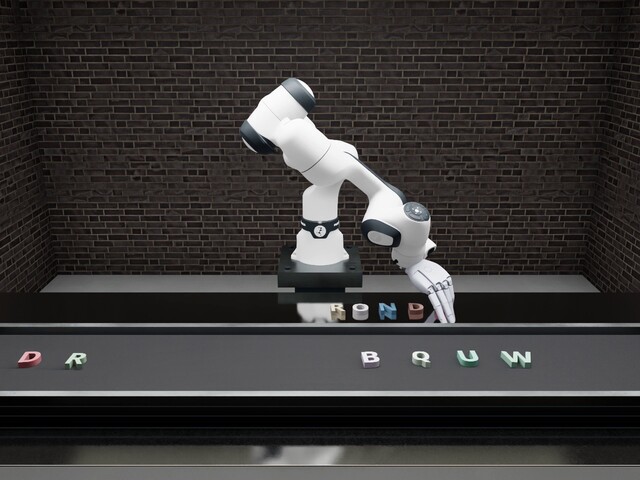}
    }
    {%
        \primarycap{Target Selection}
        \secondcap{Motion Prediction}
        \embodiment{Single-Arm Dex}
        \crossembodiment{Cross-Embodiment}
    }
    \cardfield{Description}{%
        The workspace contains a conveyor carrying uppercase letter blocks and a tabletop for assembling a word. The robot's objective is to collect the required letters from the conveyor and stand them upright in a row on the table to spell RONDO from left to right.
    }
    \cardfield{Instruction}{%
        \instquote{Collect the letter blocks from the conveyor and stand them upright in a row on the table to spell RONDO from left to right.}
    }
    \cardfield{Subtask Scores}{%
        \begin{subtasklist}
            \item 5 letters placed (30)
            \item 4 adjacent pairs ordered (90)
            \item Completion (100)
        \end{subtasklist}
    }
    \cardfield{Dynamics}{Letter blocks move continuously on a conveyor.
    }
    \cardfield{Success Criteria}{%
        Required 5 letter blocks are collected from the belt and placed upright left-to-right to spell RONDO.
    }
\end{taskentry}

\begin{taskentry}
    {Flip Parcel}
    {%
        \taskimg{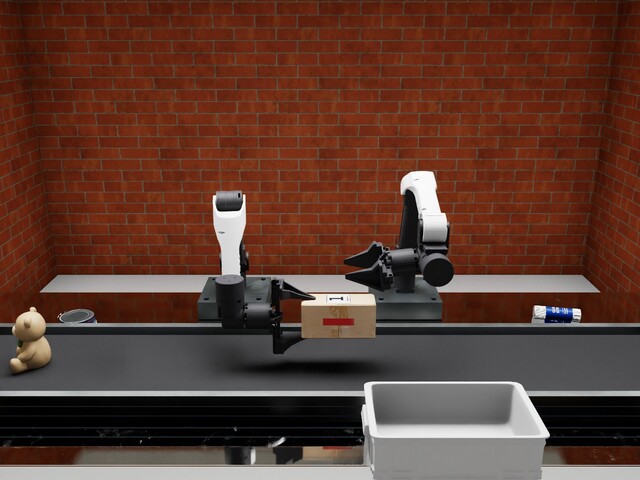}
    }
    {%
        \primarycap{Target Selection}
        \secondcap{Motion Prediction}
        \embodiment{Dual-Arm Gripper}
    }
    \cardfield{Description}{%
        The workspace contains a continuously running conveyor carrying cartons, courier mailers, and plush toys or figurines past a dual-arm sorting station with a tabletop reject bin in front of the belt. The robot's objective is to keep the conveyor running, lift toys and figurines off the belt and place them in the front reject bin, flip upside-down cartons and mailers so their shipping labels face upward and return them to the belt, and leave parcels whose labels already face upward untouched to pass downstream.
    }
    \cardfield{Instruction}{%
        \instquote{Keep the conveyor running, pick up toys and figurines and place them in the front tabletop reject bin, flip upside-down cartons and mailers label-up back onto the belt, and leave already label-up parcels untouched.}
    }
    \cardfield{Subtask Scores}{%
        \begin{subtasklist}
            \item Upright parcels passed (15)
            \item Flipped \& rejects binned (90)
            \item Completion (100)
        \end{subtasklist}
    }
    \cardfield{Dynamics}{Mixed parcels and distractors move on a conveyor.
    }
    \cardfield{Success Criteria}{%
        Toys/figurines are sorted into the reject bin and upside-down parcels are flipped label-up on the running belt.
    }
\end{taskentry}
\subsection{Precise Execution}
\label{app:precise_execution}
\ruaapplypalette{pe}

\begin{taskentry}
    {Match Rod and Groove}
    {%
        \taskimg{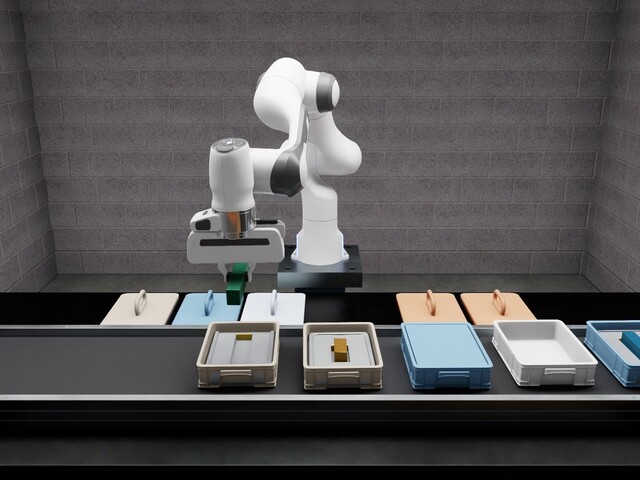}
    }
    {%
        \primarycap{Precise Execution}
        \secondcap{Target Selection}
        \embodiment{Single-Arm Gripper}
    }
    \cardfield{Description}{%
        The workspace contains rods of different lengths and moving boxes with lids, some containing channels. The robot's objective is to open the lids on the moving boxes to find the slots and fit each rod into a channel of matching length.
    }
    \cardfield{Instruction}{%
        \instquote{Open the lids on the moving boxes to find the slots, and fit each rod into the channel of matching length.}
    }
    \cardfield{Subtask Scores}{%
        \begin{subtasklist}
            \item Box lids uncovered (15)
            \item Slots inspected (30)
            \item Rods fitted in grooves (90)
            \item Finish (100)
        \end{subtasklist}
    }
    \cardfield{Dynamics}{Lidded slot boxes move continuously on a conveyor.
    }
    \cardfield{Success Criteria}{%
        Moving box lids are uncovered and each rod is seated inside a channel of matching length.
    }
\end{taskentry}

\begin{taskentry}
    {Slice Banana}
    {%
        \taskimg{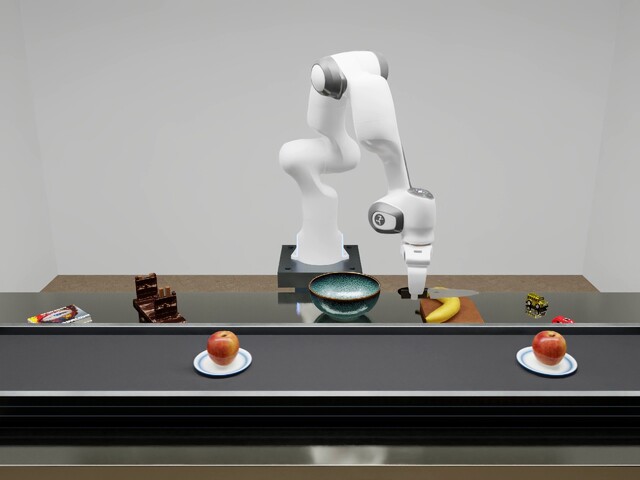}
    }
    {%
        \primarycap{Precise Execution}
        \secondcap{Long-Horizon Planning}
        \embodiment{Single-Arm Gripper}
    }
    \cardfield{Description}{%
        The workspace contains a conveyor carrying a bowl with a banana, and a worktable with a cutting board and a knife holder. The robot's objective is to take the bowl off the conveyor and set it down securely on the worktable, move the banana onto the board and cut it in half, return the knife, and return both halves in the same bowl to the conveyor.
    }
    \cardfield{Instruction}{%
        \instquote{Take the banana bowl off the conveyor and place it securely on the worktable, halve the banana on the cutting board, return the knife to its cradle, and return both halves in the original bowl to the conveyor.}
    }
    \cardfield{Subtask Scores}{%
        \begin{subtasklist}
            \item Bowl parked \& on board (20)
            \item Banana cut (50)
            \item Halves in bowl (70)
            \item Knife returned (80)
            \item Bowl on belt (100)
        \end{subtasklist}
    }
    \cardfield{Dynamics}{The bowl arrives and departs on a moving conveyor.
    }
    \cardfield{Success Criteria}{%
        Banana is halved on the chopping board, knife returned to its cradle, and both halves returned in the bowl to the belt.
    }
\end{taskentry}

\begin{taskentry}
    {Slot Tools}
    {%
        \taskimg{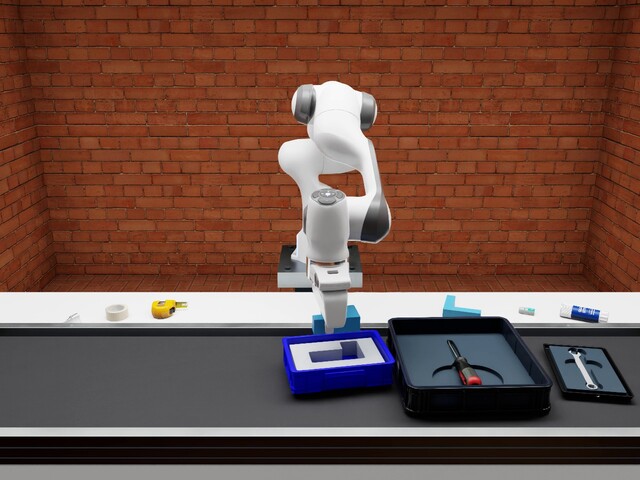}
    }
    {%
        \primarycap{Precise Execution}
        \secondcap{Target Selection}
        \embodiment{Single-Arm Gripper}
    }
    \cardfield{Description}{%
        The workspace contains tools and parts on a table and moving trays with shaped recesses. The robot's objective is to select the tools or parts that match the recesses in shape and place each one into its corresponding recess.
    }
    \cardfield{Instruction}{%
        \instquote{Choose the tools and parts that fit the recesses and place each in its matching recess on a moving tray.}
    }
    \cardfield{Subtask Scores}{%
        \begin{subtasklist}
            \item Part 0 seated (30)
            \item Part 1 seated (60)
            \item Part 2 seated (90)
            \item Completion (100)
        \end{subtasklist}
    }
    \cardfield{Dynamics}{Recessed target trays move continuously on a belt.
    }
    \cardfield{Success Criteria}{%
        All 3 matching parts/tools are seated inside their corresponding recessed slots on the moving trays.
    }
\end{taskentry}

\begin{taskentry}
    {Block Wind}
    {%
        \taskimg{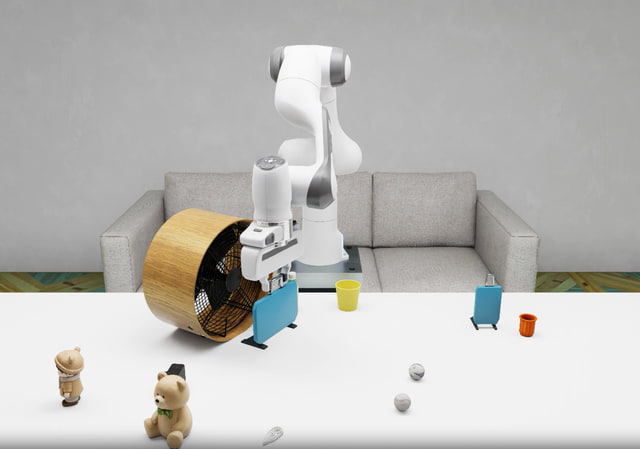}
    }
    {%
        \primarycap{Precise Execution}
        \secondcap{Target Selection}
        \embodiment{Single-Arm Gripper}
    }
    \cardfield{Description}{%
        The workspace contains a fan facing two balls on a table and several available wind screens. The robot's objective is to position a wind screen between the fan and the balls to keep both from being blown away.
    }
    \cardfield{Instruction}{%
        \instquote{Position a wind screen between the fan and the balls to keep both from being blown~away.}
    }
    \cardfield{Subtask Scores}{%
        \begin{subtasklist}
            \item Screen placed per ball (30)
            \item Balls shielded (90)
            \item Completion (100)
        \end{subtasklist}
    }
    \cardfield{Dynamics}{Continuous fan airflow pushes both balls across.
    }
    \cardfield{Success Criteria}{%
        Wind screen is stably positioned to shield both balls from the fan airflow.
    }
\end{taskentry}

\begin{taskentry}
    {Fetch Wrench}
    {%
        \taskimg{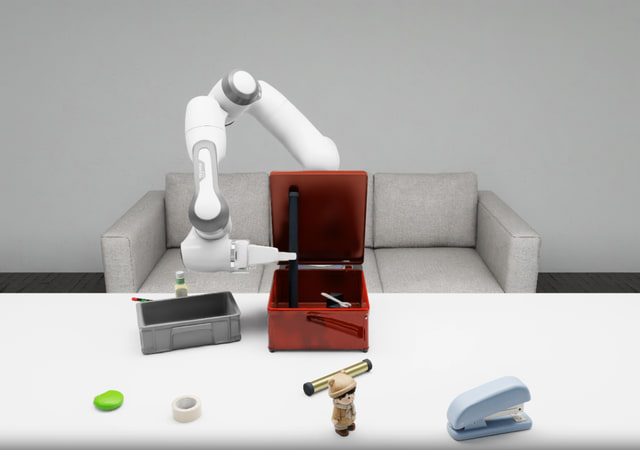}
    }
    {%
        \primarycap{Precise Execution}
        \embodiment{Single-Arm Gripper}
    }
    \cardfield{Description}{%
        The workspace contains a self-closing toolbox with a wrench, movable support props, and a delivery tray. The robot's objective is to use a prop to hold the toolbox lid open, retrieve the wrench from the toolbox, and place it in the delivery tray.
    }
    \cardfield{Instruction}{%
        \instquote{Use a prop to hold the toolbox lid open, retrieve the wrench from the toolbox, and place it in the delivery tray.}
    }
    \cardfield{Subtask Scores}{%
        \begin{subtasklist}
            \item Lid opened (10)
            \item Prop supported (30)
            \item Wrench extracted (55)
            \item Delivered to tray (90)
            \item Completion (100)
        \end{subtasklist}
    }
    \cardfield{Dynamics}{A spring hinge continuously pulls the lid shut.
    }
    \cardfield{Success Criteria}{%
        Toolbox lid is propped open, wrench extracted, and placed on the delivery tray.
    }
\end{taskentry}

\begin{taskentry}
    {Stack Bowls}
    {%
        \taskimg{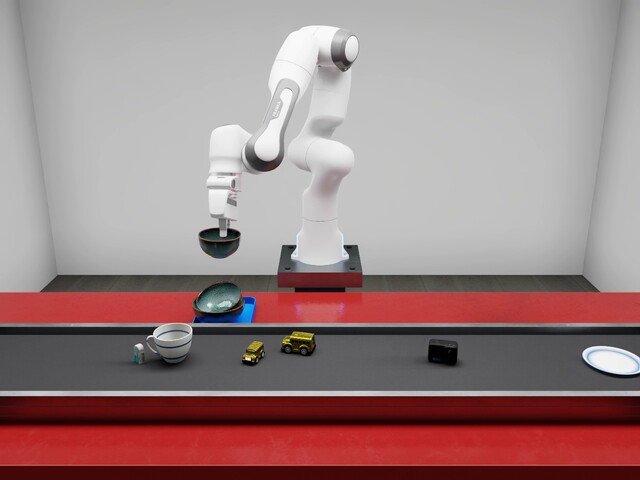}
    }
    {%
        \primarycap{Precise Execution}
        \secondcap{Long-Horizon Planning}
        \embodiment{Single-Arm Gripper}
        \crossembodiment{Cross-Embodiment}
    }
    \cardfield{Description}{%
        The workspace contains three bowls of different sizes on a conveyor, other objects, and a tray on the worktable. The robot's objective is to collect the three bowls and nest them by size in the tray, with the largest on the bottom.
    }
    \cardfield{Instruction}{%
        \instquote{Collect the three bowls from the conveyor and nest them by size in the tray on the worktable with the largest on the bottom.}
    }
    \cardfield{Subtask Scores}{%
        \begin{subtasklist}
            \item Large bowl seated (20)
            \item Middle bowl nested (55)
            \item Small bowl nested (90)
            \item Completion (100)
        \end{subtasklist}
    }
    \cardfield{Dynamics}{Three sized bowls move continuously on a conveyor.
    }
    \cardfield{Success Criteria}{%
        All three bowls are nested in descending size order inside the worktable tray with the largest at the bottom.
    }
\end{taskentry}

\begin{taskentry}
    {Pull Yellow Book}
    {%
        \taskimg{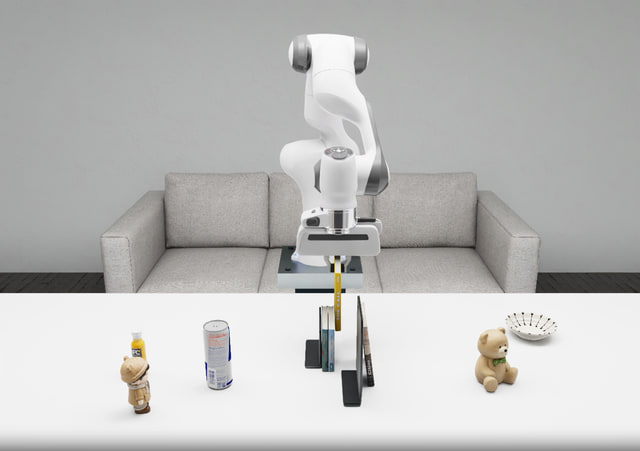}
    }
    {%
        \primarycap{Precise Execution}
        \secondcap{Reactive Control}
        \embodiment{Single-Arm Gripper}
        \crossembodiment{Cross-Embodiment}
    }
    \cardfield{Description}{%
        The workspace contains a leaning row of books including a yellow book, a table, and a movable bookend. The robot's objective is to remove the yellow book and lay it flat on the table while keeping the others upright.
    }
    \cardfield{Instruction}{%
        \instquote{Remove the yellow book and lay it flat on the table while keeping the others upright.}
    }
    \cardfield{Subtask Scores}{%
        \begin{subtasklist}
            \item Neighbours preserved (25)
            \item Yellow book delivered (60)
            \item Neighbours upright (90)
            \item Completion (100)
        \end{subtasklist}
    }
    \cardfield{Dynamics}{Leaning books collapse unless the bookend is held.
    }
    \cardfield{Success Criteria}{%
        Yellow book is laid flat on the table while neighbouring books remain upright.
    }
\end{taskentry}

\begin{taskentry}
    {Stack Bowls}
    {%
        \taskimg{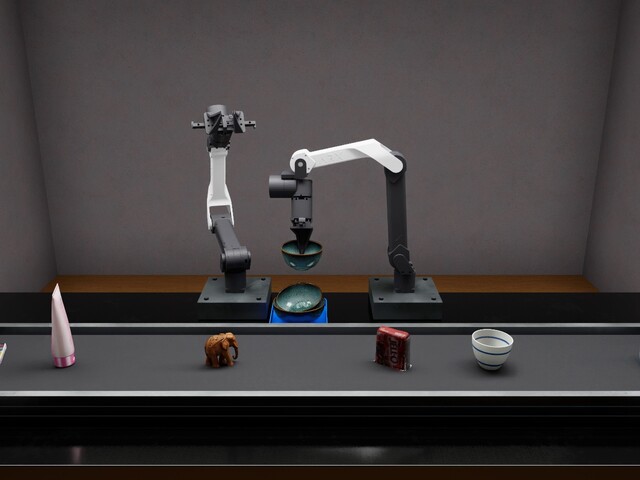}
    }
    {%
        \primarycap{Precise Execution}
        \secondcap{Long-Horizon Planning}
        \embodiment{Dual-Arm Gripper}
        \crossembodiment{Cross-Embodiment}
    }
    \cardfield{Description}{%
        The workspace contains a moving conveyor carrying three bowls of different sizes along with distractor objects and a receiver tray on the worktable. The robot's objective is to collect the three bowls with both arms and nest them by size in the receiver tray with the largest bowl on~the~bottom.
    }
    \cardfield{Instruction}{%
        \instquote{Collect the three bowls from the moving conveyor with both arms and nest them by size in the receiver tray with the largest bowl on the bottom.}
    }
    \cardfield{Subtask Scores}{%
        \begin{subtasklist}
            \item Large bowl seated (20)
            \item Middle bowl nested (55)
            \item Small bowl nested (90)
            \item Completion (100)
        \end{subtasklist}
    }
    \cardfield{Dynamics}{Three sized bowls move continuously on a conveyor.
    }
    \cardfield{Success Criteria}{%
        All three bowls are nested in descending size order inside the worktable tray with the largest at the bottom.
    }
\end{taskentry}

\begin{taskentry}
    {Pull Yellow Book}
    {%
        \taskimg{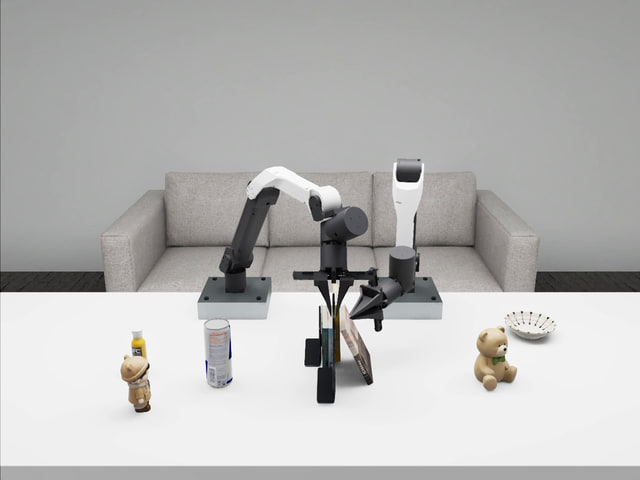}
    }
    {%
        \primarycap{Precise Execution}
        \secondcap{Reactive Control}
        \embodiment{Dual-Arm Gripper}
        \crossembodiment{Cross-Embodiment}
    }
    \cardfield{Description}{%
        The workspace contains a row of upright books supported by a bookend, desk distractors, and a flat placement area on the worktable. The robot's objective is to steady the adjacent books with one arm, extract the target book from the row with the other arm without disturbing its neighbors, and lay the target book flat on the table.
    }
    \cardfield{Instruction}{%
        \instquote{Steady the neighboring books with one arm, extract the target book from the row with the other arm without disturbing its neighbors, and lay it flat on the table.}
    }
    \cardfield{Subtask Scores}{%
        \begin{subtasklist}
            \item Neighbours preserved (25)
            \item Yellow book delivered (60)
            \item Neighbours upright (90)
            \item Completion (100)
        \end{subtasklist}
    }
    \cardfield{Dynamics}{Leaning books collapse unless the bookend is held.
    }
    \cardfield{Success Criteria}{%
        Yellow book is laid flat on the table while neighbouring books remain upright.
    }
\end{taskentry}

\begin{taskentry}
    {Rack Two Mugs}
    {%
        \taskimg{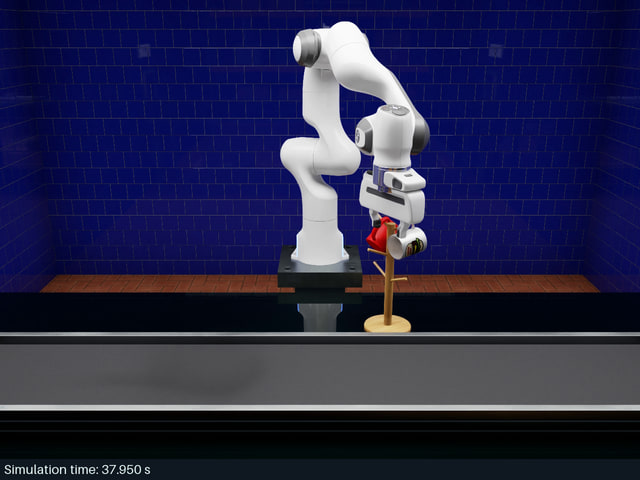}
    }
    {%
        \primarycap{Precise Execution}
        \embodiment{Single-Arm Gripper}
        \compositetask{Composite: Cup Rescue + Hang Mug}
    }
    \cardfield{Description}{%
        The workspace contains a moving conveyor carrying two mugs sequentially and a fixed mug rack with hooks for hanging them by their handles. The robot's objective is to pick up each mug before it leaves the workspace in arrival order, hang the mugs in that same order by their handles on different hooks, and leave them hanging securely.
    }
    \cardfield{Instruction}{%
        \instquote{Pick up the mugs from the moving belt in arrival order and hang them by their handles in the same order on separate hooks.}
    }
    \cardfield{Subtask Scores}{%
        \begin{subtasklist}
            \item First mug picked \& hung (45)
            \item 2nd mug picked \& hung (85)
            \item Both stable (100)
        \end{subtasklist}
    }
    \cardfield{Dynamics}{Water rises while two mugs arrive on a conveyor.
    }
    \cardfield{Success Criteria}{%
        Both mugs are hung stably on separate rack pegs before rising water contacts the cup bodies.
    }
\end{taskentry}

\begin{taskentry}
    {Build Pyramid}
    {%
        \taskimg{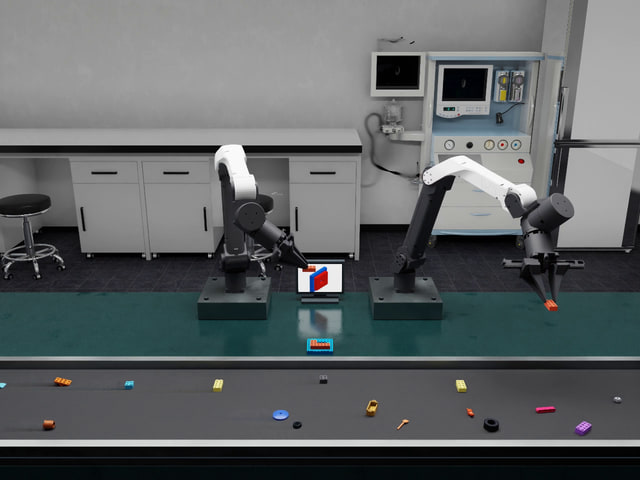}
    }
    {%
        \primarycap{Precise Execution}
        \secondcap{Long-Horizon Planning}
        \embodiment{Dual-Arm Gripper}
    }
    \cardfield{Description}{%
        The workspace contains a moving feed conveyor carrying required building bricks and distractors, a build guide screen, and a flat assembly area on the worktable. The robot's objective is to pick the required bricks with both arms and assemble them into the target four-layer pyramid with all studs and interfaces seated.
    }
    \cardfield{Instruction}{%
        \instquote{Pick the required bricks from the moving feed belt with both arms and assemble them into the target four-layer pyramid on the work area.}
    }
    \cardfield{Subtask Scores}{%
        \begin{subtasklist}
            \item Bricks installed (45)
            \item Interfaces engaged (70)
            \item Studs seated (90)
            \item Completion (100)
        \end{subtasklist}
    }
    \cardfield{Dynamics}{Bricks and distractors move on the feed conveyor.
    }
    \cardfield{Success Criteria}{%
        Required bricks are picked from the moving belt and assembled into a stud-interlocked pyramid matching the screen.
    }
\end{taskentry}

\begin{taskentry}
    {Harvest Tomato}
    {%
        \taskimg{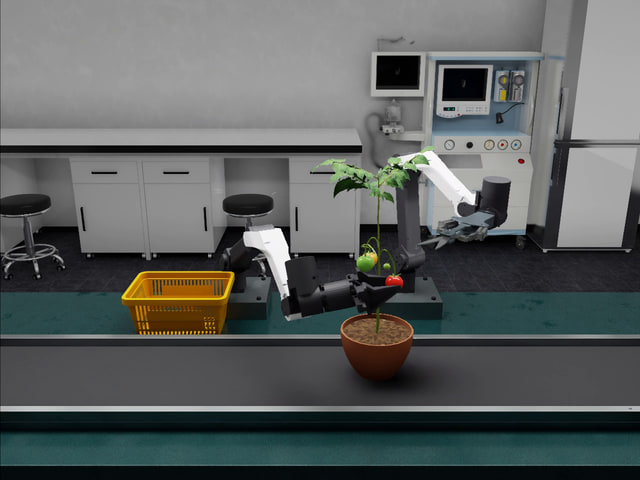}
    }
    {%
        \primarycap{Precise Execution}
        \secondcap{Motion Prediction}
        \embodiment{Dual-Arm Gripper}
    }
    \cardfield{Description}{%
        The workspace contains a tabletop conveyor moving a potted tomato plant at constant speed past a dual-arm station equipped with harvest shears and a tabletop collection basket. The robot's objective is to track the moving plant, hold the ripe red tomato gently with the left arm, cut its pedicel with the right shears, withdraw the shears, and place the undamaged tomato into~the~basket.
    }
    \cardfield{Instruction}{%
        \instquote{Track the bare tomato plant moving along the conveyor, hold the ripe red tomato gently with the left arm, cut its stem with the right shears, and place it into the basket.}
    }
    \cardfield{Subtask Scores}{%
        \begin{subtasklist}
            \item Ripe fruit grasped \& cut (40)
            \item Shears back, fruit carried (65)
            \item In basket \& undamaged (90)
            \item Completion (100)
        \end{subtasklist}
    }
    \cardfield{Dynamics}{The compliant-stem plant moves on a conveyor.
    }
    \cardfield{Success Criteria}{%
        Ripe red tomato is harvested into the basket while green tomatoes remain on the moving plant.
    }
\end{taskentry}

\begin{taskentry}
    {Nest Bowl Sets}
    {%
        \taskimg{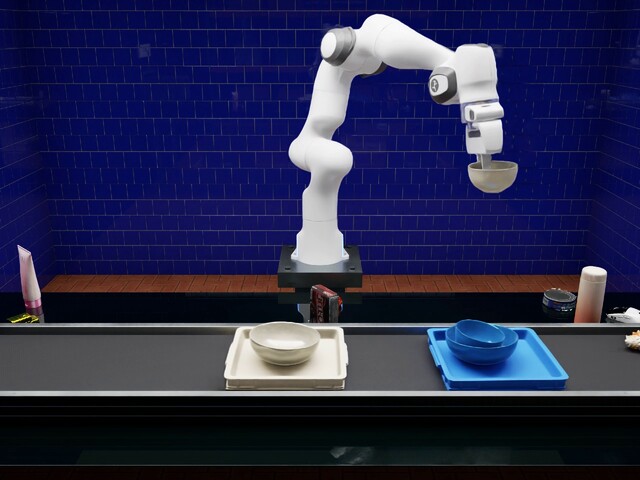}
    }
    {%
        \primarycap{Precise Execution}
        \secondcap{Long-Horizon Planning}
        \embodiment{Single-Arm Gripper}
        \compositetask{Composite: Stack Bowls + Color-Matched Tray}
    }
    \cardfield{Description}{%
        The workspace contains small and large bowls in two colours and their matching trays on a conveyor. The robot's objective is to nest each small bowl inside the large bowl of the same colour and place each nested pair on its matching tray.
    }
    \cardfield{Instruction}{%
        \instquote{Match the bowls by colour and place each nested pair on its matching tray.}
    }
    \cardfield{Subtask Scores}{%
        \begin{subtasklist}
            \item Bottom bowls placed (40)
            \item Bowls nested by color (90)
            \item Both sets stable (100)
        \end{subtasklist}
    }
    \cardfield{Dynamics}{Bowls and target trays both move on a conveyor.
    }
    \cardfield{Success Criteria}{%
        Both color-matched bowl pairs are nested and seated on their matching moving trays.
    }
\end{taskentry}

\begin{taskentry}
    {Stack Bowls}
    {%
        \taskimg{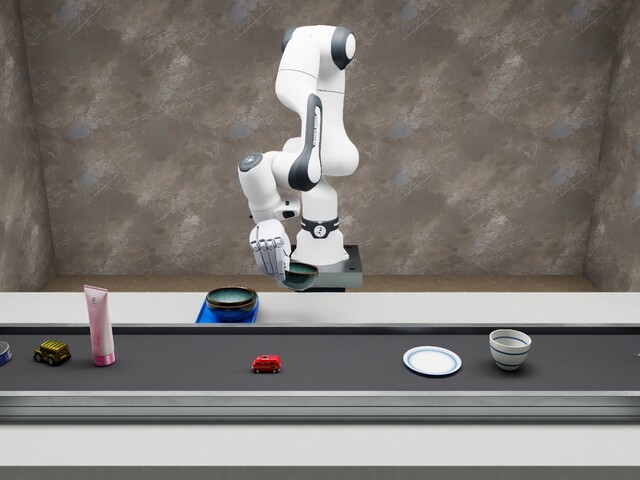}
    }
    {%
        \primarycap{Precise Execution}
        \secondcap{Long-Horizon Planning}
        \embodiment{Single-Arm Dex}
        \crossembodiment{Cross-Embodiment}
    }
    \cardfield{Description}{%
        The workspace contains three bowls of different sizes on a conveyor, other objects, and a tray on the worktable. The robot's objective is to collect the three bowls and nest them by size in the tray, with the largest on the bottom.
    }
    \cardfield{Instruction}{%
        \instquote{Collect the three bowls from the conveyor and nest them by size in the tray on the worktable with the largest on the bottom.}
    }
    \cardfield{Subtask Scores}{%
        \begin{subtasklist}
            \item Large bowl seated (20)
            \item Middle bowl nested (55)
            \item Small bowl nested (90)
            \item Completion (100)
        \end{subtasklist}
    }
    \cardfield{Dynamics}{Three sized bowls move continuously on a conveyor.
    }
    \cardfield{Success Criteria}{%
        All three bowls are nested in descending size order inside the worktable tray with the largest at the bottom.
    }
\end{taskentry}

\begin{taskentry}
    {Pull Yellow Book}
    {%
        \taskimg{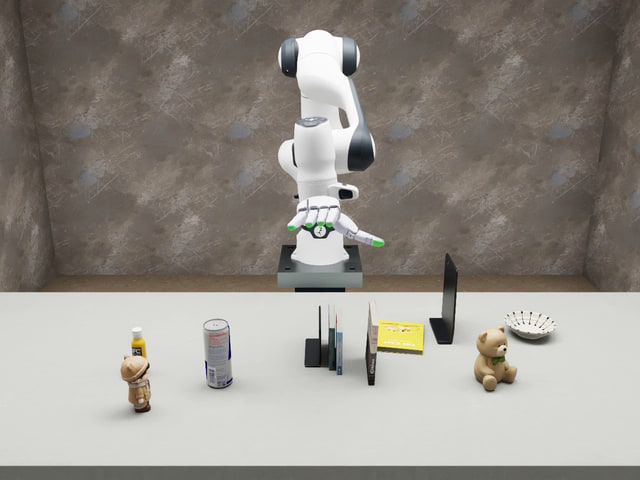}
    }
    {%
        \primarycap{Precise Execution}
        \secondcap{Reactive Control}
        \embodiment{Single-Arm Dex}
        \crossembodiment{Cross-Embodiment}
    }
    \cardfield{Description}{%
        The workspace contains a leaning row of books including a yellow book, a table, and a movable bookend. The robot's objective is to remove the yellow book and lay it flat on the table while keeping the others upright.
    }
    \cardfield{Instruction}{%
        \instquote{Remove the yellow book and lay it flat on the table while keeping the others upright.}
    }
    \cardfield{Subtask Scores}{%
        \begin{subtasklist}
            \item Neighbours preserved (25)
            \item Yellow book delivered (60)
            \item Neighbours upright (90)
            \item Completion (100)
        \end{subtasklist}
    }
    \cardfield{Dynamics}{Leaning books collapse unless the bookend is held.
    }
    \cardfield{Success Criteria}{%
        Yellow book is laid flat on the table while neighbouring books remain upright.
    }
\end{taskentry}
\subsection{Motion Prediction}
\label{app:motion_prediction}
\ruaapplypalette{mp}

\begin{taskentry}
    {Clear Track}
    {%
        \taskimg{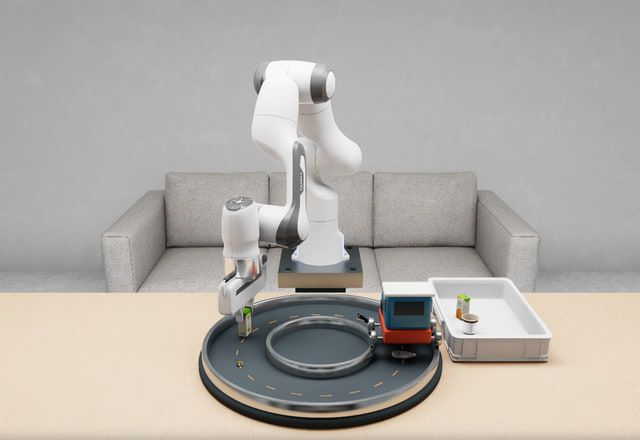}
    }
    {%
        \primarycap{Motion Prediction}
        \secondcap{Target Selection}
        \embodiment{Single-Arm Gripper}
    }
    \cardfield{Description}{%
        The workspace contains a moving train, a circular track with obstacles, and a recovery box. The robot's objective is to put the obstacles that block the train into the recovery box so the train completes one collision-free lap on its own.
    }
    \cardfield{Instruction}{%
        \instquote{Put the obstacles that block the train in the recovery box.}
    }
    \cardfield{Subtask Scores}{%
        \begin{subtasklist}
            \item Tall obstacles recovered (60)
            \item Low obstacles in place (70)
            \item Legal train lap (90)
            \item Finish (100)
        \end{subtasklist}
    }
    \cardfield{Dynamics}{An autonomous train circulates along the track.
    }
    \cardfield{Success Criteria}{%
        Tall obstacles are placed in the recovery box, low obstacles remain untouched, and the train completes a full lap.
    }
\end{taskentry}

\begin{taskentry}
    {Bank Ball}
    {%
        \taskimg{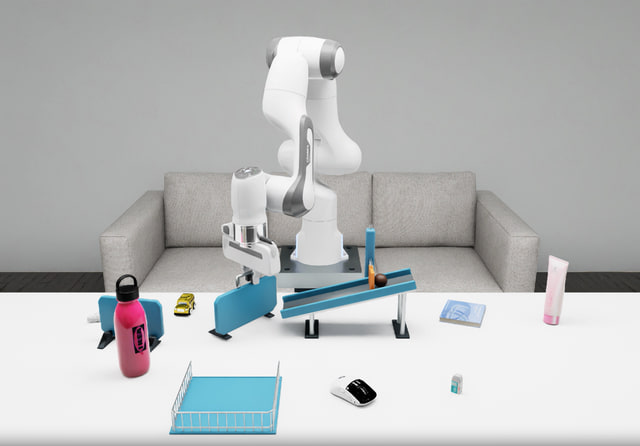}
    }
    {%
        \primarycap{Motion Prediction}
        \secondcap{Precise Execution}
        \embodiment{Single-Arm Gripper}
    }
    \cardfield{Description}{%
        The workspace contains a ball launcher, clutter in the rebound area, candidate rebound boards, and a basket. The robot's objective is to clear the rebound area, then position a suitable board before launch to bounce the ball into the basket.
    }
    \cardfield{Instruction}{%
        \instquote{Clear the rebound area, then position a suitable board before launch to bounce the ball into the basket.}
    }
    \cardfield{Subtask Scores}{%
        \begin{subtasklist}
            \item Clutter cleared (30)
            \item Board bounce (70)
            \item Ball collected (90)
            \item Completion (100)
        \end{subtasklist}
    }
    \cardfield{Dynamics}{A launcher fires the ball across the rebound zone.
    }
    \cardfield{Success Criteria}{%
        Ball rests inside the recovery basket without direct robot handling.
    }
\end{taskentry}

\begin{taskentry}
    {Stamp Sheets}
    {%
        \taskimg{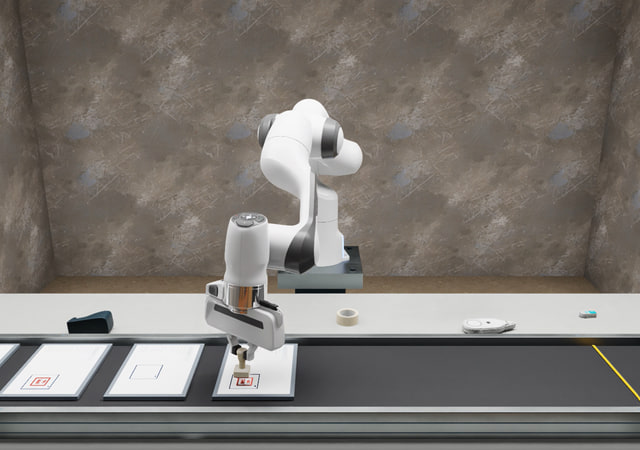}
    }
    {%
        \primarycap{Motion Prediction}
        \secondcap{Precise Execution}
        \embodiment{Single-Arm Gripper}
        \crossembodiment{Cross-Embodiment}
    }
    \cardfield{Description}{%
        The workspace contains a stamp and a conveyor carrying sheets with marked stamping boxes. The robot's objective is to stamp each unstamped sheet inside its marked box.
    }
    \cardfield{Instruction}{%
        \instquote{Stamp each unstamped sheet inside its marked box.}
    }
    \cardfield{Subtask Scores}{%
        \begin{subtasklist}
            \item Blank paper 1 stamped (45)
            \item Blank paper 2 stamped (90)
            \item Completion (100)
        \end{subtasklist}
    }
    \cardfield{Dynamics}{Target sheets move continuously on a conveyor.
    }
    \cardfield{Success Criteria}{%
        Each unstamped sheet is stamped inside its marked box while pre-stamped sheets are skipped.
    }
\end{taskentry}

\begin{taskentry}
    {Hang Mug}
    {%
        \taskimg{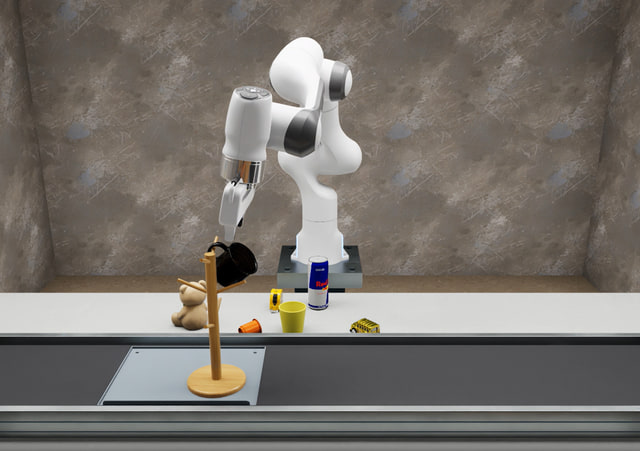}
    }
    {%
        \primarycap{Motion Prediction}
        \secondcap{Precise Execution}
        \embodiment{Single-Arm Gripper}
    }
    \cardfield{Description}{%
        The workspace contains a handled mug on the table and a moving rack with a peg for hanging. The robot's objective is to hang the mug by its handle on the rack's peg.
    }
    \cardfield{Instruction}{%
        \instquote{Hang the mug by its handle on the rack's peg.}
    }
    \cardfield{Subtask Scores}{%
        \begin{subtasklist}
            \item Mug picked up (15)
            \item Mug hanging on peg (70)
            \item Completion (100)
        \end{subtasklist}
    }
    \cardfield{Dynamics}{The rack peg moves continuously on a conveyor.
    }
    \cardfield{Success Criteria}{%
        Mug handle is slipped onto a moving rack peg and released cleanly so the mug hangs stably.
    }
\end{taskentry}

\begin{taskentry}
    {Catch Balls}
    {%
        \taskimg{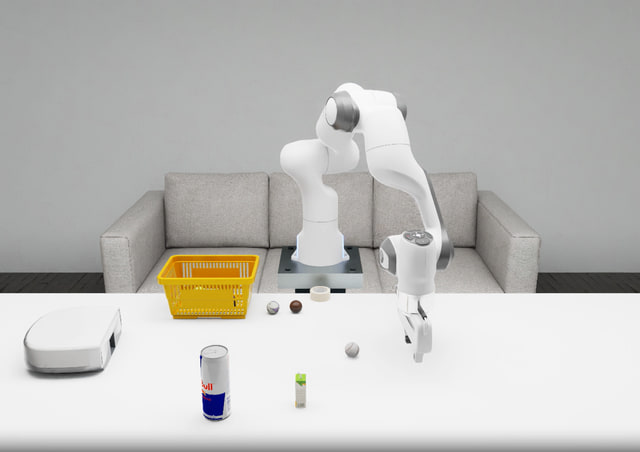}
    }
    {%
        \primarycap{Motion Prediction}
        \embodiment{Single-Arm Gripper}
    }
    \cardfield{Description}{%
        The workspace contains a sweeping launcher that rolls five balls across a tabletop and an upright basket. The robot's objective is to catch at least three rolling balls and put them in the upright basket.
    }
    \cardfield{Instruction}{%
        \instquote{Catch at least three rolling balls and put them in the upright basket.}
    }
    \cardfield{Subtask Scores}{%
        \begin{subtasklist}
            \item Ball 1 recovered (30)
            \item Ball 2 recovered (60)
            \item Ball 3 recovered (90)
            \item Completion (100)
        \end{subtasklist}
    }
    \cardfield{Dynamics}{A sweeping launcher rolls five balls sequentially.
    }
    \cardfield{Success Criteria}{%
        At least 3 of 5 rolling balls rest inside the upright basket.
    }
\end{taskentry}

\begin{taskentry}
    {Stamp Sheets}
    {%
        \taskimg{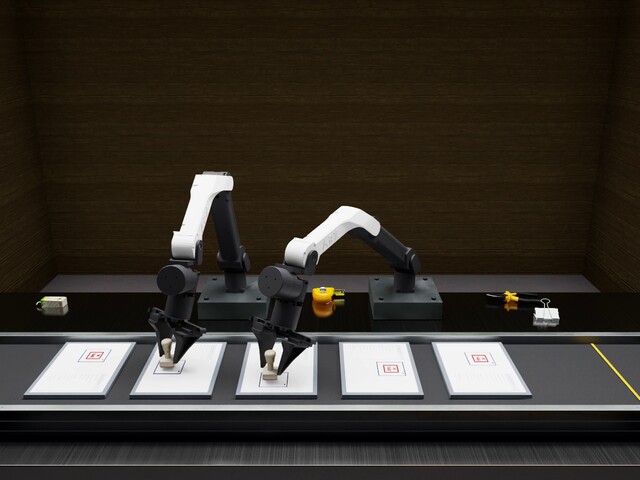}
    }
    {%
        \primarycap{Motion Prediction}
        \secondcap{Precise Execution}
        \embodiment{Dual-Arm Gripper}
        \crossembodiment{Cross-Embodiment}
    }
    \cardfield{Description}{%
        The workspace contains a stamp and a conveyor carrying sheets with marked stamping boxes. The robot's objective is to stamp each unstamped sheet inside its marked box.
    }
    \cardfield{Instruction}{%
        \instquote{Stamp each unstamped sheet inside its marked box.}
    }
    \cardfield{Subtask Scores}{%
        \begin{subtasklist}
            \item Blank paper 1 stamped (45)
            \item Blank paper 2 stamped (90)
            \item Completion (100)
        \end{subtasklist}
    }
    \cardfield{Dynamics}{Target sheets move continuously on a conveyor.
    }
    \cardfield{Success Criteria}{%
        Each unstamped sheet is stamped inside its marked box while pre-stamped sheets are skipped.
    }
\end{taskentry}

\begin{taskentry}
    {Insert Pins}
    {%
        \taskimg{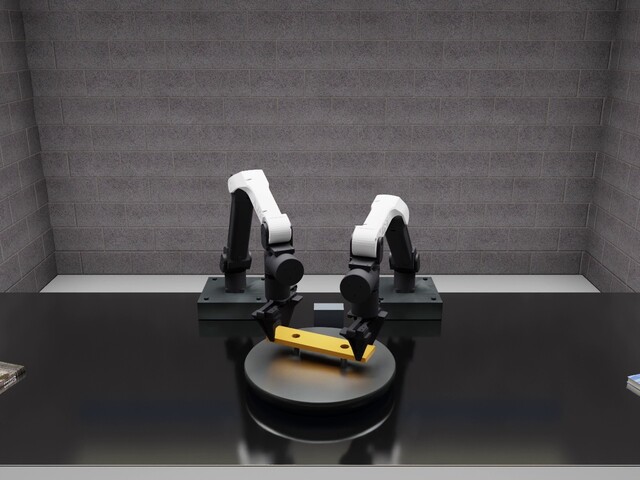}
    }
    {%
        \primarycap{Motion Prediction}
        \secondcap{Precise Execution}
        \embodiment{Dual-Arm Gripper}
    }
    \cardfield{Description}{%
        The workspace contains a bridge workpiece on a stand and a continuously rotating turntable fitted with two alignment pins. The robot's objective is to lift the bridge with both arms, align and seat it onto the two rotating pins without stalling the turntable, and release it cleanly.
    }
    \cardfield{Instruction}{%
        \instquote{Lift the bridge with both arms, align it with the two pins on the rotating turntable, seat it fully, and release it cleanly.}
    }
    \cardfield{Subtask Scores}{%
        \begin{subtasklist}
            \item Bimanual lift (30)
            \item Seated on rotating pins (70)
            \item Released on turntable (90)
            \item Completion (100)
        \end{subtasklist}
    }
    \cardfield{Dynamics}{Two alignment pins rotate on a motorized turntable.
    }
    \cardfield{Success Criteria}{%
        Bridge piece is seated simultaneously onto two continuously rotating alignment pins and released.
    }
\end{taskentry}

\begin{taskentry}
    {Fetch Tool from Box}
    {%
        \taskimg{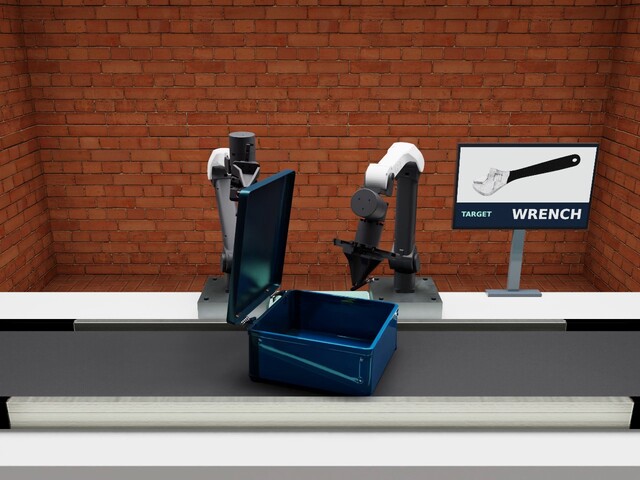}
    }
    {%
        \primarycap{Motion Prediction}
        \secondcap{Target Selection}
        \embodiment{Dual-Arm Gripper}
    }
    \cardfield{Description}{%
        The workspace contains a moving conveyor carrying a closed toolbox, a display identifying the requested tool, and a delivery pad on the worktable. The robot's objective is to open the moving toolbox, retrieve the requested tool, and release it securely on the delivery pad.
    }
    \cardfield{Instruction}{%
        \instquote{Open the moving toolbox on the conveyor, retrieve the tool shown on the display, and release it securely on the delivery pad.}
    }
    \cardfield{Subtask Scores}{%
        \begin{subtasklist}
            \item Toolbox lid revealed (25)
            \item Target tool grasped (40)
            \item Extraction verified (70)
            \item Delivery stable on pad (90)
            \item Completion (100)
        \end{subtasklist}
    }
    \cardfield{Dynamics}{The closed toolbox moves continuously on a belt.
    }
    \cardfield{Success Criteria}{%
        Moving toolbox is opened, requested tool retrieved, and released securely on the delivery pad.
    }
\end{taskentry}

\begin{taskentry}
    {Load Eggs}
    {%
        \taskimg{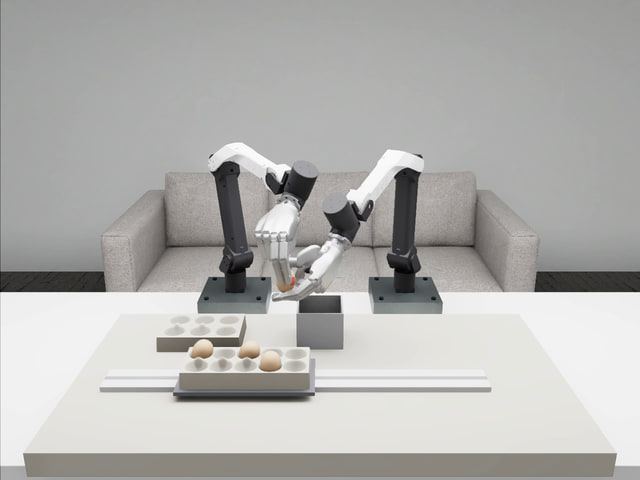}
    }
    {%
        \primarycap{Motion Prediction}
        \secondcap{Precise Execution}
        \embodiment{Dual-Arm Dex}
    }
    \cardfield{Description}{%
        The workspace contains a supply tray holding upright eggs, some marked with a red reject sticker, a gray reject box beside the tray, and an empty egg carton riding past on a rail without stopping. The robot's objective is to seat every plain egg in a cup of the moving carton and place every stickered egg into the gray reject box, leaving all eggs released and undamaged before the carton exits.
    }
    \cardfield{Instruction}{%
        \instquote{Load every plain egg into a cup of the moving carton and place every red-stickered egg into the gray reject box, leaving all eggs released.}
    }
    \cardfield{Subtask Scores}{%
        \begin{subtasklist}
            \item 5 eggs picked from rail (15)
            \item Eggs packed, bad culled (90)
            \item Completion (100)
        \end{subtasklist}
    }
    \cardfield{Dynamics}{The empty egg carton glides continuously past on a rail.
    }
    \cardfield{Success Criteria}{%
        Red-stickered eggs are placed in the gray reject box and plain eggs seated in the moving carton cups before rail exit.
    }
\end{taskentry}

\begin{taskentry}
    {Stamp Sheets}
    {%
        \taskimg{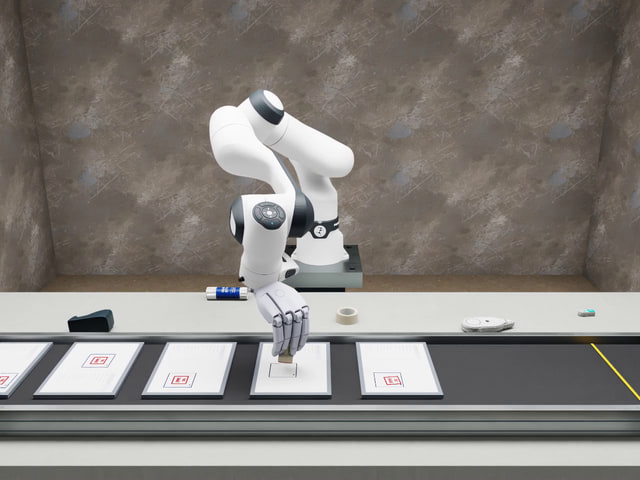}
    }
    {%
        \primarycap{Motion Prediction}
        \secondcap{Precise Execution}
        \embodiment{Single-Arm Dex}
        \crossembodiment{Cross-Embodiment}
    }
    \cardfield{Description}{%
        The workspace contains a stamp and a conveyor carrying sheets with marked stamping boxes. The robot's objective is to stamp each unstamped sheet inside its marked box.
    }
    \cardfield{Instruction}{%
        \instquote{Stamp each unstamped sheet inside its marked box.}
    }
    \cardfield{Subtask Scores}{%
        \begin{subtasklist}
            \item Blank paper 1 stamped (45)
            \item Blank paper 2 stamped (90)
            \item Completion (100)
        \end{subtasklist}
    }
    \cardfield{Dynamics}{Target sheets move continuously on a conveyor.
    }
    \cardfield{Success Criteria}{%
        Each unstamped sheet is stamped inside its marked box while pre-stamped sheets are skipped.
    }
\end{taskentry}

\begin{taskentry}
    {Bank Hidden Ball}
    {%
        \taskimg{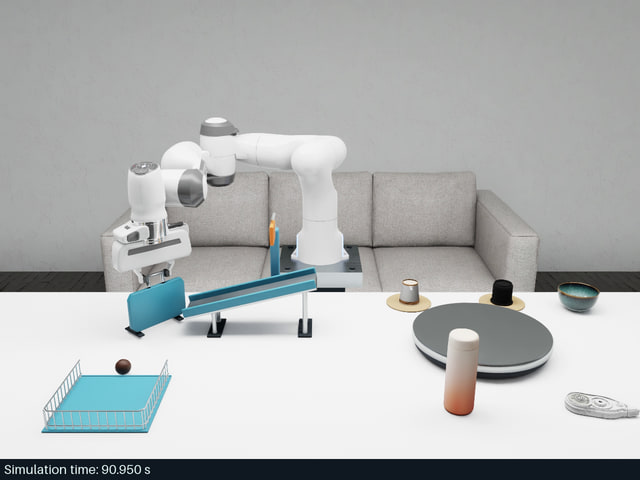}
    }
    {%
        \primarycap{Motion Prediction}
        \secondcap{Long-Horizon Planning}
        \embodiment{Single-Arm Gripper}
        \compositetask{Composite: Find Ball + Bank Ball}
    }
    \cardfield{Description}{%
        The workspace contains cups hiding a ball on a turntable, cup pads, a gated ramp, rebound boards, and a basket. The robot's objective is to find and pick up the hidden ball, then load that same ball onto the ramp and release it before the gate opens. Position and release a suitable board to guide the ball into the basket. Finish with both cups stable and released on their respective pads and the ball settled in the basket after travelling there from the ramp on its own. Once the gate opens, do not manipulate the ball directly or through a held or thrown object.
    }
    \cardfield{Instruction}{%
        \instquote{Find the hidden ball, load and release it on the ramp before the gate opens, and position and release a board to guide it into the basket, finishing with the cups on their pads and the ball settled in the basket.}
    }
    \cardfield{Subtask Scores}{%
        \begin{subtasklist}
            \item Revealed \& captured (20)
            \item Loaded on ramp (40)
            \item Cups parked (50)
            \item Bounce \& collected (90)
            \item Completion (100)
        \end{subtasklist}
    }
    \cardfield{Dynamics}{A rotating turntable precedes a sloped ramp.
    }
    \cardfield{Success Criteria}{%
        Hidden ball is uncovered, cups parked on pads, and ball bounces off the deflector board into the basket.
    }
\end{taskentry}
\subsection{Reactive Control}
\label{app:reactive_control}
\ruaapplypalette{rc}

\begin{taskentry}
    {Carbonate Limewater}
    {%
        \taskimg{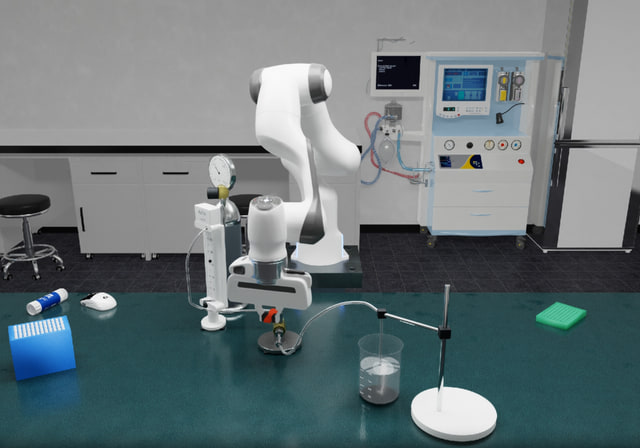}
    }
    {%
        \primarycap{Reactive Control}
        \embodiment{Single-Arm Gripper}
    }
    \cardfield{Description}{%
        The workspace contains clear limewater, a carbon dioxide supply, and a valve for controlling the gas. The robot's objective is to admit carbon dioxide into the limewater and close the valve so the suspension stays milky.
    }
    \cardfield{Instruction}{%
        \instquote{Admit carbon dioxide into the limewater and close the valve so the suspension stays~milky.}
    }
    \cardfield{Subtask Scores}{%
        \begin{subtasklist}
            \item Gas \& solid formed (15)
            \item Retained solid (50)
            \item Closed \& settled (75)
            \item Probe withdrawn (90)
            \item Completion (100)
        \end{subtasklist}
    }
    \cardfield{Dynamics}{CO\$ bubbles drive time-varying precipitation.
    }
    \cardfield{Success Criteria}{%
        CO2 is introduced until limewater reaches the target cloudy state, gas valve closed, and probe withdrawn.
    }
\end{taskentry}

\begin{taskentry}
    {Dose Antifoam}
    {%
        \taskimg{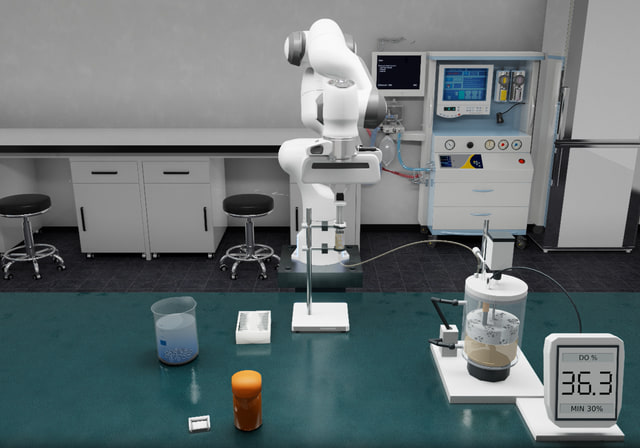}
    }
    {%
        \primarycap{Reactive Control}
        \embodiment{Single-Arm Gripper}
    }
    \cardfield{Description}{%
        The workspace contains a culture vessel with visible foam, a dissolved oxygen display, and an antifoam syringe, where foam height reflects the displayed oxygen level. The robot's objective is to keep the displayed dissolved oxygen at or above 30\% and below 50\% by dosing antifoam as needed.
    }
    \cardfield{Instruction}{%
        \instquote{Add antifoam as needed to keep the displayed dissolved oxygen at or above 30\% and below 50\%.}
    }
    \cardfield{Subtask Scores}{%
        \begin{subtasklist}
            \item Valid antifoam dose (10)
            \item Hold O2 \& foam safe (90)
            \item Completion (100)
        \end{subtasklist}
    }
    \cardfield{Dynamics}{Foam height and dissolved oxygen evolve over time.
    }
    \cardfield{Success Criteria}{%
        Antifoam is dosed to keep simulated dissolved oxygen within the target range without overflow.
    }
\end{taskentry}

\begin{taskentry}
    {Titrate Solution}
    {%
        \taskimg{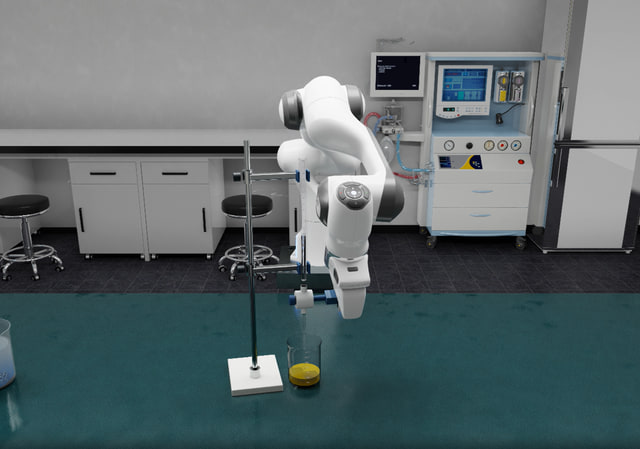}
    }
    {%
        \primarycap{Reactive Control}
        \embodiment{Single-Arm Gripper}
    }
    \cardfield{Description}{%
        The workspace contains a burette with a stopcock and a beaker beneath it containing liquid that changes colour as titrant mixes in. The robot's objective is to add titrant gradually and close the stopcock so the liquid in the beaker beneath the burette becomes uniformly green after mixing, with no further titrant added.
    }
    \cardfield{Instruction}{%
        \instquote{Add titrant gradually, close the stopcock, and allow the liquid in the beaker beneath the burette to become uniformly green.}
    }
    \cardfield{Subtask Scores}{%
        \begin{subtasklist}
            \item Titrant added (25)
            \item Color endpoint reached (60)
            \item Stopcock closed (80)
            \item Beaker stable (90)
            \item Completion (100)
        \end{subtasklist}
    }
    \cardfield{Dynamics}{Titrant flow and color change evolve continuously.
    }
    \cardfield{Success Criteria}{%
        Titrant is added gradually and the stopcock closed at a uniformly green endpoint.
    }
\end{taskentry}

\begin{taskentry}
    {Plate Copper}
    {%
        \taskimg{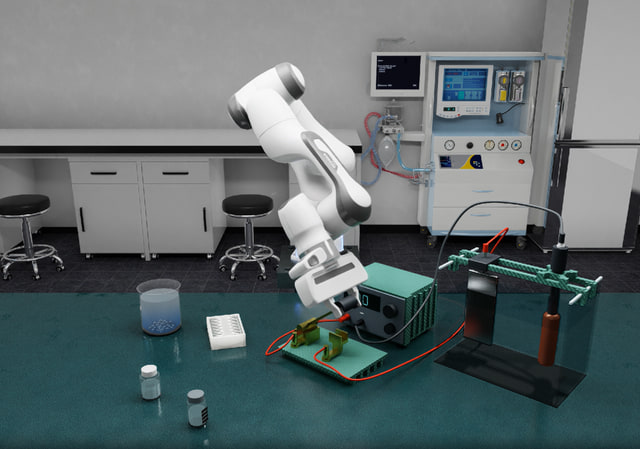}
    }
    {%
        \primarycap{Reactive Control}
        \embodiment{Single-Arm Gripper}
    }
    \cardfield{Description}{%
        The workspace contains an electrolysis cell with a growing copper deposit and a knife switch with an insulated handle. The robot's objective is to let enough copper deposit without excessive nickel impurities, then open the knife switch and leave it open.
    }
    \cardfield{Instruction}{%
        \instquote{Let enough copper deposit, then open the knife switch and leave it open.}
    }
    \cardfield{Subtask Scores}{%
        \begin{subtasklist}
            \item Open knife switch (15)
            \item Target copper mass met (45)
            \item Low impurity level met (70)
            \item Switch held open (90)
            \item Completion (100)
        \end{subtasklist}
    }
    \cardfield{Dynamics}{Copper deposits before nickel impurities co-deposit.
    }
    \cardfield{Success Criteria}{%
        Target copper mass is deposited with low impurities and the knife switch is opened and held open.
    }
\end{taskentry}

\begin{taskentry}
    {Fill Cup}
    {%
        \taskimg{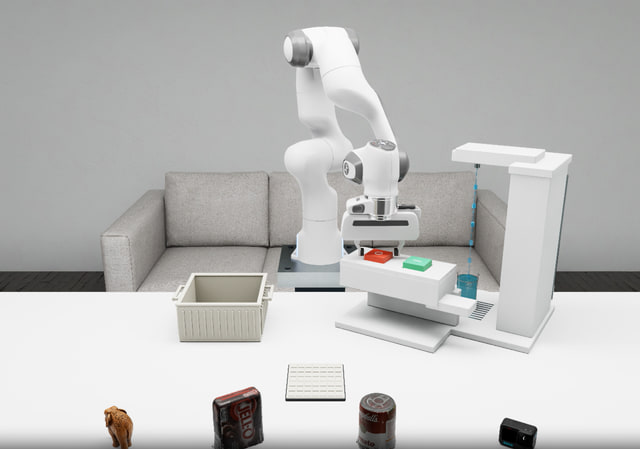}
    }
    {%
        \primarycap{Reactive Control}
        \secondcap{Precise Execution}
        \embodiment{Single-Arm Gripper}
    }
    \cardfield{Description}{%
        The workspace contains an empty cup, a dispenser with start and stop controls, and a fixed delivery tray. The robot's objective is to leave the cup about four-fifths full of water after stopping the dispenser and allowing residual flow to end, then deliver it upright to the tray without~spilling.
    }
    \cardfield{Instruction}{%
        \instquote{Fill the cup about four-fifths full of water, stopping the dispenser early enough to allow for residual flow, then wait for the flow to end and deliver the cup upright to the tray without~spilling.}
    }
    \cardfield{Subtask Scores}{%
        \begin{subtasklist}
            \item Water received (20)
            \item Fill stopped cleanly (60)
            \item Cup delivered upright (80)
            \item Completion (100)
        \end{subtasklist}
    }
    \cardfield{Dynamics}{Residual water drips after the dispenser shuts off.
    }
    \cardfield{Success Criteria}{%
        Cup is filled to ~4/5 capacity accounting for residual flow and transferred upright onto the tray without spilling.
    }
\end{taskentry}

\begin{taskentry}
    {Derust Plate}
    {%
        \taskimg{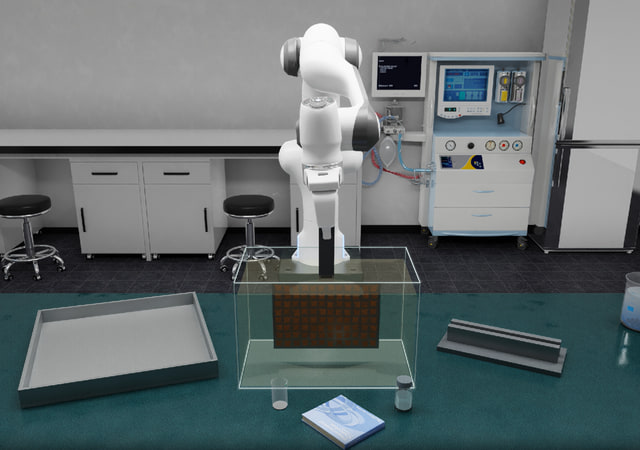}
    }
    {%
        \primarycap{Reactive Control}
        \embodiment{Single-Arm Gripper}
    }
    \cardfield{Description}{%
        The workspace contains a rusty iron plate, an acid bath for removing rust, and a tray. The robot's objective is to dip the iron plate in the bath until the rust is removed, then lift it out and place it on the tray.
    }
    \cardfield{Instruction}{%
        \instquote{Dip the iron plate in the acid bath to remove the rust, then lift it out and place it on~the~tray.}
    }
    \cardfield{Subtask Scores}{%
        \begin{subtasklist}
            \item Submerge plate in bath (15)
            \item Rust removed intact (50)
            \item Withdraw from acid (65)
            \item Deliver plate to tray (90)
            \item Completion (100)
        \end{subtasklist}
    }
    \cardfield{Dynamics}{Acid removes rust before corroding the iron plate.
    }
    \cardfield{Success Criteria}{%
        Rust layer is removed while the iron plate remains intact and is delivered to the tray.
    }
\end{taskentry}

\begin{taskentry}
    {Stop Leak}
    {%
        \taskimg{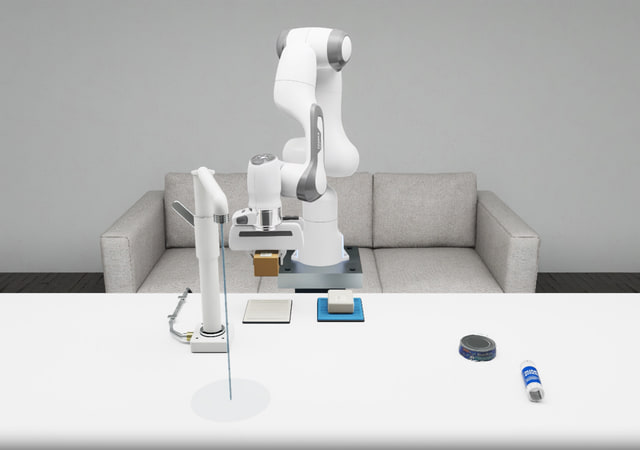}
    }
    {%
        \primarycap{Reactive Control}
        \embodiment{Single-Arm Gripper}
        \crossembodiment{Cross-Embodiment}
    }
    \cardfield{Description}{%
        The workspace contains a brown carton, a pale flat parcel, two pads, and a leaking faucet. The carton belongs on the ivory pad and the flat parcel on the blue pad. The robot's objective is to protect both packages from water damage and finish with both on their assigned pads and the faucet shut off.
    }
    \cardfield{Instruction}{%
        \instquote{Protect both packages from water damage and shut off the faucet, with the brown carton on the ivory pad and the pale flat parcel on the blue pad.}
    }
    \cardfield{Subtask Scores}{%
        \begin{subtasklist}
            \item Parcel 0 delivered dry (30)
            \item Parcel 1 delivered dry (60)
            \item Valve closed (80)
            \item Completion (100)
        \end{subtasklist}
    }
    \cardfield{Dynamics}{Water leaks from the tap and spreads on the table.
    }
    \cardfield{Success Criteria}{%
        Both packages rest on their designated dry mats and the water tap is closed.
    }
\end{taskentry}

\begin{taskentry}
    {Collect Distillate}
    {%
        \taskimg{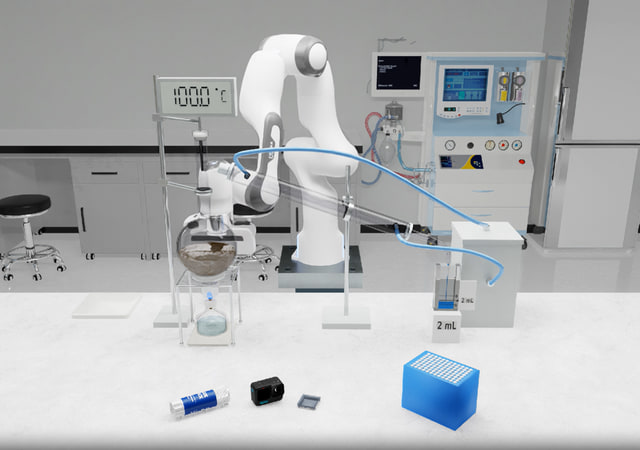}
    }
    {%
        \primarycap{Reactive Control}
        \embodiment{Single-Arm Gripper}
    }
    \cardfield{Description}{%
        The workspace contains a distillation apparatus, an alcohol lamp, a fixed container with a fill mark, and a long-handled lamp cap. The robot's objective is to collect blue distillate in the fixed container to the marked final level, extinguishing the alcohol lamp with its cap early enough to account for residual flow after heating stops.
    }
    \cardfield{Instruction}{%
        \instquote{Collect the blue distillate in the fixed container to the marked final level, extinguishing the alcohol lamp with its cap early enough to account for residual flow.}
    }
    \cardfield{Subtask Scores}{%
        \begin{subtasklist}
            \item Lift snuffer cap (10)
            \item Extinguish alcohol lamp (30)
            \item Seat \& release cap (40)
            \item 1.8--2.2 mL collected (90)
            \item Completion (100)
        \end{subtasklist}
    }
    \cardfield{Dynamics}{Thermal inertia keeps distillate dripping after cap.
    }
    \cardfield{Success Criteria}{%
        Alcohol lamp is capped in time so residual distillate brings the liquid level to the marked target.
    }
\end{taskentry}

\begin{taskentry}
    {Fetch Iced Drink}
    {%
        \taskimg{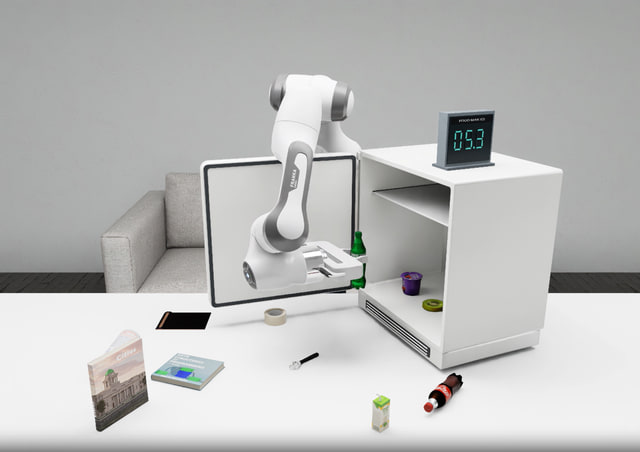}
    }
    {%
        \primarycap{Reactive Control}
        \secondcap{Target Selection}
        \embodiment{Single-Arm Gripper}
        \crossembodiment{Cross-Embodiment}
    }
    \cardfield{Description}{%
        The workspace contains a mini fridge containing one bottled drink and other food, with a mat outside. The robot's objective is to retrieve the bottled drink from the fridge, place it on the mat, and close the fridge promptly to keep the remaining food cold.
    }
    \cardfield{Instruction}{%
        \instquote{Retrieve the bottled drink from the fridge, place it on the mat, and close the fridge promptly to keep the remaining food cold.}
    }
    \cardfield{Subtask Scores}{%
        \begin{subtasklist}
            \item Door opened (10)
            \item Drink retrieved (35)
            \item Delivered to mat (65)
            \item Door closed (80)
            \item Food $<$ 10 C (90)
            \item Completion (100)
        \end{subtasklist}
    }
    \cardfield{Dynamics}{Opening the fridge door causes continuous warming.
    }
    \cardfield{Success Criteria}{%
        Bottled drink is placed on the exterior mat, fridge door closed, and retained food stays below 10 C.
    }
\end{taskentry}

\begin{taskentry}
    {Sear Steak}
    {%
        \taskimg{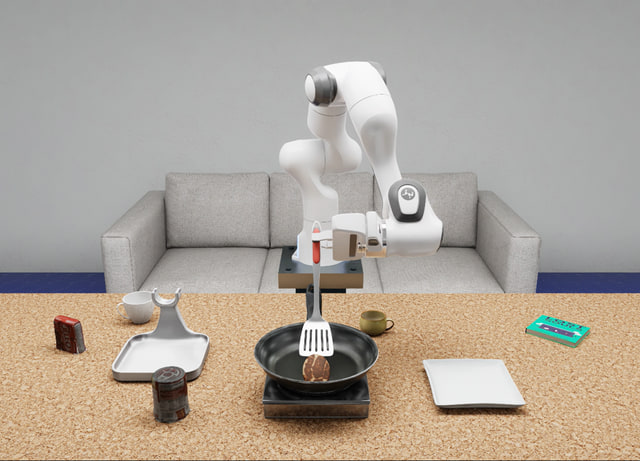}
    }
    {%
        \primarycap{Reactive Control}
        \secondcap{Precise Execution}
        \embodiment{Single-Arm Gripper}
    }
    \cardfield{Description}{%
        The workspace contains a preheated hotplate, a steak, a serving plate, a spatula, and its holder. The robot's objective is to use the spatula to cook one side of the steak, serve it, and return the spatula to its holder.
    }
    \cardfield{Instruction}{%
        \instquote{Use the spatula to cook one side of the steak, serve it, and return the spatula to~its~holder.}
    }
    \cardfield{Subtask Scores}{%
        \begin{subtasklist}
            \item One side cooked (25)
            \item Scooped (50)
            \item Served on plate (75)
            \item Spatula returned (90)
            \item Completion (100)
        \end{subtasklist}
    }
    \cardfield{Dynamics}{The preheated hotplate cooks the steak continuously.
    }
    \cardfield{Success Criteria}{%
        One side of the steak is seared, served onto the plate, and the spatula returned to its holder.
    }
\end{taskentry}

\begin{taskentry}
    {Stop Leak}
    {%
        \taskimg{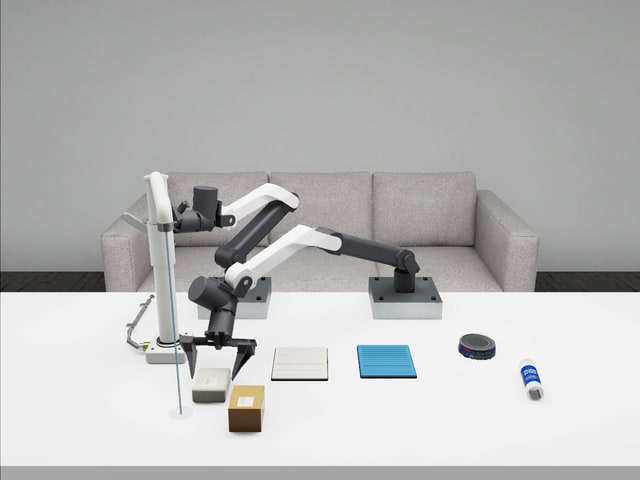}
    }
    {%
        \primarycap{Reactive Control}
        \embodiment{Dual-Arm Gripper}
        \crossembodiment{Cross-Embodiment}
    }
    \cardfield{Description}{%
        The workspace contains a leaking faucet spreading water on the worktable, two target parcels at risk of getting wet, and a dry delivery zone. The robot's objective is to rescue both target parcels dry to the safe zone and close the faucet valve using both arms.
    }
    \cardfield{Instruction}{%
        \instquote{Rescue both target parcels dry to the safe zone and close the leaking faucet valve using both arms.}
    }
    \cardfield{Subtask Scores}{%
        \begin{subtasklist}
            \item Parcel 0 delivered dry (30)
            \item Parcel 1 delivered dry (60)
            \item Valve closed (80)
            \item Completion (100)
        \end{subtasklist}
    }
    \cardfield{Dynamics}{Water leaks from the tap and spreads on the table.
    }
    \cardfield{Success Criteria}{%
        Both packages rest on their designated dry mats and the water tap is closed.
    }
\end{taskentry}

\begin{taskentry}
    {Fetch Iced Drink}
    {%
        \taskimg{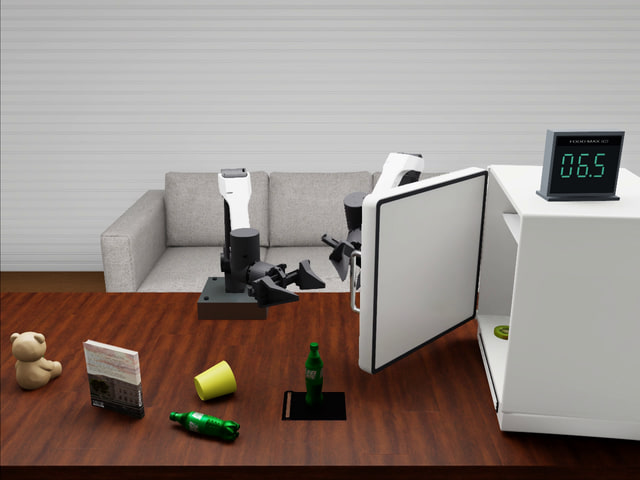}
    }
    {%
        \primarycap{Reactive Control}
        \secondcap{Target Selection}
        \embodiment{Dual-Arm Gripper}
        \crossembodiment{Cross-Embodiment}
    }
    \cardfield{Description}{%
        The workspace contains a closed refrigerator holding chilled drinks and food items beside a delivery zone on the worktable. The robot's objective is to open the refrigerator door with one arm, retrieve the requested drink and place it on the table with the other arm, and close the door promptly so the remaining items stay cold.
    }
    \cardfield{Instruction}{%
        \instquote{Open the refrigerator door with one arm, retrieve the requested drink and set it on the table with the other arm, and close the door promptly.}
    }
    \cardfield{Subtask Scores}{%
        \begin{subtasklist}
            \item Door opened (10)
            \item Drink retrieved (35)
            \item Delivered to mat (65)
            \item Door closed (80)
            \item Food $<$ 10 C (90)
            \item Completion (100)
        \end{subtasklist}
    }
    \cardfield{Dynamics}{Opening the fridge door causes continuous warming.
    }
    \cardfield{Success Criteria}{%
        Bottled drink is placed on the exterior mat, fridge door closed, and retained food stays below 10 C.
    }
\end{taskentry}

\begin{taskentry}
    {Tilt Tray}
    {%
        \taskimg{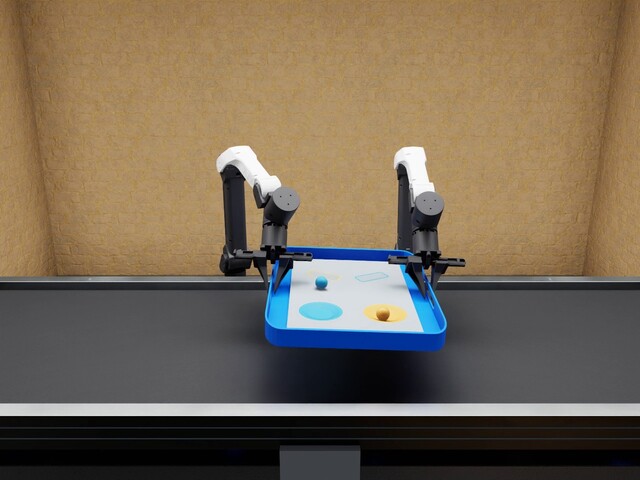}
    }
    {%
        \primarycap{Reactive Control}
        \secondcap{Motion Prediction}
        \embodiment{Dual-Arm Gripper}
    }
    \cardfield{Description}{%
        The workspace contains a moving conveyor carrying a tray with two loose balls and two marked target rings inside the tray. The robot's objective is to lift the tray with both arms without touching either ball, tilt the tray until both balls rest inside their marked targets, and return the tray to the conveyor to travel downstream.
    }
    \cardfield{Instruction}{%
        \instquote{Lift the moving tray with both arms without touching either ball, tilt it to seat both balls in their marked targets, and return it to the conveyor.}
    }
    \cardfield{Subtask Scores}{%
        \begin{subtasklist}
            \item Tray arrived, lifted (30)
            \item Both balls seated in rings (65)
            \item Tray back \& outbound (90)
            \item Completion (100)
        \end{subtasklist}
    }
    \cardfield{Dynamics}{Loose balls roll under gravity on a moving tray.
    }
    \cardfield{Success Criteria}{%
        Both balls settle inside their target rings via tray tilting without direct gripper contact, and tray returns to the belt.
    }
\end{taskentry}

\begin{taskentry}
    {Pour Tea}
    {%
        \taskimg{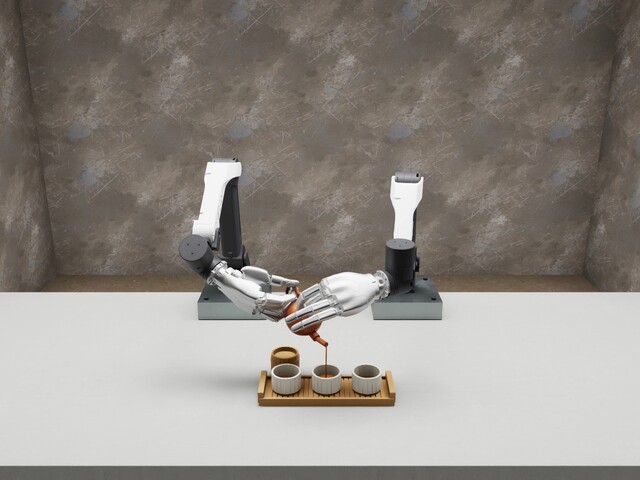}
    }
    {%
        \primarycap{Reactive Control}
        \secondcap{Precise Execution}
        \embodiment{Dual-Arm Dex}
    }
    \cardfield{Description}{%
        The workspace contains a teapot filled with tea, a loose lid resting on the teapot, a pot rest, and three empty teacups arranged on a serving tray. The robot's objective is to steady the loose lid with one hand while lifting and tilting the teapot with the other to pour tea evenly across all three cups over repeated passes without spilling.
    }
    \cardfield{Instruction}{%
        \instquote{Hold the teapot handle with your right hand and press the loose lid with your left while pouring tea evenly into the three cups.}
    }
    \cardfield{Subtask Scores}{%
        \begin{subtasklist}
            \item Qualified pour volume (35)
            \item All 3 cups filled evenly (70)
            \item Repeat pour quality (90)
            \item Completion (100)
        \end{subtasklist}
    }
    \cardfield{Dynamics}{Pouring shifts weight while a loose lid slides.
    }
    \cardfield{Success Criteria}{%
        Loose teapot lid is held steady while pouring tea evenly into three empty cups.
    }
\end{taskentry}

\begin{taskentry}
    {Catch Jet}
    {%
        \taskimg{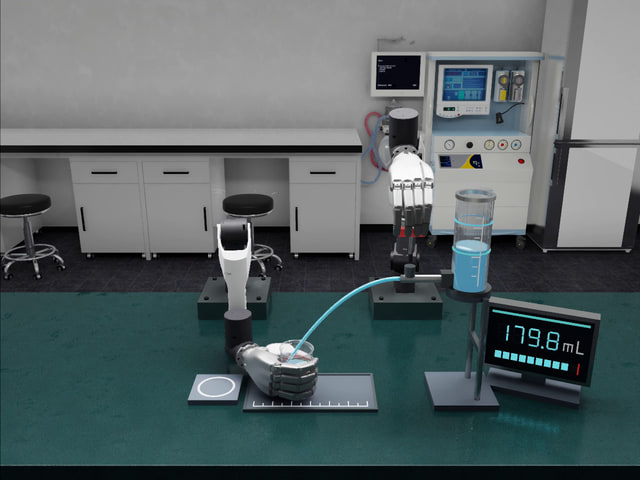}
    }
    {%
        \primarycap{Reactive Control}
        \secondcap{Motion Prediction}
        \embodiment{Dual-Arm Dex}
    }
    \cardfield{Description}{%
        The workspace contains a plugged water tank with a side nozzle, a movable beaker, and a return pad on the work surface. The robot's objective is to unplug the nozzle, hold and track the beaker beneath the shifting water jet until the target volume is caught without spilling, replug the tank, and return the upright beaker to the return pad.
    }
    \cardfield{Instruction}{%
        \instquote{Open the plug with the left hand and track the jet with the right-hand beaker until it holds 200 mL, then replug the tank and return the beaker.}
    }
    \cardfield{Subtask Scores}{%
        \begin{subtasklist}
            \item Side plug opened (15)
            \item 200 mL volume caught (50)
            \item Jet parabola tracked (70)
            \item Replugged, beaker back (90)
            \item Completion (100)
        \end{subtasklist}
    }
    \cardfield{Dynamics}{Tank drainage shrinks the water jet range.
    }
    \cardfield{Success Criteria}{%
        Torricelli water jet is tracked with the beaker to collect 200 mL, tank replugged, and both hands released $\le$ 0.5 N.
    }
\end{taskentry}

\begin{taskentry}
    {Swirl Flask}
    {%
        \taskimg{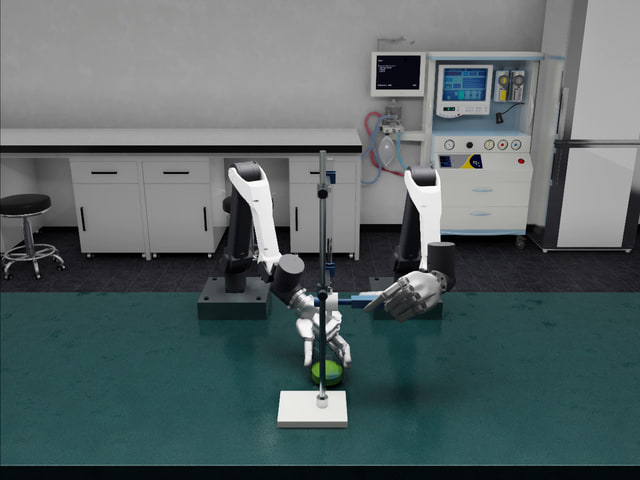}
    }
    {%
        \primarycap{Reactive Control}
        \secondcap{Precise Execution}
        \embodiment{Dual-Arm Dex}
    }
    \cardfield{Description}{%
        The workspace contains a clamped burette with a stopcock above a movable beaker of acidic sample whose indicator turns green as titrant mixes in. The robot's objective is to operate the stopcock with one hand while holding and gently swirling the upright beaker under the burette tip with the other hand, finishing with the mixed solution green, the stopcock closed, and the beaker still held under the tip.
    }
    \cardfield{Instruction}{%
        \instquote{Hold and swirl the upright beaker under the burette tip with one hand while operating the stopcock with the other until the solution turns green and the valve is closed.}
    }
    \cardfield{Subtask Scores}{%
        \begin{subtasklist}
            \item Beaker held \& dripped (20)
            \item Dosed \& mixed green (70)
            \item Stopcock shut \& native (100)
        \end{subtasklist}
    }
    \cardfield{Dynamics}{Titrant flow, sloshing, and color evolve together.
    }
    \cardfield{Success Criteria}{%
        Solution is swirled beneath the burette until uniformly green and stopcock closed with $\le$ 0.5 mL spill.
    }
\end{taskentry}

\begin{taskentry}
    {Pour Agar}
    {%
        \taskimg{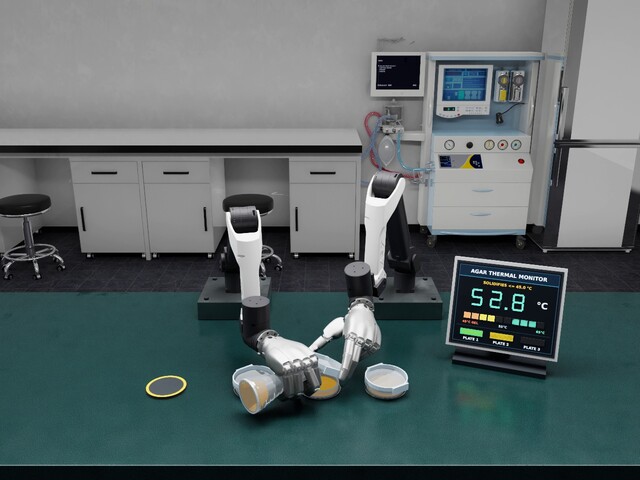}
    }
    {%
        \primarycap{Reactive Control}
        \secondcap{Precise Execution}
        \embodiment{Dual-Arm Dex}
    }
    \cardfield{Description}{%
        The workspace contains three covered Petri dishes and a warm flask of liquid agar resting on a yellow coaster on the laboratory bench. The robot's objective is to slit-open each dish lid in turn, pour the target volume of agar into all three dishes before it gels without spilling, reclose every lid, and return the flask upright onto the yellow coaster with both hands clear.
    }
    \cardfield{Instruction}{%
        \instquote{Crack each lid at one corner with your left hand and use your right hand to pour 18 to 28 mL of agar into each dish before it gels, close each lid flush, and return the flask upright to~its~coaster.}
    }
    \cardfield{Subtask Scores}{%
        \begin{subtasklist}
            \item 3 dishes filled 18--28 mL (54)
            \item 3 dishes sealed flush (81)
            \item Bottle back on coaster (90)
            \item Completion (100)
        \end{subtasklist}
    }
    \cardfield{Dynamics}{Warm liquid agar cools and solidifies over time.
    }
    \cardfield{Success Criteria}{%
        18--28 mL of agar is poured into each of three Petri dishes before gelation and all lids are closed flush.
    }
\end{taskentry}

\begin{taskentry}
    {Stop Leak}
    {%
        \taskimg{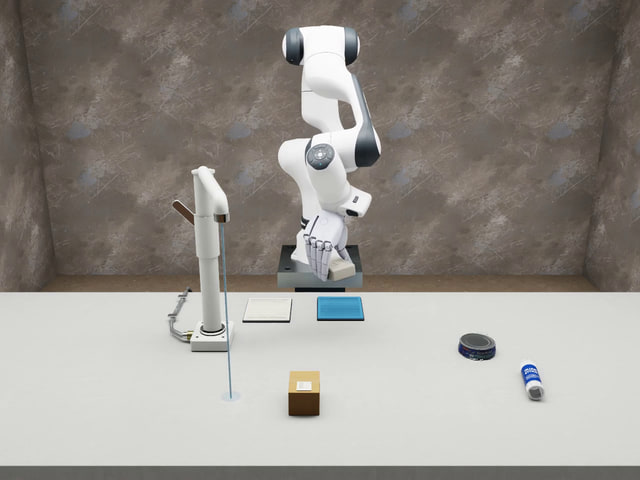}
    }
    {%
        \primarycap{Reactive Control}
        \embodiment{Single-Arm Dex}
        \crossembodiment{Cross-Embodiment}
    }
    \cardfield{Description}{%
        The workspace contains a brown carton, a pale flat parcel, two pads, and a leaking faucet. The carton belongs on the ivory pad and the flat parcel on the blue pad. The robot's objective is to protect both packages from water damage and finish with both on their assigned pads and the faucet shut off.
    }
    \cardfield{Instruction}{%
        \instquote{Protect both packages from water damage and shut off the faucet, with the brown carton on the ivory pad and the pale flat parcel on the blue pad.}
    }
    \cardfield{Subtask Scores}{%
        \begin{subtasklist}
            \item Parcel 0 delivered dry (30)
            \item Parcel 1 delivered dry (60)
            \item Valve closed (80)
            \item Completion (100)
        \end{subtasklist}
    }
    \cardfield{Dynamics}{Water leaks from the tap and spreads on the table.
    }
    \cardfield{Success Criteria}{%
        Both packages rest on their designated dry mats and the water tap is closed.
    }
\end{taskentry}

\begin{taskentry}
    {Fetch Iced Drink}
    {%
        \taskimg{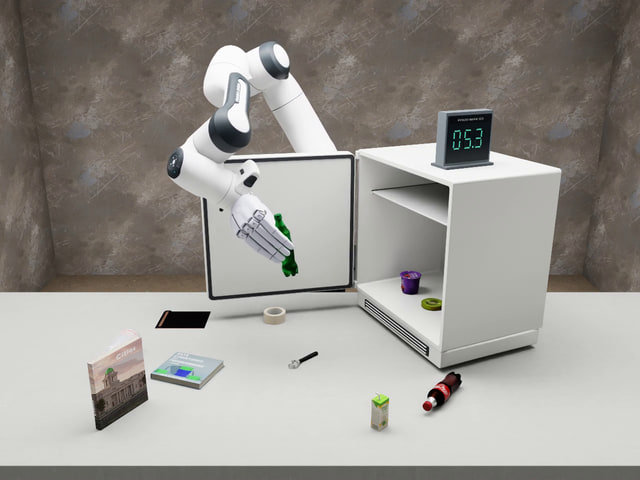}
    }
    {%
        \primarycap{Reactive Control}
        \secondcap{Target Selection}
        \embodiment{Single-Arm Dex}
        \crossembodiment{Cross-Embodiment}
    }
    \cardfield{Description}{%
        The workspace contains a mini fridge containing one bottled drink and other food, with a mat outside. The robot's objective is to retrieve the bottled drink from the fridge, place it on the mat, and close the fridge promptly to keep the remaining food cold.
    }
    \cardfield{Instruction}{%
        \instquote{Retrieve the bottled drink from the fridge, place it on the mat, and close the fridge promptly to keep the remaining food cold.}
    }
    \cardfield{Subtask Scores}{%
        \begin{subtasklist}
            \item Door opened (10)
            \item Drink retrieved (35)
            \item Delivered to mat (65)
            \item Door closed (80)
            \item Food $<$ 10 C (90)
            \item Completion (100)
        \end{subtasklist}
    }
    \cardfield{Dynamics}{Opening the fridge door causes continuous warming.
    }
    \cardfield{Success Criteria}{%
        Bottled drink is placed on the exterior mat, fridge door closed, and retained food stays below 10 C.
    }
\end{taskentry}

\begin{taskentry}
    {Separate Layers}
    {%
        \taskimg{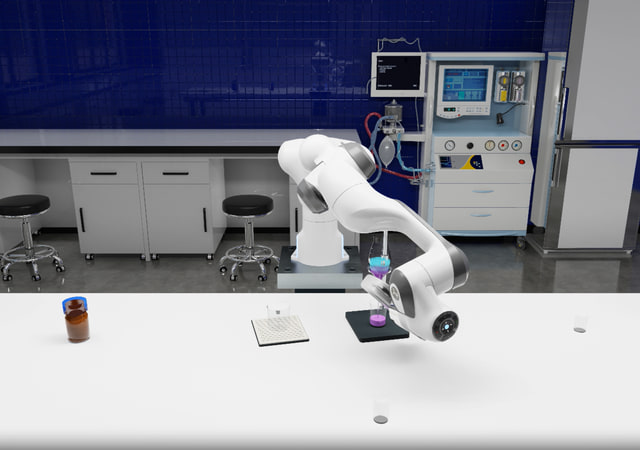}
    }
    {%
        \primarycap{Reactive Control}
        \embodiment{Single-Arm Gripper}
    }
    \cardfield{Description}{%
        The workspace contains a transfer cup on its mat holding a liquid mixture, a separating funnel, a fixed collection beaker beneath the funnel, and a mat for the transfer cup. The robot's objective is to pour the liquid mixture from the transfer cup into the funnel, return that cup to its mat, collect only the purple liquid layer from the separating funnel in the collection beaker beneath it, and close the funnel valve.
    }
    \cardfield{Instruction}{%
        \instquote{Pour the liquid mixture from the transfer cup into the separating funnel, put that cup on its mat, collect only the purple liquid layer from the separating funnel in the collection beaker beneath it, and close the funnel valve.}
    }
    \cardfield{Subtask Scores}{%
        \begin{subtasklist}
            \item Poured, cup returned (20)
            \item Purple layer drained (70)
            \item Valve closed \& stable (90)
            \item Completion (100)
        \end{subtasklist}
    }
    \cardfield{Dynamics}{Two immiscible liquid layers drain under gravity.
    }
    \cardfield{Success Criteria}{%
        Only the purple layer is drained into the collection beaker, funnel valve closed, and transfer cup returned to its mat.
    }
\end{taskentry}

\begin{taskentry}
    {Brew Coffee}
    {%
        \taskimg{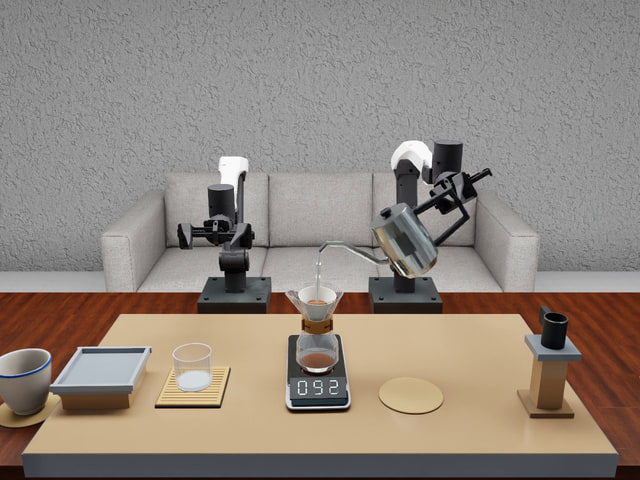}
    }
    {%
        \primarycap{Reactive Control}
        \secondcap{Long-Horizon Planning}
        \embodiment{Dual-Arm Gripper}
    }
    \cardfield{Description}{%
        The workspace contains a pour-over brewer with a seated paper filter on a digital scale, a gooseneck kettle on a coaster, a dosing cup holding 20 g of coffee grounds on a stand, a waste cup, and a filter tray on the left. The robot's objective is to rinse the filter with 30 g of water, hold the filter clear while draining the rinse water from the brewer into the waste cup and reseating both on the scale, add the 20 g of coffee grounds and return the dosing cup to its stand, pour water to 100 g, 200 g, and 300 g across three stages while pausing upright between pours and waiting for full drawdown, place the used filter into the filter tray, and leave 300 g of brewed coffee upright on the scale with the kettle returned to its coaster.
    }
    \cardfield{Instruction}{%
        \instquote{Rinse the seated filter with 30 g of water, lift the filter clear to drain the rinse water into the waste cup and reseat both on the scale, add 20 g of grounds and return the dosing cup, pour water to 100 g, 200 g, and 300 g across three stages with upright pauses and full drawdown, place the used filter in the left tray, and return the kettle to its coaster.}
    }
    \cardfield{Subtask Scores}{%
        \begin{subtasklist}
            \item Rinse \& drain/reseat (35)
            \item Dose grounds (50)
            \item Brew stages \& 300g (75)
            \item Discard filter \& native (100)
        \end{subtasklist}
    }
    \cardfield{Dynamics}{Pouring, drainage, and drawdown evolve continuously.
    }
    \cardfield{Success Criteria}{%
        Filter is rinsed (30 g water) and drained, 20 g grounds added, 300 g brew yielded, and used filter discarded.
    }
\end{taskentry}
\subsection{Long-Horizon Planning}
\label{app:long_horizon}
\ruaapplypalette{lh}

\begin{taskentry}
    {Pack and Ship Carton}
    {%
        \taskimg{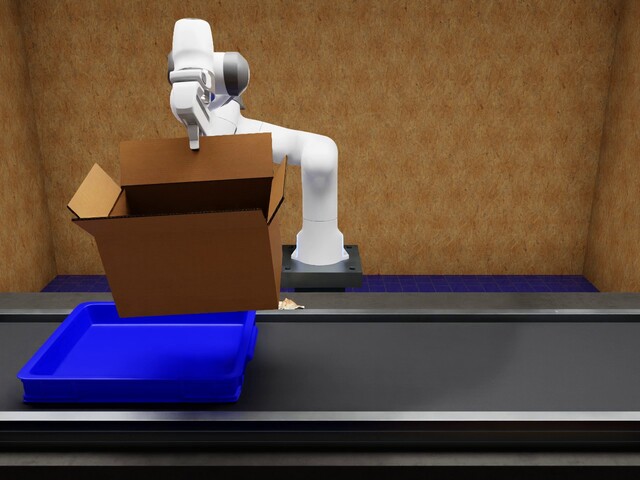}
    }
    {%
        \primarycap{Long-Horizon Planning}
        \secondcap{Precise Execution}
        \embodiment{Single-Arm Gripper}
    }
    \cardfield{Description}{%
        The workspace contains four designated items, a carton with four folding flaps, and a moving shipping tray. The robot's objective is to pack all four items into the carton, close all four flaps, and set it on the moving shipping tray.
    }
    \cardfield{Instruction}{%
        \instquote{Pack all four items into the carton, close all four flaps, and set it on the moving shipping tray.}
    }
    \cardfield{Subtask Scores}{%
        \begin{subtasklist}
            \item Pack 4 designated items (40)
            \item Close all 4 flaps (60)
            \item Carton on moving tray (90)
            \item Completion (100)
        \end{subtasklist}
    }
    \cardfield{Dynamics}{The shipping tray moves continuously on a belt.
    }
    \cardfield{Success Criteria}{%
        All 4 designated items are packed, all 4 flaps closed, and the carton rests stably on the moving tray.
    }
\end{taskentry}

\begin{taskentry}
    {Burn Iron}
    {%
        \taskimg{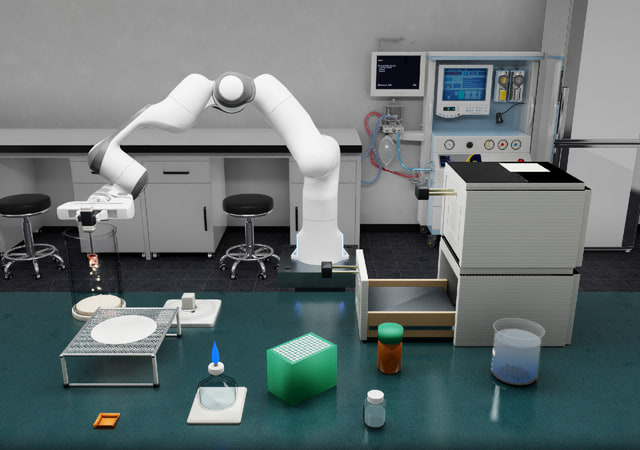}
    }
    {%
        \primarycap{Long-Horizon Planning}
        \secondcap{Reactive Control}
        \embodiment{Single-Arm Gripper}
    }
    \cardfield{Description}{%
        The workspace contains an iron-wire assembly in a drawer, an alcohol lamp, and a covered oxygen jar. The robot's objective is to retrieve the coil, heat it with the lamp, then promptly open the oxygen jar and place the coil inside to react.
    }
    \cardfield{Instruction}{%
        \instquote{Retrieve the coil, heat it with the lamp, then open the oxygen jar and place it inside~to~react.}
    }
    \cardfield{Subtask Scores}{%
        \begin{subtasklist}
            \item Grasp iron wire (15)
            \item Heat wire over lamp (35)
            \item Stage on mesh (50)
            \item Place wire in jar (70)
            \item $\ge$15\% oxidation (90)
            \item Completion (100)
        \end{subtasklist}
    }
    \cardfield{Dynamics}{Heated wire cools in air as jar oxidation evolves.
    }
    \cardfield{Success Criteria}{%
        Iron wire specimen reaches and sustains the target oxidation reaction state in the oxygen jar.
    }
\end{taskentry}

\begin{taskentry}
    {Light Lamp and Recycle Match}
    {%
        \taskimg{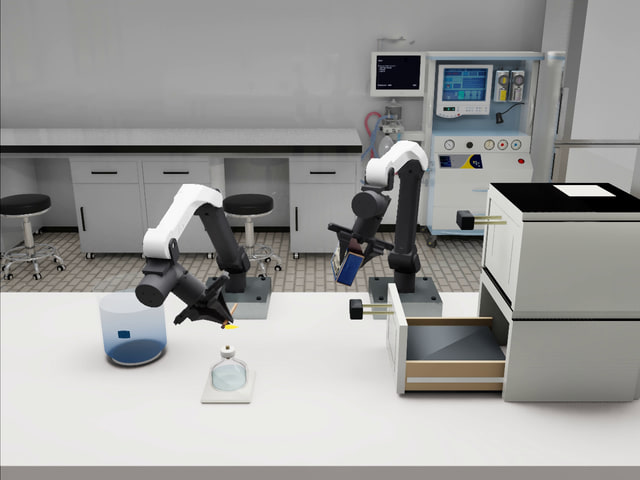}
    }
    {%
        \primarycap{Long-Horizon Planning}
        \secondcap{Precise Execution}
        \embodiment{Dual-Arm Gripper}
    }
    \cardfield{Description}{%
        The workspace contains a spirit lamp, a disposal tray, and a closed drawer holding a matchbox and a match. The robot's objective is to retrieve the match and matchbox, strike the match to light the spirit lamp, discard the used match, return the matchbox to the drawer, and close~the~drawer.
    }
    \cardfield{Instruction}{%
        \instquote{Open the drawer, strike a match on the matchbox to light the spirit lamp, discard the used match, return the matchbox, and close the drawer.}
    }
    \cardfield{Subtask Scores}{%
        \begin{subtasklist}
            \item Drawer open, get box (20)
            \item Match ignited \& lamp lit (65)
            \item Match disposed (80)
            \item Box back, drawer shut (90)
            \item Completion (100)
        \end{subtasklist}
    }
    \cardfield{Dynamics}{A struck match burns for a finite duration.
    }
    \cardfield{Success Criteria}{%
        Spirit lamp is lit with a match, used match discarded, and matchbox returned to the closed drawer.
    }
\end{taskentry}

\begin{taskentry}
    {Process Iron Wire}
    {%
        \taskimg{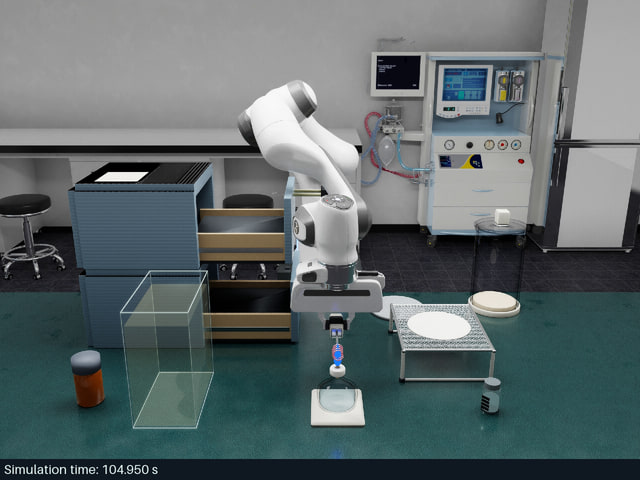}
    }
    {%
        \primarycap{Long-Horizon Planning}
        \secondcap{Reactive Control}
        \embodiment{Single-Arm Gripper}
        \compositetask{Composite: Derust Plate + Burn Iron}
    }
    \cardfield{Description}{%
        The workspace contains a drawer holding a rusty iron coil, an acid bath, an alcohol lamp, and an oxygen jar. The robot's objective is to retrieve the coil, remove its rust in the bath, heat it directly, and transfer it into the oxygen jar to react.
    }
    \cardfield{Instruction}{%
        \instquote{Grab the coil, strip its rust in the bath, heat it directly, then transfer it into the oxygen jar to react.}
    }
    \cardfield{Subtask Scores}{%
        \begin{subtasklist}
            \item Retrieve holder (10)
            \item Derust coil in acid (35)
            \item Heat coil (55)
            \item Open oxygen jar (65)
            \item Coil inserted \& reacting (90)
            \item Native completion (100)
        \end{subtasklist}
    }
    \cardfield{Dynamics}{Acid corrodes wire and heated wire cools rapidly.
    }
    \cardfield{Success Criteria}{%
        Same iron wire is derusted, heated, and sustains target oxidation in the oxygen jar.
    }
\end{taskentry}

\begin{taskentry}
    {Prop and Sort Tools}
    {%
        \taskimg{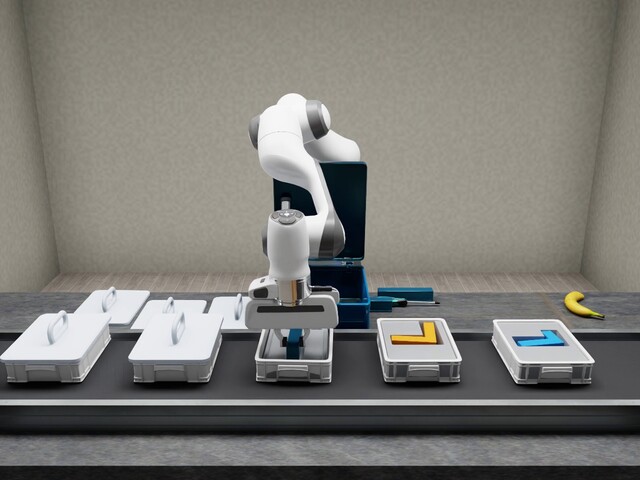}
    }
    {%
        \primarycap{Long-Horizon Planning}
        \secondcap{Precise Execution}
        \embodiment{Single-Arm Gripper}
        \compositetask{Composite: Fetch Wrench + Slot Tools}
    }
    \cardfield{Description}{%
        The workspace contains a toolbox holding two L-shaped blocks, one elongated block, and an obstacle, rods of different lengths, and lidded boxes moving along a conveyor, some with slots inside. The robot's objective is to open the toolbox, find a suitable object to prop its lid open, move the obstacle aside, uncover the slots, and insert matching items into all three slots.
    }
    \cardfield{Instruction}{%
        \instquote{Open the toolbox, prop its lid with a suitable object, move the obstacle aside, uncover the conveyor slots, and insert a matching item into each of the three slots.}
    }
    \cardfield{Subtask Scores}{%
        \begin{subtasklist}
            \item Lid opened \& propped (20)
            \item Banana removed (30)
            \item All 3 parts seated in slots (90)
            \item Native completion (100)
        \end{subtasklist}
    }
    \cardfield{Dynamics}{A spring lid closes while boxes move on a belt.
    }
    \cardfield{Success Criteria}{%
        Toolbox lid is propped open, distractor removed, and all 3 parts are seated in matching moving-tray slots.
    }
\end{taskentry}

\begin{taskentry}
    {Fetch and Serve Steak}
    {%
        \taskimg{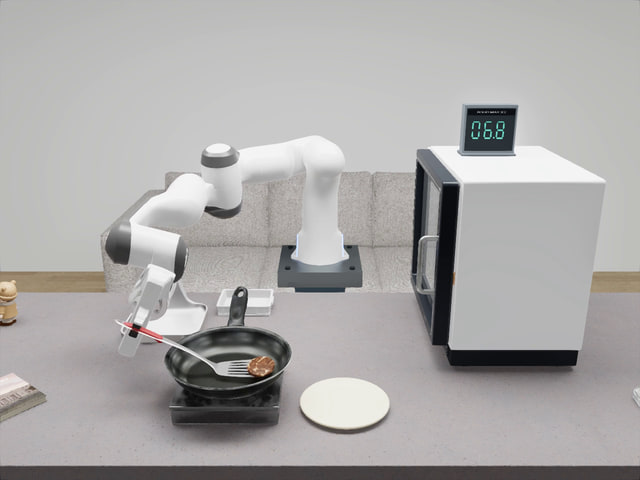}
    }
    {%
        \primarycap{Long-Horizon Planning}
        \secondcap{Reactive Control}
        \embodiment{Single-Arm Gripper}
        \compositetask{Composite: Fetch Iced Drink + Sear Steak}
    }
    \cardfield{Description}{%
        The workspace contains a glass-front cold cabinet holding a steak on a prep tray alongside other food, an empty skillet, a spatula, and a serving plate. The robot's objective is to take out the tray, close the cabinet promptly to keep the remaining food cold, slide the steak into the skillet, sear one side, and serve it on the plate with the spatula.
    }
    \cardfield{Instruction}{%
        \instquote{Take out the prep tray, close the cabinet promptly to keep the remaining food cold, slide the steak into the skillet, sear one side, and serve it on the serving plate with the spatula.}
    }
    \cardfield{Subtask Scores}{%
        \begin{subtasklist}
            \item Tray out \& door shut (25)
            \item Poured into skillet (45)
            \item Single-side cooked (65)
            \item Served on plate (90)
            \item Native completion (100)
        \end{subtasklist}
    }
    \cardfield{Dynamics}{The cold cabinet warms while the skillet cooks.
    }
    \cardfield{Success Criteria}{%
        Steak tray retrieved with cold cabinet shut ($<$10 C), one side seared, and steak served onto the plate.
    }
\end{taskentry}

\begin{taskentry}
    {Clear and Pack Obstacles}
    {%
        \taskimg{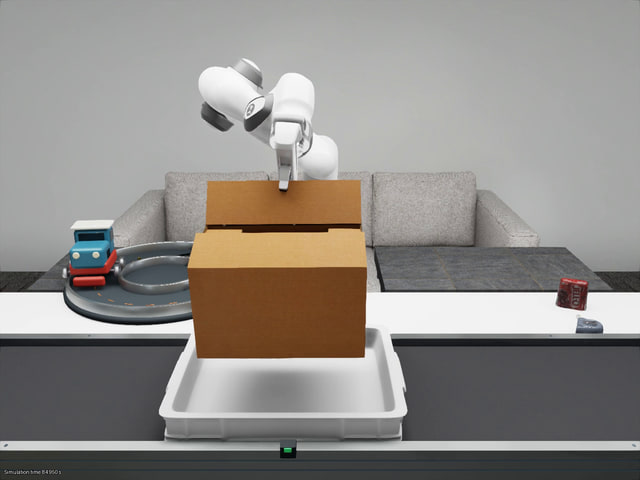}
    }
    {%
        \primarycap{Long-Horizon Planning}
        \secondcap{Motion Prediction}
        \embodiment{Single-Arm Gripper}
        \compositetask{Composite: Clear Track + Pack and Ship Carton}
    }
    \cardfield{Description}{%
        The workspace contains a moving train, a circular track with tall and low obstacles, a carton, and a moving tray. The robot's objective is to clear the tall obstacles from the track and pack those same objects into the carton, close its flaps, and release the carton securely on the tray before the tray crosses the shipping line. Let the train complete a collision-free lap on its own; clearing, packing, and the lap may overlap. Low obstacles may remain on the track, be packed into the carton, or be safely released on the table, provided they do not interfere with the train. Keep the cargo inside and the carton closed and securely supported until both delivery and the train's lap~are~complete.
    }
    \cardfield{Instruction}{%
        \instquote{Clear the tall obstacles from the track into the carton, close its flaps, and release it securely on the moving tray before the tray crosses the shipping line while letting the train complete a collision-free lap.}
    }
    \cardfield{Subtask Scores}{%
        \begin{subtasklist}
            \item Tall obstacles packed (40)
            \item Low safe \& patrol (70)
            \item Carton closed \& shipped (90)
            \item Finish (100)
        \end{subtasklist}
    }
    \cardfield{Dynamics}{A train loops on the track as the tray moves.
    }
    \cardfield{Success Criteria}{%
        Tall obstacles are packed and closed inside the carton on the moving tray, low obstacles remain safe, and the train completes a lap.
    }
\end{taskentry}

\begin{taskentry}
    {Separate and Assay Sample}
    {%
        \taskimg{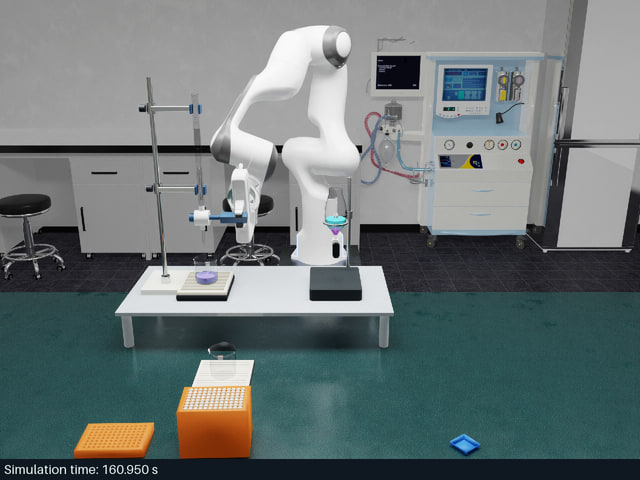}
    }
    {%
        \primarycap{Long-Horizon Planning}
        \secondcap{Reactive Control}
        \embodiment{Single-Arm Gripper}
        \compositetask{Composite: Separate Layers + Titrate Solution}
    }
    \cardfield{Description}{%
        The workspace contains a source beaker holding a two-phase liquid sample, a separatory funnel with a valve, a receiving beaker beneath the funnel, and a burette with a valve above a titration mat. The robot's objective is to pour the sample into the separatory funnel and wait for separation, collect only the lower aqueous layer in the receiving beaker before closing the funnel valve, move that same receiving beaker upright onto the titration mat beneath the burette, titrate the collected liquid with mixing pauses to the cyan endpoint, and finish with the beaker upright on the mat, both valves closed, and the beaker and valves released.
    }
    \cardfield{Instruction}{%
        \instquote{Pour the two-phase sample from the source beaker into the separatory funnel and wait for separation, collect only the lower aqueous layer in the receiving beaker and close the funnel valve before the upper layer enters, carry that same receiving beaker upright to the mat beneath the burette, titrate the collected liquid with mixing pauses until the cyan endpoint, and finish with both valves closed and the beaker and valves released.}
    }
    \cardfield{Subtask Scores}{%
        \begin{subtasklist}
            \item Sample extracted/poured (15)
            \item Purple layer drained (40)
            \item Receiver transferred (60)
            \item Titrated to green (90)
            \item Valves closed (100)
        \end{subtasklist}
    }
    \cardfield{Dynamics}{Funnel drainage transitions into titration.
    }
    \cardfield{Success Criteria}{%
        Purple layer drained ($\ge$72\% aqueous, $<$2 mL organic), solution titrated to green endpoint, and both valves closed.
    }
\end{taskentry}

\end{document}